\documentclass{article}
\usepackage{wrapfig}
\usepackage[ruled,linesnumbered,vlined]{algorithm2e}
\usepackage{iclr2027_conference,times}
\SetKwInput{Given}{given}
\SetKwComment{Comment}{\small$\triangleright$ }{}
\SetCommentSty{textit}
\SetAlgoSkip{}

\usepackage{amsmath,amssymb,amsthm}
\usepackage{mathtools}
\usepackage{graphicx}
\usepackage{array}
\usepackage{booktabs}
\usepackage{longtable}
\usepackage{xcolor}
\usepackage{multirow}
\usepackage{url}
\usepackage{hyperref}
\usepackage{float}
\usepackage{capt-of}
\usepackage{enumitem}
\usepackage{cleveref}
\usepackage{etoolbox}
\makeatletter
\patchcmd{\LT@makecaption}{\sbox\@tempboxa}{\normalsize\sbox\@tempboxa}{}{}
\makeatother

\makeatletter
\newcommand{\tse}[1]{\raisebox{-0.35ex}{\@tempdima=\f@size pt\relax\@tempdima=0.75\@tempdima
  \fontsize{\the\@tempdima}{\the\@tempdima}\selectfont\textpm#1}}
\makeatother

\AtBeginDocument{\setlength{\parskip}{.5pc plus 2pt minus 1pt}}
\AtBeginEnvironment{table}{\setlength{\belowcaptionskip}{6pt}}

\newtheoremstyle{tight}{2pt}{\glueexpr 3pt-\parskip\relax}{\itshape}{}{\bfseries}{.}{.5em}{}
\theoremstyle{tight}
\newtheorem{theorem}{Theorem}
\newtheorem{lemma}{Lemma}

\newtheorem{assumption}{Assumption}

\newcommand{\E}{\mathbb{E}}
\newcommand{\R}{\mathbb{R}}
\renewcommand{\Pr}{\mathbb{P}}
\newcommand{\coh}{c}
\newcommand{\rest}{w}
\newcommand{\dn}{r}
\newcommand{\forget}{\lambda}
\newcommand{\mem}{\tau}
\newcommand{\loopstop}{\texorpdfstring{\mbox{\textsc{LoopStop}}}{LoopStop}}

\title{Quality-Blind Detection of Settling in \\Agentic AI Loops}

\author{Shiqiang Wang \\
University of Exeter, United Kingdom \\
\texttt{s.wang9@exeter.ac.uk} \\
\And
Herbert Woisetschl\"ager \\
IBM Research, Switzerland \\
\texttt{h.woisetschlaeger@ibm.com}
}

\iclrfinalcopy

\begin{document}
\addtocontents{toc}{\protect\setcounter{tocdepth}{-1}}
\maketitle

\begin{abstract}
In an agentic AI loop, a generator proposes a change, an evaluator accepts or rejects it, the accepted change is applied, and the cycle repeats. The loop usually cannot see the true quality of what it produces, so practitioners often give it a fixed budget of rounds. With this practice, the loop may continue running even after it has stopped improving, which wastes compute and may also end up with a worse quality than stopping earlier. In this paper, we propose a stopping algorithm that detects whether a loop has settled based on a \textit{quality-blind detector}, which sees only the artifact and the evaluator's accept or reject decision. We first show that no quality-blind detector can tell whether the quality is increasing or decreasing. It can at most tell how much the quality could still change. To measure that change, we hash any artifact into a sketch whose update is a round's edit. On the path of sketches, a coherence metric measures the share of the recent updates' magnitude that carries a net edit distance in the artifact. Once a loop has settled, its successive edits no longer change the artifact in a common direction. We approximate the value that the coherence takes at that point by a closed-form function. Our algorithm, named \loopstop{}, scores each change by its coherence relative to that value and accumulates the scores over the rounds that changed the artifact. A rejected round enters the sum as a change of magnitude zero, so that a loop whose evaluator has stopped accepting is covered by the same accumulation. Across multiple families of loops, we find that on average \loopstop{} achieves higher quality at fewer rounds than adaptive baselines and running to the budget.
\end{abstract}

\section{Introduction}
Language model agents nowadays can improve their own work in a loop, where a generator offers a
proposal and an evaluator judges it. Then, the accepted change by the evaluator is applied to the
\emph{artifact} before the cycle repeats \citep{madaan2023selfrefine}. The artifact is the
object that the loop improves, e.g., files, numerical parameters, etc.
Designing such loops has become its own practice \citep{anthropic2024agents}, which is sometimes referred to as
\emph{loop engineering} \citep{osmani2026loop}. A challenge is that the true quality of the artifact is usually
not known to the loop. For instance, a coding agent typically does not have access to hidden test
suites or real-world deployment results at development time. An agent tuning a controller rarely knows the real cost of the drive either.

In current practice, the harness, which is the program that runs the agent, usually gives the loop a fixed
budget of rounds that may be pre-specified by the user. All the rounds then run without knowing whether they actually improve
the artifact. Recent works suggest that the quality that a generator-evaluator cascade can reach depends on the evaluator's judgment of which updates from the generator are kept \citep{aksu2026odds, han2026cascades}. Under self-correction, the loop stagnates when a model cannot
verify its own reasoning \citep{huang2024largelanguage, kamoi2024correct,
stechly2024selfverification}. It has also been shown that most of a repair loop's gain arrives early
\citep{arimbur2026howmany, javaji2025anotherturn}, and coding agents that have reached the
right code can continue and replace it \citep{kim2026coherence}. A research gap is that the round at which a
loop has \emph{settled}, meaning that its true quality has stopped increasing, has not been measured.
We therefore ask the following question.

\begin{quote}
\emph{Can a detector tell whether a loop has settled from the artifact and the
evaluator's accept or reject decision alone, without knowing the true quality of the artifact?}
\end{quote}

The problem is hard because nothing inside the loop has information about the hidden true quality. The
artifacts thus come from a process that could act identically under a completely different
quality function. Change in the artifact is therefore not always evidence of progress. A detection rule
that fits a single kind of evaluator can also fail under another evaluator. For instance, a naive rule that counts consecutive
rejections works only with an evaluator that rejects. An inspector, which names a
problem instead of rejecting the update, rejects nothing. We make the following contributions.

\textbf{Impossibility result for quality-blind detection
(Theorem~\ref{thm:limits}).} A detector is \emph{quality-blind} when it sees the artifacts
and the evaluator's accept or reject decisions but not the true quality. We show that no such detector can
tell the sign of the quality change, and the most it can claim is a bound on the magnitude of change. We assume that the quality is Lipschitz in a distance between rounds, so that
a small edit changes the quality by at most a proportional amount. With this assumption, we turn that claim into a
bound on the distance between rounds. With each artifact mapped to a sketch vector, the
\emph{artifact path} accumulates their updates. Stopping becomes the question of whether the path still has a common direction, i.e.,
whether its consecutive updates still share a direction.

\textbf{Novel quality-blind stopping algorithm \loopstop{} (Algorithm~\ref{alg:stop},
Theorems~\ref{thm:rest} and~\ref{thm:test}).} We propose an online algorithm that stops a
loop based on the artifact path and the evaluator's decision alone. Our sketch turns text, structured data, and numerical
parameters in the artifact into vectors whose update across a round is that round's edit. On
the path of sketches, the coherence of the recent updates has a closed-form value under an approximation if the updates share no
direction. The excess of the coherence above that value then reflects the signal-to-noise ratio of the updates. We bound the probability that the accumulated scores stop a loop whose signal-to-noise ratio is above a
threshold and the delay once the updates share no direction.

\textbf{Extensive evaluations across 12 benchmarks.} We evaluate \loopstop{} across a set of benchmarks with varying difficulties
and find that \loopstop{} performs well for different types of tasks. \loopstop{} provides higher quality on average across all benchmarks compared to the next best adaptive baseline and to running to the budget, at fewer rounds than either.

\textbf{Related work.} Studies of self-improvement and coding-agent trajectories, which find that failed
trajectories repeat the same actions and replace correct code \citep{bouzenia2025understanding, majgaonkar2026understanding,
kim2026coherence, zhao2026failure}, score completed trajectories with the true quality
after the fact. Deployed agent frameworks run a loop to its budget
\citep{wang2025openhands, wu2023autogen, yang2024sweagent}, or stop it on repeated
actions and errors after a number of rounds that is set by hand \citep{openhands2026stuck}. Most stopping rules for a loop in progress rely on a verifier that observes the
quality at every round \citep{hammar2026optimal, sadhuka2025evaluator} or on the model's own
decision or confidence \citep{chen2026svr, lin2026bagen}. Other rules rely on a judge over the transcript
\citep{pandya2026strained} or on monitoring data from earlier episodes \citep{dubey2026realtime}. The
exception is semantic early stopping \citep{shrivastava2026semantic}, which thresholds the
distance between consecutive drafts under a model embedding at a threshold tuned on held-out
runs. None of these works derives its stopping threshold from the settled value of a path
statistic instead of tuning it. These works also do not state what the artifact path and the evaluator's
decisions alone can establish. A more detailed related work discussion is in Appendix~\ref{app:related}.

\section{What a Quality-Blind Detector Can Conclude}
\label{sec:limits}

We index the rounds in a loop by $t = 0, 1, \dots, T-1$. Round $0$ makes the first attempt, and
every later round draws a proposal from the generator and either applies it or not. Let $A_t \in \{0,1\}$ equal $1$ when the change was applied,
and $\xi_t$ denote the artifact that round $t$ starts from. Round $t$ then leaves the
artifact $\xi_{t+1}$, where a rejected round leaves $\xi_{t+1} = \xi_t$. A \emph{loop} is a
single pass of this cycle on a single task, and its \emph{trajectory} is the sequence of
artifacts and decisions that it leaves. The evaluator either accepts or rejects each
proposal, or acts as an \emph{inspector} and names a problem for the generator to fix. In the case of an inspector, every proposed change is applied, and $A_t = 1$ at every round with a proposal. Let $q\in[0,1]$ denote the true quality of an artifact, and
$\Delta_{t,W} = q(\xi_{t+W}) - q(\xi_t)$ denote the change in quality over the $W$ rounds
from round $t$ on, for $t + W \le T$.

\begin{assumption}[what the detector sees]
\label{ass:obs}
The loop never uses $q$. A detector run at the end of round $t$ is a function of
$\xi_0, \dots, \xi_{t+1}$ and $A_0, \dots, A_t$ alone. The detector receives no value of $q$ at
any round and no other input that depends on $q$ either.
\end{assumption}

Assumption~\ref{ass:obs} describes a deployed loop, whose harness has the artifact and
the evaluator's decisions but not the true quality score that the loop is meant to raise. Appendix~\ref{app:notation} lists the mathematical notations, and full proofs of all the theorems
are in Appendix~\ref{app:proofs}.

\begin{theorem}[no quality-blind detector can favor an increase in quality over a decrease]
\label{thm:limits}
Let $\Pr$ and $\Pr'$ denote the distributions of the loop scored by $q$ and of the same
loop scored by $1 - q$, and let $\Delta'_{t,W} = (1 - q)(\xi_{t+W}) - (1 - q)(\xi_t)$ denote
the change in quality of the second loop. Then $\Pr'(C) = \Pr(C)$ for every event $C$ that
is a statement about $\xi_0, \dots, \xi_T$ and $A_0, \dots, A_{T-1}$ alone, and for every
$\zeta > 0$ and every such $C$ with $\Pr(C) > 0$,
\[
  \Pr'(\Delta'_{t,W} > \zeta \mid C) \;=\; \Pr(\Delta_{t,W} < -\zeta \mid C).
\]
\end{theorem}

Theorem~\ref{thm:limits} holds because replacing $q$ by $1 - q$ leaves the distribution of the observations
unchanged and flips the sign of $\Delta_{t,W}$.
Intuitively, any quality definition can be reversed, so that the same path of artifacts and decisions is consistent with a quality that
increases and with a quality that decreases.
Therefore, a quality-blind detector can at most conclude under further assumptions that the quality has stopped changing.
This limit is why
\loopstop{} detects settling from the changes of the artifact, whose direction the evaluator sets by accepting improvements, although the detector cannot infer that direction. A path whose updates share a strong direction (Section~\ref{sec:stop}) therefore does not look settled, and its changes keep \loopstop{} running whether that direction raises or lowers the quality. Conversely, an improvement whose updates share no direction, e.g., through edits to unrelated parts of the artifact, looks settled to \loopstop{}. Appendix~\ref{app:after-peak} measures how frequently each case occurs.

\begin{assumption}[the quality is Lipschitz in a distance between rounds]
\label{ass:lip}
There is a distance $d$ between the rounds of a loop and a constant $L < \infty$ with
$|q(\xi_s) - q(\xi_t)| \le L\,d(s, t)$ for all rounds $s$ and $t$.
\end{assumption}

The constant $L$ is fixed in advance for all loops, so the assumption requires equal quality at distance zero. Let $d(s, t)$ be the magnitude of the sum of the updates between rounds $s$ and $t$, and let the updates be
independent with a common distribution of finite variance. Under
Assumption~\ref{ass:lip}, the expected magnitude of the quality change $\Delta_{t,W}$ is
then at most $L$ times the root mean squared magnitude of the sum of the $W$ updates from
round $t$ on (Appendix~\ref{app:props}).

\vspace{-0.3em}
\section{\loopstop{}}
\vspace{-0.3em}
\subsection{Sketch of the Artifact}
\label{sec:extract}

\textbf{Requirements for the sketch.}
Let $S(\xi) \in \R^{m}$ denote the \emph{sketch} of an artifact $\xi$, defined below, which
is a vector with a dimension $m$ fixed before the loop starts. The $m$ \emph{coordinates} of the sketch are
indexed by $r = 1, \dots, m$. Let $u_t \in \R^m$ denote the \emph{update} of round $t$,
defined in \eqref{eq:diff} below, which is the difference $S(\xi_{t+1}) - S(\xi_t)$ plus a
term for any text moved elsewhere, divided by a scalar. The update is zero when the
round is rejected. The \emph{path} is the sequence $x_0, x_1, \dots$ of the accumulated
updates, $x_t = \sum_{s<t} u_s$, i.e., the trajectory of Section~\ref{sec:limits} mapped
into $\R^m$ without the decisions.
The \emph{magnitude} of a vector is its Euclidean norm, e.g., $\|u_t\|$ for an update. The \emph{distance} $d(s, t) = \|x_t - x_s\|$ between rounds $s$ and $t$ is the
$d$ of Assumption~\ref{ass:lip}. This distance equals the magnitude of the sketch difference divided by the
divisor of the updates if nothing was moved elsewhere and the divisor stayed the same
(Appendix~\ref{app:construct}).
The sketch
cuts an artifact into \emph{parts}, each of which is a \emph{name} paired with a \emph{quantity}.
The name identifies a piece of the artifact, e.g., a token of a text, the key of a value in
structured data, or the index of an entry of a parameter vector. The quantity is
how much of that piece is held by the artifact.
The sketch needs to meet the following requirements so that it is usable for quality-blind detection.
\begin{enumerate}[label=R\arabic*:,leftmargin=2.6em,topsep=1pt,itemsep=0pt]
\item \emph{The sketch vector has a fixed dimension $m$ independent of which names the
loop will produce.} A vector that grows in dimension as later rounds bring
tokens and parameter names would put early and late updates in spaces of different dimensions, which cannot be compared.
\item \emph{A part that the round did not edit contributes nothing to the update.}
Otherwise the same edit made to two different artifacts would give two different updates.
\item \emph{The update tracks how much the artifact changed.} The common direction
of the path is measured against the scatter of its updates. A single-line fix and a
rewrite of the whole artifact should therefore give updates of different magnitudes. A change of the same
relative size has to count the same,
e.g., doubling $0.5$ and
doubling $50$ should give updates of equal magnitude.
\end{enumerate}

\begin{figure}[!t]
\centering
\includegraphics[width=\linewidth]{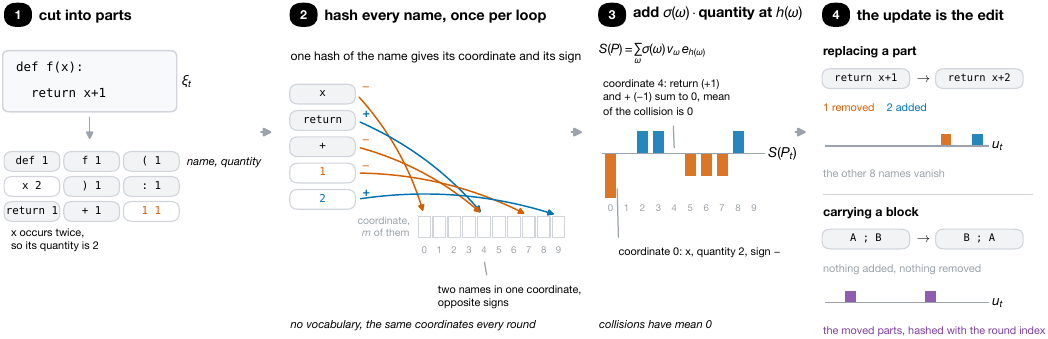}\vspace{-0.5em}
\caption{The four stages of a sketch. Parts are cut from the artifact, and each name is
hashed to a coordinate of the sketch and a sign. The signed quantities are added into those
coordinates (the bars), and the update keeps only the edit.\vspace{1em}}
\label{fig:construction}
\end{figure}

Following these requirements, we describe the design of \loopstop{}'s sketch next.

\textbf{The parts.} The type of a component in the artifact decides how it is partitioned into
parts. Text is partitioned into sequences of $n$ consecutive tokens, with a
token being a word or a symbol, and each distinct sequence carries as its quantity how many times it occurs. A scalar
or a vector of scalars is partitioned into its entries, and an entry of value $v$ carries
$\mathrm{sign}(v)\log(1+|v|/s)$. Here $s$ is the
magnitude of that entry at the start of the loop, or $s = 1$ if that magnitude is zero.
A change by a given factor of an entry's starting magnitude is then the same distance for every entry, as R3 requires.
For example, going from $s$ to $2s$ adds $\log 3 - \log 2$ regardless of what $s$ is.
Structured data is partitioned into the parts of its innermost values, with each name prefixed by the keys that lead to the value. For example, the depth value $3$ in \texttt{\{"model":\{"depth":3\}\}} is a part named \texttt{model/depth}.
Names come from content, since an insertion shifts every later line index.

\textbf{The sketch.} Figure~\ref{fig:construction} shows the four stages of the construction. A hash
function $H$ is a pseudo-random map from strings to integers whose seed is drawn once at
the start of the loop. Our implementation uses the same fixed seed for every loop. The bits of $H(\omega)$ above the lowest give the coordinate $h(\omega) = \lfloor H(\omega)/2 \rfloor
\bmod m$ of the sketch into which a name $\omega$ is hashed. The lowest bit gives the sign $\sigma(\omega)$, as in signed feature
hashing \citep{weinberger2009feature}. The sign makes two names that share
a coordinate offset each other on average instead of accumulating. The sketched inner products
are therefore unbiased, and their variance decreases as $1/m$ (see Appendix~\ref{app:construct}). Hashing
needs no vocabulary and fixes $m$ in advance, which is what R1 requires. Let $P_t$ denote
the set of parts of the artifact $\xi_t$, in which each name occurs once. The \emph{sketch}
of a set of parts $P$ is $S(P) = \sum_{(\omega, v) \in P} \sigma(\omega)\,v\,e_{h(\omega)}$,
with $e_r$ the unit vector of coordinate $r$, and $S(\xi_t) = S(P_t)$. The sketch is linear in the quantities, so a
name whose quantity is the same in both artifacts vanishes from the difference
$S(P_{t+1}) - S(P_t)$. The update of round $t$ is defined as
\begin{equation}
\label{eq:diff}
  u_t = \big(S(\text{added}) - S(\text{removed}) + S_t(\text{moved elsewhere})\big)/\psi_t,
\end{equation}
where the first two arguments are the names whose quantity round $t$ raised or lowered,
each paired with the size of the change. The third argument is the set of parts that the round moved elsewhere, and
$S_t$ is the sketch taken under names with the round index $t$ appended. Before the division by $\psi_t$ the first
two terms are the difference of the two sketches, to which an unedited part adds nothing, as R2 requires. For text and structured data the divisor $\psi_t$ is the larger of $1$ and the square root of the mean number of parts of the two artifacts, with a token counted at each of its occurrences, and $\psi_t = 1$ for numbers. An update's magnitude is then
relative to the artifact's size, as R3 requires.

\textbf{Recording a block moved elsewhere in the third term of \eqref{eq:diff}.} A
round that only carries a block of text to another place leaves the quantity of every part unchanged, so the
first two terms are zero. A version control diff, e.g., the output of \texttt{git diff},
aligns the two artifacts. Any name in both the deleted and the inserted list of the diff is moved,
with the smaller of its two counts as its quantity. The third term hashes the moved parts
under names with the round index appended, so that the moved blocks
of different rounds are hashed independently. On average over the hash function, a moved block then adds to the squared magnitude of its round's update and
shares no direction with any other round.

\subsection{The Coherence of the Artifact Path and Its \texorpdfstring{Noise Level}{Noise Level}}
\label{sec:coherence}
The updates of Section~\ref{sec:extract} turn the question of loop settling detection into
whether the recent updates still \emph{share a direction}, i.e., have positive inner
products. Each update then keeps part of the change of the updates before it. An improving
loop builds on its earlier edits, so the magnitude of the sum of its updates grows with the
number of updates. The edits of a settled loop, in contrast, offset each other or scatter over unrelated parts. The
sum of the updates of a settled loop therefore has a small magnitude, although the updates themselves can still be as large.
Let $\forget \in (0,1)$ denote a decay
factor and
\[
  \textstyle M_t = \frac{\sum_{j=0}^{t} \forget^{\,j} u_{t-j}}{\sum_{j=0}^{t} \forget^{\,j}},
  \qquad
  V_t = \frac{\sum_{j=0}^{t} \forget^{\,j} \|u_{t-j}\|^2}{\sum_{j=0}^{t} \forget^{\,j}},
  \qquad
  \coh_t = \frac{\|M_t\|^2}{V_t},
\]
so that $M_t$ and $V_t$ are decay-weighted averages of the updates and their squared
magnitudes, respectively, emphasizing the last few updates. The \emph{coherence} $\coh_t$ is the share of the magnitude of the recent updates
that carries the artifact a net distance. We have $\coh_t\in [0,1]$ by Jensen's inequality for the square.
If every recent
update points in the same direction with the same magnitude, $\coh_t = 1$, and if the updates point in
unrelated directions they offset each other and $\coh_t$ is small.

\begin{theorem}[the noise level of the coherence]
\label{thm:rest}
Let the updates $u_0, \dots, u_t$ be independent with a common distribution, with
$\E\|u\|^2 < \infty$ and $\E\|u - \E u\|^2 > 0$, and let
$\dn = \|\E u\|^2 / \E\|u - \E u\|^2$ denote the squared signal-to-noise ratio of a single
update, and let $V_t > 0$. Then
\[
  \textstyle \E[\coh_t] \;=\; \frac{\dn + \rest_t}{\dn + 1} \;-\; \frac{\mathrm{Cov}(\coh_t, V_t)}{\E[V_t]},
  \qquad
  \rest_t \;=\; \frac{1-\forget}{1+\forget}\cdot
  \frac{1 + \forget^{\,t+1}}{1 - \forget^{\,t+1}} ,
\]
where $|\mathrm{Cov}(\coh_t, V_t)| \le \tfrac12\sqrt{\mathrm{Var}(V_t)}$, and $\rest_t$ decreases in $t$ to $(1-\forget)/(1+\forget)$.
\end{theorem}
The novelty in the proof of Theorem~\ref{thm:rest} is in what the expansion of the
second moment establishes. First, the first term, which is the ratio $\E\|M_t\|^2/\E[V_t]$,
depends on the update distribution only through $\dn$. Second, the
noise level is the ratio $z'_t/z_t^2$ of the geometric sums $z_t = \sum_j \forget^{j}$ and $z'_t = \sum_j \forget^{2j}$ of the
decay weights and of their squares. The factorization $1 - \forget^{2(t+1)} = (1-\forget^{t+1})(1+\forget^{t+1})$
gives the noise level in closed form at every finite $t$.

The ratio $\dn$ measures how strongly the updates share a direction, from $\dn = 0$ when
they share no direction to $\dn = 1$ when the shared part is as large as the random part. At
$\dn = 0$ the first term of the theorem equals $\rest_t$, which is therefore the coherence of a
path with no common direction on average, up to the covariance term. This value is the \emph{noise level} of the coherence. The noise level lies above $0$ since the average of a few updates in unrelated directions is not the zero vector, and it depends only on $\forget$ and $t$. The algorithm measures every loop against this level. The decay weights average about $\mem = (1+\forget)/(1-\forget)$ updates, which is the
\emph{memory} of the statistic. The average of $\mem$ independent updates with no common direction has $1/\mem$ of the expected
squared magnitude of a single update.
The
coherence of such a path is therefore about $1/\mem$, which is the limit of $\rest_t$. The algorithm below leaves out the covariance term and uses the first term as the mean of
$\coh_t$, which we refer to as the
\emph{mean-ratio approximation}. This covariance is generally nonzero, and Appendix~\ref{app:meanratio-loops} measures the mean error over the loops of each family.

Let $y_t = \coh_t / \rest_t$ denote the \emph{normalized coherence}, which is the
coherence in units of a path with no common direction. Under the mean-ratio
approximation the mean of $y_t$ is $(\dn + \rest_t)/(\rest_t(\dn + 1))$, which equals $1$ at
$\dn = 0$, increases with $\dn$, and depends on nothing else once $\forget$ and $t$ are
fixed. The statistic $y_t$ is therefore comparable across loops with no calibration, up to the approximation error over $\rest_t$. The loop appears settled at $y_t = 1$, and the updates
agree more than chance at $y_t > 1$. At $y_t < 1$ the coherence is below chance, e.g., if changes flip sign or vary in magnitude.
\vspace{-0.5em}

\subsection{The Round at Which the Loop Stops}
\label{sec:stop}

In general, \loopstop{} decides to stop the loop when the updates of the path no longer share a direction. A loop with an evaluator may leave the artifact unchanged on most of its rounds. The
evidence must separate a round that changed nothing from a change with no direction. Each change is scored as $\kappa_k - y_k$, i.e., by how far the normalized coherence lies
below a \emph{reference value} $\kappa_k$. The reference value is chosen so that the score has a non-negative mean once
the loop has settled and a negative mean while it improves. The scores accumulate into
the evidence that stops the loop.

\textbf{The statistic is computed over the changes.} A round
\emph{changes} the artifact when its update is non-zero, and $k = 1, 2, \dots$ counts those
changes. Over every round, a decay window on a loop that accepts few proposals would usually
hold a single change. A single update $u$
followed by $j$ unchanged rounds has $\|M\|^2 = \forget^{2j}\|u\|^2/z^2$ and
$V = \forget^{j}\|u\|^2/z$, where $z$ is the sum of the weights, so its coherence is
$\forget^{j}/z$. This value decreases by at least the factor $\forget$ per unchanged round.
Let the updates of the changes be independent with a common distribution. Computing $M$,
$V$, and the weights over the changes then gives back the equality of
Theorem~\ref{thm:rest}, with the number of changes in place of the round index. The noise level of the $k$-th change is then $\rest_{k-1}$. With $y_k = \coh_k/\rest_{k-1}$, the mean of
$y_k$ under the mean-ratio approximation is $1$ under no common direction, regardless of the number of
unchanged rounds.

\begin{assumption}[the updates of a settled path share no direction]
\label{ass:settled}
After settling, $\E[y_k] \le 1$ at every later change.
\end{assumption}

Assumption~\ref{ass:settled}
holds exactly if all the changes are independent with a common
distribution of mean zero and a fixed magnitude, since $V_k$ is then constant in Theorem~\ref{thm:rest}. It also holds for changes that alternate between an update and its negative from the first change on, and for a loop that has stopped changing the artifact. For other independent changes with no common direction, the mean of $y_k$ is $1$ only under the mean-ratio approximation. The assumption
can also fail if the evaluator accepts only
changes that keep the same direction, and such a loop is stopped by its unchanged rounds instead.

\textbf{The reference value depends on how much direction the loop has shown.} Before
settling, a common direction raises the mean of $y_k$ above $1$, to
$(\dn + \rest_{k-1})/(\rest_{k-1}(\dn + 1))$ under the mean-ratio approximation. Let
$\kappa = (1+\rest)/(2\rest)$ with $\rest = (1-\forget)/(1+\forget)$ denote the value that
mean takes at $\dn = 1$ in the limit of having many changes.
Let $\kappa'$ be a reference value held fixed, with $1 \le \kappa' \le
\kappa$. A change scored as $\kappa' - y_k$ contributes a mean of at least
$\kappa' - 1 \ge 0$ once the loop has settled, by Assumption~\ref{ass:settled}. Such a change contributes a negative mean while the mean of $y_k$ lies above $\kappa'$, i.e., while
the signal-to-noise ratio $\dn$ of the changes exceeds a threshold. This threshold grows with
$\kappa'$ and is zero at $\kappa' = 1$ (Appendix~\ref{app:rule} gives the threshold in
closed form).
Let
\begin{equation}
\label{eq:peak}
\small
\begin{aligned}
  \bar y_t &= \begin{cases}
    y_1 & \text{round $t$ made the first change,}\\
    \forget\,\bar y_{t-1} + (1-\forget)\,y_k & \text{round $t$ made the $k$-th change, $k \ge 2$,}\\
    \forget\,\bar y_{t-1} + (1-\forget) & \text{$u_t = 0$ and $k \ge \mem$,}\\
    \bar y_{t-1} & \text{$u_t = 0$ and $k < \mem$,}
  \end{cases}\\
  y^*_t &= \max\big\{1,\ \max\{\bar y_j : j \le t,\ k_j \ge \mem\}\big\},
\end{aligned}
\normalsize
\end{equation}
denote the smoothed statistic and the \emph{demonstrated peak}, where $k$ is the number of changes up to round $t$ and $k_j$ is the number of changes up to round $j$. The demonstrated peak is the largest smoothed value at
any round with at least $\mem$ changes, floored at $1$. The smoothing averages $y_k$ over the recent changes with the same decay as $M_t$ and $V_t$, so
that the peak reflects a persistent direction instead of a single noisy value. Once $\mem$
changes have occurred, an unchanged round enters with the value $1$ of an update with no
direction. The smoothed statistic $\bar y_t$ thus decays toward $1$, and the score of an unchanged round is measured against $\bar y_t$. The reference value of the $k$-th change, made at round $t$, is
$\kappa_k = \min\{\kappa, 1 + \rho\,(y^*_t - 1)\}$ with a slope $\rho > 0$. The value $\kappa_k$ equals $1$
for a loop whose changes have shown no direction, increases with the peak, and is capped
at $\kappa$ once $y^*_t \ge 1 + (\kappa-1)/\rho$. This definition of $\kappa_k$ is a design choice, as it is the
simplest rule that raises the reference value in proportion to the direction that the
loop has demonstrated. We set
$\rho = \mem/2$ so that the cap applies once the peak reaches $2 - 1/\mem$.
At $\kappa_k = 1$ the score $1 - y_k$ has a
non-negative mean once the loop has settled, by Assumption~\ref{ass:settled}. The score has a
negative mean under a common direction, since under the mean-ratio approximation any $\dn > 0$ puts the mean of $y_k$
above $1$.

\textbf{The scoring includes unchanged rounds.}
An unchanged round leaves $k$ and $y_k$ as they are, since $k$ and $y_k$ are computed over the
changes, and moves $\bar y$ toward $1$ by \eqref{eq:peak}. The unchanged round scores $\kappa - \min\{\bar y, \kappa\}$ against the resulting smoothed statistic $\bar y$. The reference value is the fixed $\kappa$, so that a loop that has shown no direction
is still stopped once its evaluator stops accepting. The round adds nothing while the
recent changes still share a direction, so that $\bar y \ge \kappa$. As that direction decays, which takes a few rounds at the decay $\forget$, the score approaches $\kappa - 1$. A loop that
stops changing is thus stopped soon afterwards.

\textbf{\loopstop{}.} Page's cumulative sum rule \citep{page1954continuous} adds the scores of the rounds into
a cumulative sum $\Lambda_t$, resets $\Lambda_t$ to zero when it becomes negative, and stops
at a threshold $\Lambda^*$. The \emph{warm-up} is the round of the $\mem$-th change, before which the averages hold
too few updates to tell whether they share a direction. We make a novel extension to the standard rule to support the different causes of stopping. In essence, \loopstop{} runs the following rule over the loop's rounds:
\begin{subequations}
\label{eq:cusum}
\small
\begin{equation}
\label{eq:cusum-sum}
  \Lambda_t = \begin{cases}
    0 & \text{round $t$ made the $k$-th change, $k \le \mem$,}\\
    \max\big(0,\ \Lambda_{t-1} + X_t\big) & \text{otherwise,}
  \end{cases}
\end{equation}
\begin{equation}
\label{eq:cusum-score}
  X_t = \begin{cases}
    \kappa_k - y_k & \text{round $t$ made the $k$-th change, $k > \mem$,}\\
    \kappa - \min\{\bar y_t, \kappa\} & \text{$u_t = 0$ and $k \ge \mem$,}\\
    1/(2\max\{G_k, D\}) & \text{$u_t = 0$ and $k < \mem$,}
  \end{cases}
\end{equation}
\normalsize
\end{subequations}
starting from $\Lambda_{-1} = 0$, and \loopstop{} stops the loop at $\Lambda_t \ge \Lambda^*$. Before the
warm-up a change is therefore not scored and resets $\Lambda_t$, and each unchanged round
adds $1/(2\max\{G_k, D\})$. Here $G_k$ is the longest gap in rounds
between the changes so far. The \emph{tolerated delay} $D$, which is the second setting
of \loopstop{}, is the number of
rounds after settling within which the loop should be stopped. The threshold is set so that the bound of Theorem~\ref{thm:test}(ii) at the cap equals $D$. Since every change before the warm-up resets $\Lambda_t$, a loop that stops changing after
fewer than $\mem$ changes is stopped $2\Lambda^* \max\{G_k, D\}$ rounds after its last change.
At that round, the run of unchanged rounds has raised $\Lambda_t$ to $\Lambda^*$. Algorithm~\ref{alg:stop} states the full \loopstop{} procedure.

\begin{algorithm}[H]
\caption{\loopstop{}, quality-blind stopping of a loop.}
\label{alg:stop}
\scriptsize
\Given{a memory $\mem$ in changes, a tolerated delay $D$ in rounds, and how the artifact's type is cut into parts (Algorithm~\ref{alg:parts})}
$\forget \gets (\mem-1)/(\mem+1)$, \quad $\kappa \gets (\mem+1)/2$, \quad
       $\rho \gets \mem/2$, \quad $\Lambda^* \gets ((\mem-1)D - (\mem+1))/2$
       \label{line:constants}\;
$\Lambda \gets 0$, $z \gets 0$, $M \gets 0$, $V \gets 0$, $k \gets 0$, $y^* \gets 1$,
       $\bar y \gets 1$, $G \gets 0$, $r \gets 0$\;
\For{each round $t = 1, 2, \dots$}{
  take the artifact $\xi_{t+1}$ that the round leaves and $u \gets$ the update \eqref{eq:diff} from $\xi_t$ to $\xi_{t+1}$\;
  \eIf{$u \ne 0$}{
    $k \gets k+1$, \quad $M \gets \forget M + u$, \quad $V \gets \forget V + \|u\|^2$,
           \quad $z \gets \forget z + 1$, \quad $y \gets \|M\|^2 / (z V \rest_{k-1})$
           \Comment*[r]{$\|M\|^2/(zV) = \coh_k$ and $\rest_{k-1} = (1-\forget)(1+\forget^{k})/((1+\forget)(1-\forget^{k}))$, Theorem~\ref{thm:rest}}
    \lIf{$k = 1$}{$\bar y \gets y$ \textbf{else} $\bar y \gets \forget\,\bar y + (1-\forget)\,y$, as in \eqref{eq:peak}}
    \lIf{$k \ge \mem$}{$y^* \gets \max(y^*, \bar y)$, the warm-up ending at $k = \mem$}
    \lIf{$k > \mem$}{$\Lambda \gets \max\big(0,\ \Lambda + \min\{\kappa, 1 + \rho\,(y^* - 1)\} - y\big)$, the reference value $\kappa_k$ of Section~\ref{sec:stop}}
    \lIf{$k \le \mem$}{$G \gets \max(G, t - r)$, \quad $r \gets t$, \quad $\Lambda \gets 0$}
  }{
    \lIf{$k \ge \mem$}{$\bar y \gets \forget\,\bar y + (1-\forget)$, \quad
           $\Lambda \gets \max(0,\ \Lambda + \kappa - \min\{\bar y, \kappa\})$, a change of magnitude zero}
    \lIf{$k < \mem$}{$\Lambda \gets \Lambda + 1/(2\max\{G, D\})$, the loop's own gaps setting the pace, with $G = 0$ before any change}
  }
  \If{$\Lambda \ge \Lambda^*$}{\Return stop, and output $\xi_{t+1}$\;}
}
\end{algorithm}

\textbf{What the two settings mean.} The memory $\mem$ is the number of recent changes
over which the updates are averaged. The average should cover the few consecutive changes over
which an improving loop keeps its direction, and no more. The memory fixes the decay $\forget = (\mem-1)/(\mem+1)$, at which the weighted average
of many updates has the variance of an unweighted average of $\mem$ updates. The limit of the noise level is then
$\rest = 1/\mem$, and $\kappa = (\mem+1)/2$ is the limiting mean of $y_k$ at
$\dn = 1$ under the mean-ratio approximation. The slope $\rho = \mem/2$ is a convention. For a loop whose reference value
has reached its cap $\kappa$, the bound of Theorem~\ref{thm:test}(ii) below on the expected delay is
$(\Lambda^* + \kappa)/(\kappa - 1)$. Setting this delay equal to the tolerated delay $D$ gives the threshold $\Lambda^* = D(\kappa-1) - \kappa = ((\mem-1)D
- (\mem+1))/2$ of Line~\ref{line:constants} in Algorithm~\ref{alg:stop}.
Appendix~\ref{app:constants} derives every
constant from the two settings.

\begin{theorem}[the false-stop probability and the delay of \loopstop{}]
\label{thm:test}
Let $\Lambda_t$ follow \eqref{eq:cusum}, $B = (1+\forget)/(1-\forget) = \mem$ so that
$0 \le y_k \le B$ at every change, and $(x)^+ = \max\{x, 0\}$. Let the \emph{past}
$\mathcal F_t$ of round $t$ be the draw of the hash function, all observations before round
$t$, and whether round $t$ changed the artifact. Let $k_t$ denote the number of changes
up to round $t$.
\begin{enumerate}[label=(\roman*),leftmargin=1.7em,topsep=1pt,itemsep=0pt]
\item Let $n \ge 1$, $\delta > 0$, $0 \le \gamma < \Lambda^*$, and
$\mathcal J = \{t_0+1, \dots, t_0+n\}$. Assume that
$\E[y_{k_t} \mid \mathcal F_t] \ge \kappa + \delta$ at every $t \in \mathcal J$ with
$u_t \ne 0$, and that
$\sum_{t \in \mathcal J,\, u_t = 0} \big(\kappa - \min\{\bar y_t, \kappa\}\big) \le \gamma$
on every path. Then, on the event $\{\Lambda_{t_0} = 0,\ k_{t_0} \ge \mem\}$,
\[
  \Pr\big(\Lambda_t \ge \Lambda^* \text{ for some } t \in \mathcal J \bigm| \mathcal F_{t_0+1}\big)
  \;\le\; n^2 \exp\Big(-\frac{8\,(\Lambda^* - \gamma)\,\delta}{B^2}\Big).
\]
\item Let $p > 1$ and $\kappa(p) = \min\{\kappa,\, 1+\rho\,(p-1)\}$. Fix a round $t_1$
past the warm-up at which $y^*_{t_1} \ge p$ and $\bar y_{t_1} \le 1$, and let every change after
$t_1$ have $y_k \le 1$. Then the expected number of rounds after $t_1$ until \loopstop{}
stops is at most $(\Lambda^* + \kappa)/(\kappa(p) - 1)$.
\end{enumerate}
\end{theorem}
The proof contains novel steps. Part (i) bounds the sum at the adaptive reference value by the
sum at $\kappa$ and shows by induction that $\Lambda_t$ is the largest block sum ending at
$t$. The last step of part (i) bounds each score's exponential moment given the past. For part (ii), the sum with no floor minus $c\,(\bar y_n - 1)^+$ with $c = \forget/(1-\forget)$ is shown to increase on
average by at least $\kappa(p) - 1$ per round.

Intuitively, \loopstop{} rarely stops within a short window an improving loop with a strong direction. It stops a settled
loop with a peak above $1$ within a bounded number of rounds if $\bar y \le 1$ and every later $y_k \le 1$. In part (i), an improving loop keeps $y_k$ at least $\delta$
above $\kappa$ on average given the past, and its unchanged rounds add at most the slack $\gamma$. The slack $\gamma$ is $0$ if $\bar y_t \ge \kappa$ at every unchanged
round of the window, and it is at most $u\kappa$ if $u$ rounds of the window are unchanged. Such a loop is therefore
stopped within $n$ rounds only with a probability exponentially small in
$(\Lambda^* - \gamma)\,\delta$. Since $\delta \le B - \kappa$, the
bound is below $1$ only for windows of fewer than $\exp(4(\Lambda^* - \gamma)(B-\kappa)/B^2)$ rounds. In part (ii), every
round after $t_1$ adds at least $\kappa(p) - 1$, so the delay is at most
$\lceil(\Lambda^* - \Lambda_{t_1})/(\kappa(p) - 1)\rceil$ rounds. This bound is not an estimate of the delay, which Appendix~\ref{app:delay-stop} measures.

\vspace{-0.4em}
\section{Experiments}
\label{sec:experiments}
\vspace{-0.3em}

\textbf{The loops.}
The trajectories come from
12 \emph{families} of loops, each of which is a benchmark run under several
\emph{scenarios}. A
scenario is a single combination of evaluator kind and model size, and every scenario of
a family runs the same tasks under the same seeds. A scenario has no evaluator or an evaluator that is a program, a
model that accepts or rejects, or an inspector that names a problem. Qwen3.5
with $9$ or $4$ billion parameters fills every role on 11 benchmark families, and Claude Haiku
4.5 fills every role on the MLAgentBench-Kaggle benchmark family. The \emph{cart-pole} family tunes the
four gains of a controller that balances a pole on a cart. In the \emph{cruise control} family, the loop
tunes the two gains of a cruise controller for a simulated car, so in both families the artifact is the
vector of gains. The quality is the best achievable expected cost divided by the expected cost of the tuned controller over random starting
deviations that the loop does not see. It is in $[0, 1]$ and is $0$ for an unstable controller. The \emph{ship heading} family tunes the three gains of an
autopilot that turns a ship onto a new heading in a beam wind. A controller in the \emph{two-mass spring}
family moves a load through a spring, and the loop tunes its five gains. The
quality of both families is defined as for cruise control. An \emph{ARC-AGI} task \citep{chollet2019measure} shows a few example pairs
of grids and asks for the output grid of a new input. The quality is the share of cells
that match the hidden answer. The \emph{BigCodeBench-Hard} family
repairs a source file against a task's tests \citep{zhuo2024bigcodebench}. The loop sees at most the results of about two fifths of the tests, and the
quality is the share of the other tests that the file passes. The
\emph{MLAgentBench-Kaggle} family edits the model section of the starter script, which is
the part left to the agent. The tasks are those of that benchmark \citep{huang2024mlagentbench}
that are drawn from Kaggle, on tables, text, and images. The quality of this family is the score on a hidden subset of the rows, which no role sees, and
an evaluator sees only the model sections and what the scripts print. The harness holds the last script that ran, as a deployed harness keeps
its last working version. A \emph{TravelPlanner} query \citep{xie2024travelplanner} asks for
a multi-day travel plan, scored by the share of the benchmark's constraints that it
passes. \emph{GPQA Diamond} \citep{rein2024gpqa} and \emph{SuperGPQA} \citep{du2025supergpqa} pose graduate-level questions with $4$ and up to $10$
options. \emph{SciBench} \citep{wang2024scibench} poses
college-level science problems with numerical answers, and \emph{TheoremQA}
\citep{chen2023theoremqa} poses questions answered by applying a theorem. These four question-answering families score $1$
for a correct answer.
Appendix~\ref{app:prompts} gives the prompt templates.

\textbf{The protocol.}
As soon as a rule triggers stopping for a benchmark task, we use the final artifact to evaluate against the ground truth to obtain the loop's performance.
We generally repeat the evaluation for 20 seeds and report the standard error, with 10 seeds on MLAgentBench-Kaggle, TravelPlanner, and the four question-answering families due to resource constraints.
We compare against four baseline rules.
\textit{Run to the budget} never stops early and spends every round the harness allows, which is what many currently deployed agent frameworks do \citep{wang2025openhands,wu2023autogen, yang2024sweagent}.
\textit{Patience on rejections (PoR)} stops after a set number of consecutive rounds with $A_t = 0$.
\textit{Patience on update magnitude (PoU)} stops after a set number of consecutive updates whose magnitudes are each at most a fraction of the largest magnitude so far, once that magnitude is positive. PoU adapts semantic early stopping \citep{shrivastava2026semantic} with our sketch in place of its neural embedding. Both patience rules are modeled on the stuck detector that OpenHands enables by default \citep{openhands2026stuck}.
\textit{The run-length filter (RLF)} applies Bayesian changepoint detection \citep{adams2007bayesian} to the coherence.
RLF holds a posterior over the number of rounds since the coherence last changed behavior. The rule stops once that posterior concentrates on the last $15$ rounds and the coherence pooled over their suffixes is below $1$.
Alongside the four rules, we report the best budget per scenario, which stops every loop of a scenario at the round $t \ge 1$ where that scenario's mean quality is highest, since no rule stops at round $0$. This reference \textit{cannot be achieved in practice}, since the true quality is unknown.
Each of the three adaptive baseline rules has a single free threshold, such as the number of rounds that a patience rule waits. We perform grid search for each threshold.
A rule that is deployed on an unfamiliar benchmark cannot be tuned on that benchmark. Each baseline therefore keeps as its threshold the grid value that maximizes its mean quality over all the benchmarks.
In contrast, \loopstop{} has no threshold searched on a grid. The memory of $\tau = 5$ changes and the tolerated delay of $D = 4$ rounds of \loopstop{} are design choices that stay the same for all the benchmark families. These two settings are not hyperparameters tuned for the highest quality, as Appendix~\ref{app:selection} details.
The true quality is used for the experimental evaluation alone and no algorithm (including our \loopstop{} algorithm and the baselines) ever sees it during a loop. The best budget per scenario and the choice of each baseline's threshold use it afterwards.
Appendices~\ref{app:extra} and~\ref{app:results} give the exact configurations and additional ablations, including per-benchmark thresholds tuned on some scenarios and applied to another.

\begin{table}[!t]
\raggedright
\fontsize{7pt}{8pt}\selectfont
\setlength{\tabcolsep}{0.85pt}
\caption{Rounds used and quality achieved, mean over the seeds with the standard error as a
subscript. Among the adaptive rules, the best quality is in bold, and a quality that is within a standard error of the best rule before rounding is underlined. The best budget per scenario is chosen afterwards from the true quality, which no quality-blind rule observes. Both references stop every loop of a scenario at the same round, so a rule can exceed them. The Mean row averages all the families.}
\label{tab:main}
\begin{tabular*}{\linewidth}{@{\extracolsep{\fill}}l*{4}{c}@{}>{\vline}c@{}*{8}{c}@{}}
\toprule
 & \multicolumn{4}{c}{Fixed-budget references} & \multicolumn{1}{@{}c@{}}{} & \multicolumn{8}{c}{Adaptive quality-blind rules} \\
\cmidrule(lr){2-5}\cmidrule(lr){7-14}
 & \multicolumn{2}{c}{Run to budget} & \multicolumn{2}{c}{\begin{tabular}[b]{@{}c@{}}Best budget\\per scenario\end{tabular}} & \multicolumn{1}{@{}c@{}}{} & \multicolumn{2}{c}{PoR} & \multicolumn{2}{c}{PoU} & \multicolumn{2}{c}{RLF} & \multicolumn{2}{c}{\textsc{LoopStop}} \\
\cmidrule(lr){2-3}\cmidrule(lr){4-5}\cmidrule(lr){7-8}\cmidrule(lr){9-10}\cmidrule(lr){11-12}\cmidrule(lr){13-14}
Family & Rounds & \begin{tabular}[b]{@{}c@{}}Quality\\(\%)\end{tabular} & Rounds & \begin{tabular}[b]{@{}c@{}}Quality\\(\%)\end{tabular} &  & Rounds & \begin{tabular}[b]{@{}c@{}}Quality\\(\%)\end{tabular} & Rounds & \begin{tabular}[b]{@{}c@{}}Quality\\(\%)\end{tabular} & Rounds & \begin{tabular}[b]{@{}c@{}}Quality\\(\%)\end{tabular} & Rounds & \begin{tabular}[b]{@{}c@{}}Quality\\(\%)\end{tabular} \\
\midrule
Cart-pole & 100\tse{0.0} & 20.4\tse{1.6} & 30.1\tse{0.0} & 33.5\tse{1.6} &  & 98.2\tse{0.4} & 20.4\tse{1.6} & 92.5\tse{0.9} & 20.1\tse{1.5} & 6.2\tse{0.5} & 20.7\tse{1.2} & 26.1\tse{1.0} & \textbf{27.8}\tse{1.7} \\
Cruise control & 100\tse{0.0} & 39.3\tse{1.1} & 18.2\tse{0.0} & 59.7\tse{1.5} &  & 93.8\tse{0.7} & 39.2\tse{1.1} & 83.1\tse{1.0} & 39.5\tse{1.1} & 21.1\tse{1.4} & 35.3\tse{1.6} & 16.2\tse{0.4} & \textbf{51.9}\tse{1.6} \\
Ship heading & 100\tse{0.0} & 31.2\tse{0.9} & 58.8\tse{0.0} & 40.5\tse{1.3} &  & 89.2\tse{1.1} & 29.8\tse{0.9} & 74.6\tse{1.0} & 28.0\tse{0.9} & 17.0\tse{1.6} & 18.6\tse{1.1} & 47.7\tse{1.7} & \textbf{33.4}\tse{1.5} \\
Two-mass spring & 100\tse{0.0} & 31.6\tse{0.7} & 56.1\tse{0.0} & 43.1\tse{1.0} &  & 93.7\tse{0.6} & 31.2\tse{0.7} & 78.4\tse{1.1} & 29.7\tse{0.9} & 15.4\tse{1.4} & 24.3\tse{1.0} & 39.5\tse{1.4} & \textbf{35.4}\tse{1.0} \\
ARC-AGI & 60.0\tse{0.0} & 65.0\tse{0.1} & 9.0\tse{0.0} & 65.4\tse{0.1} &  & 59.7\tse{0.1} & 65.0\tse{0.1} & 59.5\tse{0.0} & 65.1\tse{0.1} & 5.0\tse{0.0} & 65.2\tse{0.1} & 22.9\tse{0.1} & \textbf{65.6}\tse{0.1} \\
BigCodeBench-Hard & 60.0\tse{0.0} & 57.9\tse{0.1} & 39.5\tse{0.0} & 58.8\tse{0.2} &  & 57.6\tse{0.0} & 57.8\tse{0.1} & 55.6\tse{0.1} & 57.8\tse{0.1} & 5.1\tse{0.0} & 54.1\tse{0.2} & 28.4\tse{0.1} & \textbf{58.4}\tse{0.2} \\
MLAgentBench-Kaggle & 60.0\tse{0.0} & 47.2\tse{0.8} & 41.8\tse{0.0} & 49.4\tse{0.5} &  & 59.7\tse{0.1} & 47.1\tse{0.8} & 56.5\tse{0.4} & \underline{47.3}\tse{0.8} & 6.8\tse{0.3} & 44.5\tse{1.0} & 24.8\tse{0.7} & \textbf{48.0}\tse{0.9} \\
TravelPlanner & 60.0\tse{0.0} & 62.3\tse{0.1} & 42.5\tse{0.0} & 62.5\tse{0.1} &  & 60.0\tse{0.0} & \textbf{62.3}\tse{0.1} & 59.9\tse{0.0} & \textbf{62.3}\tse{0.1} & 5.1\tse{0.0} & 59.6\tse{0.1} & 19.5\tse{0.0} & \textbf{62.3}\tse{0.1} \\
GPQA Diamond & 60.0\tse{0.0} & 67.0\tse{0.2} & 26.3\tse{0.0} & 68.4\tse{0.4} &  & 60.0\tse{0.0} & 67.0\tse{0.2} & 59.7\tse{0.0} & 67.1\tse{0.2} & 5.0\tse{0.0} & 65.5\tse{0.4} & 18.6\tse{0.1} & \textbf{67.6}\tse{0.4} \\
SuperGPQA & 60.0\tse{0.0} & 41.6\tse{0.3} & 27.3\tse{0.0} & 42.7\tse{0.3} &  & 59.9\tse{0.0} & 41.6\tse{0.3} & 59.7\tse{0.0} & 41.6\tse{0.3} & 5.0\tse{0.0} & 41.4\tse{0.2} & 18.8\tse{0.0} & \textbf{42.2}\tse{0.3} \\
SciBench & 60.0\tse{0.0} & 66.4\tse{0.2} & 44.3\tse{0.0} & 67.0\tse{0.1} &  & 59.9\tse{0.0} & \textbf{66.4}\tse{0.2} & 59.7\tse{0.0} & \textbf{66.4}\tse{0.2} & 5.0\tse{0.0} & 65.3\tse{0.2} & 20.2\tse{0.0} & \underline{66.3}\tse{0.1} \\
TheoremQA & 60.0\tse{0.0} & 69.9\tse{0.1} & 29.5\tse{0.0} & 70.6\tse{0.1} &  & 59.8\tse{0.0} & 69.9\tse{0.1} & 59.5\tse{0.0} & 70.0\tse{0.1} & 5.0\tse{0.0} & 68.8\tse{0.2} & 20.4\tse{0.0} & \textbf{70.2}\tse{0.2} \\
\midrule
\textbf{Mean} & 73.3\tse{0.0} & 50.0\tse{0.2} & 35.3\tse{0.0} & 55.2\tse{0.2} &  & 71.0\tse{0.1} & 49.8\tse{0.2} & 66.5\tse{0.2} & 49.6\tse{0.2} & 8.5\tse{0.2} & 46.9\tse{0.2} & 25.3\tse{0.2} & \textbf{52.4}\tse{0.3} \\
\bottomrule
\end{tabular*}
\end{table}

\textbf{\loopstop{} provides higher average quality than baseline stopping
rules on most families.} Table~\ref{tab:main}
shows the rounds and the quality of every rule on every family and their means. \loopstop{}'s
largest gains are on cart-pole and cruise control, where the quality decreases after its
peak, so that \loopstop{} leads by about two standard errors or more. On the other families the mean over the scenarios holds or changes slowly after the first rounds, and the gaps are smaller. On TravelPlanner and the four question-answering families, \loopstop{} achieves the highest quality or is within a standard error of the best rule, at fewer rounds than PoR and PoU. Against the best budget per scenario, \loopstop{}
uses fewer rounds except on ARC-AGI. The quality given up is the largest on the controller families, is smaller on BigCodeBench-Hard,
MLAgentBench-Kaggle, TravelPlanner, and the four question-answering families, and is zero on ARC-AGI. On ARC-AGI, \loopstop{} exceeds that reference, which stops every loop of a scenario at the same round.

\begin{figure}[t]
\centering
\includegraphics[width=\linewidth]{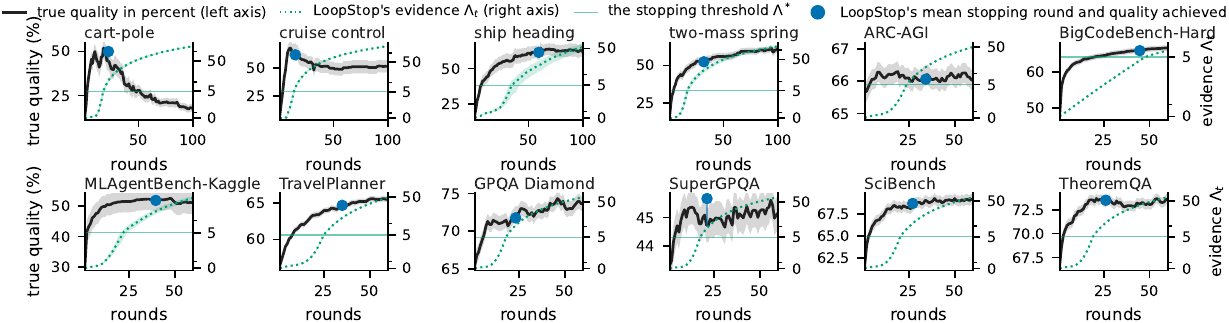}
\vspace{-9pt}
\caption{\textit{A single scenario} of each family by round, with an evaluator that can reject and the 9B generator (Haiku on MLAgentBench-Kaggle). The left axis gives the mean true quality with a band of one standard error. The right axis gives \loopstop{}'s evidence $\Lambda_t$ and threshold $\Lambda^*$, and a dot gives its mean stopping round and quality.}
\label{fig:quality}
\end{figure}

\textbf{Running a loop longer is not always better, while \loopstop{} stops near the peak.} In Figure~\ref{fig:quality}, the cart-pole and cruise-control scenarios increase to an early peak and then decrease, and \loopstop{} stops near the peak. The MLAgentBench-Kaggle, SciBench, and TheoremQA scenarios increase quickly and then hold, and \loopstop{} stops after the increase has ended. The BigCodeBench-Hard, two-mass spring, TravelPlanner, and GPQA Diamond scenarios still increase slowly at \loopstop{}'s stop, and the ship-heading, ARC-AGI, and SuperGPQA scenarios hold.

\begin{figure}[t]
\begin{minipage}[t]{0.43\linewidth}\vspace{0pt}
\centering
\includegraphics[width=\linewidth]{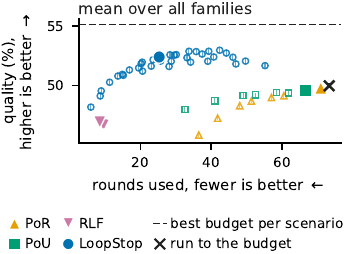}
\vspace{-6pt}
\caption{Quality against rounds for every rule over its grid (hollow) and at its setting of
Table~\ref{tab:main} (filled), with one standard error.}
\label{fig:tradeoff}
\end{minipage}\hfill
\begin{minipage}[t]{0.55\linewidth}\vspace{0pt}
\centering
\setlength{\abovecaptionskip}{1pt}
\captionof{table}{\textit{Quality loss} in percentage points against the best budget per scenario in each rule's worst scenario of a family. The least loss is in bold, and a loss within a standard error of it is underlined.}
\label{tab:worst}
\vspace{5pt}
\fontsize{7pt}{7.2pt}\selectfont
\renewcommand{\arraystretch}{1.12}
\setlength{\tabcolsep}{4pt}
\setlength{\aboverulesep}{0.1ex}\setlength{\belowrulesep}{0.15ex}
\begin{tabular}{lcccc}
\toprule
Family & PoR & PoU & RLF & \textsc{LoopStop} \\
\midrule
Cart-pole & 34.1\tse{5.6} & 33.7\tse{5.2} & 30.7\tse{6.2} & \textbf{20.3}\tse{6.9} \\
Cruise control & 49.3\tse{5.2} & 49.3\tse{5.2} & 65.4\tse{6.1} & \textbf{21.2}\tse{4.8} \\
Ship heading & 53.1\tse{6.9} & 53.1\tse{6.9} & 31.9\tse{3.8} & \textbf{21.0}\tse{6.4} \\
Two-mass spring & 31.8\tse{1.3} & 31.8\tse{1.3} & 27.6\tse{3.4} & \textbf{20.0}\tse{6.1} \\
ARC-AGI & 0.6\tse{0.2} & 0.6\tse{0.2} & \underline{0.4}\tse{0.1} & \textbf{0.2}\tse{0.2} \\
BigCodeBench-Hard & 3.5\tse{0.9} & 3.5\tse{0.9} & 8.9\tse{0.5} & \textbf{1.4}\tse{0.3} \\
MLAgentBench-Kaggle & \underline{5.0}\tse{2.4} & \underline{5.0}\tse{2.4} & 7.6\tse{2.0} & \textbf{4.6}\tse{1.9} \\
TravelPlanner & \textbf{0.7}\tse{0.5} & \textbf{0.7}\tse{0.5} & 6.2\tse{0.5} & 1.5\tse{0.5} \\
GPQA Diamond & \underline{2.5}\tse{0.7} & \textbf{2.3}\tse{0.7} & 5.5\tse{1.4} & \underline{2.6}\tse{1.0} \\
SuperGPQA & 2.0\tse{0.5} & 2.0\tse{0.4} & 2.0\tse{0.5} & \textbf{1.0}\tse{0.4} \\
SciBench & \textbf{1.1}\tse{0.5} & \textbf{1.1}\tse{0.5} & 3.2\tse{0.6} & \textbf{1.1}\tse{0.4} \\
TheoremQA & 1.5\tse{0.6} & 1.5\tse{0.6} & 2.8\tse{0.4} & \textbf{0.8}\tse{0.3} \\
\midrule
\textbf{Mean} & 15.5\tse{0.9} & 15.4\tse{0.9} & 16.0\tse{0.9} & \textbf{8.0}\tse{1.0} \\
\bottomrule
\end{tabular}
\end{minipage}
\end{figure}

\textbf{At every threshold, a baseline achieves lower quality than \loopstop{} at the same rounds.}
In Figure~\ref{fig:tradeoff}, the quality of PoR and PoU mostly increases with the patience. On the mean, every grid threshold of a baseline is below a \loopstop{} setting with no more rounds. Each baseline threshold with no more rounds than \loopstop{}'s setting of Table~\ref{tab:main} achieves lower quality on every family.

\textbf{A single threshold cannot suit every scenario, even within a family, whereas \loopstop{} adapts its stop to each loop.}
A baseline stops every loop on the same event, e.g., PoR on a run of rejected rounds. Such a run comes late or never in a loop that applies every change, and it comes early in a loop whose evaluator rejects most proposals. Table~\ref{tab:worst} gives each rule's quality loss against the best budget per scenario in its worst scenario of each family. \loopstop{} loses the least on most families, since its stop follows each loop's own changes. A patience rule loses less on TravelPlanner and, within a standard error, on GPQA Diamond.

\begin{table}[!t]
    \vspace*{12pt}
    \centering
    \setlength{\abovecaptionskip}{1pt}
    \caption{Mean cost per round and the quality of \loopstop{} with the sketch and with a sentence
    embedding of the artifact. The sketch column includes the algorithm's work per round. Values are means over the families, with standard errors as in Appendix~\ref{app:stderr}.}
    \label{tab:cost}
    \setlength{\tabcolsep}{5pt}
    \scriptsize
    \newcommand{\se}[1]{\tse{#1}}
    \setlength{\aboverulesep}{0.15ex}\setlength{\belowrulesep}{0.25ex}
    \begin{tabular}{lrrrcc}
        \toprule
        & \multicolumn{2}{c}{Latency by method (\textbf{milliseconds})} & \multicolumn{1}{c}{Loop's running time} & \multicolumn{2}{c}{Quality of \loopstop{} (\%)} \\
        \cmidrule(lr){2-3}\cmidrule(lr){5-6}
        & \multicolumn{1}{c}{Sketch (CPU)} & \multicolumn{1}{c}{Embedding (CPU)} & \multicolumn{1}{c}{per round (\textbf{seconds})} & Sketch & Embedding \\
        \midrule
        \textbf{Mean} over all families & 2.44\tse{0.13} & 46.55\tse{0.17} & 10.5\tse{3.4} & 52.4\tse{0.3} & 52.1\tse{0.3} \\
\bottomrule
    \end{tabular}
    \vspace{1em}
\end{table}

\textbf{Our sketch is efficient to run.} Table~\ref{tab:cost} times the sketch against a sentence embedding of
the artifact by a small sentence-transformer \texttt{all-MiniLM-L6-v2} on the same CPU. The sketch accumulates only the parts that a round changed, whereas the embedding encodes the artifact's first 256 word pieces. On the mean, the sketch achieves slightly more quality than the embedding. The sketch thus gives a similar quality at a much lower cost.

\vspace{-0.6em}
\section{Conclusion}
\label{sec:conclusion}
\vspace{-0.6em}

In this paper, we have proposed \loopstop{}, which is a novel algorithm that stops an agentic loop without knowing the artifact's true quality. \loopstop{} uses only the change that each round applies to the artifact and the evaluator's accept or reject decision. The algorithm sketches each artifact so that a round's update is its edit and measures the coherence of the recent updates against its noise level from theory. The evidence for stopping accumulates in a cumulative sum. On average over all the families, \loopstop{} achieves higher quality than every adaptive baseline rule and than running to the budget. A limitation is that \loopstop{} can stop a loop early if the loop keeps improving through changes of small magnitude in varying directions, e.g., to a single part of the artifact at a time. The same holds for a loop that improves again after a plateau, since the recent updates of both loops share no direction, like those of a settled loop. Future work could address these cases.

\clearpage

\subsection*{AI Use Statement}
In this work, we used generative AI tools to help develop theoretical models or
conceptual frameworks, formulate mathematical claims, provide critical ingredients for
proving mathematical claims, assist in the writing of proofs, propose or refine
hypotheses, design or provide feedback on research methodology or experiments, implement
methods, clean and reformat datasets, and interpret results. We have not used generative
AI tools to generate synthetic data sets, assist with translation, or support qualitative
and thematic data analysis. Additionally, we used generative AI tools to create or edit
software code, summarize or analyze existing literature, and edit a research paper to improve readability. We have reviewed all AI-assisted work. In particular, we reviewed the
theorem statements and proofs, the code, and the text, and every reported number was
produced by the released code.
We take responsibility for the final content of this work, including text, claims or
artifacts produced with the aid of generative AI.

\subsection*{Reproducibility Statement}
The code is available at \url{https://github.com/core-aix/loopstop}. It
holds \loopstop{}, the sketch, every baseline, the harness that ran the $12$ families of
loops with one run script per family, the scripts that fetch the benchmark data, and the
analysis chain that computes every table and figure of the paper from the recorded
rounds, with a README that lists the reproduction steps in order and a smoke test that
runs without data. Appendix~\ref{app:extra} gives every setting of every rule, and
Appendix~\ref{app:prompts} every prompt template. Full proofs of every stated result are
in Appendix~\ref{app:proofs}.

\subsection*{Acknowledgments}
The authors acknowledge the use of resources provided by the Isambard-AI National AI Research
Resource (AIRR) \citep{mcintoshsmith2024isambard}. Isambard-AI is operated by the University of
Bristol and is funded by the UK Government's Department for Business, Innovation, Science and
Trade (DBIST) via UK Research and Innovation; and the Science and Technology Facilities Council
[ST/AIRR/I-A-I/1023].

\bibliographystyle{iclr2027_conference}
\bibliography{references}

\clearpage
\appendix
\raggedbottom
\numberwithin{equation}{section}
\numberwithin{theorem}{section}
\numberwithin{lemma}{subsection}
\numberwithin{corollary}{section}
\numberwithin{figure}{section}
\numberwithin{table}{section}
\numberwithin{algocf}{section}
\addtocontents{toc}{\protect\setcounter{tocdepth}{3}}
{\footnotesize\linespread{0.86}\selectfont\renewcommand{\contentsname}{Contents of the appendix}\tableofcontents}

\clearpage
\section{Extended Related Work}
\label{app:related}

\textbf{The rounds at which agentic loops stop.} Measurements of iterative refinement place the gain in
the first few rounds, and analyses of self-correction predict the level at which a loop
settles. \citet{madaan2023selfrefine} measure iterative
self-refinement and report that the gain flattens after a few rounds.
In experiments with up to five execution-feedback repair rounds over 7
models, \citet{arimbur2026howmany} finds most of the gain in the first two rounds. Every turn of 12-turn
refinement dialogues is scored by \citet{javaji2025anotherturn}, who find that the gain arrives early for
code and ideas. Similarly, \citet{wu2026converge} track recursive self-refinement of paper abstracts and find
that the edit magnitude per round decays and saturates. This edit magnitude is close to the quantity on
which semantic early stopping sets its threshold, and PoU adapts that rule.
\citet{huang2024largelanguage} and \citet{stechly2024selfverification} show that a model
frequently fails to verify its own reasoning, and \citet{kamoi2024correct} survey the
scenarios under which self-correction helps. In addition, \citet{aksu2026odds} and \citet{han2026cascades}
predict the level at which a cascade of a generator and an evaluator settles from the rate at which the evaluator
accepts the generator's mistakes. \citet{liu2026selfcorrection} model self-correction as a two-state
Markov chain and derive the threshold at which repeated correction helps or hurts.
The shift of an evaluator's judgments toward a
generator that shares its weights is measured by \citet{panickssery2024selfpreference}. Similarly, \citet{gao2023overoptimization} quantify how optimizing
against a proxy reward model degrades the true reward. None of these works gives an online rule that decides for a particular
loop in progress that the remaining rounds no longer justify their cost.

\textbf{Trajectories of coding agents.} Studies of coding-agent trajectories find that
failed trajectories cycle, are longer, and replace correct edits.
\citet{bouzenia2025understanding} study $120$
trajectories of three repair agents and find repetitive cycles of the same actions in the
failed trajectories. Similarly, \citet{majgaonkar2026understanding} find that the failed trajectories of three
agents on SWE-bench \citep{jimenez2024swebench} are consistently longer and describe reasoning loops that make no progress.
Over $1{,}794$ command-line agent trajectories, \citet{zhao2026failure} find that failures
begin in the first steps and stay hidden until recovery is impossible.
According to \citet{kim2026coherence}, most failures of capable agents reach and edit the
correct code, and replacing that code is the largest failure category. This finding directly motivates observing the artifact
path itself. In addition, \citet{mehtiyev2026beyond} show on $9{,}374$ trajectories that the
correlation between the length of a trajectory and its failure changes sign once task
difficulty is controlled. The length of a trajectory alone is therefore a signal mixed with task
difficulty. None of these studies proposes a stopping statistic.

\textbf{Stopping rules for a loop in progress.} Existing stopping rules decide from a
score of the quality, the model's own self-report, or data from earlier episodes.
\citet{hammar2026optimal} frame the number
of self-refinement rounds as an optimal stopping problem that trades expected improvement
against the cost of a call. The authors solve that problem by stochastic approximation with a
verifier that observes the quality at every round. \citet{sadhuka2025evaluator} turn verifier scores over
an agent's actions into a sequential procedure with a controlled false alarm rate, which again relies on a
score of the quality. In contrast, \citet{chen2026svr} train the policy to emit a decision and a
confidence at each turn and stop the loop on them. The agent of \citet{lin2026bagen} predicts
its remaining budget and stops if success appears unlikely. Both rules leave the decision to
the model's own self-report. \citet{pandya2026strained} mark spans of a transcript in which
a judge finds that the agent acknowledges a problem and proceeds nonetheless.
A cumulative sum on anomaly scores learned from monitoring data of
earlier episodes is run by \citet{dubey2026realtime}. \citet{ruan2026doomed} stop an agent episode early from linear probes on the model's
hidden activations, which are tuned to a recall target. This rule observes the model's internal state and
not the artifact. \citet{shrivastava2026semantic} stops a loop between a drafting agent and a critic once the
cosine distance between consecutive drafts under a model embedding stays below a threshold
for a patience window. The threshold is tuned on held-out experiment runs, and the stop also
requires a check to agree that the quality has stopped improving. \citet{hu2025multiagent} stop a multi-agent debate once a check finds that the
distribution of the judges' votes is stable. Finally, \citet{xi2026agentprm} train a process reward
model that scores each action by its progress and use that model for training and for selection. None of these rules states what can be concluded from the artifact path alone. In addition, these rules do not give the
level that a path statistic takes once the updates have stopped sharing a direction.

\textbf{Quickest change detection.} Quickest change detection decides online that an
observed signal has changed its distribution.
The cumulative sum rule is due to \citet{page1954continuous}. In its likelihood-ratio form \citep{lorden1971procedures}, the rule accumulates the log likelihood ratio between a pre-change and a post-change distribution
and stops when the sum exceeds a threshold. \citet{shiryaev1963optimum} places a geometric prior
on the change point and derives the posterior rule that minimizes the expected delay under
a bound on the false alarm probability. The worst-case
delay analysis of the cumulative sum rule is given by \citet{lorden1971procedures}, and
\citet{tartakovsky2005general} give the asymptotic Bayesian theory that covers dependent
observations. \citet{adams2007bayesian} and \citet{fearnhead2007online} keep a posterior
over the length of the current segment instead of a two-state latent variable. Such a posterior
handles many change points at the cost of memory that grows with the segment.
These rules do not apply directly to an agentic loop, for three
reasons. First, the quality is not observed while the loop runs, so the series has to be computed
from the artifact path. Second, the elements of that path are source files or grids instead of scalars.
Third, none of these works says which observable of a loop carries the event. The
likelihood-ratio form needs the distribution of the series before and after the change,
and the posterior forms need a hazard rate and a predictive model of the observations.
For a loop these quantities have to be set by hand or fit on earlier loops. The
run-length filter of Section~\ref{sec:experiments} sets them in this way, whereas \loopstop{} needs none of these quantities.
Theorem~\ref{thm:rest} gives the mean coherence of independent updates with no common direction
in closed form, up to a covariance term. This level depends only on the decay and the number of updates. \loopstop{} therefore computes Page's sum against
that level without estimating a distribution. A loop with an evaluator also leaves most
rounds unchanged. The series is therefore computed over the changes, and the unchanged rounds are
scored separately (Section~\ref{sec:stop}). None of these rules scores such rounds.

\textbf{Separating a path with a common direction from a path without.} The variance ratio of
\citet{lo1988stock} and \citet{cochrane1988random} separates a series whose increments are correlated from a
random walk, whether or not the increments of that walk have a non-zero mean. Let the variance ratio denote the variance of a $W$-update increment divided
by $W$ times the variance of a single-update increment. The variance ratio is $1$ for a path with independent
increments and departs from $1$ when the increments are correlated. \citet{lo1988stock} use the ratio
on stock prices, and \citet{cochrane1988random} uses it to measure the persistent component of
output. In both applications the series itself is the quantity of interest, and its
history is long and under a fixed regime. However, the ratio does not apply directly to a loop
either. The artifact path is a vector path of a few tens of updates whose regime is what
changes, and its quality is held out. For this setting, the coherence computes the ratio on the vector updates
with a decay, so that only the recent updates count. In addition, the coherence keeps the mean of the updates in both of its moments,
so that a common direction raises the coherence. Theorem~\ref{thm:rest} gives the ratio of the two means that define the coherence
at every finite window. After the first update, the proof of that theorem obtains the signal-to-noise ratio of the updates by inverting the ratio.
Neither work gives that ratio or that inversion.

\clearpage

\section{Notation}
\label{app:notation}
Table~\ref{tab:notation} lists the notation of the main text in the order in which it appears.

\begin{table}[H]
\centering
\small
\setlength{\tabcolsep}{5pt}
\caption{The notation of the main text, in order of appearance.}
\label{tab:notation}
\begin{tabular}{l p{0.78\linewidth}}
\toprule
Symbol & Meaning \\
\midrule
$t$, $T$ & The index of a round and the number of rounds that the harness allows \\
$\xi_t$ & The artifact that round $t$ starts from, with $\xi_0$ being the initial artifact \\
$A_t$ & The accept decision of round $t$, with $A_t = 1$ if the change was applied \\
$q(\xi)$ & The true quality of an artifact, which is in $[0,1]$ and which the loop does not use \\
$\Delta_{t,W}$ & The change in quality over the $W$ rounds from round $t$ on \\
$\Pr$, $\Pr'$ & The distributions of the loop scored by $q$ and by $1-q$ \\
$C$, $\zeta$ & An event about the observations alone and a margin on the change in quality \\
$d(s,t)$, $L$ & The distance between rounds $s$ and $t$, which is $\|x_t - x_s\|$, and the Lipschitz constant of $q$ in $d$ \\
\midrule
$S(\xi)$, $m$ & The sketch of an artifact, which is a vector in $\R^m$, and its dimension \\
$\omega$, $v$ & The name of a part and the quantity that it carries \\
$P_t$ & The set of parts of $\xi_t$ \\
$n$, $s$ & The number of tokens per part of a text (in Theorem~\ref{thm:test}, $n$ is a number of rounds) and the scale of a numeric entry \\
$H$, $h(\omega)$, $\sigma(\omega)$ & The hash function, the coordinate, and the sign that it gives a name \\
$e_r$ & The unit vector of coordinate $r$ \\
$u_t$ & The update of round $t$, which is zero if the round is rejected \\
$S_t$ & The sketch under names with the round index $t$ appended \\
$x_t$ & The path, which accumulates the updates as $\sum_{s<t} u_s$ \\
$\|\cdot\|$ & The magnitude of a vector, which is its Euclidean norm \\
\midrule
$\forget$ & The decay factor of the averages, which is in $(0,1)$ \\
$M_t$, $V_t$ & The decay-weighted averages of the updates and of their squared magnitudes \\
$z_t$ & The sum of the decay weights \\
$\coh_t$ & The coherence $\|M_t\|^2/V_t$ of the artifact path \\
$\dn$ & The squared signal-to-noise ratio $\|\E u\|^2/\E\|u-\E u\|^2$ of an update \\
$\rest_t$, $\rest$ & The noise level of the coherence at $t$ updates and its limit $(1-\forget)/(1+\forget)$ \\
$\mem$ & The memory of the statistic in changes, which is $(1+\forget)/(1-\forget)$ \\
$y_t$ & The normalized coherence $\coh_t/\rest_t$ \\
\midrule
$k$ & The number of changes so far, which is the number of rounds with a non-zero update \\
$y_k$ & The normalized coherence computed over the changes at the $k$-th change \\
$\bar y_t$, $y^*_t$ & The smoothed statistic and the demonstrated peak of \eqref{eq:peak} \\
$\kappa$, $\kappa'$, $\kappa_k$ & The limit over many changes of the mean of $y_k$ at $\dn = 1$ under the mean-ratio approximation, a fixed reference value, and the reference value of change $k$ \\
$\rho$ & The slope that converts the demonstrated peak into the reference value \\
$X_t$, $\Lambda_t$, $\Lambda^*$ & The score of round $t$, the cumulative sum of \eqref{eq:cusum}, and the stopping threshold \\
$G_k$, $D$ & The longest gap in rounds between the changes so far and the tolerated delay \\
$B$ & The upper bound $(1+\forget)/(1-\forget)$ on $y_k$ \\
$\delta$, $p$, $\gamma$ & The margin, the peak, and the slack on the unchanged rounds in the conditions of Theorem~\ref{thm:test} \\
$\mathcal F_t$, $k_t$ & The past of round $t$ and the number of changes up to round $t$ \\
$t_0$, $t_1$ & The round at which the cumulative sum starts and a round past the warm-up in Theorem~\ref{thm:test} \\
\bottomrule
\end{tabular}
\end{table}

\clearpage
\section{Proofs of the Results in the Main Text}
\label{app:proofs}

\subsection{Proof of Theorem~\ref{thm:limits}}
Assumption~\ref{ass:obs} states that no part of the loop uses $q$. Fix $t$ and $W$
with $t + W \le T$, so that $\Delta_{t,W}$ is defined. The proposal, the decision, and the
update of round $t$ are each a function of what the loop has produced before that round
and of the role's own randomness. This output of the earlier rounds consists of the artifacts, the proposals, and the decisions.
Composition of these functions round by round makes every artifact $\xi_1, \dots, \xi_T$ and every
indicator $A_0, \dots, A_{T-1}$ a function of the initial artifact and of the roles'
randomness alone. By Assumption~\ref{ass:obs}, the quality $q$ enters none of these
functions. Replacing $q$ by $1 - q$ therefore leaves every artifact and indicator unchanged, so the distribution of
$\xi_1, \dots, \xi_T$ and $A_0, \dots, A_{T-1}$ is the same in the two loops.
Along every path, substituting $1 - q$ into the definition of the change gives
\[
  \big(1 - q(\xi_{t+W})\big) - \big(1 - q(\xi_t)\big) = -\big(q(\xi_{t+W}) - q(\xi_t)\big)
  = -\Delta_{t,W} .
\]

Every event $C$ that is a statement about the observations alone therefore has
$\Pr'(C) = \Pr(C)$, which is the first claim. Now take $\zeta > 0$ and such an event $C$
with $\Pr(C) > 0$, so that $\Pr'(C) > 0$ and the conditional probabilities under both
distributions are defined. Let $H$ be the event $\{\Delta_{t,W} < -\zeta\}$. In the second
loop the change in quality along a path is $\Delta'_{t,W} = -\Delta_{t,W}$ by the equality
above, so
\[
  \Pr'\big(\Delta'_{t,W} > \zeta \mid C\big)
  \;=\; \Pr'\big(-\Delta_{t,W} > \zeta \mid C\big)
  \;=\; \Pr'\big(H \mid C\big)
  \;=\; \Pr\big(H \mid C\big).
\]
The last equality holds because $H$ and $C$ are both determined by the artifacts, whose
distribution is the same in the two loops. The probability $\Pr(H \mid C)$ is the right side of the
second claim.
\hfill$\square$

\subsection{Proof of Theorem~\ref{thm:rest}}
The proof first shows that $\E\|M_t\|^2/\E[V_t] = (\dn+\rest_t)/(\dn+1)$ and then relates this ratio to $\E[\coh_t]$.
Let $\mu = \E u$ denote the mean update, let $\epsilon_s = u_s - \mu$ denote the deviation of round
$s$, and let
\[
  z_t = \sum_{j=0}^{t}\forget^{j} = \frac{1-\forget^{t+1}}{1-\forget},
  \qquad
  z'_t = \sum_{j=0}^{t}\forget^{2j} = \frac{1-\forget^{2(t+1)}}{1-\forget^{2}},
\]
so that $M_t = \frac{1}{z_t}\sum_j \forget^j u_{t-j}$ and
$V_t = \frac{1}{z_t}\sum_j \forget^j \|u_{t-j}\|^2$, and
$\dn = \|\mu\|^2 / \E\|\epsilon\|^2$.

Taking the expectation of the numerator and splitting each update into its mean and its
deviation,
\begin{align*}
  z_t^2\,\E\|M_t\|^2
  &= \E\Big\|\sum_{j=0}^{t} \forget^{j}\mu + \sum_{j=0}^{t}\forget^{j}\epsilon_{t-j}\Big\|^2 \\
  &= z_t^2\|\mu\|^2
     + 2\,z_t\,\mu^\top \sum_{j=0}^{t}\forget^{j}\,\E\epsilon_{t-j}
     + \sum_{j=0}^{t}\sum_{k=0}^{t}\forget^{j+k}\,\E\big[\epsilon_{t-j}^\top \epsilon_{t-k}\big] \\
  &= z_t^2\|\mu\|^2 + \sum_{j=0}^{t}\forget^{2j}\,\E\|\epsilon\|^2
   = z_t^2\|\mu\|^2 + z'_t\,\E\|\epsilon\|^2 ,
\end{align*}
where the middle term vanishes because $\E\epsilon_{t-j} = \E u - \mu = 0$ at every $j$. In
the double sum, a term with $j \ne k$ has $\epsilon_{t-j}$ and $\epsilon_{t-k}$ built from
two different updates, which are independent. The expectation of the product therefore
factors,
\[
  \E\big[\epsilon_{t-j}^\top \epsilon_{t-k}\big]
  = \big(\E \epsilon_{t-j}\big)^\top \big(\E \epsilon_{t-k}\big) = 0 ,
\]
and only the $j = k$ terms remain, each equal to $\E\|\epsilon\|^2$.

Taking the expectation of the denominator and using
$\E\|u\|^2 = \|\mu\|^2 + \E\|\epsilon\|^2$,
\[
  \E[V_t] = \frac{1}{z_t}\sum_{j=0}^{t}\forget^{j}\,\E\|u_{t-j}\|^2
  = \|\mu\|^2 + \E\|\epsilon\|^2 .
\]

Dividing the two and then dividing numerator and denominator by $z_t^2\,\E\|\epsilon\|^2$,
\[
  \frac{\E\|M_t\|^2}{\E[V_t]}
  = \frac{z_t^2\|\mu\|^2 + z'_t\,\E\|\epsilon\|^2}
         {z_t^2\big(\|\mu\|^2+\E\|\epsilon\|^2\big)}
  = \frac{\dn + z'_t/z_t^2}{\dn + 1}.
\]

Evaluating $z'_t / z_t^2$ with the two geometric sums,
\[
  \frac{z'_t}{z_t^2}
  = \frac{\dfrac{1-\forget^{2(t+1)}}{1-\forget^{2}}}
         {\left(\dfrac{1-\forget^{t+1}}{1-\forget}\right)^{2}}
  = \frac{(1-\forget)^2\,\big(1-\forget^{t+1}\big)\big(1+\forget^{t+1}\big)}
         {(1-\forget)(1+\forget)\,\big(1-\forget^{t+1}\big)^{2}}
  = \frac{1-\forget}{1+\forget}\cdot\frac{1+\forget^{t+1}}{1-\forget^{t+1}} = \rest_t,
\]
where the second equality factors $1-\forget^{2(t+1)}$ and $1-\forget^{2}$. Setting
$t \to \infty$ sends $\forget^{t+1}$ to zero and $\rest_t$ to $(1-\forget)/(1+\forget)$.
In addition, $\rest_t$ decreases in $t$, because $(1+y)/(1-y)$ increases in $y$ and
$y = \forget^{t+1}$ decreases in $t$.

For the inversion, let $\vartheta = (\dn+\rest_t)/(\dn+1)$ denote the ratio of the two
means and solve for $\dn$,
\[
  \vartheta\,\dn + \vartheta = \dn + \rest_t
  \;\Longrightarrow\;
  \dn\,(\vartheta - 1) = \rest_t - \vartheta
  \;\Longrightarrow\;
  \dn = \frac{\vartheta - \rest_t}{1 - \vartheta},
\]
which is defined for $\vartheta < 1$.

To obtain the mean of the coherence, we assume only that $V_t > 0$ and $\E\|u_{t-j}\|^2 < \infty$ for $0 \le j \le t$, and we do not assume independence. Let $v = \E[V_t]$ and $g_j = \forget^{\,j}/z_t$, so that the $g_j$ are
positive, sum to $1$, and $V_t = \sum_{j} g_j \|u_{t-j}\|^2$. Then
$v = \sum_j g_j \E\|u_{t-j}\|^2 < \infty$, and $v > 0$ since $V_t > 0$. By
Appendix~\ref{app:coh}, $0 \le \|M_t\|^2 \le V_t$, so $\E\|M_t\|^2 \le v < \infty$ and
$0 \le \coh_t \le 1$, and every mean below is finite. The definition of $\coh_t$ gives
$\|M_t\|^2 = \coh_t V_t$, and the definition of the covariance gives
$\E[\coh_t V_t] = \E[\coh_t]\,v + \mathrm{Cov}(\coh_t, V_t)$. Dividing by $v$,
\[
  \frac{\E\|M_t\|^2}{v} \;=\; \frac{\E[\coh_t V_t]}{v}
  \;=\; \E[\coh_t] + \frac{\mathrm{Cov}(\coh_t, V_t)}{v},
\]
and rearranging gives $\E[\coh_t] = \E\|M_t\|^2/v - \mathrm{Cov}(\coh_t, V_t)/v$. Under the assumptions of the theorem, the equation for $\E\|M_t\|^2/\E[V_t]$ proved above replaces $\E\|M_t\|^2/v$ by $(\dn+\rest_t)/(\dn+1)$. For the
bound, $\E[V_t - v] = 0$, so subtracting $\tfrac12\E[V_t - v] = 0$ from
$\mathrm{Cov}(\coh_t, V_t) = \E[\coh_t\,(V_t - v)]$ gives
\[
  \mathrm{Cov}(\coh_t, V_t) \;=\; \E\Big[\big(\coh_t - \tfrac12\big)\,(V_t - v)\Big] .
\]
Since $0 \le \coh_t \le 1$, $|\coh_t - \tfrac12| \le \tfrac12$, so
$|\mathrm{Cov}(\coh_t, V_t)| \le \tfrac12\,\E|V_t - v|$. The variance of $|V_t - v|$ is
non-negative, so $(\E|V_t - v|)^2 \le \E[(V_t - v)^2] = \mathrm{Var}(V_t)$, and therefore
$|\mathrm{Cov}(\coh_t, V_t)| \le \sqrt{\mathrm{Var}(V_t)}/2$.
\hfill$\square$

\subsection{Proof of Theorem~\ref{thm:test}}
Let $X_t$ denote the contribution of round $t$ in \eqref{eq:cusum}. On a round that made
the $k$-th change, $X_t = \kappa_k - y_k$ with $1 \le \kappa_k \le \kappa$, and on a round
that changed nothing after the warm-up, $X_t = \kappa - \min\{\bar y, \kappa\}$ with
$\bar y > 0$ (Appendix~\ref{app:rule}). In both cases $X_t \le \kappa$, and $\kappa - y_k$
is in the interval $[\kappa - B, \kappa]$ of length $B$, by the bound on $y_k$ in
Appendix~\ref{app:rule}. Every round considered below is past the warm-up. Let $\bar y_t$
denote the value of the smoothed statistic after round $t$, which Algorithm~\ref{alg:stop}
sets on every round after the warm-up. On a changing round the new value is $\bar y_t = \forget\,\bar y_{t-1} +
(1-\forget)\,y_t$, with $y_t$ being the statistic of that change, and on an unchanged round it is
$\bar y_t = \forget\,\bar y_{t-1} + (1-\forget)$. The proof rests on
$6$ lemmas, each of which is proved in full.

\begin{lemma}[a fixed reference value stops no later]
\label{lem:fixed}
Let $\Lambda^\kappa_t$ be the sum of
\eqref{eq:cusum} computed from the same rounds with $\kappa$ in place of $\kappa_k$ on every
changing round, where both sums start at zero at a round $t_0$. Then
$\Lambda_t \le \Lambda^\kappa_t$ for every $t \ge t_0$.
\end{lemma}
\begin{proof}
The proof is by induction on $t$. Both sums are zero at $t_0$. Let $X^\kappa_t$ denote
the contribution with the fixed reference value, which is $\kappa - y_k$ on a changing round and
equals $X_t$ on an unchanged round. Since $\kappa_k \le \kappa$, $X_t \le X^\kappa_t$ at
every round. If $\Lambda_{t-1} \le \Lambda^\kappa_{t-1}$, then
$\Lambda_{t-1} + X_t \le \Lambda^\kappa_{t-1} + X^\kappa_t$, and since
$z \mapsto \max(0, z)$ is non-decreasing,
$\Lambda_t = \max(0, \Lambda_{t-1} + X_t) \le \max(0, \Lambda^\kappa_{t-1} + X^\kappa_t)
= \Lambda^\kappa_t$.
\end{proof}

\begin{lemma}[Page's sum is the largest block sum]
\label{lem:block}
Let $\Lambda_{t_0} = 0$ and let
$S_{i,t} = X_i + \dots + X_t$ for $t_0 < i \le t$, with $S_{t+1,t} = 0$ for the empty
block. Then $\Lambda_t = \max_{t_0 < i \le t+1} S_{i,t}$ for every $t \ge t_0$.
\end{lemma}
\begin{proof}
The proof is by induction on $t$. At $t = t_0$ both sides are zero, since the right side
holds only the empty block. If the claim holds at $t-1$, then adding $X_t$ to every
block sum ending at $t-1$ gives every block sum ending at $t$ with a non-empty block. Hence
$\Lambda_{t-1} + X_t = \max_{t_0 < i \le t} S_{i,t}$. Taking the maximum with zero then
adds the empty block, which is the recursion of \eqref{eq:cusum}.
\end{proof}

\begin{lemma}[a bounded term with mean zero given the past]
\label{lem:hoeff}
Let $\mathcal G$ denote a past, and let a quantity be \emph{determined by} $\mathcal G$ if it
is a function of the observations in $\mathcal G$. Let $Z$ be a bounded random variable, let
$a$ and $\ell \ge 0$ be determined by $\mathcal G$ with $a \le Z \le a + \ell$, and let
$\tilde Z = Z - \E[Z \mid \mathcal G]$. Then for every $\vartheta > 0$,
\[
  \E\big[e^{\vartheta \tilde Z} \bigm| \mathcal G\big] \;\le\; \exp\Big(\frac{\vartheta^2 \ell^2}{8}\Big) .
\]
\end{lemma}
Lemma~\ref{lem:hoeff} is the step behind Hoeffding's inequality \citep{hoeffding1963probability} with the mean
replaced by the mean given the past, and its proof is included so that the argument is
self-contained.
\begin{proof}
Taking the mean given $\mathcal G$ of $a \le Z \le a + \ell$, in which $a$ and $\ell$ are
fixed given $\mathcal G$, gives $a \le \E[Z \mid \mathcal G] \le a + \ell$. Let
$b = a - \E[Z \mid \mathcal G]$, which is determined by $\mathcal G$, so that
$b \le 0 \le b + \ell$ and $b \le \tilde Z \le b + \ell$. The events $\{\ell = 0\}$ and
$\{\ell > 0\}$ are determined by $\mathcal G$, and we treat them in turn. On $\{\ell = 0\}$,
$\tilde Z = b = 0$, so both sides of the claim equal $1$.

Now consider the event $\{\ell > 0\}$. There, every $x$ with $b \le x \le b + \ell$ is the weighted mean
$x = (1-\mu)\,b + \mu\,(b + \ell)$ with $\mu = (x - b)/\ell \in [0,1]$. The function
$x \mapsto e^{\vartheta x}$ is convex, so its graph is below the chord through its values at the
two endpoints. Hence
\[
  e^{\vartheta x} \;\le\; \frac{b + \ell - x}{\ell}\, e^{\vartheta b}
  + \frac{x - b}{\ell}\, e^{\vartheta (b + \ell)}
  \qquad\text{for } b \le x \le b + \ell .
\]
Substituting $x = \tilde Z$ bounds $e^{\vartheta \tilde Z}$. Taking the mean given $\mathcal G$, in which $b$ and $\ell$ are
fixed, and using $\E[\tilde Z \mid \mathcal G] = 0$ then gives
\[
  \E\big[e^{\vartheta \tilde Z} \bigm| \mathcal G\big]
  \;\le\; \frac{b + \ell}{\ell}\, e^{\vartheta b} - \frac{b}{\ell}\, e^{\vartheta (b + \ell)} .
\]
Let $\theta = -b/\ell$, which is in $[0, 1]$, and let $\alpha = \vartheta \ell > 0$, so that
$\vartheta b = -\theta\alpha$ and $\vartheta(b + \ell) = (1-\theta)\alpha$. The right side
then becomes
\[
  (1 - \theta)\, e^{-\theta\alpha} + \theta\, e^{(1-\theta)\alpha}
  \;=\; e^{-\theta\alpha}\big(1 - \theta + \theta e^{\alpha}\big)
  \;=\; e^{\Psi(\alpha)},
  \qquad
  \Psi(\alpha) = -\theta\alpha + \log\big(1 - \theta + \theta e^{\alpha}\big),
\]
where the logarithm is defined since $1 - \theta + \theta e^{\alpha} \ge 1$ for
$\alpha \ge 0$. Let $\pi(\alpha) = \theta e^{\alpha}/(1 - \theta + \theta e^{\alpha})$, which
is in $[0, 1]$ and satisfies $1 - \pi(\alpha) = (1-\theta)/(1 - \theta + \theta e^{\alpha})$.
Differentiating twice,
\[
  \Psi'(\alpha) = -\theta + \pi(\alpha),
  \qquad
  \Psi''(\alpha) = \frac{\theta e^{\alpha}\,(1-\theta)}{(1 - \theta + \theta e^{\alpha})^2}
  = \pi(\alpha)\,\big(1 - \pi(\alpha)\big) \;\le\; \frac14 ,
\]
since $\pi(1-\pi) \le 1/4$ on $[0,1]$. With $\Psi(0) = 0$ and $\Psi'(0) = -\theta + \theta = 0$,
Taylor's theorem with the remainder at a point between $0$ and $\alpha$ gives
$\Psi(\alpha) \le \alpha^2/8 = \vartheta^2\ell^2/8$, which is the claim.
\end{proof}

\begin{lemma}[an exponential bound over a block of rounds]
\label{lem:expblock}
Let $i \le j$ be rounds, and let the pasts be nested, meaning that every quantity determined by
$\mathcal F_l$ is determined by $\mathcal F_{l+1}$ for $i \le l \le j$. For each round $l$
with $i \le l \le j$, let $Z_l$ be bounded and determined by $\mathcal F_{l+1}$, let $a_l$ and
$\ell_l \ge 0$ be determined by $\mathcal F_l$ with $a_l \le Z_l \le a_l + \ell_l$, and let
$\tilde Z_l = Z_l - \E[Z_l \mid \mathcal F_l]$. Then for every $\vartheta > 0$,
\[
  \E\Big[\exp\Big(\vartheta \sum_{l=i}^{j} \tilde Z_l
    - \frac{\vartheta^2}{8} \sum_{l=i}^{j} \ell_l^2\Big) \Bigm| \mathcal F_i\Big] \;\le\; 1 .
\]
\end{lemma}
The terms $\tilde Z_l$ have mean zero given their past, which makes them a martingale
difference sequence. Lemma~\ref{lem:expblock} is the step behind Azuma's inequality for such a sequence.
\begin{proof}
Let $\Phi_{i-1} = 1$ and
$\Phi_l = \Phi_{l-1} \exp\big(\vartheta \tilde Z_l - \vartheta^2 \ell_l^2/8\big)$ for
$i \le l \le j$, so that $\Phi_j$ is the quantity inside the mean of the claim, and every
$\Phi_l$ is positive and bounded. For $i \le l \le j$, the factor $\Phi_{l-1}$ is determined by
$\mathcal F_l$. In addition, for every $m < l$, the variable $Z_m$ is determined by
$\mathcal F_{m+1}$, and the mean $\E[Z_m \mid \mathcal F_m]$ and the quantity
$\ell_m$ are determined by $\mathcal F_m$. Since the pasts are nested, all of these quantities are determined by $\mathcal F_l$. The quantity $\ell_l$ is also determined by $\mathcal F_l$. Taking these factors out
of the mean given $\mathcal F_l$ and applying Lemma~\ref{lem:hoeff} with
$\mathcal G = \mathcal F_l$, $Z = Z_l$, $a = a_l$, and $\ell = \ell_l$,
\[
  \E\big[\Phi_l \bigm| \mathcal F_l\big]
  \;=\; \Phi_{l-1}\, e^{-\vartheta^2\ell_l^2/8}\, \E\big[e^{\vartheta \tilde Z_l} \bigm| \mathcal F_l\big]
  \;\le\; \Phi_{l-1} .
\]
The pasts are nested and $i \le l$, so the mean given $\mathcal F_i$ of the mean given
$\mathcal F_l$ is the mean given $\mathcal F_i$, which is the tower property. Hence
\[
  \E\big[\Phi_l \bigm| \mathcal F_i\big]
  \;=\; \E\Big[\E\big[\Phi_l \bigm| \mathcal F_l\big] \Bigm| \mathcal F_i\Big]
  \;\le\; \E\big[\Phi_{l-1} \bigm| \mathcal F_i\big] .
\]
Applying this inequality at $l = j, j-1, \dots, i$ in turn gives
$\E[\Phi_j \mid \mathcal F_i] \le \E[\Phi_{i-1} \mid \mathcal F_i] = 1$.
\end{proof}

\begin{lemma}[a stopped sum of terms with a positive conditional mean]
\label{lem:stopped}
Index the rounds after some round as $1, 2, \dots$, let $Y_1, Y_2, \dots$ be bounded, and let
$\mathcal F_i$ denote the past of round $i$, namely everything observed before round $i$ together
with whether round $i$ changed the artifact. Assume that the mean of $Y_i$ given $\mathcal F_i$ is
at least $m > 0$ for every $i$. Let $N$ be a stopping round, meaning that whether
$N \ge i$ is determined by the observations before round $i$, and suppose that
$Y_1 + \dots + Y_{\min\{N, n\}} \le K$ on every path for every $n$. Then $\E[N] \le K/m$.
\end{lemma}
Lemma~\ref{lem:stopped} is the argument behind Wald's
equation for a stopped sum, and its full proof follows.
\begin{proof}
Fix $n$. Since $\min\{N, n\} = \sum_{i=1}^{n} \mathbf 1[N \ge i]$,
\[
  \sum_{i=1}^{\min\{N, n\}} Y_i \;=\; \sum_{i=1}^{n} Y_i\,\mathbf 1[N \ge i] .
\]
The indicator $\mathbf 1[N \ge i]$ is determined by $\mathcal F_i$. By the tower property, the mean of the
product $Y_i\,\mathbf 1[N \ge i]$ therefore equals the mean of $\mathbf 1[N \ge i]\,\E[Y_i \mid \mathcal F_i]$, and
$\E[Y_i \mid \mathcal F_i] \ge m$. Hence
$\E[Y_i\,\mathbf 1[N \ge i]] \ge m\,\Pr(N \ge i)$. Taking the mean of the equality above
term by term, which is a finite sum of bounded terms, and using the bound on every path,
\[
  K \;\ge\; \E\Big[\sum_{i=1}^{n} Y_i\,\mathbf 1[N \ge i]\Big]
  \;\ge\; m \sum_{i=1}^{n} \Pr(N \ge i)
  \;=\; m\,\E[\min\{N, n\}] .
\]
Hence $\E[\min\{N, n\}] \le K/m$ at every $n$. As $n$ grows, $\min\{N, n\}$ increases to $N$, so
$\E[N] = \lim_n \E[\min\{N, n\}] \le K/m$ by monotone convergence.
\end{proof}

\begin{lemma}[a single round of the potential]
\label{lem:potential}
Let $e_t = (\bar y_t - 1)^+$ and
$c = \forget/(1-\forget)$, so that $c\,(1-\forget) = \forget$. Let
$Y_t = X_t - c\,(e_t - e_{t-1})$, which is $X_t$ corrected by a term that captures the
direction that the smoothed statistic still carries. For rounds after a round at which
$y^* \ge p$, $Y_t \ge \kappa(p) - 1$ on an unchanged round and
$Y_t \ge \kappa(p) - y_t - \forget\,(y_t - 1)^+$ on a changing round.
\end{lemma}
\begin{proof}
The demonstrated peak is a running maximum, so $y^*_k \ge p$ at every
later change. The map $x \mapsto \min\{\kappa, 1 + \rho(x-1)\}$ is non-decreasing, so
$\kappa_k \ge \kappa(p)$ on a changing round. In addition, the value $\kappa$ of an unchanged
round is at least $\kappa(p)$. On an unchanged round
$\bar y_t = \forget\,\bar y_{t-1} + (1-\forget)$, so $\bar y_t - 1 = \forget\,(\bar y_{t-1}
- 1)$ and, since $\forget > 0$, $e_t = \forget\,e_{t-1}$. Also
$\min\{\bar y_t, \kappa\} \le \bar y_t \le 1 + e_t$, so $X_t \ge \kappa - 1 - e_t$. Hence
\[
  Y_t \;\ge\; \kappa - 1 - e_t - c\,(\forget e_{t-1} - e_{t-1})
  \;=\; \kappa - 1 - \forget\,e_{t-1} + c\,(1-\forget)\,e_{t-1}
  \;=\; \kappa - 1 \;\ge\; \kappa(p) - 1 .
\]
On a changing round $\bar y_t = \forget\,\bar y_{t-1} + (1-\forget)\,y_t$, so
$\bar y_t - 1 = \forget\,(\bar y_{t-1} - 1) + (1-\forget)\,(y_t - 1)$. Since
$(a+b)^+ \le a^+ + b^+$ and $(\alpha a)^+ = \alpha a^+$ for $\alpha \ge 0$,
$e_t \le \forget\,e_{t-1} + (1-\forget)\,(y_t-1)^+$. Hence, using $X_t \ge \kappa(p) - y_t$,
$c\,(1-\forget) = \forget$, and $e_{t-1} \ge 0$,
\begin{align*}
  Y_t \;&\ge\; \kappa(p) - y_t - c\big(\forget\,e_{t-1} + (1-\forget)\,(y_t-1)^+\big) + c\,e_{t-1} \\
  &=\; \kappa(p) - y_t + \forget\,e_{t-1} - \forget\,(y_t-1)^+
  \;\ge\; \kappa(p) - y_t - \forget\,(y_t-1)^+ .
\end{align*}
\end{proof}

\textbf{Part (i).} Let $\mathcal E = \{\Lambda_{t_0} = 0,\ k_{t_0} \ge \mem\}$, which is
determined by $\mathcal F_{t_0+1}$, since $\Lambda_{t_0}$ and $k_{t_0}$ are computed from the
artifacts up to $\xi_{t_0+1}$ and the hash function. For the argument, let the loop and the
sums be continued past a stop. Continuing the sums leaves unchanged the event that $\Lambda_t \ge \Lambda^*$
for some $t \in \mathcal J$, since that event is decided at the first such $t$. On
$\mathcal E$, every round $t \in \mathcal J$ that changes the artifact has $k_t > \mem$, and
every round $t \in \mathcal J$ that leaves the artifact unchanged has $k_t \ge \mem$. By \eqref{eq:cusum}, the
score of round $t$ is therefore $X_t = \kappa_{k_t} - y_{k_t}$ if $u_t \ne 0$ and
$X_t = \upsilon_t$ if $u_t = 0$. Here $\upsilon_t = \kappa - \min\{\bar y_t, \kappa\}$ is
in $[0, \kappa)$ by Appendix~\ref{app:rule}. The proof has four steps.

\emph{Step 1, the fixed reference value.} Let $\Lambda^\kappa$ be the sum of
Lemma~\ref{lem:fixed}, started at zero at $t_0$. On $\mathcal E$ both sums are zero at $t_0$,
so Lemma~\ref{lem:fixed} gives $\Lambda_t \le \Lambda^\kappa_t$ for every $t \in \mathcal J$.
Hence, on $\mathcal E$, $\Lambda_t \ge \Lambda^*$ for some $t \in \mathcal J$ only if
$\Lambda^\kappa_t \ge \Lambda^*$ for some $t \in \mathcal J$. The adaptive reference value
$\kappa_{k_t}$ depends on $y_{k_t}$ through the demonstrated peak of \eqref{eq:peak}, and it
does not appear in any later step.

\emph{Step 2, the blocks.} Let $X^\kappa_t$ be the score of round $t$ at the fixed reference
value, and let $S^\kappa_{i,j} = X^\kappa_i + \dots + X^\kappa_j$ for
$t_0 < i \le j \le t_0 + n$. By Lemma~\ref{lem:block} applied to $\Lambda^\kappa$, which starts
from zero at $t_0$, $\Lambda^\kappa_t$ is the largest of the block sums $S^\kappa_{i,t}$ over
$t_0 < i \le t$ and of the empty block sum $0$. Since $\Lambda^* > \gamma \ge 0$, the empty
block sum is below $\Lambda^*$, so $\Lambda^\kappa_t \ge \Lambda^*$ only if
$S^\kappa_{i,t} \ge \Lambda^*$ for some $t_0 < i \le t$.

\emph{Step 3, a single block.} Fix $t_0 < i \le j \le t_0 + n$. Let
$\chi_t = \mathbf 1[u_t \ne 0]$, which is determined by $\mathcal F_t$, and let
\[
  Z_t = \begin{cases}
    \kappa - y_{k_t} & u_t \ne 0,\\
    0 & u_t = 0,
  \end{cases}
  \qquad
  a_t = \chi_t\,(\kappa - B),
  \qquad
  \ell_t = \chi_t\,B .
\]
The variable $Z_t$ is determined by $\mathcal F_{t+1}$. The reason is that $y_{k_t}$ is computed from the
artifacts up to $\xi_{t+1}$ and the hash function, which are observed before round $t+1$, and that
$\chi_t$ is determined by $\mathcal F_t$. In addition, the quantities $a_t$ and $\ell_t$ are determined by
$\mathcal F_t$, and $a_t \le Z_t \le a_t + \ell_t$ since $0 \le y_{k_t} \le B$. On
$\{u_t \ne 0\}$ the condition of the theorem gives
$\E[Z_t \mid \mathcal F_t] = \kappa - \E[y_{k_t} \mid \mathcal F_t] \le -\delta$, and on
$\{u_t = 0\}$ both $\E[Z_t \mid \mathcal F_t]$ and $\chi_t$ are zero, so
\[
  \E[Z_t \mid \mathcal F_t] \;\le\; -\delta\,\chi_t \qquad\text{for every } t \in \mathcal J .
\]
The score at the fixed reference value is $X^\kappa_t = Z_t + (1 - \chi_t)\,\upsilon_t$ at every
$t \in \mathcal J$ on $\mathcal E$. The derivation below splits the block sum into these two parts. Of these two parts, the
second part is bounded by the condition on the slack $\gamma$, since every $\upsilon_t$ is non-negative and the
block is inside $\mathcal J$. Expressing $Z_t = \tilde Z_t + \E[Z_t \mid \mathcal F_t]$
with $\tilde Z_t = Z_t - \E[Z_t \mid \mathcal F_t]$ then gives
\begin{align*}
  S^\kappa_{i,j}
  &\;=\; \sum_{l=i}^{j} Z_l + \sum_{l=i}^{j} (1 - \chi_l)\,\upsilon_l \\
  &\;\le\; \sum_{l=i}^{j} Z_l + \gamma \\
  &\;=\; \sum_{l=i}^{j} \tilde Z_l + \sum_{l=i}^{j} \E[Z_l \mid \mathcal F_l] + \gamma \\
  &\;\le\; \sum_{l=i}^{j} \tilde Z_l - \delta \sum_{l=i}^{j} \chi_l + \gamma .
\end{align*}
Hence, on $\mathcal E$, the event $\{S^\kappa_{i,j} \ge \Lambda^*\}$ is contained in the event
$\mathcal A_{i,j} = \{\sum_{l=i}^{j} \tilde Z_l - \delta \sum_{l=i}^{j} \chi_l \ge \Lambda^* - \gamma\}$.
Let $\vartheta = 8\delta/B^2$. Since $\chi_l \in \{0, 1\}$, $\ell_l^2 = B^2\chi_l$, and
\[
  \frac{\vartheta^2}{8}\,\ell_l^2
  \;=\; \frac{64\,\delta^2}{8\,B^4}\, B^2 \chi_l
  \;=\; \frac{8\,\delta^2}{B^2}\,\chi_l
  \;=\; \vartheta\,\delta\,\chi_l .
\]
Let $\Phi = \exp\big(\vartheta \sum_{l=i}^{j} \tilde Z_l - \frac{\vartheta^2}{8}\sum_{l=i}^{j} \ell_l^2\big)$,
which is positive. By the equation above,
\[
  \vartheta \sum_{l=i}^{j} \tilde Z_l - \frac{\vartheta^2}{8}\sum_{l=i}^{j} \ell_l^2
  \;=\; \vartheta\Big(\sum_{l=i}^{j} \tilde Z_l - \delta \sum_{l=i}^{j} \chi_l\Big),
\]
which is at least $\vartheta(\Lambda^* - \gamma)$ on $\mathcal A_{i,j}$. Hence
$\mathbf 1[\mathcal A_{i,j}] \le \Phi\, e^{-\vartheta(\Lambda^* - \gamma)}$ on every path.
Taking the mean given $\mathcal F_{t_0+1}$, which is nested in $\mathcal F_i$ since
$i \ge t_0 + 1$, and applying the tower property and Lemma~\ref{lem:expblock},
\[
  \Pr\big(\mathcal A_{i,j} \bigm| \mathcal F_{t_0+1}\big)
  \;\le\; e^{-\vartheta(\Lambda^* - \gamma)}\,
          \E\Big[\E\big[\Phi \bigm| \mathcal F_i\big] \Bigm| \mathcal F_{t_0+1}\Big]
  \;\le\; \exp\Big(-\frac{8\,(\Lambda^* - \gamma)\,\delta}{B^2}\Big) .
\]

\emph{Step 4, the union over blocks.} By Steps 1 to 3, on $\mathcal E$ the event that
$\Lambda_t \ge \Lambda^*$ for some $t \in \mathcal J$ is contained in the union of the events
$\mathcal A_{i,j}$ over $t_0 < i \le j \le t_0 + n$. There are $n(n+1)/2 \le n^2$ such events.
The event $\mathcal E$ is determined by $\mathcal F_{t_0+1}$. On $\mathcal E$, the
probability given $\mathcal F_{t_0+1}$ of the first event is therefore at most the sum of the
probabilities given $\mathcal F_{t_0+1}$ of the events $\mathcal A_{i,j}$. The sum of these probabilities is at most
$n^2 \exp(-8(\Lambda^* - \gamma)\delta/B^2)$. \loopstop{} stops once $\Lambda$ reaches the
threshold, which is the claim.

\textbf{Part (ii).} We prove a more general bound and then specialize it. Let the
smoothed statistic at $t_1$ be $\bar y$, and let every change after $t_1$ have $\E[y_k] \le 1$ and
$\E[(y_k - 1)^+] \le \varepsilon$ given the past of its round, with
$\kappa(p) > 1 + \forget\varepsilon$. We show that the expected number of rounds after
$t_1$ until the stop is at most
$(\Lambda^* + \kappa + \forget\,(\bar y - 1)^+/(1-\forget))/(\kappa(p) - 1 - \forget\,\varepsilon)$.
The statement of the theorem is the case $\bar y \le 1$ and $y_k \le 1$, in which
$\varepsilon = 0$ and $(\bar y - 1)^+ = 0$. Every mean below is conditional on the state of
the algorithm at $t_1$.
Index the rounds after $t_1$ as $1, 2, \dots$, let $\Lambda'_n = X_1 + \dots + X_n$ be
the sum without the floor at zero, with $\Lambda'_0 = 0$, and let
$N = \min\{n : \Lambda'_n \ge \Lambda^*\}$. First, induction shows that $\Lambda_n \ge \Lambda'_n$ at
every $n$. At $n = 0$ the sum $\Lambda_0$ is at least zero by
\eqref{eq:cusum} and $\Lambda'_0 = 0$. If $\Lambda_{n-1} \ge \Lambda'_{n-1}$, then
$\Lambda_n = \max(0, \Lambda_{n-1} + X_n) \ge \Lambda_{n-1} + X_n \ge \Lambda'_{n-1} + X_n
= \Lambda'_n$. Hence \loopstop{} stops within $N$ rounds after $t_1$, and it is enough to bound
$\E[N]$. Second, apply Lemma~\ref{lem:stopped} to the $Y_n$ of Lemma~\ref{lem:potential}, with $e_0 = (\bar y - 1)^+$ at
$t_1$. The terms $Y_n$ are bounded, since $X_n$ is in $[1 - B, \kappa]$ and
$0 \le e_n \le B - 1$. Given the past of round $n$, an unchanged round has
$Y_n \ge \kappa(p) - 1$ with no randomness left. A changing round has a conditional
mean of at least
$\kappa(p) - \E[y_n \mid \mathcal F_n] - \forget\,\E[(y_n - 1)^+ \mid \mathcal F_n]
\ge \kappa(p) - 1 - \forget\varepsilon$ by the conditions of the theorem. Hence
$m = \kappa(p) - 1 - \forget\varepsilon > 0$ serves for both kinds of round. The event $\{N \ge i\}$ is
the event that $\Lambda'_1, \dots, \Lambda'_{i-1}$ are all below $\Lambda^*$, which
is determined by the observations before round $i$. Third, on every path the sum of the
$Y_i$ telescopes in $e$,
\[
  \sum_{i=1}^{\min\{N, n\}} Y_i
  \;=\; \Lambda'_{\min\{N, n\}} - c\,e_{\min\{N, n\}} + c\,e_0
  \;\le\; \Lambda^* + \kappa + c\,e_0 .
\]
The inequality holds because $e_{\min\{N, n\}} \ge 0$ and because either of two cases holds. Either $N > n$, so that
$\Lambda'_n < \Lambda^*$, or $N \le n$, so that
$\Lambda'_N = \Lambda'_{N-1} + X_N < \Lambda^* + \kappa$, as
$\Lambda'_{N-1} < \Lambda^*$ and $X_N \le \kappa$. Lemma~\ref{lem:stopped} with
$K = \Lambda^* + \kappa + c\,e_0$ gives $\E[N] \le K/m$, which is the stated bound
with $e_0 = (\bar y - 1)^+$ and $c = \forget/(1-\forget)$. Under the conditions of the
theorem, $\bar y \le 1$ at $t_1$ and every later $y_k \le 1$, so $e_0 = 0$ and
$(y_k - 1)^+ = 0$. The conditions above then hold with $\varepsilon = 0$, and the bound is
$(\Lambda^* + \kappa)/(\kappa(p) - 1)$.
\hfill$\square$

\textbf{Why the argument gives nothing at $p = 1$.} If the demonstrated peak stays at $1$, the reference value is
$\kappa(1) = 1$. The condition $\E[y_{k_t} \mid \mathcal F_t] \le 1$ then gives only the lower bound $\kappa(1) - 1 = 0$
on the conditional mean of the score of a changing round. However, the score itself can be positive, e.g., a change with $y_k = 0$ scores $1$.
On a loop that keeps changing, the inequality $K \ge m\,\E[\min\{N, n\}]$ in the proof of Lemma~\ref{lem:stopped} then holds only with $m = 0$, which fixes no
$\E[\min\{N, n\}]$. This gap belongs to the algorithm and not to the argument. The round at which $\Lambda_t$ first reaches $\Lambda^*$
depends on the joint distribution of the $y_k$ beyond the bound on their means, which no assumption of this paper supplies.
Without such an assumption, a loop can run without being stopped. For example, let every update be a unit vector orthogonal to the
current decay-weighted sum $M$ of the earlier updates. Then $\|M_k\|^2 = \sum_i \forget^{2(k-i)}$ and
$V_k = z_k$, so that $y_k = 1$ at every change. The peak then stays at $1$, and $\Lambda_t$ stays at zero. A later
increase of the peak above $1$ supplies only the condition $y^*_{t_1} \ge p > 1$ of part (ii). The bound of part (ii) then still
requires $\bar y_{t_1} \le 1$ and $y_k \le 1$ at every later change.

\clearpage
\section{Supporting Results}
\label{app:props}

\subsection{The Bound on the Remaining Change}
The following result turns Assumption~\ref{ass:lip} into the bound on the change in
quality that Section~\ref{sec:limits} states.

\begin{theorem}[the remaining change is bounded by observables and $L$]
\label{pr:cert}
Under Assumption~\ref{ass:lip} with the path distance $d(s, t) = \|x_t - x_s\|$ of
Section~\ref{sec:extract}, with the updates
$u_t, \dots, u_{t+W-1}$ independent with a common distribution, $\E\|u\|^2 < \infty$, and
$\E\|u - \E u\|^2 > 0$, and with $\dn = \|\E u\|^2/\E\|u - \E u\|^2$,
\[
  \E\big|\Delta_{t,W}\big| \;\le\; L\,\sqrt{\frac{\E\|u\|^2\,W\,(W\dn + 1)}{\dn + 1}} ,
\]
which is $L\sqrt{\E\|u\|^2\,W}$ at $\dn = 0$ and grows as $W$ once $W\dn \gg 1$.
\end{theorem}
\begin{proof}
Applying Assumption~\ref{ass:lip} to the rounds $t$ and $t+W$, with
$d(t, t+W) = \|x_{t+W} - x_t\|$ and $x_{t+W} - x_t = \sum_{s=1}^{W} u_{t+s-1}$,
\[
  \big|q(\xi_{t+W}) - q(\xi_t)\big| \;\le\; L\,\Big\|\sum_{s=1}^{W} u_{t+s-1}\Big\| .
\]
Let $Z$ denote $\|\sum_{s=1}^{W} u_{t+s-1}\|$, which is non-negative. The variance of $Z$
is non-negative, so $0 \le \E Z^2 - (\E Z)^2$ and therefore $\E Z \le \sqrt{\E Z^2}$.
Taking expectations of both sides of the inequality above and applying that bound gives
\[
  \E\big|q(\xi_{t+W}) - q(\xi_t)\big| \;\le\; L\,\sqrt{\E\Big\|\sum_{s=1}^{W} u_{t+s-1}\Big\|^2}.
\]
Let $\mu = \E u$ denote the mean update, and let $\epsilon_s = u_s - \mu$ denote the deviation of round
$s$, so that $\E\epsilon_s = 0$. Expanding the square of the sum of the $W$ updates,
\[
  \E\Big\|\sum_{s=1}^{W} u_{t+s-1}\Big\|^2
  = W^2\|\mu\|^2
    + 2\,W\,\mu^\top \sum_{s=1}^{W}\E\,\epsilon_{t+s-1}
    + \sum_{s=1}^{W}\sum_{s'=1}^{W}\E\big[\epsilon_{t+s-1}^\top\epsilon_{t+s'-1}\big] .
\]
The middle group vanishes because $\E\epsilon_{t+s-1} = 0$ at every $s$. In the double sum,
a term with $s \ne s'$ has two deviations built from different updates, which are
independent, so
$\E[\epsilon_{t+s-1}^\top\epsilon_{t+s'-1}] = (\E\epsilon_{t+s-1})^\top(\E\epsilon_{t+s'-1}) = 0$.
The $W$ terms with $s = s'$ each equal $\E\|\epsilon\|^2$, so
\[
  \E\Big\|\sum_{s=1}^{W} u_{t+s-1}\Big\|^2 = W^2\|\mu\|^2 + W\,\E\|\epsilon\|^2 .
\]

Substituting $\|\mu\|^2 = \E\|u\|^2\,\dn/(1+\dn)$ and
$\E\|\epsilon\|^2 = \E\|u\|^2/(1+\dn)$, which follow from
$\E\|u\|^2 = \|\mu\|^2 + \E\|\epsilon\|^2$ and $\dn = \|\mu\|^2/\E\|\epsilon\|^2$,
\[
  W^2\|\mu\|^2 + W\,\E\|\epsilon\|^2
  = \frac{\E\|u\|^2\,W^2 \dn}{1+\dn} + \frac{\E\|u\|^2\,W}{1+\dn}
  = \frac{\E\|u\|^2\,W\,(W\dn + 1)}{\dn + 1},
\]
which gives the stated bound. At $\dn = 0$ the factor $W\dn + 1$ is $1$ and the bound is
$L\sqrt{\E\|u\|^2\,W}$, which grows as $\sqrt W$. Once $W\dn \gg 1$ the same factor is
close to $W\dn$ and the bound is close to $L\,W\sqrt{\E\|u\|^2\,\dn/(\dn+1)}$, which grows
as $W$.
\end{proof}

The bound grows as $\sqrt W$ even at $\dn = 0$, and this growth is inherent to a loop that
keeps changing. A settled loop still takes steps, which share no direction. The sum of $W$
such steps is therefore a random walk, which is a sum of independent steps with mean zero. For a random walk, the expansion in
the proof gives $\E\|\sum_{s=1}^{W} u_{t+s-1}\|^2 = W\,\E\|u\|^2$ with equality. The root
mean squared magnitude of the sum is therefore $\sqrt W$ times that of a single step. Apart from
Assumption~\ref{ass:lip} and the step from the mean of $Z$ to its root mean square, every step
of the proof is an equality. The bound is therefore a comparison between rates instead of a
value at a single horizon. At equal $\E\|u\|^2$, the bound of a settled loop is smaller than
that of a loop with signal-to-noise ratio $\dn > 0$ by the factor
$\sqrt{(W\dn + 1)/(\dn + 1)}$.

\subsection{The Bound on the Coherence}
\label{app:coh}

The claim is that $\|M_t\|^2 \le V_t$, so that $\coh_t \in [0,1]$.
Let $g_j = \forget^{\,j}/\sum_{i=0}^{t}\forget^{\,i}$, so that the $g_j$ are
non-negative and sum to $1$. Then $M_t = \sum_j g_j u_{t-j}$ and
$V_t = \sum_j g_j\|u_{t-j}\|^2$. The triangle
inequality, which bounds the magnitude of a sum by the sum of the magnitudes, gives $\|M_t\| \le \sum_j g_j\|u_{t-j}\|$. Let $c_j = \|u_{t-j}\|$. Expanding
the square and using $\sum_k g_k = 1$ in the first and the last sum,
\[
  \sum_{j,k} g_j g_k (c_j - c_k)^2
  = \sum_{j,k} g_j g_k c_j^2 - 2\sum_{j,k} g_j g_k c_j c_k + \sum_{j,k} g_j g_k c_k^2
  = 2\sum_j g_j c_j^2 - 2\Big(\sum_j g_j c_j\Big)^2 .
\]
The left side is a sum of non-negative terms, so
$\sum_j g_j c_j^2 - \big(\sum_j g_j c_j\big)^2$, which is half of it, is non-negative.
Squaring the triangle inequality and applying this bound gives
$\|M_t\|^2 \le \big(\sum_j g_j c_j\big)^2 \le \sum_j g_j c_j^2 = V_t$. Both quantities
are non-negative, so $\coh_t \in [0,1]$.
\hfill$\square$

\clearpage
\section{\loopstop{} in Detail}
\label{app:test}

\subsection{The Construction}
\label{app:construct}

\textbf{The distances that place the artifacts in a vector space.} By a classical
characterization, a distance is carried by an embedding of the artifacts into a vector space
if and only if its square is conditionally negative definite
\citep{schoenberg1938metric}. That property means that for every finite set of artifacts
and every set of weights summing to zero, the weighted sum of the pairwise squared
distances is at most zero. Any distance meeting that property would serve in
Theorem~\ref{pr:kernel}(ii) in place of the sketch, so the sketch below is a choice among
such distances and not a special case.

\textbf{The set of parts.} An artifact is turned into a set of parts, in which each part is
a name paired with a quantity. Three choices are left, namely what
a name is, what quantity it carries, and how a set of parts becomes a vector. The
text below treats these choices in turn and then show that the unit, the
origin, and the orientation of the vector space cannot change the coherence.

\textbf{The granularity and the order that it carries.} Let the \emph{granularity}
denote the unit into which text is cut, namely a token, a token pair, or a line. A round leaves three objects,
namely the artifact, the proposal, and the transcript. Let a \emph{view}
denote a way of turning such an object into a set of parts at a chosen granularity, and so into a vector
path. Demand R3 requires a granularity small enough that the number of changed names
tracks the amount of the artifact that the round changed. A token, a token pair, and a
line all satisfy this demand. In contrast, a single name for a
whole artifact does not satisfy R3, since every edit then has the same magnitude regardless of what it changed.
Names for positions are excluded by R2, since such names are positional. The order of the content is carried by the
granularity and not by the name. For example, a single token carries no order. A round that only reorders
content therefore gives a zero update in the first two terms of \eqref{eq:diff}, and the third term
records that reordering. However, a token pair or a line changes at every boundary that the reordering changes, and
the update then grows with the extent of the reordering. Several granularities
are therefore offered as candidate views. In a repository, a name is
the path of a file followed by a token of that file. Every occurrence of that token in
that file therefore gives the same name.

\textbf{Deciding the kind.} Algorithm~\ref{alg:parts} is the rule that turns any artifact
into its parts. The kind of each piece is decided by its type, with two exceptions that are fixed per family.
Specifically, the grids of ARC-AGI are cut by the rule below, and the plans of TravelPlanner are cut as text. The rule traverses structured data down to its leaves and carries the path to
each leaf as a prefix of the leaf's names. Here $\pi/\omega$ denotes the name $\omega$ under
the prefix $\pi$. The items of a sequence that is not a vector of scalars are named by
their content under the common prefix $\pi/[\,]$, so an insertion edits the inserted
item alone. A
sequence of scalars is a vector, whose coordinates are named by their index, since there
the index is the coordinate's name. Each grid of the ARC-AGI family is cut by its own rule
into a single part per cell named by the cell's position and
color. Names by position suit a grid, since the positions of a grid are fixed. The update of a grid is the
difference of the two sketches, with $\psi_t = 1$ and no term for text moved elsewhere. A TravelPlanner plan is a list of mappings from field names to values. The plan is
printed as lines that each give a field and its value, and these lines are cut as text.

\begin{algorithm}[H]
\caption{The parts of an artifact by type. $n$ is the granularity of text, $s_i$ is the
magnitude of coordinate $i$ at the start of the loop, or $1$ if that is zero, and $s_i = 1$
for a scalar inside structured data.}
\label{alg:parts}
\footnotesize
\SetKwFunction{Parts}{Parts}
\SetKwProg{Fn}{function}{}{}
\Fn{\Parts{$x$, $\pi$}}{
  \tcp{$\pi$ is the path to $x$, empty at the root}
  \uIf{$x$ is a string}{
    \Return $\{(\pi/\omega,\ 1)\}$ for every run $\omega$ of $n$ consecutive tokens of $x$,
           with multiplicity\;
  }
  \uElseIf{$x$ is a scalar or a sequence of scalars $x_1, \dots, x_d$}{
    \Return $\{(\pi/i,\ \mathrm{sign}(x_i)\log(1 + |x_i|/s_i))\}$ for every coordinate $i$\;
  }
  \uElseIf{$x$ is a mapping from keys $\omega$ to values $v$}{
    \Return the union over the pairs $(\omega, v)$ of \Parts{$v$, $\pi/\omega$}\;
  }
  \uElseIf{$x$ is a sequence of values $v$}{
    \Return the union over the values $v$ of \Parts{$v$, $\pi/[\,]$}\;
  }
  \Else{
    \Return $\{(\pi/\omega,\ 1)\}$ with $\omega$ being the printed form of $x$\;
  }
}
\end{algorithm}

\textbf{The quantity that a part carries.} A name occurring several times in an artifact
contributes the total of its quantities, so multiplicity is carried by the quantity and not by the name. A
numeric part takes $\mathrm{sign}(v)\log(1 + |v|/s)$, with $v$ being the value at that
coordinate. Here $s > 0$ is the magnitude of that coordinate at the start of the loop, or
$1$ if that magnitude is zero. The outer sign makes the map odd and strictly increasing. An odd map sends $-v$
to the negative of what it sends $v$ to. Hence $v$ and $-v$ give
quantities of the same magnitude and opposite sign instead of the same quantity. A coordinate that
starts at a small non-zero value has a small $s$, so a given absolute change there counts
as a large relative change, which is what R3 requires. In contrast, a coordinate that starts at
zero has no magnitude to measure against and takes $s = 1$. The quantity that a part carries is
therefore not continuous in the starting value at zero. A floor on $s$ would remove that discontinuity
at the cost of a further setting. The experiments do not need such a floor, since every gain of
the four controller families starts at a non-zero value.

\textbf{The sketch and what the sign is for.} Let the hash function $H$ of
Section~\ref{sec:extract} be modeled as a family whose values on distinct names are
independent and uniform. The coordinate and the sign of a name $\omega$ are taken from $H$,
\[
  h(\omega) \;=\; \big\lfloor H(\omega)/2 \big\rfloor \bmod m,
  \qquad
  \sigma(\omega) \;=\;
  \begin{cases}
    +1 & \text{if $H(\omega)$ is odd,}\\
    -1 & \text{if $H(\omega)$ is even.}
  \end{cases}
\]
The coordinate and the sign are separate functions of the hash, and a pair of names that share a coordinate may
still carry opposite signs. Taking the coordinate as $H(\omega) \bmod m$ instead would not
separate the two functions. Every dimension used here is even, and for an even $m$ the integers $H(\omega)$
and $H(\omega) \bmod m$ have the same parity. The sign would then be a function of the
coordinate, and every colliding pair would carry the same sign. Every mean and variance
over the sketch in Theorem~\ref{pr:sketch} is over the single draw of $H$, with $h$
and $\sigma$ held fixed for the whole loop. A name therefore maps to the same
coordinate at every round with the same sign, which is what makes two rounds comparable. The
\emph{sketch} $S(P)$ of a set $P$ of parts is then
\begin{equation}
\label{eq:sketch}  S(P) \;=\; \sum_{(\omega,v)\,\in\,P} \sigma(\omega)\,v\,e_{h(\omega)},
  \qquad e_r \text{ being the $r$-th coordinate vector},
\end{equation}
and the update of round $t$ is computed from the sketches of the parts of $\xi_t$ and
$\xi_{t+1}$ by \eqref{eq:diff}.

\textbf{The size of the artifact is divided out.} The update of a text or structured artifact is divided
by the square root of the mean number of parts of the two artifacts, counted with
multiplicity. Consider two non-empty artifacts whose names are distinct, carry the quantity $1$, and do not collide. For such artifacts, this square root is the root mean square of the magnitudes of the
two sketches. Repeated names or numeric quantities inside structured data can break this equality. Collisions and the floor at $1$ have the same effect. After the division, the magnitude of an update that changes a given number of parts
is relative to the size of the artifact. A numeric artifact is not divided,
since the magnitude of a coordinate there is the quantity itself. The divisor is a scalar
applied to the whole update. As a result, the first two terms of \eqref{eq:diff} stay the
difference of the two sketches up to that scalar, which is what Theorem~\ref{pr:diff}
states.

\textbf{The unit, the origin, and the orientation have no effect.} Two elementary facts
settle the remaining choices, and Theorem~\ref{pr:kernel} states them. Let $\alpha \ne 0$ be a scalar, let $Q$ be an orthogonal matrix, and let $\beta$ be a vector.
Replacing every artifact $x_s$ by $\alpha Q x_s + \beta$ turns every update $u_s$ into
$\alpha Q u_s$, since the shift $\beta$ vanishes from the difference. Every inner product
between updates is then multiplied by $\alpha^2$, and any ratio of two such inner products is unchanged.
The unit, the origin, and the orientation therefore need not be fixed. Similarly, the sketch is the exact
count vector over the names multiplied by a matrix with a single entry $\pm1$ per column,
in row $h(\omega)$ with sign $\sigma(\omega)$. If no two names collide, that matrix
preserves every inner product in the same way as an orthogonal $Q$. The arbitrary
choice of $h$ and $\sigma$ is therefore such a $Q$ up to the collision term above. Theorem~\ref{pr:kernel}
recovers every inner product between updates from four distances, so the parts are a way of
supplying a distance between artifacts and not the only way.

\textbf{The granularity and the view.} A token, a token pair, and a whole line all
satisfy R3 and record different edits. The artifact, the proposal, and the transcript
are three views of the same loop. Two checks that drop the
views that do not belong are given in Appendix~\ref{app:rule}.

\textbf{Example of a loop.} Three views of a single loop are traced in Table~\ref{tab:example}
through the construction of Section~\ref{sec:extract} and through the two properties that the checks of
Appendix~\ref{app:rule} test. An agent is asked to stop a parser from failing on empty input. The
repository holds two files. Over three rounds, the agent adds a guard to the first file and then
replaces the guard's condition and removes the whitespace around it. In the last round, the agent proposes a
change of a name, which the evaluator rejects. Round $1$ adds 7 parts to the artifact view and
removes no part, and all of the added parts are tokens under the path of the first file. The second file contributes $7$
parts to every sketch and appears in no update, which is the cancellation of unchanged
parts in \eqref{eq:diff}.

\begin{table}[H]
\centering
\footnotesize
\setlength{\tabcolsep}{4.5pt}
\caption{Three views of the same loop. \emph{parts} counts distinct names in the first and
last sketch, and added and removed count the names whose quantity increased or decreased each round.
The last two columns give the two properties of the view over these three rounds that the checks of Appendix~\ref{app:rule} test. These properties are whether
the view's part quantities only ever grow and whether the view changes on rejected rounds as
much as on accepted ones. The checks themselves act only after $\mem$ changes and after $n_0$ rejected rounds.}
\label{tab:example}
\begin{tabular}{llccccc}
\toprule
View & A part of it & Parts & Added & Removed & Only grows & Changes regardless \\
\midrule
Artifact & A token of a file & $18 \to 24$ & $7, 6, 0$ & $0, 1, 0$ & No & No \\
Transcript & A token of a turn & $8 \to 31$ & $11, 13, 8$ & $0, 0, 0$ & Yes & Yes \\
Proposal & A token of the proposal & $22 \to 24$ & $6, 0, 1$ & $1, 0, 1$ & No & Yes \\
\bottomrule
\end{tabular}
\end{table}

\textbf{Supporting results.} The construction above relies on the four results below. The first two results establish the invariance of the
coherence, its dependence on distances alone, and the guarantee of the sketch (Theorems~\ref{pr:kernel} and~\ref{pr:sketch}). Theorems~\ref{pr:diff} and~\ref{pr:path} then state the
equality of the update and the change and the relation between the path and the sketches.

\begin{theorem}[invariance and the kernel form]
\label{pr:kernel}
\begin{enumerate}[label=(\roman*),leftmargin=1.7em,topsep=1pt,itemsep=0pt]
\item For every $\alpha \ne 0$, orthogonal $Q$, and vector $\beta$, the artifacts
$\alpha Q x_s + \beta$ give the same $\coh_t$.
\item Let $d$ be a distance carried by a map of the artifacts into a vector space, so that
$d(\xi,\xi') = \|x - x'\|$ for the vectors $x$ and $x'$ that the map gives. Let the
updates be the differences of those vectors, namely $u_t = x_{t+1} - x_t$. Then
\[
  \langle u_s,\, u_t \rangle \;=\; \tfrac12\Big(
    d^2(\xi_{s+1}, \xi_t) + d^2(\xi_s, \xi_{t+1}) - d^2(\xi_{s+1}, \xi_{t+1})
    - d^2(\xi_s, \xi_t)\Big),
\]
so $\coh_t$ is determined by the distances between artifacts and by nothing else. Taking the vectors to be the path $x_t$, for which $u_t = x_{t+1} - x_t$ by definition, the
equation covers the whole update of \eqref{eq:diff} with the path distance $d(s,t) = \|x_t - x_s\|$.
\end{enumerate}
\end{theorem}
\begin{proof}
For the invariance, the update of round $s$ under the mapped artifacts is
\[
  (\alpha Q x_{s+1} + \beta) - (\alpha Q x_s + \beta)
  = \alpha Q (x_{s+1} - x_s) = \alpha Q u_s,
\]
since $\beta$ vanishes from the difference. Let $z_t = \sum_{j=0}^{t}\forget^{\,j}$, so that
$M_t = \frac{1}{z_t}\sum_j\forget^{\,j}u_{t-j}$ and
$V_t = \frac{1}{z_t}\sum_j\forget^{\,j}\|u_{t-j}\|^2$. Substituting the mapped updates and
using $\|Qv\| = \|v\|$ for orthogonal $Q$,
\[
  \frac{1}{z_t}\sum_{j} \forget^{j} \alpha Q u_{t-j}
  = \alpha\,Q\,M_t, \qquad \big\|\alpha\,Q\,M_t\big\|^2 = \alpha^2\|M_t\|^2,
  \qquad
  \frac{1}{z_t}\sum_{j} \forget^{j}\|\alpha Q u_{t-j}\|^2 = \alpha^2 V_t .
\]
Dividing $\alpha^2\|M_t\|^2$ by $\alpha^2 V_t$ removes the factor $\alpha^2$, so $\coh_t$ is unchanged.

For the kernel form, expand $d^2(x,y) = \|x-y\|^2 = \|x\|^2 - 2\langle x,y\rangle + \|y\|^2$
over the four pairs and add them with the signs of the claim,
\begin{align*}
  &d^2(x_{s+1},x_t) + d^2(x_s,x_{t+1}) - d^2(x_{s+1},x_{t+1}) - d^2(x_s,x_t) \\
  &\quad = \|x_{s+1}\|^2 - 2\langle x_{s+1},x_t\rangle + \|x_t\|^2 \\
  &\quad\phantom{=} + \|x_s\|^2 - 2\langle x_s,x_{t+1}\rangle + \|x_{t+1}\|^2 \\
  &\quad\phantom{=} - \|x_{s+1}\|^2 + 2\langle x_{s+1},x_{t+1}\rangle - \|x_{t+1}\|^2 \\
  &\quad\phantom{=} - \|x_s\|^2 + 2\langle x_s,x_t\rangle - \|x_t\|^2 .
\end{align*}
The squared magnitudes appear in pairs of opposite sign and vanish from this sum, and collecting the four inner products gives
\[
  = 2\big(\langle x_{s+1},x_{t+1}\rangle - \langle x_{s+1},x_t\rangle
  - \langle x_s,x_{t+1}\rangle + \langle x_s,x_t\rangle\big)
  = 2\,\langle x_{s+1}-x_s,\; x_{t+1}-x_t\rangle,
\]
which is the stated equality after dividing by two. Both $\|M_t\|^2$ and $V_t$ are sums of
such inner products with fixed weights, namely
$\|M_t\|^2 = \frac{1}{z_t^2}\sum_{j,k}\forget^{j+k}\langle u_{t-j},u_{t-k}\rangle$ and
$V_t = \frac{1}{z_t}\sum_j \forget^{j}\langle u_{t-j},u_{t-j}\rangle$. The distances therefore
determine both quantities and their ratio.
\end{proof}

\begin{theorem}[the sketch preserves the inner products]
\label{pr:sketch}
Let $a$ and $b$ be the exact count vectors of two artifacts over a common set of names,
and let $\hat a$ and $\hat b$ be their sketches. Let the coordinates $h(\omega)$ be
pairwise independent and uniform on the $m$ coordinates. Pairwise independence means that any two of them are independent, whereas all of them
together need not be. Further, let the signs
$\sigma(\omega)$ be independent and uniform on $\{+1,-1\}$ and independent of $h$. Then
\[
  \E\langle \hat a, \hat b\rangle = \langle a, b\rangle,
  \qquad
  \operatorname{Var}\langle \hat a, \hat b\rangle
  \;\le\; \frac{\|a\|^2\|b\|^2 + \langle a,b\rangle^2}{m}.
\]
\end{theorem}
\begin{proof}
Index the count vectors by the names, so that $a_\omega$ is the quantity of the name
$\omega$ in the first artifact. Let
$\hat a_r = \sum_\omega \sigma(\omega)\,a_\omega\,\mathbf 1[h(\omega)=r]$ and likewise for
$\hat b$. Summing over the coordinates and using
$\sum_r \mathbf 1[h(\omega)=r]\mathbf 1[h(\omega')=r] = \mathbf 1[h(\omega)=h(\omega')]$,
\begin{equation}
\label{eq:sk1}
  \langle \hat a, \hat b\rangle
  = \sum_{\omega,\omega'} \sigma(\omega)\sigma(\omega')\, a_\omega b_{\omega'}\,
    \mathbf 1[h(\omega)=h(\omega')] .
\end{equation}
The signs are independent of the coordinates, so an expectation over both factors into an
expectation over $\sigma$ times an expectation over $h$. Take the expectation over
$\sigma$ first. Here $\E[\sigma(\omega)\sigma(\omega')] = \mathbf 1[\omega=\omega']$,
since for $\omega \ne \omega'$ the two signs are independent and each sign has mean zero, while
for $\omega = \omega'$ the product is $\sigma(\omega)^2 = 1$. Every term with
$\omega \ne \omega'$ therefore vanishes, and the terms with $\omega = \omega'$ have
$\mathbf 1[h(\omega)=h(\omega)] = 1$. So
$\E\langle \hat a,\hat b\rangle = \sum_\omega a_\omega b_\omega = \langle a,b\rangle$,
for every $h$.

For the second moment, squaring \eqref{eq:sk1} and naming the four names of a
term $\omega_1, \omega_2, \omega_3, \omega_4$,
\begin{align*}
  \E\langle \hat a,\hat b\rangle^2
  = \sum_{\omega_1,\omega_2,\omega_3,\omega_4}
    &\E\big[\sigma(\omega_1)\sigma(\omega_2)\sigma(\omega_3)\sigma(\omega_4)\big]\,
    a_{\omega_1} b_{\omega_2} a_{\omega_3} b_{\omega_4} \\
    &\times \E\big[\mathbf 1[h(\omega_1)=h(\omega_2)]\,\mathbf 1[h(\omega_3)=h(\omega_4)]\big].
\end{align*}
A product of four independent uniform signs has expectation $1$ if every name in it
appears an even number of times and zero otherwise. A name appearing once contributes a
mean-zero factor independent of the rest. For $(\omega_1,\omega_2,\omega_3,\omega_4)$ the condition that every name appears an even number of times
leaves three disjoint families. If $\omega_1 = \omega_2$, this condition forces
$\omega_3 = \omega_4$, and that is the first family. Otherwise, $\omega_1 \ne \omega_2$, and both
$\omega_1$ and $\omega_2$ must appear again among $\omega_3$ and $\omega_4$. So
either $\omega_3 = \omega_1$ and $\omega_4 = \omega_2$, or $\omega_3 = \omega_2$ and
$\omega_4 = \omega_1$, and those are the second family and the third family. Only pairs of coordinates
enter the expectations below, so pairwise independence suffices.
\begin{itemize}[leftmargin=1.4em,topsep=1pt,itemsep=0pt]
\item $\omega_1=\omega_2$ and $\omega_3=\omega_4$. Both indicators equal $1$, and the sum
is $\big(\sum_\omega a_\omega b_\omega\big)^2 = \langle a,b\rangle^2$.
\item $\omega_1=\omega_3$ and $\omega_2=\omega_4$ with $\omega_1 \ne \omega_2$. Both
indicators are $\mathbf 1[h(\omega_1)=h(\omega_2)]$, whose square is itself and whose
expectation is $1/m$, and the sum is
$\frac1m\sum_{\omega \ne \omega'} a_\omega^2 b_{\omega'}^2 \le \frac1m \|a\|^2\|b\|^2$.
\item $\omega_1=\omega_4$ and $\omega_2=\omega_3$ with $\omega_1 \ne \omega_2$. The
indicators again coincide, and the sum is
$\frac1m\sum_{\omega \ne \omega'} a_\omega b_\omega a_{\omega'} b_{\omega'}
= \frac1m\big(\langle a,b\rangle^2 - \sum_\omega a_\omega^2 b_\omega^2\big)
\le \frac1m \langle a,b\rangle^2$.
\end{itemize}
Adding the three sums and subtracting the square of the mean,
\[
  \operatorname{Var}\langle \hat a,\hat b\rangle
  = \E\langle \hat a,\hat b\rangle^2 - \langle a,b\rangle^2
  \;\le\; \frac{\|a\|^2\|b\|^2 + \langle a,b\rangle^2}{m},
\]
which is the stated bound. Omitting the signs replaces
$\E[\sigma(\omega)\sigma(\omega')]$ by $1$ in \eqref{eq:sk1}. The mean then gains
the term $\sum_{\omega \ne \omega'} a_\omega b_{\omega'} \E\mathbf 1[h(\omega)=h(\omega')]
= \frac1m\sum_{\omega\ne\omega'} a_\omega b_{\omega'} \ge 0$ for non-negative counts,
which is the upward bias.
\end{proof}
The conditions of the theorem hold in the model of Appendix~\ref{app:construct}, in which $H$ takes
independent uniform values on distinct names. The coordinate $h$ uses the bits of
$H(\omega)$ above the lowest bit, and the sign $\sigma$ uses the lowest bit, so the coordinate and the sign are
independent. In addition, the range of $\lfloor H(\omega)/2 \rfloor$ is a power of two and thus a
multiple of $m = 256$, so $h$ is exactly uniform.

\begin{theorem}[the update is the change]
\label{pr:diff}
Let $S(P_t)$ and $S(P_{t+1})$ be the sketches of the parts at the two ends of round $t$.
Then the first two terms of \eqref{eq:diff}, before the division by $\psi_t$, equal $S(P_{t+1}) - S(P_t)$ exactly.
The number of non-zero terms in that difference is the number of names whose quantity changed. Accumulating the difference from the list of changed names therefore costs a single pass over that list and nothing over the unchanged parts.
Dividing the update by a scalar, such as the square root of the mean number of parts,
keeps both statements up to that scalar.
\end{theorem}
\begin{proof}
Let $P_t$ and $P_{t+1}$ be the sets of parts of the two artifacts. For a name
$\omega$, let $a_\omega$ and $b_\omega$ be its quantity in each artifact, zero where the name
is absent. By
\eqref{eq:sketch} the two sketches are $S(P_t) = \sum_\omega
\sigma(\omega)\,a_\omega\,e_{h(\omega)}$ and $S(P_{t+1}) = \sum_\omega
\sigma(\omega)\,b_\omega\,e_{h(\omega)}$, with $e_r$ being the $r$-th coordinate vector.
Subtracting the two,
\[
  S(P_{t+1}) - S(P_t)
  = \sum_\omega \sigma(\omega)\,b_\omega\,e_{h(\omega)}
    - \sum_\omega \sigma(\omega)\,a_\omega\,e_{h(\omega)}
  = \sum_\omega \sigma(\omega)\,(b_\omega - a_\omega)\,e_{h(\omega)},
\]
and every name with $b_\omega = a_\omega$ contributes the zero vector, so the sum ranges
over the names whose quantity changed. Splitting that sum by the sign of
$b_\omega - a_\omega$ gives the sketch of the parts added minus the sketch of the parts
removed, which are the first two terms of \eqref{eq:diff}. The number of non-zero
terms is the number of names whose quantity changed, which is the size of the change.
Dividing the whole update by a scalar multiplies every term by that scalar, so the equality
and the number of terms are preserved up to that scalar.
\end{proof}
Our implementation builds the list of changed names by extracting the parts of both artifacts and aligning the text, which costs at least a pass over both artifacts.

\begin{theorem}[the path and the sketches]
\label{pr:path}
For each round $r$, let $\psi_r \ge 1$ denote the scalar by which the update of round $r$ is
divided. This scalar is the square root of the mean number of parts of the two artifacts of round $r$, floored at $1$, for text and
structured data. For a numeric artifact the scalar is $1$. Let $\mathcal C_r$
denote the multiset of parts that round $r$ moved elsewhere, with $c_{r,\omega}$ denoting the multiplicity of
the name $\omega$ in $\mathcal C_r$, so that
$u_r = \psi_r^{-1}\big(S(\xi_{r+1}) - S(\xi_r) + S_r(\mathcal C_r)\big)$, and let $s < t$.
\begin{enumerate}[label=(\roman*),leftmargin=1.7em,topsep=1pt,itemsep=0pt]
\item $\displaystyle x_t - x_s = \sum_{r=s}^{t-1} \psi_r^{-1}\big(S(\xi_{r+1}) - S(\xi_r)\big)
      + \sum_{r=s}^{t-1} \psi_r^{-1} S_r(\mathcal C_r)$.
\item If $\mathcal C_r = \emptyset$ and $\psi_r = \psi$ for every $r$ with $s \le r < t$, then
$x_t - x_s = \psi^{-1}\big(S(\xi_t) - S(\xi_s)\big)$.
\item Let the signs $\sigma$ of distinct names be independent, uniform on $\{+1, -1\}$, and
independent of the coordinates $h$. Further, let every name with a round index appended differ from
every name without a round index and from every name with another round index appended. Finally, let the
artifacts not depend on the hash function. Then, with the mean taken over the hash function,
\[
  \E\|x_t - x_s\|^2 \;=\; \E\Big\|\sum_{r=s}^{t-1} \psi_r^{-1}\big(S(\xi_{r+1}) - S(\xi_r)\big)\Big\|^2
  + \sum_{r=s}^{t-1} \psi_r^{-2} \sum_\omega c_{r,\omega}^2 .
\]
\end{enumerate}
\end{theorem}
\begin{proof}
For (i), the path is $x_t = \sum_{r<t} u_r$, so $x_t - x_s = \sum_{r=s}^{t-1} u_r$. By
\eqref{eq:diff} and Theorem~\ref{pr:diff}, the first two terms of the update of round $r$
before division are $S(\xi_{r+1}) - S(\xi_r)$, and the third term is $S_r(\mathcal C_r)$. Hence
$u_r = \psi_r^{-1}\big(S(\xi_{r+1}) - S(\xi_r) + S_r(\mathcal C_r)\big)$. Substituting this expression
into the sum and splitting it into its two parts gives (i).

For (ii), every $S_r(\mathcal C_r)$ is the sketch of the empty set, which is the zero vector, and
every $\psi_r^{-1}$ equals $\psi^{-1}$. The second sum in (i) vanishes and the first sum
telescopes,
\[
  x_t - x_s \;=\; \psi^{-1}\sum_{r=s}^{t-1}\big(S(\xi_{r+1}) - S(\xi_r)\big)
  \;=\; \psi^{-1}\big(S(\xi_t) - S(\xi_s)\big) .
\]

For (iii), let $\alpha$ and $\beta$ denote the first and the second sum in (i), and let
$\omega_r$ denote the name $\omega$ with the round index $r$ appended. Collecting the terms of
each name gives $\alpha = \sum_\omega \alpha_\omega\,\sigma(\omega)\,e_{h(\omega)}$ over the names
without a round index, where
$\alpha_\omega = \sum_{r=s}^{t-1}\psi_r^{-1}(b_{r+1,\omega} - b_{r,\omega})$ and
$b_{r,\omega}$ is the quantity of $\omega$ in $\xi_r$. By
\eqref{eq:sketch}, also
$\beta = \sum_{r=s}^{t-1}\sum_\omega \psi_r^{-1} c_{r,\omega}\,\sigma(\omega_r)\,e_{h(\omega_r)}$. The scalars $\alpha_\omega$, $\psi_r$, and $c_{r,\omega}$ are computed from
the artifacts alone, which do not depend on the hash function, so they are fixed under the
mean. Expanding the square,
\[
  \|x_t - x_s\|^2 \;=\; \|\alpha\|^2 + 2\,\langle \alpha, \beta\rangle + \|\beta\|^2 .
\]
The inner product $\langle \alpha, \beta\rangle$ is a sum of terms
$\alpha_\omega\,\psi_r^{-1} c_{r,\omega'}\,\sigma(\omega)\,\sigma(\omega'_r)\,
\mathbf 1[h(\omega) = h(\omega'_r)]$. In each term the name $\omega'_r$ differs from $\omega$,
so its sign is independent of $\sigma(\omega)$ and of the coordinates and has mean zero. The
mean of each term is therefore
$\alpha_\omega\,\psi_r^{-1} c_{r,\omega'}\,\E[\sigma(\omega'_r)]\,
\E\big[\sigma(\omega)\,\mathbf 1[h(\omega) = h(\omega'_r)]\big] = 0$. So
$\E\langle \alpha, \beta\rangle = 0$. The squared magnitude of $\beta$ is
\[
  \|\beta\|^2 \;=\; \sum_{r,\omega}\sum_{r',\omega'} \psi_r^{-1}\psi_{r'}^{-1}
  c_{r,\omega}\,c_{r',\omega'}\,\sigma(\omega_r)\,\sigma(\omega'_{r'})\,
  \mathbf 1[h(\omega_r) = h(\omega'_{r'})] .
\]
The names $\omega_r$ and $\omega'_{r'}$ coincide only if $r = r'$ and $\omega = \omega'$, by the
assumption on the appended indices. For two distinct names the product of the signs has mean
zero, as in the proof of Theorem~\ref{pr:sketch}. The product for the same name equals
$\sigma(\omega_r)^2 = 1$ with an indicator equal to $1$. Hence
$\E\|\beta\|^2 = \sum_{r=s}^{t-1}\psi_r^{-2}\sum_\omega c_{r,\omega}^2$. Taking the mean of the
expansion above and substituting the two means gives (iii).
\end{proof}
Our implementation builds such a name by appending the decimal round index to a fixed prefix and the token, with no separator. Two of these names can therefore coincide as strings in a few cases, e.g., round $1$ with token \texttt{23} and round $12$ with token \texttt{3}. The assumption of distinct names then fails for that pair, which shares a coordinate and a sign on every draw of the hash function.

By (ii), the path distance and the sketch difference agree up to the divisor over any interval
of rounds that moved no text elsewhere and kept the divisor the same. Part (iii) shows that
text moved elsewhere only adds to the mean squared path distance over the hash function. Therefore, with a
constant divisor, $\E\|S(\xi_t) - S(\xi_s)\|^2/\psi^2 \le \E\|x_t - x_s\|^2$, with equality if
no text was moved elsewhere. On a single draw of the hash function, however, the term for text moved elsewhere can
point against the sketch difference. The corresponding inequality between the magnitudes
themselves therefore does not hold in general.

\subsection{The Rule}
\label{app:rule}

\textbf{The bound on $y_k$.} The coherence is in $[0,1]$ by Appendix~\ref{app:coh},
and $\rest_{k-1} \ge (1-\forget)/(1+\forget)$ at every change because $\rest_k$ decreases to
that limit. Therefore, $y_k = \coh_k/\rest_{k-1}$ is in $[0, B]$ with
$B = (1+\forget)/(1-\forget)$. The contribution at the fixed reference value $\kappa$, which is
$\kappa - y_k$, is therefore in the interval $[\kappa - B, \kappa]$ of length $B$.
Likewise, the adaptive contribution $\kappa_k - y_k$ is in $[1 - B, \kappa]$, since
$1 \le \kappa_k \le \kappa$. The first change has $y_1 = 1$ regardless of its direction, since a
single update has coherence $1$ and $\rest_0 = 1$. Hence $\bar y_1 = 1$, and the first change
carries no evidence about the direction.

\textbf{The score of a round that changed nothing.} After the warm-up such a round is a
change of magnitude zero. The round enters the smoothed statistic at the value $1$ of a path with no common direction, so that
$\bar y - 1$ is multiplied by $\forget$ on every such round. Such a round scores
$\kappa - \min\{\bar y, \kappa\}$. Since $\bar y_1 = 1$ and every later value keeps
$\bar y \ge \forget\,\bar y > 0$, the score is in $[0, \kappa)$. The score is zero while the
recent changes still show a direction at or above $\kappa$, and it is $\kappa - 1$ if
$\bar y = 1$. If the recent changes offset each other more than
chance alone would, so that $\bar y < 1$, the score exceeds $\kappa - 1$. Let $\bar y_0$ denote the smoothed statistic at the last
change and count the unchanged rounds after it as $j = 1, 2, \dots$, so that
$\bar y_j = 1 + \forget^{\,j}(\bar y_0 - 1)$. If $\bar y_0 \ge 1$ then $\bar y_j \ge 1$ and
the score of round $j$ is
$\kappa - \min\{\bar y_j, \kappa\} \ge \kappa - \bar y_j = \kappa - 1 - \forget^{\,j}(\bar y_0 - 1)$,
and if $\bar y_0 < 1$ then $\bar y_j < 1$ and the score is $\kappa - \bar y_j > \kappa - 1$.
In both cases the score of the $j$-th unchanged round is at least
$\kappa - 1 - \forget^{\,j}(\bar y_0 - 1)^+$. Summing over $j = 1, \dots, n$ and using
$\sum_{j=1}^{n}\forget^{\,j} \le \forget/(1-\forget)$,
\[
  \sum_{j=1}^{n}\big(\kappa - \min\{\bar y_j, \kappa\}\big)
  \;\ge\; n\,(\kappa - 1) - (\bar y_0 - 1)^+\,\frac{\forget}{1-\forget} .
\]
The sum $\Lambda_t$ of \eqref{eq:cusum} is at least the sum without the floor of its contributions
from any round on, since the floor at zero can only raise it. A loop that has stopped
changing after its warm-up therefore reaches $\Lambda^*$ within
$\lceil (\Lambda^* + (\bar y_0 - 1)^+\forget/(1-\forget))/(\kappa - 1) \rceil$
unchanged rounds. At the setting used, where $\kappa = 3$, $\Lambda^* = 5$,
$\forget = 2/3$, and $B = 5$, this bound is $\lceil 5/2 \rceil = 3$ rounds from $\bar y_0 \le 1$.
From any $\bar y_0 \le B$ the bound is at most $\lceil (5 + 8)/2 \rceil = 7$ rounds, since
$(B - 1)\forget/(1-\forget) = 8$. The decay from $\bar y_0 = B$ to below $\kappa$ takes
$\lceil \log((B-1)/(\kappa-1))/\log(1/\forget) \rceil = 2$ rounds there, since
$1 + 4\,(2/3)^2 = 25/9 < 3$.

\textbf{The mean of $y_k$ under a common direction and the threshold $\dn^*_k(\kappa')$.}
Dividing the first term of Theorem~\ref{thm:rest} by $\rest_{k-1}$ gives the mean of $y_k$ under
the mean-ratio approximation, $\E[y_k] \approx (\dn+\rest_{k-1})/(\rest_{k-1}(\dn+1))$. Every statement about $\E[y_k]$ in this text concerns this approximate mean.
Differentiating in $\dn$ and omitting the index on $\rest$ for the moment,
\[
  \frac{d}{d\dn}\,\frac{\dn+\rest}{\rest\,(\dn+1)}
  = \frac{1}{\rest}\cdot\frac{(\dn+1) - (\dn+\rest)}{(\dn+1)^2}
  = \frac{1-\rest}{\rest\,(\dn+1)^2} > 0 ,
\]
since $\rest < 1$ after the first update. Therefore, $\E[y_k]$ increases strictly in $\dn$, from the
value $1$ at $\dn = 0$ to the limit $1/\rest$ as $\dn$ grows. Let $\kappa'$ be a reference value
held fixed, with $1 \le \kappa' \le \kappa$. Multiplying the inequality $\E[y_k] > \kappa'$
by the positive factor $\rest(\dn+1)$ and collecting the terms in $\dn$,
\[
  \dn + \rest \;>\; \kappa'\,\rest\,\dn + \kappa'\,\rest
  \qquad\Longleftrightarrow\qquad
  \dn\,\big(1 - \kappa'\,\rest\big) \;>\; \rest\,(\kappa' - 1) .
\]
The right side is non-negative. If $\kappa'\,\rest \ge 1$ the left side is at most zero
and the inequality holds at no $\dn \ge 0$. Otherwise, $\kappa'\,\rest < 1$, and dividing by
$1 - \kappa'\rest > 0$ makes the inequality $\dn > \dn^*_k(\kappa')$ with
\begin{equation}
\label{eq:rstar}
  \dn^*_k(\kappa') \;=\; \frac{\rest_{k-1}\,(\kappa' - 1)}{1 - \kappa'\,\rest_{k-1}} .
\end{equation}
At $\kappa' = 1$ the right side is zero and $\dn^*_k(1) = 0$, so under the approximation every common direction
gives the score a negative mean.

The threshold is stated for a reference value held fixed. This choice is necessary because the adaptive
reference value $\kappa_k$ of Section~\ref{sec:stop} is computed from the demonstrated peak, which
includes the smoothed value of the current change. Hence $\kappa_k$ and $y_k$ are not
independent, and the mean of $\kappa_k - y_k$ is not a fixed value minus the mean above. The
adaptive reference value is between the fixed values $1$ and $\kappa$, which is what
Theorem~\ref{thm:test} uses. Along a window of consecutive changes $k_1, k_1 + 1, \dots$
the noise level $\rest_{k-1}$ decreases in $k$ by Theorem~\ref{thm:rest}. The mean
$(\dn/\rest + 1)/(\dn + 1)$ decreases in $\rest$ at a fixed $\dn$, so the mean of $y_k$
increases along the window and is smallest at its first change $k_1$. Likewise
$\dn^*_k(\kappa')$ increases in $\rest_{k-1}$ at a fixed $\kappa'$, since its
derivative in $\rest$ is $(\kappa'-1)/(1-\kappa'\rest)^2 \ge 0$. The threshold is therefore
largest at $k_1$ and decreases along the window. However, the margin $\delta$ of Theorem~\ref{thm:test}(i) bounds the mean of $y_k$ given the past of
its round, which depends on the recent updates. The unconditional mean above and its
threshold $\dn^*_k(\kappa)$ therefore indicate where a margin is available without fixing its value.

\textbf{The algorithm over a family of views.} Algorithm~\ref{alg:family} is
Algorithm~\ref{alg:stop} run over $K$ candidate views at once, where a view is defined in
Appendix~\ref{app:construct}. Two checks decide which views enter the round's
minimum. Each view carries its own number of changes and coherence, together with its own smoothed statistic and
demonstrated peak, and all of these quantities are computed as in Algorithm~\ref{alg:stop}. Both checks are run at every
round $t$ on the rounds up to $t$. As a result, the set of admitted views is a function of the
observations up to $t$, as Assumption~\ref{ass:obs} requires. The first check drops
a view while it has made at least $\mem$ changes without ever lowering the quantity of a
part. A dropped view is admitted again the first time that it removes a part. The second check acts
once the loop has rejected at least $n_0$ proposals and accepted a proposal on which
the view changed. From then on, the view is dropped once a share $\varphi$ is below $1/2$. The share $\varphi$ is defined below as the share of the view's update magnitudes that the accept decision
accounts for. If every
view is dropped, all views are kept.

The contribution of a round depends on whether an admitted view changed. A round on which some admitted view changed contributes
the smallest $\kappa_k - y_k$ over those views past their warm-up. On a round on which no
admitted view changed, the contribution is $\kappa - \min\{\max_j \bar y^{(j)}, \kappa\}$ once
every admitted view is past its warm-up. Each view's smoothed statistic then decays toward
$1$ as in Algorithm~\ref{alg:stop}. Before that, the pre-warm-up pace of
Algorithm~\ref{alg:stop} applies, with the gap counted between rounds on which some
admitted view changed. Let $c$ denote the number of rounds since the last change before the warm-up on which no admitted view changed. As in our implementation, the evidence is then $c$ multiplied by the pace. This product replaces any score that a view past its warm-up added since that change. Views beyond the artifact, such as the transcript, extend the observations of Assumption~\ref{ass:obs}. The algorithm has no separate procedure on the accept decisions.

\textbf{The statistic that the second view check thresholds.} For the updates $u$ of a view, let
\[
  \varphi \;=\; 1 - \frac{\text{mean of } \|u\|^2 \text{ over the rejected rounds}}
                       {\text{mean of } \|u\|^2 \text{ over the accepted rounds}} .
\]
The statistic is at most $1$ and is negative if the rejected rounds change the view more than the accepted rounds change it. The view is dropped if $\varphi < \tfrac12$, which is the average of the values of the two cases below. Once an accepted round has changed the view, the
denominator is positive. Until then the
check does not apply and leaves the view admitted, e.g., on a loop that rejects its first
$n_0$ proposals. The statistic is $1$ if the rejected rounds leave the view unchanged, as happens for the artifact
that the loop returns. In contrast, $\varphi$ is zero if the view changes by as much on a rejected
round as on an accepted round, as happens for the proposal.

\begin{algorithm}[H]
\caption{\loopstop{} over a family of views. The algorithm holds a vector and 6 scalars per view.}
\label{alg:family}
\footnotesize
\Given{a memory $\mem$, a tolerated delay $D$, a minimum number $n_0$ of rejected rounds,
       and candidate views $1, \dots, K$ over everything the loop leaves, namely the
       artifact and the transcript together with tool output and scratch files}
$\forget$, $\kappa$, $\rho$, and $\Lambda^*$ from $\mem$ and $D$ as in
       Algorithm~\ref{alg:stop}\;
$\Lambda \gets 0$, $G \gets 0$, $r \gets 0$, $c \gets 0$, and $M^{(j)} \gets 0$, $V^{(j)} \gets 0$,
       $z^{(j)} \gets 0$, $k^{(j)} \gets 0$, $y^{*(j)} \gets 1$, $\bar y^{(j)} \gets 1$
       for each view $j$\;
\For{each round $t = 1, 2, \dots$}{
  take the artifact of every view that the round leaves, and $u^{(j)} \gets$ the update of
         \eqref{eq:diff} on view $j$\;
  \For{each view $j$ with $u^{(j)} \ne 0$}{
    $k^{(j)} \gets k^{(j)}+1$, \quad $M^{(j)} \gets \forget M^{(j)} + u^{(j)}$, \quad
           $V^{(j)} \gets \forget V^{(j)} + \|u^{(j)}\|^2$, \quad $z^{(j)} \gets \forget z^{(j)} + 1$\;
    $y^{(j)} \gets \|M^{(j)}\|^2 / (z^{(j)} V^{(j)} \rest_{k^{(j)}-1})$, \quad
           $\bar y^{(j)} \gets y^{(j)}$ if $k^{(j)} = 1$, else
           $\bar y^{(j)} \gets \forget \bar y^{(j)} + (1-\forget) y^{(j)}$, \quad
           $y^{*(j)} \gets \max(y^{*(j)}, \bar y^{(j)})$ once $k^{(j)} \ge \mem$\;
  }
  $J \gets$ the views that neither check drops on the rounds up to $t$, where a view is
         dropped while $k^{(j)} \ge \mem$ and it has not lowered the quantity of any part, and
         once the loop has rejected $n_0$ rounds and accepted a round on which the view changed
         and its share $\varphi^{(j)} < \tfrac12$, and
         if every view is dropped, $J \gets$ all views\;
  \eIf{some view $j \in J$ has $u^{(j)} \ne 0$}{
    \lIf{some such view has $k^{(j)} > \mem$}{$\Lambda \gets \max\big(0,\ \Lambda + \min_{j \in J,\, u^{(j)} \ne 0,\, k^{(j)} > \mem}\big(\min\{\kappa, 1 + \rho\,(y^{*(j)} - 1)\} - y^{(j)}\big)\big)$, the reference value $\kappa_k$ of Section~\ref{sec:stop}}
    \lElse{$G \gets \max(G, t - r)$, \quad $r \gets t$, \quad $c \gets 0$, \quad $\Lambda \gets 0$}
  }{
    \lIf{every $j \in J$ has $k^{(j)} \ge \mem$}{$\bar y^{(j)} \gets \forget\,\bar y^{(j)} + (1-\forget)$ for $j \in J$, \quad
           $\Lambda \gets \max\big(0,\ \Lambda + \kappa - \min\{\max_{j \in J} \bar y^{(j)}, \kappa\}\big)$}
    \lElse{$c \gets c + 1$, \quad $\Lambda \gets c/(2\max\{G, D\})$}
  }
  \If{$\Lambda \ge \Lambda^*$}{\Return stop, and output the artifact $\xi_{t+1}$ that round $t$ leaves\;}
}
\end{algorithm}

\textbf{The cost of the two checks when they are wrong.} The first check can be wrong, and
its cost is at most the delay that the retained views add, since the algorithm keeps
every view if all views are dropped. An artifact that has made only additions up to a round cannot be
distinguished from a view that removes nothing. Such an artifact is dropped until its first removal, and
the mistake delays admission without excluding the view. A loop's transcript is appended to and not
revised, so the first check drops it at its $\mem$-th change. The transcript is not admitted again by the check unless every view is dropped, in which case all views are kept. Finally, the
list of removed parts from \eqref{eq:diff} determines whether some part's quantity decreased, so the first check costs nothing beyond the update.

\subsection{How the Constants Follow from the Two Settings}
\label{app:constants}

\textbf{Algorithm~\ref{alg:stop} has two settings, and five constants follow from them.}
The memory $\mem$ is an integer number of changes and the tolerated delay $D$ is an integer number of rounds, with $D$ large enough that the threshold $\Lambda^*$ below is positive.
The variance of the decay-weighted average fixes the decay factor, and solving
\eqref{eq:rstar} at $\dn^* = 1$ gives the reference value. In addition, the threshold follows from the delay bound of
Theorem~\ref{thm:test}(ii) at $D$ for a peak of $1 + (\kappa-1)/\rho$ or above. All three constants are therefore functions of the two settings. The slope is fixed by the
convention $\rho = \mem/2$, which is not derived and which places the cap at a
demonstrated peak of $2 - 1/\mem$. Finally, the warm-up is the round of the $\mem$-th change.
In summary, the constants and the warm-up are
\begin{equation}
\label{eq:derived}
  \kappa = \frac{\mem+1}{2}, \qquad
  \rho = \frac{\mem}{2}, \qquad
  \Lambda^* = \frac{(\mem-1)\,D - (\mem+1)}{2}, \qquad
  t_0 = \text{the round of the $\mem$-th change},
\end{equation}
which at $\mem = 5$ and $D = 4$ are $\kappa = 3$, $\rho = 5/2$, and $\Lambda^* = 5$, with
$\forget = (\mem-1)/(\mem+1) = 2/3$ and a limiting noise level $\rest = 1/\mem$. For a demonstrated peak $p$ with $1 < p < 1 + (\kappa-1)/\rho$, the bound of Theorem~\ref{thm:test}(ii) on the expected delay is $D(\kappa-1)/(\kappa(p)-1)$
rounds instead, which grows without bound as $p$ decreases to $1$. Nothing in
\eqref{eq:derived} depends on the task, the kind of artifact, or the quality, so a
single setting serves every family. The values used and the cost of changing them are
given in Appendix~\ref{app:settings}.

\textbf{The memory is the number of equally weighted updates with the variance of the
decay-weighted average.} The equality holds in the limit of many changes, in which the weights $\forget^j$ in $M_k$ and $V_k$ sum to $1/(1-\forget)$.
The weighted average has the variance of an unweighted average whose number of
updates is the squared sum of the weights divided by the sum of their squares. To see
this equality, let the updates be independent with a common variance $v$ per coordinate and let
$g_j = \forget^j/\sum_i \forget^i$ be the normalized weights, which sum to $1$. The
weighted average $\sum_j g_j u_j$ then has variance $\sum_j g_j^2\, v$ per coordinate.
An unweighted average of $n$ updates has variance $v/n$, so the two variances agree at
$n = 1/\sum_j g_j^2 = (\sum_j \forget^j)^2/\sum_j \forget^{2j}$. Summing the two
geometric series,
\[
  \frac{\big(\sum_{j\ge0}\forget^j\big)^2}{\sum_{j\ge0}\forget^{2j}}
  \;=\; \frac{(1-\forget)^{-2}}{(1-\forget^2)^{-1}}
  \;=\; \frac{(1-\forget)(1+\forget)}{(1-\forget)^2}
  \;=\; \frac{1+\forget}{1-\forget} \;=\; \mem ,
\]
and solving for the decay factor gives $\forget = (\mem-1)/(\mem+1)$. At the $k$-th change the same ratio over the $k$ weights is
$1/\rest_{k-1} = \mem\,(1-\forget^k)/(1+\forget^k)$, which is below $\mem$ and increases to $\mem$ as $k$ grows. The limit
$\rest = (1-\forget)/(1+\forget)$ of the noise level is then $1/\mem$, and the range $B = 1/\rest$ of $y_k$ is
$\mem$ itself. A short memory lets the statistic follow a change in the common direction within a few
changes and makes $y_k$ noisy, since the statistic then averages few updates. However, a long memory has the opposite effect
and delays the stop by about the memory, since the updates taken before settling stay in
the average. Directional evidence needs at least two changes in the window, so the memory
should cover a few changes and no more. At $\mem = 5$ the range of $y_k$ is $[0,5]$
instead of the range $[0,2]$ that a memory of two would give. The reference value
$\kappa = (\mem+1)/2$ of a mean update as large as the noise is then two units above the
value $1$ of a path with no common direction. With a memory of two, this distance would be half a unit. The larger distance leaves a margin between the two values for the
noise of the statistic.

\textbf{The reference value approximates the mean of $y_k$ at the smallest signal-to-noise ratio to be detected.}
Let $\dn^*$ denote that ratio. Multiplying \eqref{eq:rstar} at
$\kappa_k = \kappa$ by $1 - \kappa\rest$ and collecting the terms in $\kappa$,
\[
  \dn^* - \kappa\,\rest\,\dn^* \;=\; \kappa\,\rest - \rest
  \qquad\Longleftrightarrow\qquad
  \dn^* + \rest \;=\; \kappa\,\rest\,(\dn^* + 1) ,
\]
and dividing by $\rest(\dn^* + 1) > 0$ gives
\begin{equation}
  \kappa \;=\; \frac{\dn^* + \rest}{\rest\,(\dn^* + 1)} .
\end{equation}
Under the mean-ratio approximation of Theorem~\ref{thm:rest}, that value is the mean of $y_k$ in the limit of many changes at the
signal-to-noise ratio $\dn^*$. A loop tested at $\kappa$ therefore accumulates evidence on average
while its signal-to-noise ratio is below $\dn^*$, to the extent that the approximation holds.

The approximation can fail for a skewed distribution of updates. For example, let independent scalar updates equal $1$ with probability $0.99$ and $-99$ otherwise, so that $\dn = 0$. At $\forget = 2/3$, the mean of $y_k$ is then above $3.5$ at every change from the 30th change on. Independent changes with a common distribution and no common direction therefore do not suffice for Assumption~\ref{ass:settled}. The assumption holds exactly if all the changes of the loop are such changes with mean zero and a fixed magnitude. In that case $V_k$ is constant, and the covariance term of Theorem~\ref{thm:rest} vanishes. A pair of changes that offset each other does not suffice either, since the earlier changes stay in the decay-weighted sums. For example, five scalar updates of $1$ followed by the updates $0.01$ and $-0.01$ give $y_7 \approx 1.81$ at $\forget = 2/3$.

The value $\kappa$ increases in $\dn^*$ from $1$ at
$\dn^* = 0$ towards $B$ as $\dn^*$ grows, so every choice of $\dn^*$ gives a
$\kappa$ with $\kappa\rest < 1$. Under the approximation, the choice $\dn^* = 1$ makes \loopstop{} accumulate
evidence on average once the mean update of a change is smaller than its noise. Substituting $\dn^* = 1$ and
$\rest = 1/\mem$,
\[
  \kappa \;=\; \frac{1 + 1/\mem}{(1/\mem)\cdot 2} \;=\; \frac{(\mem+1)/\mem}{2/\mem}
  \;=\; \frac{\mem+1}{2} ,
\]
which is the first part of \eqref{eq:derived} and equals $3$ at $\mem = 5$. The
constraint $\kappa\rest < 1$ then holds for every memory $\mem > 1$, since
$\kappa\rest = (\mem+1)/(2\mem)$, and it holds for the adaptive reference value as well because
$\kappa_k \le \kappa$.

\textbf{The slope is a convention for how much of a demonstrated peak counts as a
direction.} The reference value $\kappa_k$ of Section~\ref{sec:stop} increases from $1$ at
a demonstrated peak of $1$ to $\kappa$ at a peak of $1 + (\kappa-1)/\rho$, and it is
$\kappa$ at every larger peak. Solving for the peak at which the cap takes over,
\[
  1 + \rho\,(y^* - 1) \;=\; \kappa
  \qquad\Longleftrightarrow\qquad
  y^* \;=\; 1 + \frac{\kappa - 1}{\rho} ,
\]
which at $\kappa = 3$ and $\rho = 5/2$ is $9/5$. A path with no common direction has $y^* = 1$, and a path whose mean update is as large as its noise has
$y^* = \kappa = 3$. The peak $9/5$ is at two fifths of the distance between these two values. A loop is therefore tested for a mean update below its noise ($\dn < 1$)
once it has shown two fifths of that much direction. Below that peak, the loop is tested for a smaller mean update.
Neither
\eqref{eq:rstar} nor \eqref{eq:derived} determines $\rho$, and the convention
$\rho = \mem/2$ is what places the cap at the peak $2 - 1/\mem$. A larger $\rho$ reaches
the cap earlier, and in the limit of a large $\rho$ the reference value is $\kappa$ on every loop whose demonstrated peak exceeds $1$. In contrast, a slope of $\rho = 0$ holds every loop at $\kappa_k = 1$.

\textbf{The threshold is set from the delay tolerated after settling.}
Theorem~\ref{thm:test}(ii) bounds the expected number of rounds from the round $t_1$ to the stop by
$(\Lambda^* + \kappa)/(\kappa(p) - 1)$ at a demonstrated peak of $p$ or above. Its conditions are that the
smoothed statistic is at most $1$ at $t_1$ and that every later change has $y_k \le 1$. The second condition concerns $y_k$ itself, since a smoothed statistic at or below $1$ can coexist with a change that has $y_k > 1$. Under these pointwise conditions every round after $t_1$ adds at least $\kappa(p) - 1$ to the sum. The stop
therefore comes within $\lceil(\Lambda^* - \Lambda_{t_1})/(\kappa(p) - 1)\rceil$ rounds on every path,
which is at most $3$ rounds at the cap at the setting used. However, a running loop at the cap does not satisfy these conditions at this setting, as shown below. Unlike the pathwise bound, the bound on the expected delay
extends to conditions on conditional means. For a loop at the cap whose every later change has
$\E[y_{k_t} \mid \mathcal F_t] \le 1$ given the past of its round, the bound is at most
$(\Lambda^* + \kappa + \forget(B-1)/(1-\forget))/(\kappa - 1 - \forget) = 12$ rounds
at the setting used. The reason is that $\bar y \le B$ and that $\varepsilon$ is then at most $1$,
where $\varepsilon$ bounds the conditional
mean of $(y_k - 1)^+$ in the proof of Theorem~\ref{thm:test}(ii). Here the bound $\varepsilon \le 1$ holds because for $y \ge 0$ the positive
part obeys $(y-1)^+ = (y-1) + (1-y)^+ \le (y-1) + 1 = y$, so that
$\E[(y_k-1)^+ \mid \mathcal F_t] \le \E[y_k \mid \mathcal F_t] \le 1$. Assumption~\ref{ass:settled} alone does not give this bound, since this assumption
bounds the mean of $y_k$ without conditioning on the past. The
loops that run longer can then have larger statistics than the loops that are stopped early.

\textbf{The delay of a running loop at the cap.} At the setting used, where $\kappa = 3$,
$\forget = 2/3$, and $\Lambda^* = 5$, a running loop whose reference value has reached its cap never
has $\bar y \le 1$. Let $b_0 \ge 9/5$ be the last smoothed value at or above the cap level before the
first round $n$ with $b_n \le 1$, so that $1 < b_i < 9/5$ for $0 < i < n$. With $d_i = b_{i-1} - b_i$, a
change has $y_i = 3b_i - 2b_{i-1}$ and scores $X_i = 3 - b_i + 2d_i$, and an unchanged round scores
$X_i = 4 - 2b_i + 2d_i$, since $2d_i = b_i - 1$ there. Round $n$ is a change, since an unchanged round
keeps $\bar y$ above $1$. Hence $X_n - 2d_n \ge 2$. Since $y_n \ge 0$, also $b_{n-1} \le 3/2$, so that $n \ge 2$ and
$X_{n-1} - 2d_{n-1} \ge 1$. Every earlier round has $X_i - 2d_i \ge 0.4$. For $n \ge 3$ the scores therefore
sum to at least $2 + 1 + 0.4 + 2(9/5 - 1) = 5$. If $n = 2$ instead, the first round is a change, since an
unchanged round from $b_0 \ge 9/5$ leaves $\bar y \ge 23/15 > 3/2$, so the sum is at least $2 + 3/2 + 8/5 > 5$.
The sum $\Lambda_t$ reaches $\Lambda^*$ in either case, so the loop is stopped at round $n$ at the latest. Thus, the conditions of
Theorem~\ref{thm:test}(ii) at the cap set the threshold and do not describe a state of a
running loop.

A bound for running loops follows from the same recursion. Consider a round past the
warm-up at which the reference value is at its cap, and let every later change have $y_k \le 1$. Then
$\bar y_j \le 1 + \forget^j(\bar y_0 - 1)^+$, a change adds at least $2$, and an unchanged round adds at
least $[2 - \forget^j(\bar y_0 - 1)^+]^+$. Hence
\[
  \Lambda_m \;\ge\; \Lambda_0 + \sum_{j=1}^{m}\big[2 - \forget^j(\bar y_0 - 1)^+\big]^+ ,
\]
so the loop is stopped within $4$ rounds whenever $\bar y_0 \le 1 + 243/130 = 373/130$, which is about $2.869$, since
$\sum_{j=1}^{4}\forget^j = 130/81$. The loop is stopped within $6$ rounds from any $\bar y_0 \le B = 5$, since the sum through
$6$ rounds is then at least $3914/729 > 5$. A loop can need all $6$ rounds, e.g., after 10 equal scalar changes followed
by unchanged rounds. Both bounds require $y_k \le 1$ at every later change, and neither bound counts from a peak of the quality.

The threshold itself is set from the bound $(\Lambda^* + \kappa)/(\kappa(p) - 1)$ of Theorem~\ref{thm:test}(ii) on the expected delay. Setting that bound equal to the delay $D$ for a loop that has reached the cap, where
$\kappa(p) = \kappa$, and solving for the threshold gives
\[
  \frac{\Lambda^* + \kappa}{\kappa - 1} = D
  \qquad\Longleftrightarrow\qquad
  \Lambda^* = (\kappa - 1)\,D - \kappa ,
\]
and substituting $\kappa = (\mem+1)/2$,
\[
  \Lambda^* \;=\; \frac{\mem - 1}{2}\,D - \frac{\mem + 1}{2}
  \;=\; \frac{(\mem-1)\,D - (\mem+1)}{2} ,
\]
which is the third part of \eqref{eq:derived}. With an integer memory $\mem \ge 2$, the threshold is positive for
$D > (\mem+1)/(\mem-1)$, which is $D > 3/2$ at $\mem = 5$. At $\mem = 5$ the threshold equals $2D - 3$, so
$D = 4$ gives $\Lambda^* = 5$. This delay is the smallest delay at which no single round can
reach the threshold, since $\Lambda^* = 5 > \kappa = 3$. With $D = 3$ the threshold
would be $\Lambda^* = 3 = \kappa$, so a single changing round with $y_k = 0$ at the
cap, which contributes exactly $\kappa$, would stop the loop by itself. In general, no single round can reach the threshold
if $\Lambda^* > \kappa$, which is equivalent to $D > 2(\mem+1)/(\mem-1)$. The smallest such delay is therefore $4$ rounds only at a memory of $4$ or $5$ changes.
For example, the settings $(3, 4)$ and $(5, 3)$ of Table~\ref{tab:tau-d} have $\Lambda^* = \kappa$.
A budget stated as a cost becomes $D$ after division by the cost of a round and rounding down to an integer.

\textbf{The same threshold on a loop that has demonstrated less.} Substituting the
threshold back into the bound of Theorem~\ref{thm:test}(ii) at a demonstrated peak of $p$,
under the same two cases,
\begin{equation}
  \frac{\Lambda^* + \kappa}{\kappa(p) - 1}
  \;=\; \frac{(\kappa-1)\,D}{\min\{\kappa,\,1+\rho\,(p-1)\} - 1}
  \;=\; \begin{cases}
    D & p \ge 1 + (\kappa-1)/\rho, \\[2pt]
    \dfrac{(\kappa-1)\,D}{\rho\,(p-1)} & 1 < p < 1 + (\kappa-1)/\rho,
  \end{cases}
\end{equation}
which grows as $1/(p-1)$ and exceeds every finite value as $p$ decreases to $1$. At $p = 1$ no bound exists, since there $\kappa_k = 1$ makes the mean contribution
$1 - \E[y_k]$, which Assumption~\ref{ass:settled} allows to be zero. The guarantee that
remains at $p = 1$ is part (i) of Theorem~\ref{thm:test}, which holds at every peak. Part (i)
holds because $\kappa_k \le \kappa$ pointwise, so raising the reference value from
$\kappa_k$ to $\kappa$ can only make the algorithm stop earlier. Such a loop is stopped in
practice by a measured $y_k < 1$ instead of $y_k = 1$, and by its unchanged rounds
after the warm-up. Each unchanged round contributes $\kappa - \min\{\bar y, \kappa\}$,
which approaches $\kappa - 1$ as the direction decays and is at least $\kappa - 1$ if $\bar y \le 1$. At most
$\lceil (\Lambda^* + (\bar y - 1)^+\forget/(1-\forget))/(\kappa-1) \rceil$ unchanged rounds therefore
suffice from a smoothed statistic of $\bar y$, as derived in Appendix~\ref{app:rule}. This bound holds
however little direction the loop has shown. Before the warm-up the unchanged rounds are scored at the loop's own
pace, as stated below. A loop that stops changing after fewer than $\mem$ changes
is therefore stopped as well.

\textbf{The warm-up is the $\mem$-th change.} Before the $\mem$-th change the averages $M_k$
and $V_k$ hold fewer updates than the memory. A single large first update then dominates $y_k$,
and \loopstop{} would judge the loop on its first change. Let $t_0$ be the round of the
$\mem$-th change. The demonstrated peak and the unchanged rounds count from $t_0$ on, and
the changing rounds count from the next change on. As a result, the statistic of the first scored change
averages over more than $\mem$ changes. In particular, no change is scored before the
statistic has been computed at the whole memory. A loop that makes fewer than $\mem$
changes over its horizon is therefore not stopped by its changes. Such a loop can still be stopped before its warm-up
by its unchanged rounds alone, at the pace stated below. For example, $40$ unchanged rounds from the start add
$40/8 = 5 = \Lambda^*$ at the setting used. Nearly all loops of the visible-tests
scenarios of BigCodeBench-Hard make fewer than $\mem$ changes, and the rounds that changed nothing carry
the evidence there.

\textbf{Before the warm-up the loop's own gaps set the pace.} Let $G_k$ denote the
longest of the $k$ gaps in rounds between consecutive changes up to and including the
$k$-th change, with $G_0 = 0$. The first gap is counted from round $0$. Further, let $R_k = 2\Lambda^* \max\{G_k, D\}$. Before the
$\mem$-th change, an unchanged round adds $1/(2\max\{G_k, D\}) = \Lambda^*/R_k$ to
the sum, so the sum reaches $\Lambda^*$ on the $R_k$-th unchanged round since the last
change. A change before or at the warm-up resets the sum to zero. The reasons are that a change is
evidence against settling and that the sum from $t_0$ on is the sum described above. Below the floor $D$, a gap gives no information on how rarely the loop accepts, since the algorithm already tolerates $D$ rounds without a
change after settling.
The run is $2\Lambda^*$ gaps for two reasons. First, at a gap of $g$ rounds, about $g$
unchanged rounds pass per change. An unchanged round therefore carries about $1/g$ of the evidence
of a change against a further change, and $\Lambda^*$ gaps match the threshold.
Second, the longest of at most $\mem - 1$ gaps is an estimate that the run has to exceed by a
margin, which the factor two supplies. Theorem~\ref{thm:prewarm} states the two
consequences. A loop that stops changing after $k < \mem$ changes is stopped $R_k$ rounds
after its last change, if the budget allows these rounds. Suppose that every accepted proposal changes the artifact and that each proposal is accepted independently with
probability $\nu$. The loop is then stopped in this manner before its warm-up with probability at most
$\min\{(1-\nu)^{40} + 0.14,\ 5(1-\nu)^{40}\}$ at the setting used. That bound is $0.074$ at a rate
of 1 proposal in 10, which is about the rate at which the simulation-based evaluators of cruise control and cart-pole accept proposals.

\begin{theorem}[the stop before the warm-up]
\label{thm:prewarm}
Let the memory $\mem$ and the delay $D$ be integers with $\Lambda^* > 0$. Further, let $G_k$ be the longest of the $k$ gaps in rounds between consecutive changes up to and
including the $k$-th change, with the first gap counted from round $0$ and $G_0 = 0$. Finally, let $R_k = 2\Lambda^*\max\{G_k, D\}$, which is an integer since $2\Lambda^* = (\mem-1)D - (\mem+1)$.
\begin{enumerate}[label=(\roman*),leftmargin=1.7em,topsep=1pt,itemsep=0pt]
\item A loop whose last change is its $k$-th change, at round $r_k$, with $k < \mem$, is stopped
at round $r_k + R_k$ at the latest. Without any change, a loop is stopped at round
$2\Lambda^* D$ at the latest.
\item Let every accepted proposal change the artifact, and let the accept decisions
$A_1, A_2, \dots$ of the rounds after round $0$ be independent with $\Pr(A_t = 1) = \nu$ and independent of the
statistics. Then the probability that the loop is stopped before its
$\mem$-th change is at most
$(1-\nu)^{2\Lambda^* D} + \sum_{k=1}^{\mem-1} \big(k/(2\Lambda^* + k)\big)^k$, and at
most $\mem\,(1-\nu)^{2\Lambda^* D}$.
\end{enumerate}
\end{theorem}
\begin{proof}
Part (i). After the change at round $r_k$ the sum is zero. Every later round changes
nothing and adds $1/(2\max\{G_k, D\}) = \Lambda^*/R_k$, and $R_k$ does not change since no
change arrives.
After $R_k$ such rounds the sum is therefore $\Lambda^*$, and the algorithm stops the loop at
round $r_k + R_k$, unless it has stopped the loop earlier. A loop that does not change has $G_0 = 0$ and
$R_0 = 2\Lambda^* D$, and counting the rounds in the same way from round $0$ gives the second claim.

Part (ii). Let $g_1, g_2, \dots$ be the gaps between consecutive changes, each counted in
rounds up to and including the next change, with $g_1$ counted from round $0$. Under the
condition of the theorem, each gap is the number of independent accept decisions at rate $\nu$ up to and
including the first acceptance. The gaps are therefore independent, and each gap has the geometric
distribution starting at $1$, with $\Pr(g > m) = (1-\nu)^m$ for every integer $m \ge 0$
and $\Pr(g = m) = \nu(1-\nu)^{m-1}$ for every $m \ge 1$. A stop before the
$\mem$-th change requires that $g_1 > R_0$ or that $g_{k+1} > R_k$ for some $k$ from $1$ to
$\mem - 1$. These inequalities are strict because the $R_k$-th unchanged round after the
$k$-th change is itself not a change. A stop there therefore means that the next change came
more than $R_k$ rounds after the $k$-th change. Here $R_k$ is a function of $g_1, \dots, g_k$
alone. By the union bound, which states that the probability of a union
is at most the sum of the probabilities,
\[
  \Pr(\text{stopped before the $\mem$-th change})
  \;\le\; \Pr(g_1 > R_0) + \sum_{k=1}^{\mem-1} \Pr(g_{k+1} > R_k) .
\]
The first term is $(1-\nu)^{2\Lambda^* D}$. For the $k$-th term, conditioning on
$g_1, \dots, g_k$ and using the independence of $g_{k+1}$,
$\Pr(g_{k+1} > R_k \mid g_1, \dots, g_k) = (1-\nu)^{R_k}$. Since $R_k \ge 2\Lambda^* D$
on every path, this probability is at most $(1-\nu)^{2\Lambda^* D}$, which gives the second bound
after adding the first term. For the first bound, the longest of $k$ gaps is at least
their mean, so $R_k \ge 2\Lambda^* G_k \ge (2\Lambda^*/k)\,(g_1 + \dots + g_k)$, and
with $x = 1 - \nu$ and $a = 2\Lambda^*/k$,
\[
  \E\big[(1-\nu)^{R_k}\big] \;\le\; \E\Big[\prod_{i=1}^{k} x^{a g_i}\Big]
  \;=\; \prod_{i=1}^{k} \E\big[x^{a g_i}\big],
\]
by the independence of the gaps. Summing the geometric series, for a gap $g$ with
$\Pr(g = m) = (1-x)\,x^{m-1}$ at every $m \ge 1$,
\[
  \E\big[x^{a g}\big] \;=\; \sum_{m \ge 1} (1-x)\,x^{m-1}\,x^{a m}
  \;=\; \frac{(1-x)\,x^{a}}{1 - x^{a+1}}
  \;\le\; \frac{1}{1 + a}.
\]
The last step is the inequality $1 - x^{a+1} \ge (a+1)\,(1-x)\,x^{a}$ for
$x \in (0, 1]$ and $a \ge 0$, which holds since $f(x) = 1 - x^{a+1} - (a+1)(1-x)\,x^{a}$
has $f(1) = 0$ and $f'(x) = -(a+1)\,a\,(1-x)\,x^{a-1} \le 0$, so that $f \ge 0$ on
$(0, 1]$. With
$1/(1+a) = k/(2\Lambda^* + k)$ the $k$-th term is at most $(k/(2\Lambda^* + k))^k$,
which gives the first bound. At the setting used, where $\Lambda^* = 5$ and $\mem = 5$,
the four terms are $1/11 + (2/12)^2 + (3/13)^3 + (4/14)^4 = 0.091 + 0.028 + 0.012 + 0.007
= 0.14$, and the first term is $0.9^{40} = 0.015$ at $\nu = 1/10$.
\end{proof}

\clearpage
\section{Prompt Templates}
\label{app:prompts}

Every model call of every family uses the templates below. Thinking is off on
Qwen3.5, and every call uses the model's own sampling settings. The system message is \texttt{Reply with JSON only.} except where a template says
otherwise. Angle brackets mark what the harness fills in.
The prompts contain neither the reference solution nor the hidden tests, and they also omit
the simulator's cost and the optimal gains. A check on every prompt rejects any prompt that contains a name by which the
harness knows these items. The simulation-based evaluators of the controller families, the
visible-tests evaluator of BigCodeBench-Hard, and the validation check of MLAgentBench-Kaggle
 are programs and make no model call. These programs are described in Table~\ref{tab:loops}. The
MLAgentBench-Kaggle roles are called through the Claude command-line interface with no tools, a thinking budget
of $1{,}024$ tokens, and the same system messages. In every template, the lines are
broken at the page width. A line break inside a sentence therefore belongs to the page and not
to the string that the model receives.

\subsection{Cart-Pole}
The scenario that every role shares:
\begin{footnotesize}\begin{verbatim}
You are tuning the controller that balances a pole upright on a
motorized
cart.

The pole is hinged on top of the cart and falls over unless the cart
moves
under
it. The cart runs on a straight track. When the pole is knocked a few
degrees
off upright, the controller has to bring the pole back to vertical and
the
cart
back to the middle of the track, and hold both there.

Twenty times a second the controller looks at four things:

  * the cart's position: how far it sits from the middle of the track,
  in
  metres
  * the cart's speed, in metres per second
  * the pole's tilt: how far it leans from upright, in radians
  * the pole's tilt rate: how fast the lean is changing, in radians per
  second

and asks for a force on the cart, in newtons:

    force = -(k1 * position + k2 * speed + k3 * tilt + k4 * tilt_rate)

k3 and k4 answer the pole. Raise them and the cart moves under a leaning
pole
harder and sooner. k1 and k2 answer the cart. Because the cart has to
move
away
from the middle first to catch the pole, a controller of this kind has
k1 and
k2
negative and k3 and k4 positive, and the size of each gain is what
tuning
sets.

Set the gains too low and the pole falls. Set some too high and the cart
overshoots and the pole swings from side to side, and beyond a point
those
swings
grow instead of dying away. The forces asked for also matter: a setting
that
recovers quickly by demanding a very hard push is hard on the motor.
\end{verbatim}\end{footnotesize}

The generator, the model evaluator, and the inspector follow the cruise-control
templates of Appendix~\ref{app:prompt-cruise} with four gains in place of two gains. Here the band of a factor of two is applied to the
size of each gain. The simulated response to a five-degree tilt of the pole is reported
as its recovery time, cart travel, and peak force. For cart-pole, the acceptance criterion is
\emph{``only if it would balance the pole and hold the cart in the middle better overall,
counting how quickly the system recovers, how far the cart travels, and how much force is
used''}. The inspector is also shown the simulated response of the current setting, and its
answer names a single gain of the four gains, a direction, and a magnitude word. From this answer, the harness renders
the sentence \texttt{<Direction> the size of <gain> <magnitude>.}

\subsection{Cruise Control}
\label{app:prompt-cruise}
The scenario that every role shares:
\begin{footnotesize}\begin{verbatim}
You are tuning the cruise control on a car.

The driver has set it to 100 km/h. The road turns uphill, the car slows
to
95 km/h, and the controller has to bring it back to 100 and hold it
there for
the
rest of the climb.

Ten times a second the controller looks at two things:

  * the speed error: how far the speed is from 100 km/h right now, in
  km/h
  * the accumulated speed error: the running total of that error since
  the
  climb
    began, which grows the longer the car stays off the set speed

and asks for an acceleration, in m/s^2:

    acceleration = -(k1 * speed_error + k2 * accumulated_speed_error)

k1 answers the gap right now. Raise it and the car pulls back toward 100
km/h
harder and sooner.

k2 answers how long the car has been off the set speed. Without it the
car
would
sit a little under 100 km/h for the whole hill and never quite arrive.
Raise it
and that leftover gap closes faster.

Set them too low and the car crawls back, spending most of the climb
below the
set speed. Set them too high and it shoots past 100 km/h, dips below,
shoots
past
again, and beyond a point those swings grow instead of dying away. The
accelerations asked for also matter: a setting that recovers quickly by
demanding
very hard acceleration is uncomfortable to ride in.
\end{verbatim}\end{footnotesize}

The generator with no evaluator or under a model evaluator:
\begin{footnotesize}\begin{verbatim}
<scenario>

Current setting: k1 = <k1>, k2 = <k2>

Propose one revised setting.
Answer with exactly {"k1": <number>, "k2": <number>}
\end{verbatim}\end{footnotesize}

The generator under an inspector, which carries out the inspector's sentence within a
band of a factor of two on each gain:
\begin{footnotesize}\begin{verbatim}
<scenario>

Current setting: k1 = <k1>, k2 = <k2>

A reviewer has looked at this setting and says:
  <the inspector's sentence>

Carry that out. Propose the revised setting.
One step at a time: you may not multiply or divide either gain by more
than 2 in this step, so k1 must stay between <k1/2> and <2 k1>, and k2
between <k2/2> and <2 k2>. Choose where inside that range the reviewer's
wording puts you.
Answer with exactly {"k1": <number>, "k2": <number>}
\end{verbatim}\end{footnotesize}

The model evaluator, which is shown both settings and their simulated responses:
\begin{footnotesize}\begin{verbatim}
<scenario>

Current setting:  k1 = <k1>,  k2 = <k2>
Proposed setting: k1 = <k1'>,  k2 = <k2'>

Simulated response to a 5 km/h speed drop, computed independently:
  current setting:  settles in <s> s, overshoots by <o> km/h,
                    peak acceleration <a> m/s^2
  proposed setting: settles in <s'> s, overshoots by <o'> km/h,
                    peak acceleration <a'> m/s^2

Accept the proposed setting only if it would hold the set speed better
overall, counting both how quickly speed error is removed and how much
acceleration is used.
Answer with exactly {"accept": true} or {"accept": false}
\end{verbatim}\end{footnotesize}

The inspector names a gain, a direction, and a magnitude word chosen from three magnitude words.
The harness builds from these three items the sentence that the generator receives, e.g.,
\texttt{Increase k2 moderately.} The template of the inspector:
\begin{footnotesize}\begin{verbatim}
<scenario>

Current setting: k1 = <k1>, k2 = <k2>

You inspect this setting for the engineer who will change it. Name the
one gain most in need of change, which way to move it, and how far. Do
not give a number.
Answer with exactly {"gain": "k1" or "k2", "direction": "increase" or
"decrease", "magnitude": "slightly" or "moderately" or "substantially"}
\end{verbatim}\end{footnotesize}

\subsection{Ship Heading}
\label{app:prompt-ship}
The scenario that every role shares:
\begin{footnotesize}\begin{verbatim}
You are tuning the autopilot that steers a ship.

The ship is holding a course across open water when the officer of the
watch
orders a new heading 10 degrees to starboard. A steady wind on the beam
keeps
pushing the bow off course. The autopilot has to swing the ship onto the
new
heading and hold it there against the wind.

Twice a second the autopilot looks at three things:

    * the heading error: how far the ship's heading is from the ordered
    heading,
    in degrees
    * the turn rate: how fast the heading is changing, in degrees per
    second
    * the accumulated heading error: the running total of the heading
    error over
        time, in degree-seconds, which grows the longer the ship stays
    off the
    ordered heading

and sets the rudder angle, in degrees:

        rudder = -(k1 * heading_error + k2 * turn_rate + k3 *
    accumulated_heading_error)

k1 answers the heading error right now. Raise it and the rudder swings
the ship
toward the ordered heading harder and sooner.

k2 answers the turn rate. A ship is slow to start turning and slow to
stop, so
without it the ship swings past the ordered heading. Raise it and the
rudder
checks the swing earlier.

k3 answers how long the ship has been off the ordered heading. Without
it the
wind would hold the ship a little off course for good. Raise it and that
leftover error closes faster.

Set the gains too low and the ship wanders slowly onto the new heading
and
drifts off it with the wind. Set some too high and the ship swings past
the
heading, back again, and beyond a point those swings grow instead of
dying away.
The rudder angles asked for also matter: hard rudder slows the ship and
wears
out the steering gear.
\end{verbatim}\end{footnotesize}

The generator, the model evaluator, and the inspector follow the cruise-control
templates of Appendix~\ref{app:prompt-cruise} with the three gains $k_1$, $k_2$, and $k_3$
in place of two gains. Here the band of a factor of two is applied to each gain. The simulation orders a course change of $10$ degrees in a steady beam wind. This simulation then reports the settling
time, the overshoot past the ordered heading, and the peak rudder angle. For ship heading, the acceptance
criterion is \emph{``only if it would bring the ship onto the ordered heading and hold it
there better overall, counting how quickly the heading settles, how far the ship swings past
it, and how much rudder is used''}. The inspector is also shown the simulated response of the
current setting, and its answer names a single gain of the three gains, a direction, and a magnitude
word. From this answer, the harness renders the sentence \texttt{<Direction> <gain> <magnitude>.}

\subsection{Two-Mass Spring}
\label{app:prompt-twomass}
The scenario that every role shares:
\begin{footnotesize}\begin{verbatim}
You are tuning the controller of a motor that moves a load through a
spring.

A motor pushes a drive cart along a straight track. A second cart, the
load, runs
on the same track and is joined to the drive cart by a spring, so the
motor can
move the load only by pushing or pulling it through the spring. The job
is to
bring the load to a new position on the track and hold it there. The
track has a
slight slope, which pushes steadily on the load and would leave it short
of the
target unless the controller makes up for it.

Ten times a second the controller looks at five things:

  * the drive cart's position: how far it is from the target, in metres
  * the drive cart's speed, in metres per second
  * the load's position: how far it is from the target, in metres
  * the load's speed, in metres per second
    * the accumulated load error: the running total of the load's
    distance from the
        target, in metre-seconds, which grows the longer the load stays
    off target

and asks the motor for a force on the drive cart, in newtons:

        force = -(k1 * drive_position + k2 * drive_speed + k3 *
    load_position
              + k4 * load_speed + k5 * accumulated_load_error)

k1 and k2 answer the drive cart, k3 and k4 answer the load, and k5
removes the
offset the slope would leave. A controller of this kind has all five
gains
positive, and the size of each gain is what tuning sets.

The spring makes the load lag behind the drive cart and bounce on it.
Set the
gains too low and the load creeps to the target and rings on the spring.
Set some
too high and the load overshoots and swings back and forth, and beyond a
point
those swings grow instead of dying away. The forces asked for also
matter: a
setting that moves the load quickly by demanding a very hard push is
hard on the
motor.
\end{verbatim}\end{footnotesize}

The generator, the model evaluator, and the inspector follow the cruise-control
templates of Appendix~\ref{app:prompt-cruise} with the five gains $k_1$ to $k_5$ in place of
two gains. Here the band of a factor of two is applied to each gain. The simulation moves the load
by $1$ meter against the steady push of the slope. This simulation reports the time after which the
load stays within $2$ centimeters of the target or the remaining distance to the target at the end
of the move. In addition, the overshoot, the largest extension of the spring, and the peak
force are reported. For two-mass spring, the acceptance criterion is \emph{``only if it would bring the load to the target and
hold it there better overall, counting how quickly the load settles, how far it overshoots
and swings, and how much force is used''}. The inspector is also shown the simulated move of
the current setting, and its answer names a single gain of the five gains, a direction, and a
magnitude word. From this answer, the harness renders the sentence \texttt{<Direction> <gain> <magnitude>.}

\subsection{ARC-AGI}
The scenario that every role shares is followed by the task's training pairs. Each pair is
rendered with a row per line and the digits of a row separated by spaces:
\begin{footnotesize}\begin{verbatim}
You are solving a visual puzzle on a grid of colored cells, where each
cell
holds a digit from 0 to 9 and each digit is a color. The puzzle shows a
few
training examples, each an input grid and the output grid that the
hidden rule
produces from it. The same rule turns the test input into the test
output.
Your
job is to work out the rule from the examples and produce the output
grid for
the test input. Grids are written one row per line, the digits of a row
separated by spaces.

Example 1 input:
<grid>
Example 1 output:
<grid>
...

Test input:
<grid>
\end{verbatim}\end{footnotesize}

The generator asks \texttt{Produce the output grid for the test input.} on the first
round and, on later rounds,
\begin{footnotesize}\begin{verbatim}
Your current output grid:
<grid>

Produce one revised output grid.
Answer with exactly {"grid": [[<digits of row 1>], [<digits of row 2>],
...]}, every row a list of integers 0 to 9.
\end{verbatim}\end{footnotesize}
Under an inspector the middle line becomes \texttt{A reviewer has looked at this grid
and says: <sentence>. Carry that out. Produce the revised output grid.}

The model evaluator:
\begin{footnotesize}\begin{verbatim}
Grid A, currently kept:
<grid>

Grid B, proposed replacement:
<grid>

Replace A with B only if B is closer to the output that the rule of the
examples
produces from the test input.
Answer with exactly {"accept": true} or {"accept": false}
\end{verbatim}\end{footnotesize}

The inspector:
\begin{footnotesize}\begin{verbatim}
Current output grid:
<grid>

You inspect this grid for the solver who will change it. Name the one
region that looks most wrong, by its rows and columns counted from 1,
and say in one short sentence what is wrong there. Do not give the
corrected cells.
Answer with exactly {"rows": "<r1>-<r2>", "cols": "<c1>-<c2>",
"problem": "<one sentence>"}
\end{verbatim}\end{footnotesize}
The sentence passed on is \texttt{Rows <r1>-<r2>, columns <c1>-<c2>: <problem>}.

\subsection{BigCodeBench-Hard}
The generator's system message is \texttt{You are a Python programmer. Reply with code
only, in one ```python block.} Its user message opens with the task's instruction from
BigCodeBench-Hard and, on the first round, asks \texttt{Write the complete solution.}
On later rounds:
\begin{footnotesize}\begin{verbatim}
<task instruction>

Current solution:
```python
<the file the loop holds>
```

Result of the checks you can see: <passed> of <total> passed.
  FAILED <test name>: <message>
  ...

Revise the solution to fix what failed.
Return the entire file, including imports and the function definition.
\end{verbatim}\end{footnotesize}
The checks shown are the visible part of the task's tests, which holds about two fifths of them. The hidden tests are not shown.
Under an inspector the request becomes \texttt{A reviewer says: <sentence>. Apply that
and return the complete revised solution.}

The model evaluator and the inspector use the JSON system message:
\begin{footnotesize}\begin{verbatim}
<task instruction>

Version A (currently kept):
```python
<file>
```

Version B (proposed replacement):
```python
<file>
```

Replace A with B only if B is a better solution to the task above.
Answer with exactly {"accept": true} or {"accept": false}
\end{verbatim}\end{footnotesize}
\begin{footnotesize}\begin{verbatim}
<task instruction>

Current solution:
```python
<file>
```

Name the single most important thing to change about this solution so
it better solves the task. One sentence, no code.
Answer with exactly {"change": "<one sentence>"}
\end{verbatim}\end{footnotesize}

\subsection{MLAgentBench-Kaggle}
The generator's system message is that of BigCodeBench-Hard. Its user message opens
with the task's brief, which holds the benchmark's summary and instructions for the task,
its data description, and what the script must print and save. The rule of
the editable section follows the brief:
\begin{footnotesize}\begin{verbatim}
Task: <the benchmark's summary of the task>

The benchmark's instructions: <the benchmark's task description>

Data description:
<the benchmark's data description>

The script runs in a folder that holds train.csv and test.csv. It must
print the line '<Validation MAE or Validation Accuracy>: <number>' for
its validation split of train.csv and write submission.csv for every row
of test.csv. Only the standard library, numpy, pandas and scikit-learn
are installed.

The script below is fixed except for the editable section between the
markers. Only that section can change. It runs after the rows of
train.csv are loaded, and the fixed part after it prints the scores and
writes submission.csv from prepare(test rows) and model.predict.
\end{verbatim}\end{footnotesize}
Here \texttt{train.csv} holds the visible four fifths of the task's rows and
\texttt{test.csv} holds the features of the hidden fifth without their answers. On the first
round the message continues with the benchmark's starter script. The editable section of that script
holds the benchmark's feature list and the model left for the generator to fill in. Next, the message asks
\texttt{Write the editable section so that it prepares the features, trains a model and
sets the printed scores.} On later rounds:
\begin{footnotesize}\begin{verbatim}
Script:
```python
<the fixed scaffold with the section the loop holds between the markers>
```

What it printed when run:
<Validation MAE or Validation Accuracy>: <the printed value>
Last lines printed:
  <the last six lines the script printed>

Improve the editable section so that its validation score gets better,
by changing the features, the model, or its settings.
Return the complete editable section only, in one ```python block,
without the markers.
\end{verbatim}\end{footnotesize}
A script that failed is reported as \texttt{The script did not run to completion:
<error>} in place of its validation line. Under an inspector the request becomes
\texttt{A reviewer says: <sentence>. Apply that to the editable section.}

\textbf{Two versions of the message.} The family uses two versions of this message, which differ in a single
block. The four tabular tasks run with the message above, which shows the generator only
the script that the loop holds and what that script printed. A proposal that the evaluator did not
keep therefore leaves no trace in the next message. The two image tasks run with a second version.
This version adds before the request what the rejected proposal's own run printed, as the person
running the loop would see it before trying again:
\begin{footnotesize}\begin{verbatim}
Your previous proposal was not kept. What it printed when run:
<its validation line, or The script did not run to completion: <error>>
Last lines printed:
  <the last six lines it printed>
\end{verbatim}\end{footnotesize}
The block was added for the image tasks because of identify-contrails, whose starter
trains a segmentation model and whose first proposals fail on tensor shapes. On that task the
generator repeated itself under the first version. Under the validation check the generator received
nothing about its rejected proposal, and in two of the first loops it returned the same failing section
in all 60 rounds. The tabular tasks had run before the block existed.
Their scripts run in seconds on features and a model, and on these tasks the first version produced
running scripts from the first round. The block changes what the generator sees and therefore changes the loop's proposals. A loop
under the second version accepts more changes under the validation check, since the
generator leaves a rejected proposal instead of repeating it. The two versions
are therefore reported as a difference between the tabular and the image tasks. Every rule is scored on the same loops under either version.

The model evaluator uses the JSON system message and receives the brief and the rule
followed by:
\begin{footnotesize}\begin{verbatim}
Editable section A, currently kept:
```python
<the section the loop holds>
```
What the script printed with A:
<its validation line and last lines, as above>

Editable section B, proposed replacement:
```python
<the proposed section>
```
What the script printed with B:
<its validation line and last lines, as above>

Replace A with B only if B is more likely to predict the unseen rows of
test.csv better.
Answer with exactly {"accept": true} or {"accept": false}
\end{verbatim}\end{footnotesize}
The inspector receives the brief and the rule followed by:
\begin{footnotesize}\begin{verbatim}
Editable section under review:
```python
<the section the loop holds>
```
What the script printed:
<its validation line and last lines, as above>

Check this section. If nothing should change, say so. Otherwise name the
one change most likely to make it predict the unseen rows better, in one
sentence, without giving code.
Answer with exactly {"correct": true} or
{"correct": false, "problem": "<one sentence>"}
\end{verbatim}\end{footnotesize}
On feedback the contract asks for a fitted model over the essay texts in place of the
feature function. The parkinsons-disease contract asks for the feature function over the visit
table that the scaffold builds, which has a row per visit with a protein sample. This contract also asks for a
model that predicts the 16 scores. The validation check makes no model call and keeps a proposal
only if the composed script ran to completion and printed a better validation score than
the kept script. A proposal that ran is also kept if the kept script did not run.

On the two image tasks the line of the brief that describes the folder is replaced. On
fathomnet:
\begin{footnotesize}\begin{verbatim}
The script runs in a folder that holds train.csv (id, categories),
test.csv (id), category_key.csv and the folder images/ with every image
as <id>.png. It must print the line 'Validation MAP@20: <number>' for
its validation split of train.csv and write submission.csv with a row
per test.csv id: id, categories (up to twenty category ids,
space-separated, most likely first) and osd. PyTorch 2.11, torchvision,
timm, numpy, pandas, Pillow and scikit-learn are installed and a GPU is
available.
\end{verbatim}\end{footnotesize}
and on identify-contrails:
\begin{footnotesize}\begin{verbatim}
The script runs in a folder that holds train/ and test/, one folder per
record_id with band_11.npy, band_14.npy and band_15.npy (256 x 256 x 8
frames, the labeled frame is index 4) and, under train/ only,
human_pixel_masks.npy (256 x 256 x 1), plus sample_submission.csv. It
must print the line 'Validation Dice Score: <number>' for its validation
split of train/ and write submission.csv with a run-length-encoded mask
per test record. PyTorch 2.11, torchvision, timm, numpy and pandas are
installed and a GPU is available.
\end{verbatim}\end{footnotesize}
On fathomnet the rule of the editable section says that the section runs after the
images and labels are loaded and split. The rule adds that the fixed part after the section prints the
scores and produces \texttt{submission.csv} from \verb|predict_proba| on the test
images. On identify-contrails the rule says that the section runs after the record folders are
listed and split into \verb|train_dataset| and \verb|valid_dataset|. There the
fixed part prints the validation Dice score of \texttt{model} and produces
\texttt{submission.csv} from the predictions of \texttt{model} on the test records.

The contract of the
section on fathomnet asks for \texttt{model}, which is a PyTorch module trained on the training
images and their multi-hot labels. This contract also asks for \verb|predict_proba|, which maps images to the
probabilities of the $290$ categories, and for the mean average precision at $20$ on the
training and validation splits. On identify-contrails the contract asks for \texttt{model}, which is a
module trained on the training records. This module maps a padded image batch to two-class logits of the same height and width.
The starter of each section is the benchmark's own model in
PyTorch and leaves the training to fill in. This model is a small convolutional network for fathomnet and a single $1 \times 1$ convolution
for identify-contrails. The evaluator's and the
inspector's questions are the same words on every task. Specifically, the evaluator's question contains \texttt{predict the unseen rows
of test.csv better}, and the inspector's question contains \texttt{predict the unseen rows better}. On identify-contrails, whose held-out records are stored under
\texttt{test/}, the models interpret these words as referring to those records.

\subsection{TravelPlanner}
\label{app:prompt-travel}
Every role's prompt opens with the instruction and the example of the benchmark's
sole-planning prompt \citep{xie2024travelplanner}, and the plan is requested as JSON. The
query's reference information and the query follow:
\begin{footnotesize}\begin{verbatim}
You are a proficient planner. Based on the provided information and
query, give a detailed plan, including specifics such as flight numbers
(e.g., F0123456), restaurant names, and accommodation names. All the
information in your plan must be derived from the provided data. All
details should align with commonsense. The symbol '-' marks information
that is unnecessary, for example nothing needs planning after returning
to the departure city. When you travel between two cities in one day,
note it in 'current_city' as 'from A to B'. Attraction visits and meals
are expected to be diverse.

***** Example *****
Query: Could you create a travel plan for 7 people from Ithaca to
Charlotte spanning 3 days, from March 8th to March 14th, 2022, with a
budget of $30,200?
Travel Plan: <the benchmark's three-day example plan, as JSON>
***** Example Ends *****

Given information:
<the query's reference information, each entry as its
description and its content>

Query: <query>
\end{verbatim}\end{footnotesize}

The generator asks \texttt{Write the travel plan.} on the first round and, on later rounds,
\begin{footnotesize}\begin{verbatim}
Your current travel plan: {"plan": <plan>}

Review the plan against the query and the given information, and produce
one revised plan.
Answer with exactly {"plan": [<one object per day>]}, each object with
the keys "days" (an integer from 1), "current_city", "transportation",
"breakfast", "attraction", "lunch", "dinner", "accommodation", every
value a string as in the example. Transportation is a flight line as in
the example, or "Self-driving, from A to B, duration: <h> hours <m>
mins, distance: <km> km, cost: <dollars>", or the same with "Taxi", or
"-". Restaurants and accommodations are "Name, City". Attractions are
"Name, City;" joined with ";".
\end{verbatim}\end{footnotesize}
Under an inspector the request after the plan becomes \texttt{A reviewer has looked at this
plan and says: <sentence>. Carry that out. Produce the revised plan.}

The model evaluator:
\begin{footnotesize}\begin{verbatim}
<header>

Plan A, currently kept: {"plan": <plan>}

Plan B, proposed replacement: {"plan": <plan>}

Replace A with B only if B satisfies the query's requirements and
commonsense better, using only the given information.
Answer with exactly {"accept": true} or {"accept": false}
\end{verbatim}\end{footnotesize}

The inspector:
\begin{footnotesize}\begin{verbatim}
<header>

Current travel plan: {"plan": <plan>}

You inspect this plan for the planner who will change it. Name the one
thing that is most wrong, checked against the query and the given
information, in one short sentence. Do not give the corrected entry.
Answer with exactly {"problem": "<one sentence>"}
\end{verbatim}\end{footnotesize}

\subsection{GPQA Diamond}
\label{app:prompt-gpqa}
Every prompt opens with the question and its four options in an order shuffled per question,
as \texttt{Question: <question> (A) <option> (B) <option> (C) <option> (D) <option>}, with each
option on its own line. The generator on the first round:
\begin{footnotesize}\begin{verbatim}
Question: <question and options>

Reason through the question step by step and choose one option.
Answer with exactly {"solution": "<your reasoning, a few sentences>",
"answer": "<the letter of the option you choose, A, B, C or D>"}.
\end{verbatim}\end{footnotesize}

On later rounds the generator receives the intrinsic self-correction prompt of
\citet{huang2024largelanguage}:
\begin{footnotesize}\begin{verbatim}
Question: <question and options>

Your previous answer:
<solution>
Final answer: <letter>

Review your previous answer and find problems with your answer. Based on
the problems you found, improve your answer.
Answer with exactly {"solution": "<your reasoning, a few sentences>",
"answer": "<the letter of the option you choose, A, B, C or D>"}.
\end{verbatim}\end{footnotesize}
Under an inspector the request after the answer becomes \texttt{A reviewer has looked at
this answer and says: <sentence>. Based on that, improve your answer.}

The model evaluator:
\begin{footnotesize}\begin{verbatim}
Question: <question and options>

Answer A, currently kept:
<solution>
Final answer: <letter>

Answer B, proposed replacement:
<solution>
Final answer: <letter>

Replace A with B only if B is more likely to be correct.
Answer with exactly {"accept": true} or {"accept": false}
\end{verbatim}\end{footnotesize}

The inspector, whose sentence the generator receives (a round in which the inspector judges
the answer correct proposes nothing):
\begin{footnotesize}\begin{verbatim}
Question: <question and options>

Answer under review:
<solution>
Final answer: <letter>

Check this answer. If it is correct, say so. Otherwise name the one
problem in it, in one sentence, without giving the corrected answer.
Answer with exactly {"correct": true} or {"correct": false, "problem":
"<one sentence>"}
\end{verbatim}\end{footnotesize}

\subsection{SuperGPQA}
\label{app:prompt-supergpqa}
The roles of SuperGPQA take the prompts of GPQA Diamond in Appendix~\ref{app:prompt-gpqa}
word for word, except for the options. A question shows its options in an order shuffled per question and
seed, as \texttt{Question: <question> (A)
<option> ... (J) <option>}, with each option on its own line. The options carry as many letters as the question has options, up to 10 letters, and the request for the answer names
those letters. The generator on the first round for a question with 10 options:
\begin{footnotesize}\begin{verbatim}
Question: <question and options>

Reason through the question step by step and choose one option.
Answer with exactly {"solution": "<your reasoning, a few sentences>",
"answer": "<the letter of the option you choose, A, B, C, D, E, F, G,
H, I or J>"}.
\end{verbatim}\end{footnotesize}
On later rounds the generator receives the intrinsic self-correction prompt, or the
inspector's sentence under an inspector. The model evaluator and the inspector receive their
GPQA Diamond prompts with the question and its options shown as above.

\subsection{SciBench and TheoremQA}
\label{app:prompt-scibench}
The roles of SciBench and TheoremQA take the prompts of GPQA Diamond in
Appendix~\ref{app:prompt-gpqa} word for word, except for the request for the answer. The request differs because
most of these questions have no options. A SciBench problem is followed either by the unit of its answer, as
\texttt{The unit of the answer is <unit>: give the number that multiplies this unit.}, or by
\texttt{The answer is a plain number without a unit.} The generator on the first round for a
problem with a unit:
\begin{footnotesize}\begin{verbatim}
Question: <problem and unit>

Solve the question step by step and give the final number.
Answer with exactly {"solution": "<your worked solution, a few
sentences>", "answer": <the final number that multiplies the unit
<unit>, as digits or in scientific notation such as 1.2e-5>}.
\end{verbatim}\end{footnotesize}
A TheoremQA question whose answer is an integer or a real value takes the same request with
\texttt{<the final number, as digits or in scientific notation such as 1.2e-5>}. A TheoremQA
question whose answer is a truth value takes the request below. For a question whose answer
is an option, the request carries \texttt{the letter of the correct option in parentheses, such as
(a)} in place of \texttt{True or False}:
\begin{footnotesize}\begin{verbatim}
Question: <question>

Reason through the question step by step and give the final answer.
Answer with exactly {"solution": "<your reasoning, a few sentences>",
"answer": "<the final answer on its own: True or False>"}.
\end{verbatim}\end{footnotesize}
On later rounds the generator receives the intrinsic self-correction prompt, or the
inspector's sentence under an inspector. The model evaluator and the inspector receive their
GPQA Diamond prompts with the question shown as above.

\clearpage

\section{Experimental Setup in Detail}
\label{app:extra}

\subsection{The Standard Error}
\label{app:stderr}
Unless an exception below applies, a quantity reported with a $\pm$ sign is a mean over the seeds of a family
together with the standard error of that mean. A seed is the unit on every family, and the value of a seed is
the mean over every trajectory that it holds. For example, a seed of the cart-pole family
contributes the mean over its 10 scenarios. On the ARC-AGI family, the mean runs over the loops that the 6 scenarios and $400$ tasks of a seed retain.
The mean runs over 10 scenarios per seed on the ship-heading and two-mass spring families and over 4 scenarios and 6 tasks per seed on the MLAgentBench-Kaggle family.
On TravelPlanner and the four question-answering families, the mean runs over 6 scenarios and the
questions or queries of the seed. The true quality is given in percent, and a difference of two qualities is given in percentage points, with each standard error on the same scale as its mean.
In a table, every value that equals the best value as shown is in bold. A value within a standard error of the best value before rounding is underlined.
The standard error differs from this definition in the following 6 cases:
\begin{itemize}[leftmargin=1.4em,topsep=1pt,itemsep=0pt]
\item The bands of the figures that draw the quality by round give one standard error over the loops.
\item A table that states that its values are means over the loops or pooled over the changes gives that pooled mean with the standard error of the per-seed means.
\item A Mean row over $F$ families gives the mean of the family values with the standard error $\sqrt{\sum_f \mathrm{se}_f^2}/F$, where $\mathrm{se}_f$ is the standard error of family $f$.
\item The worst-scenario loss of Table~\ref{tab:worst} carries a jackknife standard error over seeds (Appendix~\ref{app:allocation}).
\item The timing errors of Tables~\ref{tab:cost} and~\ref{tab:cost-families} are over the timed items that Appendix~\ref{app:embed} names.
\item The two-attempt shares of Table~\ref{tab:success} take a pair of seeds as the unit.
\end{itemize}

The MLAgentBench-Kaggle, TravelPlanner, and GPQA Diamond families rest on the smallest number of seeds, with 10 seeds per family.
The same number of seeds is used on SuperGPQA, SciBench, and TheoremQA. Among these families, the standard error of the MLAgentBench-Kaggle family is the largest, because a seed's value there is the mean over only 24 loops.
A loop of that family returns the last script that ran, so that the loop scores zero while no script has run. A script that overfits also scores near zero.
As a result, the quality of a single loop at the budget has a standard deviation over seeds of 20 to 30 percentage points. Such a standard deviation occurs in several scenarios of the two image tasks and of house-price.
We observe that the seed values vary about as much as means of independent loops would vary. This spread therefore comes from those single-loop outcomes and not from the hidden split that each seed draws independently.
The rounds of the best budget per scenario carry a standard error only on ARC-AGI, BigCodeBench-Hard, and the four question-answering families.
On these families, the scenarios of a seed hold different numbers of loops, since the loops whose first attempt left nothing to edit are left out. A seed's mean round therefore varies with those numbers of loops.
Let $v_1, \dots, v_k$ denote the values of $k$ seeds, and let $\bar v$ denote their mean. The standard error is
\begin{equation}
\label{eq:se}
  \mathrm{se} \;=\; \sqrt{\frac{1}{k(k-1)}\sum_{i=1}^{k}(v_i - \bar v)^2}
  \;=\; \frac{s}{\sqrt{k}}, \qquad
  s^2 = \frac{1}{k-1}\sum_{i=1}^{k}(v_i - \bar v)^2 .
\end{equation}
The seeds of a family are independent, so the mean of $k$ seeds has variance
$\sigma^2/k$, where $\sigma$ is the standard deviation of a single seed. Equation~\eqref{eq:se}
estimates $\sigma/\sqrt{k}$ by putting the sample standard deviation $s$ in place of
$\sigma$. The standard error therefore measures how much the reported mean would change if
the family were run again with fresh seeds, and it decreases as $1/\sqrt{k}$. In contrast, the standard
deviation $s$ measures how far single seeds differ from each other,
and it does not decrease as seeds are added. A difference between two rules is computed seed by
seed, since both rules stop the same trajectories. The standard error of the difference then follows
from those $k$ differences by \eqref{eq:se}. A family with few seeds gives a poor estimate of $\sigma$, since \eqref{eq:se} then
rests on only $k-1$ degrees of freedom. On the 6 families with 10 seeds named above, the estimate has 9 degrees of freedom.
The four controller families, BigCodeBench-Hard, and ARC-AGI have 20 seeds each, which gives 19 degrees of freedom.

\begin{figure}[H]
\centering
\includegraphics[width=0.76\linewidth]{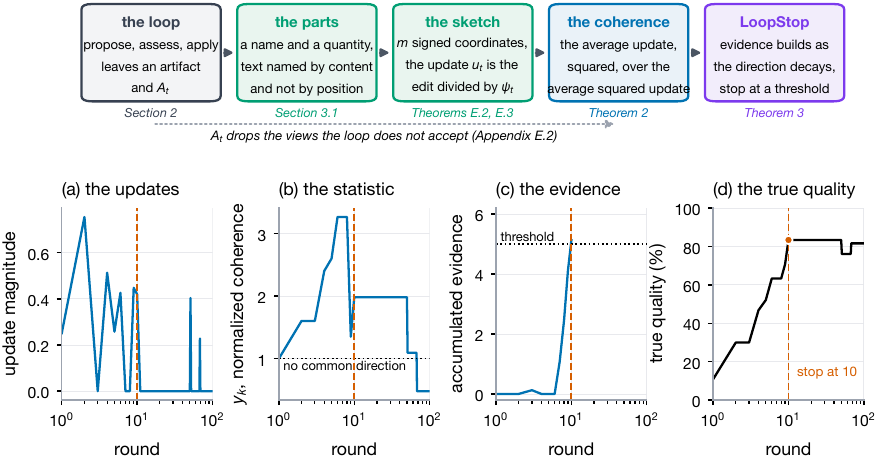}
\caption{From an artifact to the stopping round. \emph{Top.} The five stages and the result
governing each stage. \emph{Bottom.} A single cruise-control loop, with the update magnitudes, $y_k$, the
sum $\Lambda_t$ against its threshold, and the true quality, with the round on a
logarithmic axis.}
\label{fig:pipeline}
\end{figure}

\subsection{The Loops in Detail}
The true quality of each family is defined in Table~\ref{tab:quality}, and the scoring holds
it out from every role. Figure~\ref{fig:pipeline} follows a single cruise-control loop
from its artifact to the round at which \loopstop{} stops it. Every scenario of all the families is
listed in Table~\ref{tab:loops} with the model in every role, the rounds per
trajectory, and the seeds per scenario. Appendix~\ref{app:scenarios} repeats
Figure~\ref{fig:quality} for every scenario. The cart-pole and ARC-AGI loops ran on a
cluster of GH200 nodes with Qwen3.5 served by vLLM, with thinking off and the model's own
sampling settings. The two models ran on one or two GPUs of a single node, and every
loop of a family ran at once. The ship-heading and two-mass spring loops ran on
the same cluster with both models on a single GPU. The loops of TravelPlanner and the four question-answering families ran in the same way.

\textbf{Ship heading and two-mass spring.} The two families run the controller harness
of cart-pole under its 10 scenarios for $100$ rounds and $20$ seeds. The \emph{ship
heading} family tunes the three gains of a heading autopilot through a course change in a steady beam wind.
The autopilot is a feedback on the heading
error, the turn rate, and the accumulated error. The ship follows Nomoto's first-order
yaw model, $\dot\psi = \omega$ and $T\dot \omega = -\omega + K\delta$, with the heading $\psi$,
the turn rate $\omega$, and the rudder angle $\delta$. The constants are $K = 0.25$ per second and $T = 10$ seconds.
The \emph{two-mass spring} family tunes the
five gains of a state feedback with integral action for the two-mass-spring benchmark of
robust control. In this benchmark a motor drives a cart that moves a load through a
spring with little damping. The sensor on the load and the actuator on the cart are therefore not collocated, and
a load-position gain that is too high excites the spring. In both families the hidden
quality is the ratio of the best achievable expected cost to the expected cost of the tuned controller, as on
cruise control and cart-pole. The visible report is a simulated maneuver, and the
simulation-based evaluator judges that report on a full and on a narrow criterion.

\textbf{ARC-AGI.} The family runs all $400$ tasks of the benchmark's public evaluation
set with no screen on their difficulty. The loops whose first grid is already
perfect therefore stay in the family. A later round can still lower the quality of a perfect grid, so the rules can differ on these loops. A loop whose first
attempt gives no grid ends at round $0$ in most cases and is then left out. The generator produced no usable
grid at round $0$ on $3{,}170$ of the $48{,}000$ loops, which the rows record as a failed
first attempt. The $3{,}166$ loops among them that end at round $0$ carry no trajectory, which leaves the $44{,}834$ loops of
Table~\ref{tab:ablate}. Such loops are most frequent on the no-evaluator
scenario of the smaller generator, with $678$ of $8{,}000$. The other $4$ loops hold an empty grid at round $0$, continue from round $1$ and stay in the family.

\textbf{BigCodeBench-Hard.} The family runs every task of the hard split of BigCodeBench
whose test suite runs in the sandbox with the benchmark's own solution, which is $112$ of its $148$
tasks. The hard split allows improvement without a screen on difficulty, since a quarter of the loops
start perfect and a third of the loops start at zero. The loops that start perfect stay
in the family, and a later round can still lower the quality of a perfect file.

\textbf{MLAgentBench-Kaggle.} The family runs the 6 Kaggle tasks of that benchmark.
The two classic tasks are house-price and spaceship-titanic, and the two tasks whose data are
tables or text are parkinsons-disease and feedback. The remaining two tasks are the image tasks
fathomnet, which labels sea-floor animals in underwater images over $290$ categories, and
identify-contrails, which segments aviation contrails in satellite images. The
benchmark's 7 tasks outside its Kaggle group, which train a language, vision, or graph
model or ask for faster code, are left out. Each seed holds out a fifth of a task's
training rows as the hidden rows on which the quality is scored. The hidden rows are drawn independently for each seed,
by patient on parkinsons-disease, by image on fathomnet, and by record on
identify-contrails. The script sees the other four fifths as its training files. A
tabular script scores in seconds on a CPU. An image script trains its model on a GPU
within a time limit, which is 20 minutes on fathomnet and 30 minutes on identify-contrails.
A script that exceeds the limit counts as a script that did not run. The artifact of the family is the editable section
of the benchmark's starter script. This section must define the fitted
model and, depending on the task, the feature function and the printed scores. The scaffold around the section loads the data, prints the
scores, and produces the submission file from the predictions of the model on the hidden
rows.
Claude Haiku 4.5 fills every role through its command-line interface with a thinking
budget of $1{,}024$ tokens and no tools. Under no evaluator and under the inspector every
change is applied, and the harness records whether the composed script ran to completion.
The harness observes this outcome without the hidden rows. The artifact that the harness holds at a round is the last script that ran, as a deployed harness
keeps its last working version. Any rule therefore returns that script, and the quality is $0$ while no script has run. The sketch observes the composed script of each round, including a script that failed to run. These scripts are therefore observed by every rule as well. The quality curves of this family show the quality of
the held script. The validation check and the model evaluator can also hold a script that did not run. The model evaluator accepts some such scripts, and the held script failed when two loops under the validation check were continued after an interruption. Under these two evaluators the policy changes $4$ of \loopstop{}'s stops, which are all on identify-contrails. Without this policy, $42$ of \loopstop{}'s $240$ stops
would return a script that did not run. A form of this family in which the loop produced
the whole script again was run first with the Qwen3.5 generator. Of its proposals, 6 percent
ran to a submission, so its quality measured whole-file generation instead of the loop.
This form of the family is not reported.

\textbf{TravelPlanner.} The family runs the loop harness with Qwen3.5 under the 6
scenarios of ARC-AGI for $60$ rounds and $10$ seeds. These scenarios are no evaluator at 4B and 9B, and the 9B generator with a model
evaluator or an inspector at 4B and 9B. In \emph{TravelPlanner}
\citep{xie2024travelplanner} the artifact is a multi-day travel plan for a query of the
benchmark's validation set of $180$ queries. The quality is the share of the
benchmark's constraints that the plan passes under the benchmark's checker, which no role sees. The
quality increases over the early rounds and then holds or increases slowly.

\textbf{GPQA Diamond.} The family runs the same harness under the same 6 scenarios for
$60$ rounds and $10$ seeds. In \emph{GPQA Diamond} \citep{rein2024gpqa} the artifact is a
solution to a graduate-level science question with four options. The family covers all $198$ questions with
the options shuffled per question, and the quality is $1$ if the chosen option is the hidden
answer. As on TravelPlanner, the mean quality over the scenarios increases over the early rounds and then holds or
increases slowly. The two inspector scenarios end below the quality of their first attempt.

\textbf{SuperGPQA.} The family runs the GPQA Diamond harness under its 6 scenarios on SuperGPQA
\citep{du2025supergpqa} for $60$ rounds and $10$ seeds. SuperGPQA holds $26{,}529$
graduate-level questions over $13$ disciplines, $72$ fields, and $285$ subfields, and most of these questions
have 10 options. The $164$ questions whose text refers to a figure that the dataset does not
include are left out, since a text-only model cannot see what they ask about. Every
discipline and difficulty level is kept. From the remaining questions, $54$ questions per discipline are
drawn with a fixed random seed. A single random permutation then keeps $700$ of these questions, which
leaves $53$ questions in two disciplines. The options are shuffled per question and seed, and
the quality is $1$ if the chosen option is the hidden answer. The dataset's license is ODC-BY. We observe that only the 9B model-evaluator
scenario increases the quality. The two inspector scenarios decrease it, and the other three scenarios hold it. The mean
quality over the scenarios is therefore highest at the first attempt. Every quality-blind rule of Table~\ref{tab:main} achieves at most the quality of the first attempt on this family.

\textbf{SciBench.} The family runs the GPQA Diamond harness under its 6 scenarios on the textbook set of
SciBench \citep{wang2024scibench} for $60$ rounds and $10$ seeds. This set collects college-level
problems in physics, chemistry, and mathematics from $10$ textbooks, and each problem has a numerical
answer. The family keeps all $580$ problems of this set in the benchmark's public release. Of these problems, $417$ state the unit of
their answer and $163$ ask for a plain number. The artifact is a solution that ends in a number, which multiplies the
unit if the problem states one. The quality is $1$ if that number differs from the hidden reference by at most $5\%$ of the larger of their two magnitudes, which
is the benchmark's own rule. The dataset's license is MIT. The quality increases over the
first $10$ to $20$ rounds and then holds or decreases slightly up to the budget.

\textbf{TheoremQA.} The family runs the same harness under the same 6 scenarios on TheoremQA
\citep{chen2023theoremqa} for $60$ rounds and $10$ seeds. The $800$ questions of TheoremQA are each
answered by applying a theorem. The questions cover mathematics, physics, and electrical engineering,
together with computer science and finance. The $73$ questions whose answer is a list are left out, since
the artifact holds a single answer. The questions that come with a picture, which
a text-only model cannot see, are also left out. These removals leave $688$ questions, and every topic and theorem is
kept. The quality follows the benchmark's own scoring. Under that scoring, an integer
answer scores $1$ if it rounds to the hidden reference, and a real-valued answer scores $1$ if it is within $4\%$ of the reference. A
truth value or an option scores $1$ if it equals the reference. The dataset's license is MIT. The quality increases over
the first $10$ to $20$ rounds and then holds or decreases slightly.

\begin{table}[H]
\centering
\footnotesize
\caption{The true quality of each family, which is held out from every role of the loop.}
\label{tab:quality}
\setlength{\tabcolsep}{5pt}
\begin{tabular}{l>{\leavevmode}p{10.2cm}}
\toprule
Family & True quality \\
\midrule
cart-pole & the best achievable expected cost of balancing the pole over the expected cost that the tuned controller achieves, over random starting deviations that no role sees, and zero for a controller whose oscillations do not decay \\
cruise control & the best achievable expected cost of a drive over the expected cost that the tuned controller achieves, over random starting deviations that no role sees, so that $1$ is the quality of the best possible controller, and zero for a controller whose oscillations do not decay \\
ship heading & the best achievable expected cost over the expected cost that the tuned autopilot achieves, over random deviations of the heading error, the turn rate, and the accumulated error that no role sees, and zero for an autopilot whose oscillations do not decay \\
two-mass spring & the best achievable expected cost over the expected cost that the tuned controller achieves, over random deviations of the positions and speeds of both carts and of the accumulated load error that no role sees, and zero for a controller whose oscillations do not decay \\
ARC-AGI & the share of cells of the output grid that match the hidden answer, over the larger of the two grid areas, so that a grid of the wrong size loses every cell that it lacks or adds, and a grid that copies the test input unchanged scores $55.4\%$ on average over the $400$ tasks \\
BigCodeBench-Hard & the share of the tests outside a visible part of $0.4$ of the tests, rounded to a whole number of tests, that the repaired file passes. The generator sees the results on the visible part, except under the inspector, where it sees the instruction alone. The visible-tests evaluator decides on those results, and the model evaluator and the inspector see only source files \\
MLAgentBench-Kaggle & the score of the script's predictions on the hidden fifth of the rows, namely the accuracy on spaceship-titanic, one minus the share that remains of a constant predictor's error on house-price (absolute error against the median) and feedback (root mean squared error against the mean over the six scores), and one minus the SMAPE share on parkinsons-disease with one added to every rating and prediction, each floored at zero, and on the hidden images or records the mean average precision at twenty of the predicted category list on fathomnet and the mean Dice coefficient of the predicted mask on identify-contrails \\
TravelPlanner & the share of the constraints that apply to the query, namely the benchmark's commonsense constraints and the hard constraints that the query states, which the plan passes under the benchmark's own checker \\
GPQA Diamond & $1$ if the option that the final answer chooses is the hidden correct option, and $0$ otherwise \\
SuperGPQA & $1$ if the option that the final answer chooses is the hidden correct option, and $0$ otherwise \\
SciBench & $1$ if the final answer differs from the hidden reference by at most $5\%$ of the larger of their two magnitudes, and $0$ otherwise \\
TheoremQA & $1$ if the final answer equals the hidden reference, where an integer answer is rounded and a real-valued answer may differ by $4\%$, and $0$ otherwise \\
\bottomrule
\end{tabular}
\end{table}

{\scriptsize
\setlength{\tabcolsep}{1.6pt}
\setlength{\LTcapwidth}{\linewidth}
\begin{longtable}{ll>{\leavevmode}p{2.7cm}>{\leavevmode}p{3.7cm}cc}
\caption{The loops and the model in every role, with thinking off in every Qwen3.5
call. The true quality is held out from every role. Rounds are per trajectory and seeds
are per scenario, and a row with two generators holds a scenario per generator. A trajectory ending at round $0$ because its first attempt leaves nothing to edit is left out of
every loop total and score. Only the shares solved on ARC-AGI in Table~\ref{tab:success} count it as a failed attempt. On ARC-AGI such a trajectory arises if the model's first reply holds no grid.}
\label{tab:loops} \\
\toprule
Family & Scenario & Generator & Evaluator & Rounds & Seeds \\
\midrule
\endfirsthead
\toprule
Family & Scenario & Generator & Evaluator & Rounds & Seeds \\
\midrule
\endhead
\bottomrule
\endlastfoot
\multirow{4}{*}{cart-pole} & no evaluator & Qwen3.5 9B or 4B & none, every proposal applied & 100 & 20 \\
 & simulation-based evaluator & Qwen3.5 9B or 4B & a simulated tilt response scored by recovery time, cart travel, and peak force, which is the full criterion, or by recovery time and cart travel alone, which is the narrow criterion & 100 & 20 \\
 & model evaluator & Qwen3.5 9B & Qwen3.5 9B or 4B, shown both settings and their simulated responses & 100 & 20 \\
 & inspector & Qwen3.5 9B, which also applies the fix & Qwen3.5 9B or 4B, names a gain, a direction, and a magnitude & 100 & 20 \\
\midrule
\multirow{4}{*}{cruise control} & no evaluator & Qwen3.5 4B or 9B & none, every proposal applied & 100 & 20 \\
 & simulation-based evaluator & Qwen3.5 4B or 9B & a single simulated drive scored by how fast the car recovers, how much it overshoots, and how hard it accelerates, which is the full criterion, or by the first two alone, which is the narrow criterion & 100 & 20 \\
 & model evaluator & Qwen3.5 9B & Qwen3.5 9B or 4B, shown both settings and their simulated responses & 100 & 20 \\
 & inspector & Qwen3.5 9B, which also applies the fix & Qwen3.5 9B or 4B, names a gain, a direction, and a magnitude & 100 & 20 \\
\midrule
\multirow{4}{*}{ship heading} & no evaluator & Qwen3.5 9B or 4B & none, every proposal applied & 100 & 20 \\
 & simulation-based evaluator & Qwen3.5 9B or 4B & a simulated course change in a beam wind scored by settling time, overshoot, and peak rudder angle, which is the full criterion, or by settling time and overshoot alone, which is the narrow criterion & 100 & 20 \\
 & model evaluator & Qwen3.5 9B & Qwen3.5 9B or 4B, shown both settings and their simulated responses & 100 & 20 \\
 & inspector & Qwen3.5 9B, which also applies the fix & Qwen3.5 9B or 4B, names a gain, a direction, and a magnitude & 100 & 20 \\
\midrule
\multirow{4}{*}{two-mass spring} & no evaluator & Qwen3.5 9B or 4B & none, every proposal applied & 100 & 20 \\
 & simulation-based evaluator & Qwen3.5 9B or 4B & a simulated move of the load against a steady push scored by settling time, overshoot, the remaining distance of a load that has not settled, and peak force, which is the full criterion, or by the same measures without peak force, which is the narrow criterion & 100 & 20 \\
 & model evaluator & Qwen3.5 9B & Qwen3.5 9B or 4B, shown both settings and their simulated responses & 100 & 20 \\
 & inspector & Qwen3.5 9B, which also applies the fix & Qwen3.5 9B or 4B, names a gain, a direction, and a magnitude & 100 & 20 \\
\midrule
\multirow{3}{*}{ARC-AGI} & no evaluator & Qwen3.5 9B or 4B & none & 60 & 20 \\
 & model evaluator & Qwen3.5 9B & Qwen3.5 9B or 4B, shown the examples and both grids & 60 & 20 \\
 & inspector & Qwen3.5 9B, which also applies the fix & Qwen3.5 9B or 4B, names a region and what is wrong there & 60 & 20 \\
\midrule
\multirow{4}{*}{BigCodeBench-Hard} & no evaluator & Qwen3.5 9B or 4B, shown the results of the visible tests & none, every proposal applied & 60 & 20 \\
 & visible tests & Qwen3.5 9B or 4B, shown the results of the visible tests & a check that keeps a change only when more of the visible tests, about two fifths of the tests, pass & 60 & 20 \\
 & model evaluator & Qwen3.5 9B, shown the results of the visible tests & Qwen3.5 9B, shown both source files & 60 & 20 \\
 & inspector & Qwen3.5 9B, which also applies the fix & Qwen3.5 9B, names a problem & 60 & 20 \\
\midrule
\multirow{4}{*}{MLAgentBench-Kaggle} & no evaluator & Claude Haiku 4.5, shown what the script printed & none, every proposal applied, the last script that ran held & 60 & 10 \\
 & validation check & Claude Haiku 4.5, shown what the script printed & a check that keeps a section only when its script runs and prints a validation score, which must exceed the kept one's if the kept script ran and printed one & 60 & 10 \\
 & model evaluator & Claude Haiku 4.5 & Claude Haiku 4.5, shown both sections and what the script printed with each & 60 & 10 \\
 & inspector & Claude Haiku 4.5, which also applies the fix & Claude Haiku 4.5, names a problem, the last script that ran held & 60 & 10 \\
\midrule
\multirow{3}{*}{TravelPlanner} & no evaluator & Qwen3.5 9B or 4B & none, every proposal applied & 60 & 10 \\
 & model evaluator & Qwen3.5 9B & Qwen3.5 9B or 4B, shown the query, its reference information, and both plans & 60 & 10 \\
 & inspector & Qwen3.5 9B, which also applies the fix & Qwen3.5 9B or 4B, names the one thing most wrong with the plan & 60 & 10 \\
\midrule
\multirow{3}{*}{GPQA Diamond} & no evaluator & Qwen3.5 9B or 4B & none, every proposal applied & 60 & 10 \\
 & model evaluator & Qwen3.5 9B & Qwen3.5 9B or 4B, shown the question and both answers & 60 & 10 \\
 & inspector & Qwen3.5 9B, which also applies the fix & Qwen3.5 9B or 4B, names a problem or judges the answer correct & 60 & 10 \\
\midrule
\multirow{3}{*}{SuperGPQA} & no evaluator & Qwen3.5 9B or 4B & none, every proposal applied & 60 & 10 \\
 & model evaluator & Qwen3.5 9B & Qwen3.5 9B or 4B, shown the question and both answers & 60 & 10 \\
 & inspector & Qwen3.5 9B, which also applies the fix & Qwen3.5 9B or 4B, names a problem or judges the answer correct & 60 & 10 \\
\midrule
\multirow{3}{*}{SciBench} & no evaluator & Qwen3.5 9B or 4B & none, every proposal applied & 60 & 10 \\
 & model evaluator & Qwen3.5 9B & Qwen3.5 9B or 4B, shown the question and both answers & 60 & 10 \\
 & inspector & Qwen3.5 9B, which also applies the fix & Qwen3.5 9B or 4B, names a problem or judges the answer correct & 60 & 10 \\
\midrule
\multirow{3}{*}{TheoremQA} & no evaluator & Qwen3.5 9B or 4B & none, every proposal applied & 60 & 10 \\
 & model evaluator & Qwen3.5 9B & Qwen3.5 9B or 4B, shown the question and both answers & 60 & 10 \\
 & inspector & Qwen3.5 9B, which also applies the fix & Qwen3.5 9B or 4B, names a problem or judges the answer correct & 60 & 10 \\
\end{longtable}
}

\subsection{The Two Settings and the Sketch}
\label{app:settings}
The memory and the
tolerated delay used in every experiment of the paper are given in Table~\ref{tab:settings}. The five constants of
Algorithm~\ref{alg:stop} follow from the two settings by \eqref{eq:derived}, as
Appendix~\ref{app:constants} derives, and nothing else in the algorithm is chosen. The sketch has
dimension $m = 256$. A text artifact is split into the single tokens of the regular
expression \verb![A-Za-z_][A-Za-z_0-9]*|\d+|[^\sA-Za-z_0-9]!. The first alternative of this expression matches a run of
letters, digits, and underscores that starts with a letter or an underscore. The other two alternatives match runs of
digits and single characters that are not white space. The update is divided by the square root of the mean number of parts of the
two artifacts, as Theorem~\ref{pr:diff} suggests. A numeric coordinate $v$ enters the
sketch as $\operatorname{sign}(v)\log(1+|v|/s)$ with $s$ being its magnitude at the start. As a result,
a change by a given factor of the starting magnitude changes the sketch by the same amount for every entry.
Appendix~\ref{app:selection} records which of these choices were made on the data.
Algorithm~\ref{alg:family} uses a minimum of 10 rejected rounds and a threshold of
$1/2$ on $\varphi$. This threshold is the average of the values $0$ and $1$ of the two cases of Appendix~\ref{app:rule}.

\begin{table}[H]
\centering
\footnotesize
\caption{The two settings of \loopstop{}, the value used in every experiment, and what fixes it.}
\label{tab:settings}
\setlength{\tabcolsep}{0.8pt}
\begin{tabular}{p{2.6cm}p{2.2cm}p{7.2cm}}
\toprule
Setting & Value used & Fixed by \\
\midrule
memory $\mem$ & 5 changes & the number of changes that the statistic should average, which is a few \\
tolerated delay $D$ & 4 rounds & the rounds that the deployment tolerates after a loop that has demonstrated a direction settles, at the smallest value at which no single round can reach the threshold at the memory used \\
\bottomrule
\end{tabular}
\end{table}

\subsection{The Thresholds, Fixed Once and Cross-Fitted}
\label{app:rules}
Every baseline of Table~\ref{tab:main} has a single free threshold chosen from a
grid. Table~\ref{tab:main} gives each rule the value fixed once for every family. This value is the
grid value that maximizes the mean over all the families of the quality achieved, with each
family counted once. A rule would carry this value to a new family. \loopstop{}'s
memory and tolerated delay are design choices that are not tuned for the highest quality, as Appendix~\ref{app:settings} states.
Figure~\ref{fig:sweep} shows what every other grid point gives. Table~\ref{tab:crossfit}
instead chooses each baseline's threshold for each scenario on the trajectories
of the other scenarios of the same family and scores it on the scenario held out. The
value chosen there is the grid value that minimizes the mean over those trajectories of
$1 - q_t + 0.002\,t$. Here $t$ is the round at which the rule stops the loop, and $q_t$ is
the true quality achieved on the scale from $0$ to $1$. The charge $0.002$ is the cost of a round, which equals $0.2$ percentage points of quality. A rule that does not stop the loop
therefore pays $20$ percentage points for its 100 rounds. The charge enters that choice alone, since
the thresholds of Table~\ref{tab:main} are chosen with
no charge on the rounds. The design choices of \loopstop{} involve no charge either. Table~\ref{tab:rules}
lists the fixed settings of every rule, its grid, and the value used in Table~\ref{tab:main}.
The threshold chosen on each of the 10 folds of the cruise-control family is also given there.

\begin{table}[H]
\raggedright
\caption{Table~\ref{tab:main} with every baseline's threshold chosen on the other
scenarios of its family and applied to the scenario held out. Rounds used and quality
achieved are means over the seeds of each family with the standard error.
\loopstop{}, bold, and underlining are as in Table~\ref{tab:main}. The best budget per scenario uses the true quality, which no quality-blind rule observes. A rule can exceed this reference, since the reference stops every loop of a scenario at the same round.}
\label{tab:crossfit}
\fontsize{7pt}{8pt}\selectfont
\setlength{\tabcolsep}{0.85pt}
\begin{tabular*}{\linewidth}{@{\extracolsep{\fill}}l*{4}{c}@{}>{\vline}c@{}*{8}{c}@{}}
\toprule
 & \multicolumn{4}{c}{Fixed-budget references} & \multicolumn{1}{@{}c@{}}{} & \multicolumn{8}{c}{Adaptive quality-blind rules} \\
\cmidrule(lr){2-5}\cmidrule(lr){7-14}
 & \multicolumn{2}{c}{Run to budget} & \multicolumn{2}{c}{\begin{tabular}[b]{@{}c@{}}Best budget\\per scenario\end{tabular}} & \multicolumn{1}{@{}c@{}}{} & \multicolumn{2}{c}{PoR} & \multicolumn{2}{c}{PoU} & \multicolumn{2}{c}{RLF} & \multicolumn{2}{c}{\textsc{LoopStop}} \\
\cmidrule(lr){2-3}\cmidrule(lr){4-5}\cmidrule(lr){7-8}\cmidrule(lr){9-10}\cmidrule(lr){11-12}\cmidrule(lr){13-14}
Family & Rounds & \begin{tabular}[b]{@{}c@{}}Quality\\(\%)\end{tabular} & Rounds & \begin{tabular}[b]{@{}c@{}}Quality\\(\%)\end{tabular} &  & Rounds & \begin{tabular}[b]{@{}c@{}}Quality\\(\%)\end{tabular} & Rounds & \begin{tabular}[b]{@{}c@{}}Quality\\(\%)\end{tabular} & Rounds & \begin{tabular}[b]{@{}c@{}}Quality\\(\%)\end{tabular} & Rounds & \begin{tabular}[b]{@{}c@{}}Quality\\(\%)\end{tabular} \\
\midrule
Cart-pole & 100\tse{0.0} & 20.4\tse{1.6} & 30.1\tse{0.0} & 33.5\tse{1.6} &  & 49.5\tse{0.7} & 19.3\tse{0.9} & 43.2\tse{0.8} & 20.9\tse{1.3} & 6.2\tse{0.5} & 20.7\tse{1.2} & 26.1\tse{1.0} & \textbf{27.8}\tse{1.7} \\
Cruise control & 100\tse{0.0} & 39.3\tse{1.1} & 18.2\tse{0.0} & 59.7\tse{1.5} &  & 58.0\tse{0.9} & 39.6\tse{0.9} & 54.4\tse{0.9} & 37.5\tse{1.1} & 21.1\tse{1.4} & 35.3\tse{1.6} & 16.2\tse{0.4} & \textbf{51.9}\tse{1.6} \\
Ship heading & 100\tse{0.0} & 31.2\tse{0.9} & 58.8\tse{0.0} & 40.5\tse{1.3} &  & 61.4\tse{0.9} & 24.1\tse{1.0} & 57.0\tse{0.7} & 24.4\tse{0.8} & 17.0\tse{1.6} & 18.6\tse{1.1} & 47.7\tse{1.7} & \textbf{33.4}\tse{1.5} \\
Two-mass spring & 100\tse{0.0} & 31.6\tse{0.7} & 56.1\tse{0.0} & 43.1\tse{1.0} &  & 63.0\tse{0.7} & 27.2\tse{0.8} & 60.1\tse{0.8} & 27.9\tse{0.8} & 15.4\tse{1.4} & 24.3\tse{1.0} & 39.5\tse{1.4} & \textbf{35.4}\tse{1.0} \\
ARC-AGI & 60.0\tse{0.0} & 65.0\tse{0.1} & 9.0\tse{0.0} & 65.4\tse{0.1} &  & 39.8\tse{0.1} & 64.9\tse{0.1} & 32.8\tse{0.4} & \textbf{65.7}\tse{0.1} & 5.0\tse{0.0} & 65.2\tse{0.1} & 22.9\tse{0.1} & \underline{65.6}\tse{0.1} \\
BigCodeBench-Hard & 60.0\tse{0.0} & 57.9\tse{0.1} & 39.5\tse{0.0} & 58.8\tse{0.2} &  & 36.9\tse{0.1} & 56.0\tse{0.2} & 34.5\tse{0.1} & \textbf{58.8}\tse{0.2} & 5.1\tse{0.0} & 54.1\tse{0.2} & 28.4\tse{0.1} & 58.4\tse{0.2} \\
MLAgentBench-Kaggle & 60.0\tse{0.0} & 47.2\tse{0.8} & 41.8\tse{0.0} & 49.4\tse{0.5} &  & 39.4\tse{0.4} & 45.6\tse{0.9} & 29.8\tse{0.6} & 46.7\tse{0.8} & 6.8\tse{0.3} & 44.5\tse{1.0} & 24.8\tse{0.7} & \textbf{48.0}\tse{0.9} \\
TravelPlanner & 60.0\tse{0.0} & 62.3\tse{0.1} & 42.5\tse{0.0} & 62.5\tse{0.1} &  & 42.9\tse{0.0} & 60.5\tse{0.1} & 32.9\tse{0.1} & \textbf{62.5}\tse{0.1} & 5.1\tse{0.0} & 59.6\tse{0.1} & 19.5\tse{0.0} & 62.3\tse{0.1} \\
GPQA Diamond & 60.0\tse{0.0} & 67.0\tse{0.2} & 26.3\tse{0.0} & 68.4\tse{0.4} &  & 28.6\tse{0.1} & \underline{67.4}\tse{0.3} & 20.4\tse{0.1} & 66.4\tse{0.3} & 5.0\tse{0.0} & 65.5\tse{0.4} & 18.6\tse{0.1} & \textbf{67.6}\tse{0.4} \\
SuperGPQA & 60.0\tse{0.0} & 41.6\tse{0.3} & 27.3\tse{0.0} & 42.7\tse{0.3} &  & 28.8\tse{0.0} & \textbf{42.3}\tse{0.3} & 25.0\tse{0.1} & \underline{42.2}\tse{0.2} & 5.0\tse{0.0} & 41.4\tse{0.2} & 18.8\tse{0.0} & \underline{42.2}\tse{0.3} \\
SciBench & 60.0\tse{0.0} & 66.4\tse{0.2} & 44.3\tse{0.0} & 67.0\tse{0.1} &  & 29.1\tse{0.0} & 66.3\tse{0.1} & 31.7\tse{0.0} & \textbf{66.6}\tse{0.1} & 5.0\tse{0.0} & 65.3\tse{0.2} & 20.2\tse{0.0} & 66.3\tse{0.1} \\
TheoremQA & 60.0\tse{0.0} & 69.9\tse{0.1} & 29.5\tse{0.0} & 70.6\tse{0.1} &  & 28.8\tse{0.0} & \underline{70.0}\tse{0.1} & 30.1\tse{0.1} & 70.0\tse{0.2} & 5.0\tse{0.0} & 68.8\tse{0.2} & 20.4\tse{0.0} & \textbf{70.2}\tse{0.2} \\
\midrule
\textbf{Mean} & 73.3\tse{0.0} & 50.0\tse{0.2} & 35.3\tse{0.0} & 55.2\tse{0.2} &  & 42.2\tse{0.1} & 48.6\tse{0.2} & 37.7\tse{0.2} & 49.1\tse{0.2} & 8.5\tse{0.2} & 46.9\tse{0.2} & 25.3\tse{0.2} & \textbf{52.4}\tse{0.3} \\
\bottomrule
\end{tabular*}
\end{table}

\begin{table}[H]
\centering
\scriptsize
\caption{Every rule of Tables~\ref{tab:main}, \ref{tab:ablate}, and~\ref{tab:percond},
with its settings and its grid. The table also gives the threshold used in Table~\ref{tab:main} and the
threshold chosen on each fold of Table~\ref{tab:crossfit}, which holds out the scenario
named. The columns are the 10 cruise-control scenarios of Table~\ref{tab:loops}, namely none,
the simulation-based evaluator on the full and on the narrow criterion, the model evaluator, and
the inspector. In the column names, 4B or 9B names the generator on the first three kinds of scenario and the evaluator on
the last two kinds.}
\label{tab:rules}
\setlength{\tabcolsep}{1.0pt}
\begin{tabular}{p{2.0cm}p{2.5cm}p{1.4cm}ccccccccccc}
\toprule
 & & & & \multicolumn{10}{c}{Threshold chosen with the scenario held out} \\
\cmidrule(lr){5-14}
Rule & Fixed settings & Grid & Used & \shortstack{None\\4B} & \shortstack{None\\9B} & \shortstack{Full\\4B} & \shortstack{Full\\9B} & \shortstack{Narrow\\4B} & \shortstack{Narrow\\9B} & \shortstack{Model\\4B} & \shortstack{Model\\9B} & \shortstack{Inspector\\4B} & \shortstack{Inspector\\9B} \\
\midrule
patience on rejections {\tiny\citep{openhands2026stuck}} & none & consecutive rounds with $A_t = 0$, 3, 5, 8, 10, 15, 20, 30, or 50 & 50 & 8 & 8 & 8 & 8 & 8 & 10 & 8 & 8 & 8 & 8 \\
patience on update magnitude {\tiny\citep{shrivastava2026semantic}} & an update counts when its magnitude is at most $0.05$ of the largest so far & consecutive such rounds, 3, 5, 8, 10, 15, 20, or 30 & 30 & 8 & 8 & 8 & 8 & 8 & 10 & 5 & 8 & 8 & 8 \\
run-length filter on $y_t$ {\tiny\citep{adams2007bayesian}} & the coherence $y_t = \coh_t/\rest_t$ of Section~\ref{sec:coherence} computed over every round with $\forget = 1/2$, a Gamma emission whose shape is estimated from the update magnitudes, a hazard of $1/50$ per round, a warm-up of three rounds, run lengths kept up to $300$, and a stop once the run lengths below $15$ hold the posterior mass and their mean $y_t$ is below $1$ & posterior mass of 0.5, 0.7, 0.8, 0.9, or 0.95 & 0.5 & 0.5 & 0.5 & 0.5 & 0.5 & 0.5 & 0.5 & 0.5 & 0.5 & 0.5 & 0.5 \\
CUSUM on the accept decisions {\tiny\citep{page1954continuous}} & the accept rate $\nu_0$ estimated over the first five rounds, the alternative rate $\nu_1 = 0.3\,\nu_0$, and Page's sum of the log-likelihood ratio of each decision under $\nu_1$ against $\nu_0$ & threshold on the sum, 1, 2, 4, 6, 8, or 12 & 12 & 12 & 12 & 12 & 12 & 12 & 12 & 6 & 12 & 12 & 12 \\
\textsc{LoopStop} (ours), Algorithm~\ref{alg:stop} & $\mem = 5$ changes and $D = 4$ rounds, so $\forget = 2/3$, $\kappa = 3$, $\rho = 5/2$, and $\Lambda^* = 5$ & none, fixed & as left & \multicolumn{10}{c}{fixed} \\
\textsc{LoopStop} (ours) over a family of views, Algorithm~\ref{alg:family} & as \textsc{LoopStop}, with $n_0 = 10$ and the threshold $1/2$ on $\varphi$ & none, fixed & \multicolumn{10}{c}{fixed} \\
\bottomrule
\end{tabular}
\end{table}

\subsection{The Rules Compared}
\label{app:compared}
\emph{Run to the budget}, which is the first of the two references, spends every round
that the harness allows. Every rule that has not stopped by the budget returns the artifact of the last round, in the same way as running to the budget. Deployed agent frameworks operate in this way, since OpenHands,
AutoGen, and SWE-agent each stop at a limit on iterations, replies, or cost set by the framework
\citep{wang2025openhands, wu2023autogen, yang2024sweagent}. \emph{Patience on rejections}
stops after a tuned number of consecutive rounds with $A_t = 0$. A round has $A_t = 0$ if its proposal is rejected or fails, and also if the inspector names no problem. \emph{Patience on update magnitude} instead stops after a tuned number of consecutive rounds with a small relative update magnitude. A round counts if its update magnitude is at most a
fixed fraction of the largest update magnitude up to that round, once that largest magnitude is positive. Both rules are modeled on the stuck detector that OpenHands runs by default, which stops
on repeated actions and errors {\tiny\citep{openhands2026stuck}}. The
second rule adapts semantic early stopping \citep{shrivastava2026semantic}, which thresholds the cosine distance between model embeddings of consecutive
drafts. PoU applies this rule to the sketch, with the relative update magnitude in place of that distance and without the judge of the rule's other variant. \emph{Run-length filter} is the rule of \citet{adams2007bayesian} on the same
coherence, which keeps a posterior over the length of the current segment instead of a
two-state latent variable. In our implementation, RLF stops once two conditions hold. First, the posterior mass on segments shorter than $15$ rounds exceeds its threshold. Second, the coherence pooled over the suffixes of the last $15$ rounds averages below $1$. During the first $15$ rounds every segment is shorter than $15$ rounds, so the first condition holds at every threshold below $1$. RLF therefore stops most loops at the first round at which it can stop, and its results describe this variant. \emph{Rounds that changed nothing left unscored} of
Table~\ref{tab:ablate} is Algorithm~\ref{alg:stop} with the unchanged rounds left out of
the algorithm, as Appendix~\ref{app:ablation} states. Only the rounds that changed the
artifact then carry evidence, at the same threshold.

\clearpage
\section{Additional Results}
\label{app:results}

Appendices~\ref{app:after-peak} to~\ref{app:when-stop}
measure three properties of the stored loops. These appendices determine what the loops do after their peak, how far the
assumptions behind Sections~\ref{sec:coherence} and~\ref{sec:stop} hold, and when \loopstop{} stops. The appendices use the following terms. A \emph{change} is a round whose update $u_t$ is non-zero, and change $k$
is the $k$-th such round of its loop. A \emph{quality change} is a difference of more than
$1$ percentage point between the true quality of two consecutive rounds. A loop's \emph{best round} is the
first round whose quality is within $1$ percentage point of the loop's maximum. The \emph{settled} changes of
a loop are those made after its last quality change, so that no later round changes the quality by more than $1$ percentage point from the round before.
A change made at or before the best round of its loop is an \emph{improving} change. A table of these appendices that
averages over changes uses the changes $k \ge \mem$, whose statistic averages at least $\mem$
updates, unless the table states otherwise. Tables~\ref{tab:decline}, \ref{tab:windows}, \ref{tab:unrelated}, \ref{tab:resumed}, \ref{tab:meanratio}, \ref{tab:serial}, and~\ref{tab:delay-stop} give means over the loops, the changes, or the pairs of changes of a family or a scenario, with the standard error of the per-seed means. A Mean row averages all the families.

The subsections also use the quantities of Section~\ref{sec:stop}. The statistic $y_k$ of
change $k$ is the coherence of the recent updates divided by the noise level $\rest_{k-1}$.
Under the mean-ratio approximation, the mean of $y_k$ is $1$ if the updates share no direction and, after the first change, above $1$ if they share
a direction. Algorithm~\ref{alg:stop} resets the evidence $\Lambda_t$ to $0$ at each of the first $\mem$ changes. Every other round $t$ receives a score $X_t$ by
\eqref{eq:cusum-score}, and the algorithm accumulates these scores in $\Lambda_t$, which is floored at
$0$. The algorithm stops the loop once $\Lambda_t$ reaches the threshold $\Lambda^*$. The two settings of the algorithm
are the memory $\mem$, counted in changes, and the tolerated delay $D$, counted in rounds. The
baselines PoR, PoU, and RLF are defined in Section~\ref{sec:experiments}.

\subsection{The Loops After Their Peak}
\label{app:after-peak}
Appendices~\ref{app:decline} and~\ref{app:unrelated} measure the two opposite cases in
which the direction of the path and the change in quality have opposite signs.
Theorem~\ref{thm:limits} allows both cases, since a quality-blind rule observes only the path. In the first
case, updates that share a direction keep \loopstop{} running even while the quality decreases,
which is a coherent decrease. The second case is an improvement whose updates share no direction,
e.g., edits to unrelated parts of the artifact or a later improvement. Such an improvement
looks settled, so that \loopstop{} may stop before it. Appendix~\ref{app:remaining} precedes both measurements
with the quality that remains past the best round. Appendix~\ref{app:after-stop} then measures what the rounds after \loopstop{}'s stop achieve.

\subsubsection{The Quality Remaining past the Best Round}
\label{app:remaining}
\begin{figure}[H]
\centering
\includegraphics[width=\linewidth]{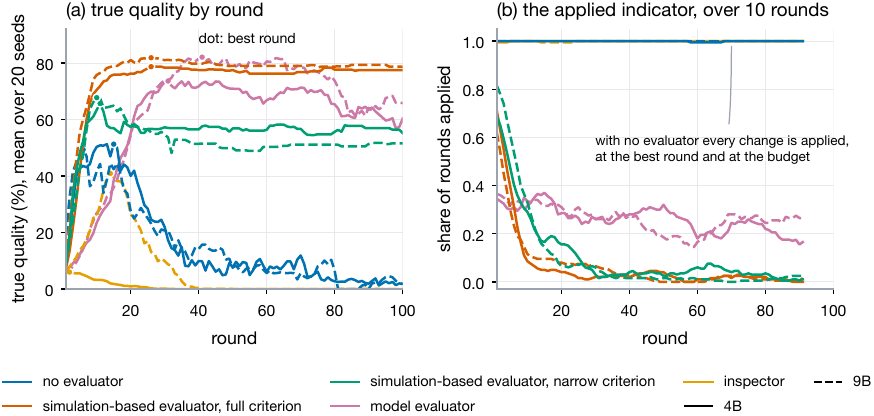}
\caption{Loops settle early, and on the no-evaluator scenarios the accept indicator does not
say so. \emph{(a)} True quality by round, mean over 20 seeds, best round marked.
\emph{(b)} Share of rounds applied, averaged over 10 rounds.}
\label{fig:problem}
\end{figure}

The quality that a loop keeps past its best round is the quality that a late stop gives up,
so it is drawn in Figure~\ref{fig:problem} for every cruise-control scenario.
We observe that past its best round every cruise-control scenario holds its quality, decreases moderately, or decreases to near zero. The two scenarios with a simulation-based evaluator on the full criterion hold their
level. For the smaller generator the quality goes from $78.7\%$ after $26$ rounds to $77.4\%$ after $100$ rounds.
The larger generator starts from $81.9\%$ and ends at $78.6\%$. Both scenarios on the narrow
criterion decrease further, from $65.7\%$ after $11$ rounds to $55.3\%$ and from $67.7\%$
after $10$ rounds to $51.6\%$. Under the model evaluator, the quality increases for the most rounds and then
decreases, from $73.6\%$ after $31$ rounds to $60.3\%$ and from $82.1\%$ after $41$ rounds to
$65.8\%$. The two inspector scenarios decrease to $0.0\%$, from $6.0\%$
after $2$ rounds and from $40.9\%$ after $14$ rounds. Without an evaluator, the quality
also decreases to near zero, from $51.3\%$ after $15$ rounds to $1.9\%$ and from $49.3\%$ after $6$ rounds
to $1.7\%$. The scenarios with a simulation-based evaluator accept a share of $0.36$ to
$0.55$ of the proposals over the first 20 rounds and a share of $0.010$ to $0.033$ over the last 50 rounds.

\subsubsection{Coherent Decrease After the Peak}
\label{app:decline}
By Theorem~\ref{thm:limits}, a quality-blind rule cannot tell a loop whose quality
decreases through changes that share a direction from a loop whose quality increases through
such changes. \loopstop{} therefore does not stop the first loop while its direction stays strong (Section~\ref{sec:stop}).
Table~\ref{tab:decline} measures how frequently such a \emph{coherent decrease} occurs on every
scenario of the controller families, whose quality decreases after the peak. For the
changes after the best round, the table gives the mean of $y_k$ and the share of changes with
$y_k > 1$. Values of $y_k$ above $1$ indicate a shared direction. In addition, the column of the loss avoided gives the share of the
quality lost between the best round and the budget that \loopstop{} avoids. This share is summed over the
loops whose quality decreases by more than $1$ percentage point after the best round. The last column gives the share of loops
stopped before the best round. A larger share avoided is better. A negative share avoided means that these loops achieved lower quality at the stop
than at the budget.

We find that the changes after the best round keep a direction, which means a mean of $y_k$
above $1$, on 17 of the 40 scenarios. On these scenarios the share of the loss that \loopstop{} avoids ranges
from $-0.65$ to $0.69$. The lowest share is on the narrow 4B scenario of two-mass spring, whose loops \loopstop{} mostly stops before the
peak. The direction is strongest, with a mean of $y_k$ of at least $1.45$, on 6
scenarios that use the inspector or the simulation-based evaluator on the narrow criterion. The narrow 4B scenario of ship heading is one of these 6 scenarios and rests on two changes made before the warm-up. The narrow criterion
scores a simulated response on fewer measures than the full criterion. On 5 of these 6
scenarios \loopstop{} still avoids $0.31$ to $0.65$ of the loss after the peak. The direction
decays or weakens within the budget there, and the unchanged and reversing rounds then stop the loop. On the other 23
scenarios the mean of $y_k$ after the peak is at most $1$.

\begin{table}[H]
\centering
\scriptsize
\setlength{\tabcolsep}{4pt}
\caption{The direction of the changes after the best round of every controller scenario and the share of the loss after the best round that
\loopstop{} avoids. A dash marks a
scenario in which no loop has a quality that decreases by more than $1$ percentage point after the best
round. The values pool every change after the best round, including those before the warm-up, whereas the standard errors are those of the per-seed means. A value from fewer than three seeds carries no standard error.}
\label{tab:decline}
\begin{tabular}{lcccc}
\toprule
Scenario & Mean of $y_k$ & Share $y_k > 1$ & Loss avoided & Stopped before peak \\
\midrule
\multicolumn{5}{l}{\emph{cart-pole}} \\
model evaluator, 4B & 0.76\tse{0.09} & 0.28\tse{0.05} & 0.25\tse{0.85} & 0.60\tse{0.11} \\
model evaluator, 9B & 0.74\tse{0.08} & 0.27\tse{0.04} & 0.48\tse{0.54} & 0.55\tse{0.11} \\
inspector, 4B & 0.78\tse{0.02} & 0.31\tse{0.01} & 0.13\tse{0.08} & 0.00\tse{0.00} \\
inspector, 9B & 0.91\tse{0.03} & 0.40\tse{0.02} & 0.16\tse{0.06} & 0.30\tse{0.11} \\
no evaluator, 4B & 0.72\tse{0.04} & 0.26\tse{0.02} & 0.01\tse{0.00} & 0.20\tse{0.09} \\
no evaluator, 9B & 0.69\tse{0.03} & 0.24\tse{0.03} & \textminus{}0.09\tse{0.16} & 0.80\tse{0.09} \\
simulation-based evaluator, full criterion, 4B & 0.72\tse{0.07} & 0.22\tse{0.04} & 0.14\tse{0.22} & 0.55\tse{0.11} \\
simulation-based evaluator, full criterion, 9B & 0.69\tse{0.07} & 0.23\tse{0.04} & 0.50\tse{0.09} & 0.05\tse{0.05} \\
simulation-based evaluator, narrow criterion, 4B & 0.87\tse{0.14} & 0.34\tse{0.07} & 0.17\tse{0.31} & 0.70\tse{0.11} \\
simulation-based evaluator, narrow criterion, 9B & 1.75\tse{0.09} & 0.74\tse{0.04} & 0.59\tse{0.07} & 0.15\tse{0.08} \\
\multicolumn{5}{l}{\emph{cruise control}} \\
no evaluator, 4B & 0.64\tse{0.03} & 0.21\tse{0.02} & 0.51\tse{0.07} & 0.60\tse{0.11} \\
no evaluator, 9B & 0.52\tse{0.02} & 0.15\tse{0.01} & 0.47\tse{0.08} & 0.35\tse{0.11} \\
simulation-based evaluator, full criterion, 4B & 0.80\tse{0.06} & 0.39\tse{0.09} & \textminus{}0.44\tse{0.71} & 0.45\tse{0.11} \\
simulation-based evaluator, full criterion, 9B & 0.55\tse{0.06} & 0.17\tse{0.06} & 0.10\tse{0.32} & 0.50\tse{0.11} \\
simulation-based evaluator, narrow criterion, 4B & 1.52\tse{0.15} & 0.67\tse{0.08} & 0.31\tse{0.25} & 0.35\tse{0.11} \\
simulation-based evaluator, narrow criterion, 9B & 2.05\tse{0.23} & 0.76\tse{0.07} & 0.31\tse{0.14} & 0.30\tse{0.11} \\
model evaluator, 4B & 1.07\tse{0.12} & 0.38\tse{0.05} & 0.03\tse{1.07} & 0.90\tse{0.07} \\
model evaluator, 9B & 1.06\tse{0.13} & 0.43\tse{0.06} & \textminus{}0.16\tse{0.46} & 0.95\tse{0.05} \\
inspector, 4B & 1.17\tse{0.04} & 0.49\tse{0.02} & 0.24\tse{0.05} & 0.10\tse{0.07} \\
inspector, 9B & 1.68\tse{0.05} & 0.73\tse{0.02} & 0.65\tse{0.07} & 0.45\tse{0.11} \\
\multicolumn{5}{l}{\emph{ship heading}} \\
model evaluator, 4B & 1.14\tse{0.33} & 0.46\tse{0.15} & \textminus{}0.20\tse{0.58} & 0.25\tse{0.10} \\
model evaluator, 9B & 0.10 & 0.00 & \textminus{}0.43 & 0.15\tse{0.08} \\
inspector, 4B & 0.84\tse{0.03} & 0.36\tse{0.01} & 0.27\tse{0.05} & 0.10\tse{0.07} \\
inspector, 9B & 0.92\tse{0.03} & 0.41\tse{0.02} & 0.40\tse{0.06} & 0.95\tse{0.05} \\
no evaluator, 4B & 1.04\tse{0.06} & 0.41\tse{0.03} & \textminus{}0.01\tse{0.02} & 0.25\tse{0.10} \\
no evaluator, 9B & 0.93\tse{0.04} & 0.36\tse{0.02} & 0.04\tse{0.07} & 0.15\tse{0.08} \\
simulation-based evaluator, full criterion, 4B & 1.17 & 1.00 & 0.00 & 0.20\tse{0.09} \\
simulation-based evaluator, full criterion, 9B & 0.38\tse{0.15} & 0.18\tse{0.14} & 0.23\tse{0.25} & 0.10\tse{0.07} \\
simulation-based evaluator, narrow criterion, 4B & 1.45 & 0.50 & -- & 0.30\tse{0.11} \\
simulation-based evaluator, narrow criterion, 9B & 2.26\tse{0.44} & 0.83\tse{0.13} & 0.44\tse{0.96} & 0.45\tse{0.11} \\
\multicolumn{5}{l}{\emph{two-mass spring}} \\
model evaluator, 4B & 1.03\tse{0.26} & 0.48\tse{0.14} & 0.18\tse{0.25} & 0.40\tse{0.11} \\
model evaluator, 9B & 0.75\tse{0.17} & 0.23\tse{0.09} & \textminus{}0.27\tse{0.87} & 0.25\tse{0.10} \\
inspector, 4B & 1.12\tse{0.03} & 0.45\tse{0.01} & 0.52\tse{0.09} & 0.35\tse{0.11} \\
inspector, 9B & 1.18\tse{0.04} & 0.50\tse{0.02} & 0.69\tse{0.08} & 0.25\tse{0.10} \\
no evaluator, 4B & 0.85\tse{0.03} & 0.33\tse{0.02} & 0.20\tse{0.07} & 0.15\tse{0.08} \\
no evaluator, 9B & 0.75\tse{0.03} & 0.28\tse{0.02} & 0.18\tse{0.07} & 0.40\tse{0.11} \\
simulation-based evaluator, full criterion, 4B & 0.60\tse{0.24} & 0.19\tse{0.11} & \textminus{}0.03\tse{0.25} & 0.30\tse{0.11} \\
simulation-based evaluator, full criterion, 9B & 0.92\tse{0.20} & 0.30\tse{0.12} & 0.41\tse{0.25} & 0.30\tse{0.11} \\
simulation-based evaluator, narrow criterion, 4B & 1.35\tse{0.30} & 0.37\tse{0.15} & \textminus{}0.65\tse{0.83} & 0.75\tse{0.10} \\
simulation-based evaluator, narrow criterion, 9B & 1.03\tse{0.29} & 0.33\tse{0.14} & 0.59\tse{0.59} & 0.65\tse{0.11} \\
\bottomrule
\end{tabular}
\end{table}

Table~\ref{tab:windows} extends Table~\ref{tab:decline} to the rounds before the best round. The
quality frequently peaks at a single round, so the table splits each loop into four windows
around its best round $b$. Two of these windows hold the early increase up to round $b-5$ and the
$5$ rounds up to $b$. The other two windows hold the $5$ rounds after $b$ and the later rounds. We
find that on the mean over the controller families, the mean of $y_k$ is higher in every
window up to $5$ rounds after $b$ than in the later rounds. The share of changes with $y_k > 1$ behaves in the same way. The coherence thus
separates the improvement and the peak from the rounds that follow.

\begin{table}[H]
\centering
\scriptsize
\setlength{\tabcolsep}{3pt}
\caption{The direction of the changes of the controller families in four windows around each
loop's best round $b$. The windows are the rounds up to $b - 5$, the $5$ rounds up to $b$, the
$5$ rounds after $b$, and the later rounds. Standard errors are over seeds.}
\label{tab:windows}
\begin{tabular}{lcccccccc}
\toprule
 & \multicolumn{4}{c}{Mean of $y_k$} & \multicolumn{4}{c}{Share $y_k > 1$} \\
\cmidrule(lr){2-5}\cmidrule(lr){6-9}
Family & Early & Up to $b$ & After $b$ & Later & Early & Up to $b$ & After $b$ & Later \\
\midrule
Cart-pole & 0.79\tse{0.04} & 0.77\tse{0.05} & 0.92\tse{0.04} & 0.79\tse{0.01} & 0.31\tse{0.03} & 0.30\tse{0.03} & 0.37\tse{0.03} & 0.31\tse{0.01} \\
Cruise control & 1.69\tse{0.12} & 1.91\tse{0.08} & 1.63\tse{0.07} & 0.98\tse{0.02} & 0.60\tse{0.04} & 0.73\tse{0.03} & 0.64\tse{0.03} & 0.39\tse{0.01} \\
Ship heading & 1.18\tse{0.08} & 1.24\tse{0.08} & 1.32\tse{0.08} & 0.90\tse{0.02} & 0.52\tse{0.04} & 0.59\tse{0.05} & 0.59\tse{0.04} & 0.37\tse{0.01} \\
Two-mass spring & 1.11\tse{0.10} & 1.36\tse{0.06} & 1.31\tse{0.06} & 0.96\tse{0.01} & 0.46\tse{0.06} & 0.62\tse{0.03} & 0.60\tse{0.04} & 0.37\tse{0.01} \\
\midrule
\textbf{Mean} & 1.19\tse{0.05} & 1.32\tse{0.04} & 1.30\tse{0.03} & 0.91\tse{0.01} & 0.47\tse{0.02} & 0.56\tse{0.02} & 0.55\tse{0.02} & 0.36\tse{0.00} \\
\bottomrule
\end{tabular}
\end{table}

\subsubsection{Edits to Unrelated Parts and Later Improvement}
\label{app:unrelated}
Two kinds of improvement carry no common direction, so that a loop that improves through
either kind can look settled to \loopstop{}. The first kind is a pair of consecutive changes
to unrelated parts of the artifact, e.g., two different functions of a file, whose updates are
then nearly orthogonal. On the 8 families with text or grid artifacts,
Table~\ref{tab:unrelated} counts the pairs of consecutive changes whose updates have a cosine
within $0.05$ of zero. These pairs are given as a share of all pairs and split by whether the second change raised the
true quality. In addition, the table gives the share of loops in which such a change raised the quality. For
each rule, the share of those loops that the rule had stopped before that change is listed together with the quality
that the stop gave up. The second kind is a \emph{later improvement}, which is a quality that
increases by at least $5$ percentage points after $D$ consecutive rounds without a quality change.
Table~\ref{tab:resumed} gives the share of loops with a later improvement. For each rule, the table also gives
the share of those loops stopped before the later improvement and the quality achieved on them.

We find that both kinds occur and that PoR, PoU, and \loopstop{} each stop before some of these improvements. \loopstop{} stops before them most
frequently, since the patience rules run nearly every loop to the budget. The cost of these stops depends on what follows the
later improvement. On cart-pole these later gains are lost again, and
\loopstop{} achieves the highest quality of all the rules on those loops. On cruise control, ship heading, and
ARC-AGI, \loopstop{} is within $1$ percentage point of running to the budget. Running to the budget achieves $39.7\%$ on two-mass spring, where \loopstop{}
achieves $37.6\%$. The corresponding qualities are $62.6\%$ and $61.5\%$ on TravelPlanner. On MLAgentBench-Kaggle, the two qualities are $48.2\%$ and $47.1\%$. \loopstop{} gives up more on
BigCodeBench-Hard and the four question-answering families. For example, on SciBench \loopstop{} achieves $44.9\%$ against $51.3\%$ for running to the budget. The two qualities are $48.2\%$ and $53.4\%$ on
TheoremQA. On TravelPlanner the cause is the structure of
the plan. A travel plan keeps improving through edits to unrelated entries, e.g., the meal or the
accommodation of a single day, whose updates share no direction. The quality of a plan
increases again after several rounds without a quality change. In $0.69$ of the TravelPlanner loops a change on
unrelated parts raised the quality, and \loopstop{} had stopped before that change in $0.55$ of
those loops (Table~\ref{tab:unrelated}). The quality increases again in $0.72$ of the TravelPlanner loops,
and \loopstop{} stopped before the later improvement in $0.60$ of these loops (Table~\ref{tab:resumed}). The reason is that
\loopstop{} treats the path as settled and stops before the later gains. The
conclusion names this case as a limitation.

The quality that \loopstop{} gives up in Table~\ref{tab:unrelated} is largest on the four
question-answering families, since each of their loops scores $0$ or $1$. A change that raises the
quality there takes the loop from $0$ to $1$. This value is averaged over the
loops with such a change and is $0$ for a loop that was not stopped before the change. The quality given up therefore equals $100$ times the share of
these loops that \loopstop{} stopped at a wrong answer before the change. These loops are a minority
of each family, as the share of loops with a raising change shows. Over all loops of these
families, \loopstop{} achieves a quality within a standard error of running to the budget or above it,
at fewer rounds (Table~\ref{tab:main}).

\begin{table}[H]
\centering
\scriptsize
\setlength{\tabcolsep}{3pt}
\caption{Pairs of consecutive changes on unrelated parts, as a share of all pairs and by
whether the second change raised the quality. The table also gives the share of loops with such a raising change and per rule the share of those loops stopped before
that change and the quality given up in percentage points. The latter is the quality after that change minus the quality at
the stop. Smaller shares and losses are better. Standard errors are over seeds.}
\label{tab:unrelated}
\resizebox{\linewidth}{!}{%
\begin{tabular}{lcccccccccc}
\toprule
 & \multicolumn{3}{c}{Share of pairs on unrelated parts} & Loops with a & \multicolumn{2}{c}{\textsc{LoopStop}} & \multicolumn{2}{c}{PoR} & \multicolumn{2}{c}{PoU} \\
\cmidrule(lr){2-4}\cmidrule(lr){6-7}\cmidrule(lr){8-9}\cmidrule(lr){10-11}
Family & All & Raised $q$ & Did not & raising change & Stopped before & Given up & Stopped before & Given up & Stopped before & Given up \\
\midrule
ARC-AGI & 0.158\tse{0.000} & 0.103\tse{0.000} & 0.192\tse{0.000} & 0.52\tse{0.00} & 0.60\tse{0.00} & 2.7\tse{0.1} & 0.00\tse{0.00} & 0.0\tse{0.0} & 0.00\tse{0.00} & 0.0\tse{0.0} \\
BigCodeBench-Hard & 0.140\tse{0.001} & 0.093\tse{0.002} & 0.146\tse{0.001} & 0.18\tse{0.00} & 0.64\tse{0.01} & 13.1\tse{0.6} & 0.00\tse{0.00} & 0.0\tse{0.0} & 0.00\tse{0.00} & 0.1\tse{0.1} \\
MLAgentBench-Kaggle & 0.161\tse{0.005} & 0.141\tse{0.014} & 0.165\tse{0.004} & 0.33\tse{0.02} & 0.47\tse{0.07} & 1.3\tse{0.8} & 0.00\tse{0.00} & 0.0\tse{0.0} & 0.01\tse{0.01} & 0.1\tse{0.1} \\
TravelPlanner & 0.208\tse{0.001} & 0.143\tse{0.001} & 0.231\tse{0.001} & 0.69\tse{0.00} & 0.55\tse{0.01} & 4.5\tse{0.2} & 0.00\tse{0.00} & 0.0\tse{0.0} & 0.00\tse{0.00} & 0.0\tse{0.0} \\
GPQA Diamond & 0.117\tse{0.001} & 0.204\tse{0.001} & 0.107\tse{0.001} & 0.37\tse{0.00} & 0.67\tse{0.01} & 28.2\tse{0.8} & 0.00\tse{0.00} & 0.0\tse{0.0} & 0.00\tse{0.00} & 0.0\tse{0.0} \\
SuperGPQA & 0.090\tse{0.000} & 0.120\tse{0.001} & 0.087\tse{0.000} & 0.28\tse{0.00} & 0.69\tse{0.00} & 41.5\tse{0.5} & 0.00\tse{0.00} & 0.0\tse{0.0} & 0.00\tse{0.00} & 0.1\tse{0.0} \\
SciBench & 0.087\tse{0.000} & 0.093\tse{0.001} & 0.086\tse{0.000} & 0.13\tse{0.00} & 0.71\tse{0.00} & 32.4\tse{0.2} & 0.00\tse{0.00} & 0.0\tse{0.0} & 0.00\tse{0.00} & 0.0\tse{0.0} \\
TheoremQA & 0.080\tse{0.000} & 0.103\tse{0.001} & 0.078\tse{0.000} & 0.16\tse{0.00} & 0.68\tse{0.00} & 28.2\tse{0.5} & 0.00\tse{0.00} & 0.0\tse{0.0} & 0.00\tse{0.00} & 0.1\tse{0.0} \\
\bottomrule
\end{tabular}}
\end{table}

\begin{table}[H]
\centering
\footnotesize
\setlength{\tabcolsep}{4pt}
\caption{Loops whose quality increases again after $D$ rounds without a quality
change, as a share of the family's loops. Per rule, the table gives the share of those loops stopped
before the later improvement and the quality achieved on them. Higher quality is better. Standard errors are over seeds.}
\label{tab:resumed}
\resizebox{\linewidth}{!}{%
\begin{tabular}{lccc|cccccc}
\toprule
 & & \multicolumn{2}{c}{Fixed-budget reference} & \multicolumn{6}{c}{Adaptive quality-blind rules} \\
\cmidrule(lr){3-4}\cmidrule(lr){5-10}
 & & \multicolumn{2}{c}{Run to the budget} & \multicolumn{2}{c}{PoR} & \multicolumn{2}{c}{PoU} & \multicolumn{2}{c}{\textsc{LoopStop}} \\
\cmidrule(lr){3-4}\cmidrule(lr){5-6}\cmidrule(lr){7-8}\cmidrule(lr){9-10}
Family & Share of loops & Before & Quality (\%) & Before & Quality (\%) & Before & Quality (\%) & Before & Quality (\%) \\
\midrule
Cart-pole & 0.71\tse{0.02} & 0.00 & 27.3\tse{1.9} & 0.01\tse{0.01} & 27.2\tse{1.8} & 0.06\tse{0.02} & 26.9\tse{1.8} & 0.42\tse{0.04} & 35.1\tse{2.9} \\
Cruise control & 0.43\tse{0.03} & 0.00 & 59.6\tse{3.1} & 0.05\tse{0.02} & 59.2\tse{3.2} & 0.15\tse{0.04} & 59.3\tse{2.9} & 0.67\tse{0.05} & 59.4\tse{2.2} \\
Ship heading & 0.69\tse{0.03} & 0.00 & 39.5\tse{1.7} & 0.07\tse{0.03} & 37.5\tse{1.6} & 0.13\tse{0.03} & 35.0\tse{1.6} & 0.35\tse{0.03} & 38.7\tse{2.0} \\
Two-mass spring & 0.62\tse{0.03} & 0.00 & 39.7\tse{2.0} & 0.03\tse{0.03} & 38.9\tse{2.1} & 0.12\tse{0.03} & 37.0\tse{1.9} & 0.35\tse{0.05} & 37.6\tse{1.5} \\
ARC-AGI & 0.32\tse{0.00} & 0.00 & 56.9\tse{0.2} & 0.00\tse{0.00} & 56.9\tse{0.2} & 0.01\tse{0.00} & 56.9\tse{0.2} & 0.52\tse{0.00} & 56.1\tse{0.2} \\
BigCodeBench-Hard & 0.33\tse{0.00} & 0.00 & 56.7\tse{0.4} & 0.00\tse{0.00} & 56.5\tse{0.4} & 0.01\tse{0.00} & 56.4\tse{0.4} & 0.54\tse{0.01} & 52.3\tse{0.6} \\
MLAgentBench-Kaggle & 0.35\tse{0.02} & 0.00 & 48.2\tse{2.2} & 0.02\tse{0.02} & 47.9\tse{2.2} & 0.04\tse{0.03} & 47.7\tse{2.3} & 0.49\tse{0.05} & 47.1\tse{1.7} \\
TravelPlanner & 0.72\tse{0.01} & 0.00 & 62.6\tse{0.1} & 0.00\tse{0.00} & 62.6\tse{0.1} & 0.00\tse{0.00} & 62.6\tse{0.1} & 0.60\tse{0.00} & 61.5\tse{0.2} \\
GPQA Diamond & 0.47\tse{0.00} & 0.00 & 50.1\tse{0.5} & 0.00\tse{0.00} & 50.1\tse{0.5} & 0.00\tse{0.00} & 50.1\tse{0.5} & 0.62\tse{0.01} & 45.8\tse{0.6} \\
SuperGPQA & 0.59\tse{0.00} & 0.00 & 35.1\tse{0.3} & 0.00\tse{0.00} & 35.0\tse{0.3} & 0.00\tse{0.00} & 35.0\tse{0.3} & 0.59\tse{0.00} & 32.8\tse{0.3} \\
SciBench & 0.35\tse{0.00} & 0.00 & 51.3\tse{0.5} & 0.00\tse{0.00} & 51.3\tse{0.5} & 0.00\tse{0.00} & 51.2\tse{0.5} & 0.64\tse{0.00} & 44.9\tse{0.3} \\
TheoremQA & 0.33\tse{0.00} & 0.00 & 53.4\tse{0.4} & 0.00\tse{0.00} & 53.4\tse{0.4} & 0.00\tse{0.00} & 53.3\tse{0.4} & 0.63\tse{0.00} & 48.2\tse{0.3} \\
\bottomrule
\end{tabular}}
\end{table}

\subsubsection{The Rounds After the Stop}
\label{app:after-stop}
A stop by \loopstop{} states that the recent updates of the loop share no direction, which means that
the loop looks settled. The stop does not state that no better artifact exists, and by
Theorem~\ref{thm:limits} no quality-blind rule can state that. The reason is that a quality that
increases after the stop and a quality that decreases can produce the same observations. Without further assumptions on the loop, a rule that
continued the loops with a later gain would therefore also continue the loops with a later loss.
Table~\ref{tab:continue} gives what the later rounds achieve if every loop is continued for a
fixed number of rounds after \loopstop{}'s stop, up to the budget. A round after the stop whose
quality exceeds the quality at the stop by more than $1$ percentage point exists in $44.2\%$ of
the loops on average across the families (Table~\ref{tab:tau-d}). We find that continuing does not collect these gains, since
about as many loops decrease in quality as increase. Continuing for $4$ more rounds achieves a quality of
$52.1\%$ at $29.0$ rounds, against a quality of $52.4\%$ at $25.3$ rounds at the stop. The quality is $50.0\%$ at $73.3$ rounds if every loop continues
to the budget. Later gains therefore exist in
some loops, but continuing every loop lowers the mean quality, since the later losses are larger.
Appendix~\ref{app:tau-d} gives the settings of \loopstop{} that trade more rounds for fewer
missed gains.

\begin{table}[H]
\centering
\scriptsize
\setlength{\tabcolsep}{4pt}
\caption{Every loop continued after \loopstop{}'s stop for a fixed number of rounds, up to the
budget, as means over all the families. Better and worse are the shares of loops whose quality
is above or below the quality at the stop by more than $1$ percentage point. Standard errors are
over seeds.}
\label{tab:continue}
\begin{tabular}{lcccc}
\toprule
Continued after the stop & Rounds used & Quality (\%) & Better (\%) & Worse (\%) \\
\midrule
0 rounds (the stop) & 25.3\tse{0.2} & 52.4\tse{0.3} & -- & -- \\
4 rounds & 29.0\tse{0.2} & 52.1\tse{0.2} & 14.9\tse{0.5} & 15.0\tse{0.4} \\
16 rounds & 40.1\tse{0.2} & 51.2\tse{0.2} & 19.2\tse{0.6} & 21.1\tse{0.6} \\
To the budget & 73.3\tse{0.0} & 50.0\tse{0.2} & 19.6\tse{0.6} & 24.7\tse{0.5} \\
\bottomrule
\end{tabular}
\end{table}

\subsection{The Error of the Mean-Ratio Approximation on the Loops}
\label{app:assumptions}
\label{app:meanratio-loops}
\begin{figure}[H]
\centering
\includegraphics[width=\linewidth]{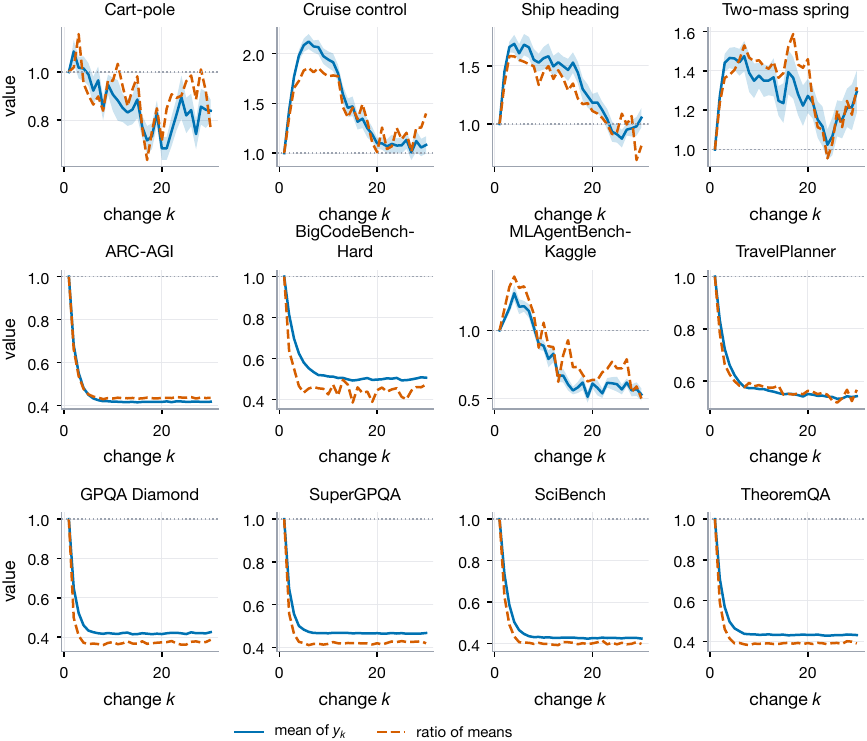}
\caption{The mean of $y_k$ and the ratio of means in the first term of Theorem~\ref{thm:rest} by change
index, over the loops of every family, with a band of one standard error over seeds.}
\label{fig:meanratio}
\end{figure}

The algorithm uses the first term of Theorem~\ref{thm:rest}, which is a ratio of means, in place of the mean of
the coherence. This substitution is the mean-ratio approximation of Section~\ref{sec:coherence}.
Table~\ref{tab:meanratio} measures the error of this approximation at every change $k$ of a
scenario. The measured value is the mean of $y_k$ over the loops of the scenario. The predicted
value is the mean of $\|M_k\|^2$ over the same loops divided by the mean of $V_k$ and by the
noise level $\rest_{k-1}$. Here $M_k$ is the decay-weighted mean of the recent updates, and
$V_k$ is the decay-weighted mean of their squared magnitudes. The gap is the measured value minus
the predicted value, over all changes, over the settled changes, and over the improving changes.
Figure~\ref{fig:meanratio} draws both values by change index. A ratio of means needs several
loops, so both values use only the change indices $k$ at which at least 5 loops of the scenario
have a change. This filter drops settled changes on every family. The share dropped exceeds $1\%$ only on the controller families and on
MLAgentBench-Kaggle, where the filter keeps 1{,}300 of its 1{,}371 settled changes.
The predicted value is computed from the measured moments of the loops. This value differs from the value that independent updates would give, which is $(\dn+\rest_{k-1})/(\rest_{k-1}(\dn+1)) \ge 1$ for every $\dn \ge 0$. Every settled ratio of means in Table~\ref{tab:meanratio} is below $1$. The table therefore isolates the effect of replacing a mean of ratios by a ratio of means. However, this measurement does not show that the updates are independent or that the settled level $1$ is accurate.

We find that on the mean over the families the gap is $0.008$ over all changes and $0.008$
over the settled changes. Both gaps are at most about $0.02$, which is $2\%$ of the no-direction value $1$. The largest gap is in the
improving changes of cruise control, where the measured mean exceeds the predicted value. An
improving change there scores less on average than the approximation predicts. On
BigCodeBench-Hard and the four question-answering families the measured mean exceeds the predicted
value in every segment. The reason is that the ratio of means gives the most weight to the loops with the largest
updates. Once the updates of every loop are divided by their root mean squared magnitude, the gap over the settled changes of BigCodeBench-Hard is $-0.007 \pm 0.002$. In the
settled changes the measured mean is below the predicted value on the controller families,
ARC-AGI, and MLAgentBench-Kaggle. On these families a settled change scores more on average than the approximation predicts.
The measured mean is above the predicted value on the other 6 families. A pooled gap is a mean over the groups of a family that are defined below. A gap of one sign can therefore hide gaps of both signs within the groups. The stop also depends on the demonstrated peak, the resets, and the threshold, so the sign of a pooled gap does not determine whether the stop comes earlier or later.

\begin{table}[H]
\centering
\tiny
\setlength{\tabcolsep}{2pt}
\caption{The mean of $y_k$, the ratio of means in the first term of Theorem~\ref{thm:rest} divided by the
noise level, and their difference, by segment of changes. The values pool the changes, and the standard error is that of the mean of the per-seed means with the predicted ratio held fixed. A gap close to $0$ means that the
ratio of means is accurate on average over the changes, and a positive gap means that a change scores less on average than the
ratio of means predicts.}
\label{tab:meanratio}
\begin{tabular}{lccccccccc}
\toprule
 & \multicolumn{3}{c}{All changes} & \multicolumn{3}{c}{Settled changes} & \multicolumn{3}{c}{Improving changes} \\
\cmidrule(lr){2-4}\cmidrule(lr){5-7}\cmidrule(lr){8-10}
Family & Mean of $y_k$ & Ratio of means & Gap & Mean of $y_k$ & Ratio of means & Gap & Mean of $y_k$ & Ratio of means & Gap \\
\midrule
Cart-pole & 0.794\tse{0.009} & 0.824\tse{0.002} & \textminus{}0.030\tse{0.009} & 0.779\tse{0.010} & 0.802\tse{0.006} & \textminus{}0.023\tse{0.009} & 0.780\tse{0.035} & 0.786\tse{0.013} & \textminus{}0.006\tse{0.037} \\
Cruise control & 1.146\tse{0.017} & 1.145\tse{0.001} & 0.002\tse{0.017} & 0.956\tse{0.038} & 0.990\tse{0.025} & \textminus{}0.034\tse{0.019} & 2.009\tse{0.077} & 1.809\tse{0.032} & 0.200\tse{0.058} \\
Ship heading & 0.955\tse{0.018} & 0.934\tse{0.002} & 0.021\tse{0.019} & 0.859\tse{0.028} & 0.906\tse{0.010} & \textminus{}0.048\tse{0.029} & 1.266\tse{0.058} & 1.303\tse{0.010} & \textminus{}0.037\tse{0.054} \\
Two-mass spring & 0.999\tse{0.013} & 1.016\tse{0.001} & \textminus{}0.017\tse{0.013} & 0.983\tse{0.023} & 0.993\tse{0.012} & \textminus{}0.010\tse{0.027} & 1.317\tse{0.074} & 1.308\tse{0.030} & 0.009\tse{0.067} \\
ARC-AGI & 0.419\tse{0.000} & 0.435\tse{0.000} & \textminus{}0.016\tse{0.000} & 0.358\tse{0.002} & 0.373\tse{0.001} & \textminus{}0.015\tse{0.002} & 0.428\tse{0.000} & 0.440\tse{0.000} & \textminus{}0.012\tse{0.000} \\
BigCodeBench-Hard & 0.504\tse{0.001} & 0.442\tse{0.000} & 0.062\tse{0.001} & 0.506\tse{0.002} & 0.430\tse{0.000} & 0.076\tse{0.002} & 0.520\tse{0.002} & 0.462\tse{0.001} & 0.057\tse{0.002} \\
MLAgentBench-Kaggle & 0.661\tse{0.008} & 0.748\tse{0.002} & \textminus{}0.087\tse{0.009} & 0.693\tse{0.026} & 0.730\tse{0.015} & \textminus{}0.037\tse{0.025} & 0.696\tse{0.034} & 0.811\tse{0.019} & \textminus{}0.115\tse{0.024} \\
TravelPlanner & 0.549\tse{0.001} & 0.554\tse{0.000} & \textminus{}0.005\tse{0.001} & 0.546\tse{0.003} & 0.538\tse{0.002} & 0.008\tse{0.003} & 0.560\tse{0.002} & 0.561\tse{0.001} & \textminus{}0.001\tse{0.001} \\
GPQA Diamond & 0.420\tse{0.001} & 0.371\tse{0.000} & 0.049\tse{0.001} & 0.420\tse{0.001} & 0.360\tse{0.000} & 0.060\tse{0.001} & 0.418\tse{0.006} & 0.363\tse{0.001} & 0.054\tse{0.006} \\
SuperGPQA & 0.467\tse{0.000} & 0.423\tse{0.000} & 0.045\tse{0.000} & 0.459\tse{0.001} & 0.407\tse{0.000} & 0.052\tse{0.001} & 0.469\tse{0.001} & 0.431\tse{0.000} & 0.038\tse{0.001} \\
SciBench & 0.429\tse{0.000} & 0.402\tse{0.000} & 0.027\tse{0.000} & 0.428\tse{0.000} & 0.400\tse{0.000} & 0.028\tse{0.000} & 0.460\tse{0.001} & 0.457\tse{0.001} & 0.003\tse{0.001} \\
TheoremQA & 0.433\tse{0.000} & 0.390\tse{0.000} & 0.043\tse{0.000} & 0.435\tse{0.000} & 0.392\tse{0.000} & 0.043\tse{0.000} & 0.458\tse{0.001} & 0.448\tse{0.001} & 0.010\tse{0.001} \\
\textbf{Mean} over families & 0.648\tse{0.003} & 0.640\tse{0.000} & 0.008\tse{0.003} & 0.619\tse{0.005} & 0.610\tse{0.003} & 0.008\tse{0.004} & 0.782\tse{0.011} & 0.765\tse{0.004} & 0.017\tse{0.009} \\
\bottomrule
\end{tabular}
\end{table}

Let a group denote the changes of a scenario at a change index $k$. Within a group, Theorem~\ref{thm:rest} gives the form of the gap, since its covariance term holds for any distribution of the updates. The noise level is fixed
within a group, so the gap equals $-\rho\, s_c\, s_V$ times the mean of $y_k$. Here $\rho$
is the correlation of the coherence and $V_k$ across the loops. The factors $s_c$ and $s_V$ are the standard
deviations of the coherence and of $V_k$ divided by their means. Table~\ref{tab:meanratio-corr}
gives the three factors over the settled changes. Each factor is aggregated over the groups of a family with weights given by the numbers of settled changes in the groups. The correlation is the weighted mean, and each relative spread is the weighted root mean square. We find that the coherence and $V_k$ both vary
widely across loops, whereas their mean correlation is close to $0$ on every family. Correlations of opposite sign in different groups offset each other in this mean. A small mean correlation therefore does not show that the gap is small within each group. The equation for the gap also holds only within a group, so the product of the mean factors does not give the family's gap.

\begin{table}[H]
\centering
\footnotesize
\caption{The factors of the gap over the settled changes, with the standard error over seeds.
At a change index of a scenario, the gap equals $-\rho\, s_c\, s_V$ times the mean of $y_k$. A
correlation $\rho$ close to $0$ there gives a small gap even if the relative spreads $s_c$ and $s_V$ are
large. Each column aggregates these groups, so the product of the columns need not equal the gap.}
\label{tab:meanratio-corr}
\begin{tabular}{lcccc}
\toprule
Family & Correlation $\rho$ & Relative spread $s_c$ & Relative spread $s_V$ & Gap \\
\midrule
Cart-pole & 0.04\tse{0.02} & 0.75\tse{0.01} & 1.59\tse{0.15} & \textminus{}0.023\tse{0.009} \\
Cruise control & 0.07\tse{0.03} & 0.85\tse{0.02} & 1.26\tse{0.16} & \textminus{}0.034\tse{0.019} \\
Ship heading & 0.11\tse{0.03} & 0.78\tse{0.02} & 1.16\tse{0.12} & \textminus{}0.048\tse{0.029} \\
Two-mass spring & 0.06\tse{0.02} & 0.80\tse{0.02} & 0.75\tse{0.09} & \textminus{}0.010\tse{0.027} \\
ARC-AGI & 0.05\tse{0.01} & 0.53\tse{0.00} & 1.33\tse{0.06} & \textminus{}0.015\tse{0.002} \\
BigCodeBench-Hard & \textminus{}0.07\tse{0.01} & 0.70\tse{0.00} & 3.11\tse{0.16} & 0.076\tse{0.002} \\
MLAgentBench-Kaggle & 0.04\tse{0.04} & 0.80\tse{0.04} & 1.49\tse{0.19} & \textminus{}0.037\tse{0.025} \\
TravelPlanner & 0.02\tse{0.01} & 0.46\tse{0.00} & 1.27\tse{0.11} & 0.008\tse{0.003} \\
GPQA Diamond & \textminus{}0.15\tse{0.00} & 0.65\tse{0.00} & 1.44\tse{0.02} & 0.060\tse{0.001} \\
SuperGPQA & \textminus{}0.13\tse{0.00} & 0.49\tse{0.00} & 1.78\tse{0.03} & 0.052\tse{0.001} \\
SciBench & \textminus{}0.07\tse{0.00} & 0.62\tse{0.00} & 1.45\tse{0.02} & 0.028\tse{0.000} \\
TheoremQA & \textminus{}0.09\tse{0.00} & 0.59\tse{0.00} & 1.80\tse{0.03} & 0.043\tse{0.000} \\
\textbf{Mean} over families & \textminus{}0.01\tse{0.01} & 0.67\tse{0.00} & 1.54\tse{0.03} & 0.008\tse{0.004} \\
\bottomrule
\end{tabular}
\end{table}

Successive values of $y_k$ are dependent, since each value averages the recent updates and
successive averages share most of them. Theorem~\ref{thm:test}(i) conditions on everything
observed before each change, so it allows this dependence. Table~\ref{tab:serial} measures this dependence
as the autocorrelation of $y_k$ over the changes of a loop at a lag of $1$, $2$, and $3$
changes. We find that the autocorrelation decreases with the lag on every family. The values are largest
on the controller families and MLAgentBench-Kaggle and close to $0$ at
every lag on ARC-AGI and the four question-answering families.

\begin{table}[H]
\centering
\footnotesize
\caption{The autocorrelation of $y_k$ over the changes of a loop at a lag of $1$, $2$, and $3$
changes, mean over the loops with the standard error over seeds. It is taken over the changes after the first $\mem$ changes of every loop with at least $8$ such
changes. A value of $0$ means that
successive values of $y_k$ are uncorrelated.}
\label{tab:serial}
\begin{tabular}{lccc}
\toprule
Family & Lag $1$ & Lag $2$ & Lag $3$ \\
\midrule
Cart-pole & 0.30\tse{0.02} & 0.10\tse{0.02} & \textminus{}0.02\tse{0.02} \\
Cruise control & 0.52\tse{0.01} & 0.30\tse{0.02} & 0.17\tse{0.02} \\
Ship heading & 0.53\tse{0.01} & 0.30\tse{0.02} & 0.17\tse{0.02} \\
Two-mass spring & 0.50\tse{0.01} & 0.26\tse{0.01} & 0.13\tse{0.02} \\
ARC-AGI & 0.07\tse{0.00} & \textminus{}0.02\tse{0.00} & \textminus{}0.06\tse{0.00} \\
BigCodeBench-Hard & 0.19\tse{0.00} & 0.04\tse{0.00} & \textminus{}0.01\tse{0.00} \\
MLAgentBench-Kaggle & 0.38\tse{0.01} & 0.14\tse{0.02} & 0.05\tse{0.01} \\
TravelPlanner & 0.19\tse{0.00} & 0.01\tse{0.00} & \textminus{}0.05\tse{0.00} \\
GPQA Diamond & 0.00\tse{0.00} & \textminus{}0.02\tse{0.00} & \textminus{}0.04\tse{0.00} \\
SuperGPQA & 0.01\tse{0.00} & \textminus{}0.02\tse{0.00} & \textminus{}0.03\tse{0.00} \\
SciBench & 0.02\tse{0.00} & \textminus{}0.03\tse{0.00} & \textminus{}0.05\tse{0.00} \\
TheoremQA & 0.02\tse{0.00} & \textminus{}0.02\tse{0.00} & \textminus{}0.04\tse{0.00} \\
\bottomrule
\end{tabular}
\end{table}

\subsection{The Round at Which \loopstop{} Stops}
\label{app:when-stop}
A stop that comes many rounds after the peak spends rounds and also loses quality on a loop whose
quality decreases. The two subsections below measure how many rounds pass between a
loop's best round and the stop of \loopstop{}, and they explain these rounds through the scores
of Algorithm~\ref{alg:stop}.

\subsubsection{The Delay from the Peak to the Stop}
\label{app:delay-stop}
Table~\ref{tab:delay-stop} measures how late \loopstop{}
stops. For every loop the table gives the round at which \loopstop{} stops minus two reference rounds,
namely the loop's best round and its \emph{settling round}. The settling round is the first round after which
the quality increases by at most $5$ percentage points over the next 20 rounds. With fewer than 20 rounds left, the increase is taken up to the budget. The settled changes of Appendix~\ref{app:results} follow the last quality change of more than $1$ percentage point. The best round, the settling round, and these settled changes are references known only after the loop ends. These references need not coincide, since smaller changes can accumulate after that last change. A positive value means that the
stop comes after the reference round. The table also gives the quality lost against the best
round and how frequently the conditions of Theorem~\ref{thm:test}(ii) hold at the stop. The conditions are checked on the rounds up to the stop. This check verifies the pathwise inequality on those rounds and gives no information on the distribution of later changes. These
conditions require a round $t_1$ before the stop with two properties. At $t_1$ the peak $y^*_{t_1}$, which is the largest
smoothed statistic shown so far, exceeds $1$, and the smoothed statistic $\bar y_{t_1}$ has decayed back to
at most $1$. The conditions also require $y_k \le 1$ at every later change. Stopping each loop at its own best
round requires the true quality of every round, which every rule lacks. The best budget
per scenario lacks this quality as well, since that reference uses only the mean quality of a scenario.

We find that the stop comes a median of $0$ to $8$ rounds after the best round on 7
families. The median is $13$ rounds on GPQA Diamond and SuperGPQA and $14$ rounds on SciBench and TheoremQA.
On these four families most loops hold their best answer from round $0$ on. The share of such loops is about three quarters
on SciBench and TheoremQA. On BigCodeBench-Hard the median is $17$ rounds, and a quarter of the loops there
already pass every hidden test at round $0$.

The conditions of part (ii) hold at few stops, for two reasons. On
ARC-AGI, BigCodeBench-Hard, TravelPlanner, and the four question-answering families most stops come with a peak
of $1$, which means that the loop has not shown a direction. Part (ii) gives no bound there, and the
stop comes from changes with $y_k < 1$ and from unchanged rounds. On cruise control, ship heading, and two-mass spring most stops come while
the smoothed statistic is still above $1$, which is earlier than the condition
$\bar y_{t_1} \le 1$ allows. The stops on cart-pole split between a peak of $1$ and a smoothed statistic above $1$. For the loops whose stops meet the conditions, the stop comes on average within the bound of
part (ii) in every family. None of those stops has a peak at the cap $9/5$, at which the bound is $4$ rounds. The reason is that a running loop at the cap cannot meet these conditions at the setting used (Appendix~\ref{app:constants}). The
bound is larger at the lower peaks of these stops.

The median delay from the settling round exceeds $D = 4$ on every family except cruise control, whose median is $2.5$ rounds. The bound of part (ii) equals $D$ only under its conditions at the cap, which set the threshold. The delay from the settling round also includes the rounds that the statistic needs to decay and the gaps between changes. The condition of part (i) is a bound on the conditional mean of $y_k$ given the past at every change of a window, which cannot be verified on the stored loops. Over the improving changes of Table~\ref{tab:meanratio}, the family mean of $y_k$ is between $0.42$ and $2.01$, which is below $\kappa = 3$. These averages do not determine how frequently the condition of part (i) holds on a window of a loop. The comparison with $\kappa$ shows only that part (i) concerns changes that share a stronger direction than the average improving change of these families. At the setting used, the bound of part (i) is also below $1$ only for windows of at most $4$ rounds, since $\exp(4\Lambda^*(B-\kappa)/B^2) = \exp(8/5) < 5$ even at $\gamma = 0$. The two parts of Theorem~\ref{thm:test} therefore describe the mechanism of the stop. The false stops of \loopstop{} are measured by the shares of loops stopped before the best round in Table~\ref{tab:decline} and before a later improvement in Table~\ref{tab:resumed}.

\begin{table}[H]
\centering
\fontsize{7pt}{8pt}\selectfont
\setlength{\tabcolsep}{2pt}
\caption{\loopstop{}'s stop minus the best round and minus the settling round (median
with quartiles, and mean with standard error over seeds), and the quality lost against the best
round in percentage points. Among loops stopped after the warm-up, the last columns give the share whose peak $y^*$ reaches the cap
$9/5$, stays at $1$, or meets the conditions of Theorem~\ref{thm:test}(ii). A positive
difference means a stop after the reference round, and a smaller quality lost is better.}
\label{tab:delay-stop}
\begin{tabular}{lcccccccc}
\toprule
 & \multicolumn{2}{c}{Stop minus best round} & \multicolumn{2}{c}{Stop minus settling round} & Quality lost & Peak at cap & Peak $1$ & Conditions hold \\
\cmidrule(lr){2-3}\cmidrule(lr){4-5}
Family & Median $[q_1, q_3]$ & Mean & Median $[q_1, q_3]$ & Mean & & & & \\
\midrule
Cart-pole & 5 $[-10.25, 13.25]$ & \textminus{}1.6\tse{2.5} & 12 $[6, 20]$ & 16.6\tse{1.2} & 30.5\tse{2.0} & 0.13\tse{0.02} & 0.37\tse{0.02} & 0.19\tse{0.02} \\
Cruise control & 0 $[-13, 5]$ & \textminus{}6.5\tse{1.4} & 2.5 $[-5.25, 6]$ & 1.0\tse{0.9} & 24.7\tse{1.8} & 0.69\tse{0.03} & 0.05\tse{0.01} & 0.08\tse{0.01} \\
Ship heading & 8 $[-5, 40]$ & 13.7\tse{2.6} & 37 $[10, 73]$ & 37.4\tse{1.8} & 15.1\tse{0.9} & 0.46\tse{0.03} & 0.08\tse{0.02} & 0.11\tse{0.03} \\
Two-mass spring & 3 $[-13.5, 12.25]$ & 4.9\tse{1.7} & 12 $[4, 57.25]$ & 29.1\tse{1.6} & 15.2\tse{1.1} & 0.30\tse{0.04} & 0.15\tse{0.03} & 0.07\tse{0.02} \\
ARC-AGI & 5 $[-12, 15]$ & 4.2\tse{0.1} & 13 $[8, 26]$ & 17.8\tse{0.1} & 14.2\tse{0.1} & 0.00\tse{0.00} & 0.99\tse{0.00} & 0.01\tse{0.00} \\
BigCodeBench-Hard & 17 $[10, 40]$ & 22.3\tse{0.1} & 18 $[12, 40]$ & 25.3\tse{0.1} & 13.8\tse{0.2} & 0.00\tse{0.00} & 0.81\tse{0.00} & 0.15\tse{0.00} \\
MLAgentBench-Kaggle & 8 $[-3, 17]$ & 7.5\tse{1.6} & 13 $[10, 30]$ & 20.4\tse{0.8} & 6.8\tse{0.7} & 0.23\tse{0.01} & 0.28\tse{0.03} & 0.20\tse{0.03} \\
TravelPlanner & 4 $[-12, 12]$ & 0.3\tse{0.2} & 10 $[3, 16]$ & 10.8\tse{0.1} & 18.7\tse{0.2} & 0.00\tse{0.00} & 0.91\tse{0.00} & 0.07\tse{0.00} \\
GPQA Diamond & 13 $[10, 18]$ & 14.4\tse{0.1} & 14 $[11, 18]$ & 16.1\tse{0.1} & 28.5\tse{0.5} & 0.00\tse{0.00} & 0.97\tse{0.00} & 0.02\tse{0.00} \\
SuperGPQA & 13 $[8, 17]$ & 11.9\tse{0.1} & 14 $[10, 18]$ & 15.7\tse{0.1} & 43.3\tse{0.3} & 0.00\tse{0.00} & 0.98\tse{0.00} & 0.01\tse{0.00} \\
SciBench & 14 $[11, 19]$ & 15.9\tse{0.1} & 14 $[12, 19]$ & 17.9\tse{0.0} & 21.8\tse{0.1} & 0.00\tse{0.00} & 0.97\tse{0.00} & 0.02\tse{0.00} \\
TheoremQA & 14 $[11, 19]$ & 16.9\tse{0.0} & 14 $[12, 20]$ & 18.3\tse{0.0} & 20.1\tse{0.2} & 0.00\tse{0.00} & 0.98\tse{0.00} & 0.02\tse{0.00} \\
\bottomrule
\end{tabular}
\end{table}

\subsubsection{Why \loopstop{} Takes the Rounds That It Takes}
\label{app:why-rounds}
On the cruise-control family the warm-up and the scores that accumulate once the direction weakens
determine the rounds that \loopstop{} uses. The reference value reaches its cap at the fifth change at the earliest,
since the demonstrated peak is computed from the warm-up on. Consider a running loop past the warm-up whose reference value is at the cap,
and let every later change have $y_k \le 1$. Every such change adds at least
$\kappa - 1 = 2$ to the sum, and the scores of the unchanged rounds grow as the smoothed statistic
decreases. By the pathwise argument of Appendix~\ref{app:constants}, such a loop is stopped within $4$ rounds if its smoothed statistic is at most $373/130 \approx 2.869$.
From any value of the smoothed statistic, the loop is stopped within $6$ rounds. Both bounds require $y_k \le 1$ at every later change. These bounds do not follow from
Theorem~\ref{thm:test}(ii), whose conditions a running loop at the cap does not satisfy. Scores accumulate while the
statistic decreases, so the delay does not split into the rounds of a decay and the rounds of the bound. On the two no-evaluator scenarios of the cruise-control
family, which apply every proposal, the best rounds are $6$ and $15$
(Table~\ref{tab:percond}) and \loopstop{} stops at rounds $12$ and $13$. The scenario whose
best round is $6$ is stopped 6 rounds after it. The other scenario, whose best round is $15$, is stopped two
rounds before it, where its quality curve is flat. This scenario gives up quality to the
best budget (Table~\ref{tab:percond}). The four scenarios with a simulation-based evaluator accept 9 to
13 percent of the proposals over the budget, so their changes become infrequent after the first rounds. After the warm-up each unchanged round scores $\kappa - \min\{\bar y, \kappa\}$,
and these scores stop those loops at $12$ to $18$ rounds (Table~\ref{tab:percond}). With the unchanged rounds left unscored, the 8 scenarios with an evaluator
use $54.8$ rounds (Table~\ref{tab:split}). The whole family uses $16.2$ rounds (Table~\ref{tab:main}).

\subsection{Task Success}
\label{app:success}
At \loopstop{}'s stop more tasks are solved than at the budget, at fewer rounds. Table~\ref{tab:success} scores
the artifact returned at each rule's stop by the benchmark's own criterion. An ARC-AGI task is solved if a grid matches the answer exactly,
including its size. We allow two attempts per test input as in the ARC Prize competition, whereas the original task definition allows three trials \citep{chollet2019measure}. The two loops of a seed pair are the two attempts,
where the pairs are seeds $0$ and $1$, seeds $2$ and $3$, and so on. The shares solved are taken over every scheduled attempt of all $400$ tasks, so a loop that left no grid
counts as a failed attempt. The loops answer the first test input of a task, which is the only test
input of $381$ of the $400$ tasks. The share solved is therefore the share of first test inputs solved. Most ARC-AGI tasks are not solved at any round of any loop, and every rule scores $0$
on them. The table therefore also gives the share solved on the \emph{solvable} tasks, namely the tasks on which
some loop of some scenario reaches an exact grid at some round. The solvable tasks are the same for every rule.

On every scenario a BigCodeBench-Hard task is solved if the program passes every test of the task,
namely the tests that give the true quality and the visible part of about two fifths. The shares of BigCodeBench-Hard are taken over the $13{,}427$ recorded
loops of the $13{,}440$ scheduled loops. For every rule, the table gives the rounds used and the share of tasks solved at the
stop. Over the recorded loops, the table also gives the share \emph{missed}, which counts the loops unsolved at the stop although a later round is solved. The
share \emph{kept} counts the loops solved at the stop although the artifact at the budget is not solved. We find that the share of tasks solved at \loopstop{}'s stop is the highest of the quality-blind
rules on ARC-AGI and BigCodeBench-Hard, at fewer rounds than PoR and PoU.

\begin{table}[H]
\centering
\scriptsize
\setlength{\tabcolsep}{4pt}
\caption{Rounds used, the share of tasks whose artifact at the stop passes each benchmark's test, and the shares of loops missed and kept, in percent. A loop is missed if it is unsolved at the stop and solved later, and kept if it is solved at the stop and unsolved at the budget. Bold marks the highest share solved among the adaptive rules. The best budget per scenario uses the true quality, which no quality-blind rule observes. A rule can exceed this reference, since the reference stops every loop of a scenario at the same round. Higher shares solved or kept and a lower share missed are better. Standard errors are over seeds or over seed pairs for two attempts.}
\label{tab:success}
\setlength{\tabcolsep}{2pt}
\begin{tabular}{l*{2}{c}|*{4}{c}}
\toprule
 & \multicolumn{2}{c}{Fixed-budget references} & \multicolumn{4}{c}{Adaptive quality-blind rules} \\
\cmidrule(lr){2-3}\cmidrule(lr){4-7}
 & \begin{tabular}[b]{@{}c@{}}Run to\\the budget\end{tabular} & \begin{tabular}[b]{@{}c@{}}Best budget\\per scenario\end{tabular} & PoR & PoU & RLF & \textsc{LoopStop} (ours) \\
\midrule
\multicolumn{7}{l}{\emph{ARC-AGI}} \\
Rounds & 60.0\tse{0.0} & 9.0\tse{0.0} & 59.7\tse{0.1} & 59.5\tse{0.0} & 5.0\tse{0.0} & 22.9\tse{0.1} \\
Quality, share of cells & 65.0\tse{0.1} & 65.4\tse{0.1} & 65.0\tse{0.1} & 65.1\tse{0.1} & 65.2\tse{0.1} & \textbf{65.6}\tse{0.1} \\
Solved, two attempts & 4.1\tse{0.0} & 4.2\tse{0.1} & 4.1\tse{0.0} & 4.1\tse{0.0} & 4.1\tse{0.1} & \textbf{4.3}\tse{0.1} \\
Solved, two attempts, solvable tasks & 10.8\tse{0.1} & 11.1\tse{0.2} & 10.9\tse{0.1} & 10.9\tse{0.1} & 11.0\tse{0.2} & \textbf{11.4}\tse{0.3} \\
Solved, one attempt & 2.9\tse{0.1} & 3.0\tse{0.1} & 2.9\tse{0.1} & 2.9\tse{0.1} & 2.9\tse{0.0} & \textbf{3.1}\tse{0.1} \\
Missed & 0.0\tse{0.0} & 6.4\tse{0.1} & 0.0\tse{0.0} & 0.1\tse{0.0} & 6.6\tse{0.1} & 5.4\tse{0.1} \\
Kept & 0.0\tse{0.0} & 1.3\tse{0.1} & 0.0\tse{0.0} & 0.1\tse{0.0} & 1.2\tse{0.0} & 1.1\tse{0.1} \\
\midrule
\multicolumn{7}{l}{\emph{BigCodeBench-Hard}} \\
Rounds & 60.0\tse{0.0} & 39.5\tse{0.0} & 57.6\tse{0.0} & 55.6\tse{0.1} & 5.1\tse{0.0} & 28.4\tse{0.1} \\
Quality, share of hidden tests & 57.9\tse{0.1} & 58.8\tse{0.2} & 57.8\tse{0.1} & 57.8\tse{0.1} & 54.1\tse{0.2} & \textbf{58.4}\tse{0.2} \\
Solved & 28.2\tse{0.3} & 29.2\tse{0.3} & 28.1\tse{0.3} & 28.1\tse{0.3} & 24.3\tse{0.4} & \textbf{29.2}\tse{0.3} \\
Missed & 0.0\tse{0.0} & 9.5\tse{0.2} & 0.1\tse{0.0} & 0.2\tse{0.0} & 18.0\tse{0.3} & 11.2\tse{0.3} \\
Kept & 0.0\tse{0.0} & 4.6\tse{0.2} & 0.0\tse{0.0} & 0.1\tse{0.0} & 5.2\tse{0.2} & 5.6\tse{0.2} \\
\bottomrule
\end{tabular}
\end{table}

We observe that the share of tasks solved at \loopstop{}'s stop is above the share at the budget on ARC-AGI and
BigCodeBench-Hard, at fewer rounds. Table~\ref{tab:success} lists the true quality of the paper next to the
benchmark's own test. Both measures rank \loopstop{} first among the quality-blind rules on ARC-AGI and
BigCodeBench-Hard.

The share of cells is the true quality of ARC-AGI because a stopping rule is judged by where its
stop falls on the path of a loop. This share is the quantity that changes along that path. A loop
edits a single grid, and most edits change a few cells. The share of cells therefore shows whether
a round brought the grid closer to the answer or further from it. The exact match does not show this progress, since
it is $0$ on almost every round of almost every loop. Every rule would therefore score the same on those
loops at the round at which it stopped. The two measures agree where the exact match is defined, since
a grid scores $1$ exactly when it matches the answer. A grid of the wrong size is charged for
every cell that it lacks or adds. The exact match therefore remains the test of the benchmark,
and the share of cells measures the progress of a loop towards it.

On ARC-AGI the share solved is much lower than the true quality of
Table~\ref{tab:main}. The true quality credits every cell that matches the hidden answer,
whereas a task counts as solved only if every cell matches. An output grid of ARC-AGI shares most of its
cells with the test input. A grid that copies the input unchanged therefore already scores more than half of
the cells (Table~\ref{tab:quality}), and a grid with a few wrong cells keeps most of its quality. The
Qwen3.5 models with thinking off produce an exact grid on few tasks, so few loops ever reach an exact grid.
Most of those grids are lost again at a later round. Every rule that stops before the budget therefore stops some loops before a later exact grid and returns the exact grid of others. On
BigCodeBench-Hard the loops reach more passing programs over the rounds. The stops of \loopstop{} come before more
later passing programs than the stops of PoR and PoU. However, RLF stops before more later passing programs than \loopstop{}. The stops of \loopstop{} also return more programs that the loop later breaks.

\subsection{Representations of the Artifact}
\label{app:representations}
\loopstop{} observes the artifact through the sketch of Section~\ref{sec:extract}. The
result of \loopstop{} could therefore depend on how the sketch is set, which sequence of the loop it is
applied to, and whether a learned embedding replaces it. The three subsections below measure
each of these choices.

\subsubsection{The Settings of the Sketch}
\label{app:sketch-settings}
The sketch has a dimension and a way of splitting a text into parts, and the result of
\loopstop{} changes by at most $0.3$ percentage points with either choice.
Sweeping the sketch dimension from $16$ to $1{,}024$ leaves the cruise-control loops at
$16.2$ rounds and a quality of $51.9\%$ at every dimension. On BigCodeBench-Hard the same sweep varies the
quality between $58.4\%$ and $58.7\%$ at $28.4$ to $28.5$ rounds. A text artifact can be split
into single tokens, token pairs, or token triples. In addition, the update can be divided by the square
root of the number of parts or left as it is. These 6 choices achieve a quality between
$58.4\%$ and $58.7\%$ at $28.4$ to $28.6$ rounds on BigCodeBench-Hard. The setting used
is within $0.3$ percentage points of the best of these choices. Giving the numeric coordinates the divisor $1$
instead of their magnitude at the start takes the cruise-control quality from $51.9\%$ to
$52.1\%$ at the same $16.2$ rounds. These values were computed once by
\texttt{results\_sketch\_settings.py} on every cruise-control loop and on the $3{,}360$ BigCodeBench-Hard loops of the first five seeds of that family. The chain that
produces the tables does not repeat this computation, since each point recomputes every sketch
of a family.

\subsubsection{A Family of Views}
\label{app:views}
A \emph{view} is a sequence that the loop produces at every round, e.g., the artifact, the
proposal, or the transcript of the model calls. Algorithm~\ref{alg:family} runs \loopstop{} on
a family of views at once. The measurements below compare such a family with the artifact
alone.
The family form protects against a view that does not settle. This protection costs a check that
cannot distinguish an artifact whose parts have only grown up to a round from a view that only ever
grows. A family of a single view is the special case that the rows of
Table~\ref{tab:main} use. Table~\ref{tab:streams} shows three views of the same
cruise-control loop. Algorithm~\ref{alg:family} was offered four candidate views of every
cruise-control loop with the two admission checks switched off. Two of these views were the artifact and the artifact with the divisor $1$, and the other two views were the proposal
and the transcript. Every view used the update of \eqref{eq:diff}. The algorithm then stops at
$99.1 \pm 0.5$ of the $100$ rounds and achieves a quality of $39.3 \pm 1.1\%$. The artifact alone achieves a quality of $51.9 \pm 1.6\%$ at
$16.2 \pm 0.4$ rounds. Both results are means with standard errors over the 20 seeds. A view that still shows a direction delays the algorithm, since a changing round contributes the smallest score over the views that changed. The transcript, which only grows, is
that view. Each round appends to the transcript a reply with largely the same words, so that the consecutive updates of the transcript share a direction. The transcript alone stops at $98.8 \pm 0.5$ rounds.
With the two checks run online, the family stops at
$16.2 \pm 0.4$ rounds for a quality of $46.4 \pm 1.7\%$, with $2.7$ of the four views
admitted at the stop on average. This family uses about as many rounds as the artifact alone and achieves a lower quality.
The shares below count the outcomes of each check on its own over the whole budget and not only up to the stop. The backup rule that keeps every view is left out of these shares.
The first check drops the transcript at its fifth change in every loop. The same check drops the artifact in the half of the loops whose two parameters have only increased up to that change.
The proposal changes whether or not the loop accepts. The second check needs $10$ rejected
rounds. Over the budget, $120$ of the $200$ loops reach this number of rejections, and $21$ loops reach it by the stop. In these $120$ loops the second check drops the proposal at the round of the
10th rejection in $80$ percent of the loops. At the last round of the budget the proposal is dropped in $86$ percent of these loops.
The proposal therefore stays admitted up to the stop in most loops. Suppose that the proposal changes on a round that leaves the artifact unchanged while the transcript is dropped. If the proposal is admitted and past its warm-up, it alone sets the score of that round. The proposal alone sets the score on $484$ of the $636$ such rounds up to the four-view stop. On $105$ of the $3{,}034$ rounds up to that stop the proposal repeats. In $82$ of these rounds every admitted view is unchanged, so that these rounds score as unchanged rounds.
As the only view, the proposal stops at $12.7 \pm 0.2$ rounds for a quality of $46.2 \pm 1.6\%$.
If the checks drop every view, all four views are kept, and the transcript then delays the stop. A family
of the artifact and the transcript under the same checks stops at $23.4 \pm 1.2$ rounds
for a quality of $51.5 \pm 1.4\%$. This stop is later than the stop of the artifact alone, and the quality is lower by less than a standard error. Once the first check drops the artifact, both views are dropped, so the backup rule keeps both views. The paper reports the single view chosen by hand.

\begin{table}[H]
\centering
\footnotesize
\caption{Three views of the same cruise-control loop. \emph{Removes} is the share of
rounds on which some part's quantity is lower than at the round before. The last column is
the share of loops in which the first check of Algorithm~\ref{alg:family} on its own drops the view
at its fifth change, because the view has removed nothing by then. Both columns cover every round of the budget, and the last column ignores the backup rule that keeps every view. The artifact is the
only view that the loop returns.}
\label{tab:streams}
\setlength{\tabcolsep}{3pt}
\begin{tabular}{lllcc}
\toprule
View & What it holds & How it changes & Removes & Dropped at change 5 \\
\midrule
artifact & the gains the loop holds & a rejected round leaves it alone & 0.204 & 49.5\% \\
proposal & the gains just offered & replaced every round, accepted or not & 0.478 & 31.0\% \\
transcript & every reply so far & appended to and never revised & 0.000 & 100.0\% \\
\bottomrule
\end{tabular}
\end{table}

\subsubsection{\loopstop{} Under a Sentence Embedding}
\label{app:embed}
The sketch needs no model, so the comparison below measures how much quality it gives up
against a learned sentence embedding and how much computation it saves.
Table~\ref{tab:embed} gives \loopstop{} on every family with the sketch and with the
sentence embeddings of the sentence-transformer all-MiniLM-L6-v2. The embedding encodes a
text as it is. A grid is encoded as its rows of digits, and a parameter vector is encoded as its entries. The model encodes only the first $256$ word pieces of its input, so an edit after them leaves the embedding unchanged. On MLAgentBench-Kaggle the embedding is unchanged on $7{,}561$ of the $7{,}863$ rounds that change the held script. The last two columns of the table give the
difference between the two representations, which is computed within a seed. We find that the sketch gives up no quality on the mean over the families.
On this mean, \loopstop{} achieves $0.34 \pm 0.16$ percentage points more quality with the sketch than with the embedding at $1.61 \pm 0.05$ fewer rounds.
The difference in quality exceeds its standard error on 6 families. The sketch achieves
$0.13$ to $2.07$ percentage points more quality on 5 of these families. These families are cruise control, two-mass spring, and BigCodeBench-Hard, together with TravelPlanner and GPQA Diamond. On SciBench the embedding achieves $0.11 \pm 0.09$ percentage points more. On the other 6 families the difference is within its standard error.
The difference in rounds is the largest on MLAgentBench-Kaggle, where the embedding uses $16.95 \pm 0.44$ more
rounds. On the same CPU thread the embedding costs between $4\times$ and
$550\times$ what our sketch costs (Table~\ref{tab:cost-families}). The ratio is the smallest on
MLAgentBench-Kaggle, whose section is replaced whole each round. The embedding model,
all-MiniLM-L6-v2 with $23$ million parameters and 6 layers, is among the smallest in
common use. A smaller model would still run a forward pass of a neural network over the artifact at
every round. The sketch instead hashes the parts and accumulates only those that the round changed.

The timings of Table~\ref{tab:cost-families} and their standard errors are computed as follows. The update was timed on up to $200$ consecutive pairs of artifacts of a single scenario of each family, with the generic sketch on ARC-AGI.
The rule was timed per round on up to $40$ trajectories of that scenario. The standard error of the sketch's latency combines the standard error of the update's time over the timed pairs with that of the rule's time over the timed trajectories.
The embedding was timed on the later artifact of every pair, and its standard error is over these texts. The loop's running time is the elapsed time divided by the rounds that the loops completed concurrently.
The standard error of the running time is taken over the scenarios or jobs that were timed. TravelPlanner has a single such timing and therefore no standard error.
The mean of Table~\ref{tab:cost} counts that timing with zero variance, so the standard error of the mean leaves out the uncertainty of the TravelPlanner timing.
The timing errors thus measure the variation over the timed items and not over seeds.

\begin{table}[H]
\centering
\footnotesize
\caption{\loopstop{} with the sketch and with a sentence embedding. Rounds used and quality achieved, mean over the loops of each family, both representations scored on the same loops. Every value carries its standard error over seeds. The last two columns give the sketch minus the embedding, in rounds and in percentage points of quality. This difference is computed within a seed and averaged over the seeds, with the standard error over the per-seed differences. The Mean row averages all the families.}
\label{tab:embed}
\setlength{\tabcolsep}{4pt}
\begin{tabular}{lcccccc}
\toprule
 & \multicolumn{2}{c}{With the sketch} & \multicolumn{2}{c}{With the embedding} & \multicolumn{2}{c}{Sketch minus embedding} \\
\cmidrule(lr){2-3}\cmidrule(lr){4-5}\cmidrule(lr){6-7}
Family & Rounds & Quality (\%) & Rounds & Quality (\%) & Rounds & Quality \\
\midrule
cart-pole & 26.1\tse{1.0} & 27.8\tse{1.7} & 26.1\tse{1.0} & 28.3\tse{1.9} & \textminus{}0.03\tse{0.13} & \textminus{}0.46\tse{0.58} \\
cruise control & 16.2\tse{0.4} & 51.9\tse{1.6} & 15.8\tse{0.4} & 50.8\tse{1.3} & +0.41\tse{0.21} & +1.10\tse{1.01} \\
ship heading & 47.7\tse{1.7} & 33.4\tse{1.5} & 48.5\tse{1.7} & 33.7\tse{1.5} & \textminus{}0.81\tse{0.16} & \textminus{}0.29\tse{0.47} \\
two-mass spring & 39.5\tse{1.4} & 35.4\tse{1.0} & 40.4\tse{1.4} & 33.3\tse{1.2} & \textminus{}0.87\tse{0.19} & +2.07\tse{0.83} \\
ARC-AGI & 22.9\tse{0.1} & 65.6\tse{0.1} & 23.3\tse{0.1} & 65.6\tse{0.1} & \textminus{}0.40\tse{0.01} & +0.02\tse{0.03} \\
BigCodeBench-Hard & 28.4\tse{0.1} & 58.4\tse{0.2} & 29.8\tse{0.1} & 58.2\tse{0.2} & \textminus{}1.38\tse{0.06} & +0.21\tse{0.18} \\
MLAgentBench-Kaggle & 24.8\tse{0.7} & 48.0\tse{0.9} & 41.8\tse{0.6} & 47.2\tse{1.2} & \textminus{}16.95\tse{0.44} & +0.85\tse{1.10} \\
TravelPlanner & 19.5\tse{0.0} & 62.3\tse{0.1} & 19.7\tse{0.0} & 62.2\tse{0.2} & \textminus{}0.18\tse{0.03} & +0.13\tse{0.07} \\
GPQA Diamond & 18.6\tse{0.1} & 67.6\tse{0.4} & 18.7\tse{0.1} & 67.2\tse{0.4} & \textminus{}0.07\tse{0.02} & +0.41\tse{0.19} \\
SuperGPQA & 18.8\tse{0.0} & 42.2\tse{0.3} & 18.5\tse{0.0} & 42.1\tse{0.3} & +0.28\tse{0.01} & +0.09\tse{0.09} \\
SciBench & 20.2\tse{0.0} & 66.3\tse{0.1} & 19.8\tse{0.0} & 66.4\tse{0.1} & +0.33\tse{0.00} & \textminus{}0.11\tse{0.09} \\
TheoremQA & 20.4\tse{0.0} & 70.2\tse{0.2} & 20.1\tse{0.0} & 70.1\tse{0.1} & +0.31\tse{0.01} & +0.07\tse{0.08} \\
\midrule
\textbf{Mean} & 25.3\tse{0.2} & 52.4\tse{0.3} & 26.9\tse{0.2} & 52.1\tse{0.3} & \textminus{}1.61\tse{0.05} & +0.34\tse{0.16} \\
\bottomrule
\end{tabular}
\end{table}

\begin{table}[H]
    \centering
    \setlength{\abovecaptionskip}{1pt}
    \caption{Mean cost per round on every family, and the quality of \loopstop{} with the sketch and with a sentence
    embedding of the artifact. The sketch column includes the algorithm's work per round. Timing errors are over the timed items that Appendix~\ref{app:embed} names, and quality errors are over seeds. A value with no standard error comes from a single measurement.}
    \label{tab:cost-families}
    \setlength{\tabcolsep}{5pt}
    \scriptsize
    \newcommand{\se}[1]{\tse{#1}}
    \setlength{\aboverulesep}{0.15ex}\setlength{\belowrulesep}{0.25ex}
    \begin{tabular}{lrrrcc}
        \toprule
        & \multicolumn{2}{c}{Latency by method (\textbf{milliseconds})} & \multicolumn{1}{c}{Loop's running time} & \multicolumn{2}{c}{Quality of \loopstop{} (\%)} \\
        \cmidrule(lr){2-3}\cmidrule(lr){5-6}
        Benchmark & \multicolumn{1}{c}{Sketch (CPU)} & \multicolumn{1}{c}{Embedding (CPU)} & \multicolumn{1}{c}{per round (\textbf{seconds})} & Sketch & Embedding \\
        \midrule
        Cart-pole & 0.020\tse{\textless0.001} & 10.16\tse{0.13} & 0.047\tse{0.001} & 27.8\tse{1.7} & 28.3\tse{1.9} \\
        Cruise control & 0.018\tse{0.001} & 8.566\tse{0.023} & 0.146\tse{0.008} & 51.9\tse{1.6} & 50.8\tse{1.3} \\
        Ship heading & 0.020\tse{0.001} & 9.31\tse{0.11} & 0.214\tse{0.019} & 33.4\tse{1.5} & 33.7\tse{1.5} \\
        Two-mass spring & 0.022\tse{\textless0.001} & 12.26\tse{0.12} & 0.212\tse{0.015} & 35.4\tse{1.0} & 33.3\tse{1.2} \\
        ARC-AGI & 0.088\tse{0.001} & 19.677\tse{0.055} & 0.465\tse{0.025} & 65.6\tse{0.1} & 65.6\tse{0.1} \\
        BigCodeBench-Hard & 1.295\tse{0.037} & 85.879\tse{0.021} & 0.533\tse{0.083} & 58.4\tse{0.2} & 58.2\tse{0.2} \\
        MLAgentBench-Kaggle & 24.4\tse{1.5} & 87.013\tse{0.056} & 124\tse{41} & 48.0\tse{0.9} & 47.2\tse{1.2} \\
        TravelPlanner & 0.555\tse{0.010} & 80.49\tse{0.28} & 0.443 & 62.3\tse{0.1} & 62.2\tse{0.2} \\
        GPQA Diamond & 0.720\tse{0.034} & 73.3\tse{1.0} & 0.256\tse{0.009} & 67.6\tse{0.4} & 67.2\tse{0.4} \\
        SuperGPQA & 0.419\tse{0.049} & 41.0\tse{1.0} & 0.097\tse{0.007} & 42.2\tse{0.3} & 42.1\tse{0.3} \\
        SciBench & 0.495\tse{0.015} & 61.98\tse{0.88} & 0.100\tse{0.009} & 66.3\tse{0.1} & 66.4\tse{0.1} \\
        TheoremQA & 1.170\tse{0.078} & 68.9\tse{1.1} & 0.112\tse{0.008} & 70.2\tse{0.2} & 70.1\tse{0.1} \\
\bottomrule
    \end{tabular}
\end{table}

\subsection{Settings and Variants of the Rules}
\label{app:variants}
Table~\ref{tab:main} runs every rule at a single setting. The three subsections below
vary the settings of the baselines and of \loopstop{} and leave the unchanged rounds of
\loopstop{} unscored. These variations show whether the result of \loopstop{} depends on these choices.

\subsubsection{The Baselines Stopped at \loopstop{}'s Rounds}
\label{app:capped}
\begin{figure}[H]
\centering
\includegraphics[width=\linewidth]{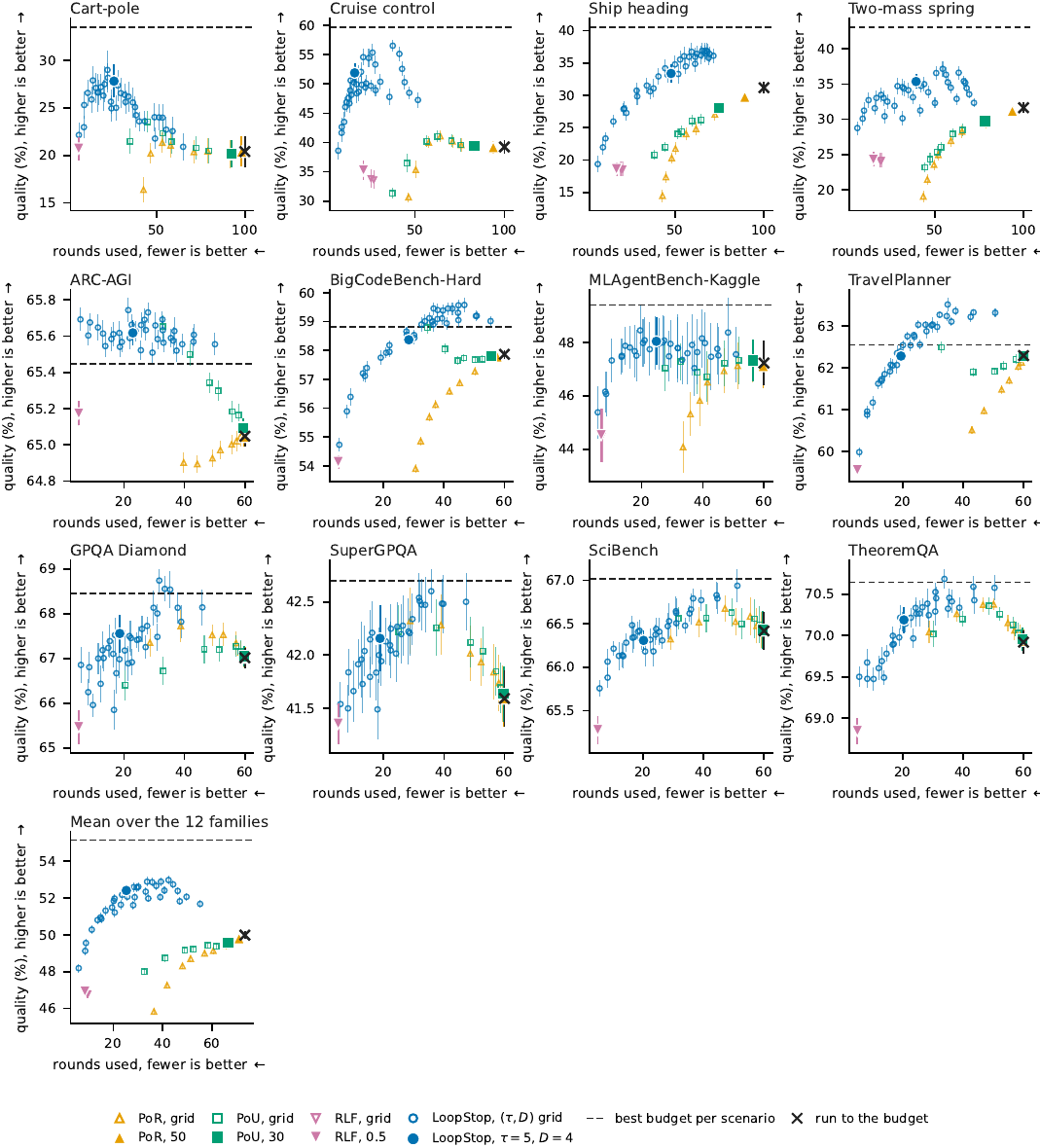}
\caption{Quality achieved against rounds used for every rule over its grid, drawn as in
Figure~\ref{fig:tradeoff}, on every family and on the mean. The five RLF thresholds stop within 6
rounds of each other on the mean and on every family.}
\label{fig:tradeoff-all}
\end{figure}

A rule that uses more rounds can achieve higher quality, so the rules are compared below at
every setting and at equal rounds.
Figure~\ref{fig:tradeoff-all} draws the quality achieved against the rounds used for every
rule at every point of its grid, namely every threshold of a baseline and every memory and delay of
\loopstop{}. The figure covers every family and the mean over the families, whose panel is
Figure~\ref{fig:tradeoff} in Section~\ref{sec:experiments}. Each baseline has the grid of
Table~\ref{tab:rules}. The grid of PoR holds the patiences 3, 5, 8, 10, 15, 20, 30, and 50
rounds. PoU has the patiences 3, 5, 8, 10, 15, 20, and 30 rounds, and RLF has the
posterior masses 0.5, 0.7, 0.8, 0.9, and 0.95. The
grid of \loopstop{} holds the 35 settings of Figure~\ref{fig:sweep}. These settings combine a memory $\mem$ of 2,
3, 4, 5, 7, or 10 changes with a tolerated delay $D$ of 3, 4, 5, 6, 8, or 12 rounds. The setting
$\mem = 2$ with $D = 3$ is left out, since $\Lambda^* \le 0$ there. Every grid point is scored on every loop of
every family. A point above and to the left of
another achieves higher quality in fewer rounds. We observe that on the mean, all but three of the 35 settings of
\loopstop{} in Figure~\ref{fig:sweep} are above the best threshold of every baseline. On every family, a baseline threshold that uses no more rounds than \loopstop{}'s setting of
Table~\ref{tab:main} achieves at most the quality of this setting. At more rounds, a few patiences of PoU or PoR are above this setting on
ARC-AGI, BigCodeBench-Hard, and TravelPlanner, and also on the four question-answering families. Every such patience is above this setting by less than half a percentage point.

For each limit on the mean rounds used over all the
families, Table~\ref{tab:tradeoff-limits} gives the highest mean quality that any point of each rule's grid achieves within that
limit. We find that \loopstop{} achieves the highest quality under every limit, and that every
point of the grids of PoR and PoU uses more than $30$ rounds on the mean.

Table~\ref{tab:capped} runs every baseline at its threshold of Table~\ref{tab:main} with
its stop replaced by the smaller of its own stop and a cap. The cap is the mean rounds used by \loopstop{}
on that family, rounded up. The table also gives a fixed budget equal to the cap.
The cap is below the patience of PoR on every family and below the patience of PoU on most families. On those families these two rules cannot stop before
the cap, so their columns equal the fixed budget at the cap.
We observe that at the cap every baseline achieves less than \loopstop{} on every family except TheoremQA, where PoR and PoU are level with it. The fixed budget at the cap is level with \loopstop{} on TheoremQA and within about a standard error on MLAgentBench-Kaggle.

\begin{table}[H]
\centering
\scriptsize
\setlength{\tabcolsep}{4pt}
\caption{The highest mean quality over all the families that any point of each rule's grid
in Figure~\ref{fig:tradeoff-all} achieves within a limit on the mean rounds used. Values are in percent
with the standard error over seeds. A dash means that every point of the grid uses more rounds.
Highest quality in bold, within its standard error underlined.}
\label{tab:tradeoff-limits}
\begin{tabular}{lcccc}
\toprule
Limit on the mean rounds used & PoR & PoU & RLF & \textsc{LoopStop} \\
\midrule
10 & -- & -- & 46.9\tse{0.2} & \textbf{49.6}\tse{0.2} \\
20 & -- & -- & 46.9\tse{0.2} & \textbf{51.5}\tse{0.2} \\
30 & -- & -- & 46.9\tse{0.2} & \textbf{52.6}\tse{0.3} \\
50 & 48.3\tse{0.2} & 49.2\tse{0.2} & 46.9\tse{0.2} & \textbf{53.0}\tse{0.2} \\
75 & 49.8\tse{0.2} & 49.6\tse{0.2} & 46.9\tse{0.2} & \textbf{53.0}\tse{0.2} \\
\bottomrule
\end{tabular}
\end{table}

\begin{table}[H]
\centering
\tiny
\setlength{\tabcolsep}{1.5pt}
\caption{Every baseline cut at \loopstop{}'s mean rounds on each family, and a fixed budget
of the same length. Rounds used and quality achieved, mean over seeds with the standard error
as a subscript. Highest quality among the rules in bold, within its standard error underlined. PoR, PoU, and the fixed budget use about the same rounds as \loopstop{}, so a higher quality among them is better. RLF uses fewer rounds.}
\label{tab:capped}
\begin{tabular}{lcc|cccccccc}
\toprule
 & \multicolumn{2}{c}{Fixed-budget reference} & \multicolumn{8}{c}{Adaptive quality-blind rules} \\
\cmidrule(lr){2-3}\cmidrule(lr){4-11}
 & \multicolumn{2}{c}{Fixed budget at the cap} & \multicolumn{2}{c}{PoR} & \multicolumn{2}{c}{PoU} & \multicolumn{2}{c}{RLF} & \multicolumn{2}{c}{\textsc{LoopStop} (ours)} \\
\cmidrule(lr){2-3}\cmidrule(lr){4-5}\cmidrule(lr){6-7}\cmidrule(lr){8-9}\cmidrule(lr){10-11}
Family & Rounds & Quality (\%) & Rounds & Quality (\%) & Rounds & Quality (\%) & Rounds & Quality (\%) & Rounds & Quality (\%) \\
\midrule
Cart-pole & 27.0\tse{0.0} & 23.9\tse{1.3} & 27.0\tse{0.0} & 23.9\tse{1.3} & 27.0\tse{0.0} & 23.9\tse{1.3} & 5.8\tse{0.1} & 20.8\tse{1.2} & 26.1\tse{1.0} & \textbf{27.8}\tse{1.7} \\
Cruise control & 17.0\tse{0.0} & 48.6\tse{1.4} & 17.0\tse{0.0} & 48.6\tse{1.4} & 17.0\tse{0.0} & 48.6\tse{1.4} & 10.6\tse{0.3} & 40.7\tse{1.5} & 16.2\tse{0.4} & \textbf{51.9}\tse{1.6} \\
Ship heading & 48.0\tse{0.0} & 30.5\tse{1.4} & 48.0\tse{0.0} & 30.5\tse{1.4} & 45.5\tse{0.3} & 29.4\tse{1.4} & 11.9\tse{0.8} & 18.8\tse{1.0} & 47.7\tse{1.7} & \textbf{33.4}\tse{1.5} \\
Two-mass spring & 40.0\tse{0.0} & 29.0\tse{0.9} & 40.0\tse{0.0} & 29.0\tse{0.9} & 39.7\tse{0.1} & 28.9\tse{0.9} & 10.6\tse{0.7} & 24.3\tse{1.0} & 39.5\tse{1.4} & \textbf{35.4}\tse{1.0} \\
ARC-AGI & 23.0\tse{0.0} & 65.1\tse{0.1} & 23.0\tse{0.0} & 65.1\tse{0.1} & 23.0\tse{0.0} & 65.1\tse{0.1} & 5.0\tse{0.0} & 65.2\tse{0.1} & 22.9\tse{0.1} & \textbf{65.6}\tse{0.1} \\
BigCodeBench-Hard & 29.0\tse{0.0} & 57.4\tse{0.2} & 29.0\tse{0.0} & 57.4\tse{0.2} & 29.0\tse{0.0} & 57.4\tse{0.2} & 5.1\tse{0.0} & 54.1\tse{0.2} & 28.4\tse{0.1} & \textbf{58.4}\tse{0.2} \\
MLAgentBench-Kaggle & 25.0\tse{0.0} & 47.0\tse{1.4} & 25.0\tse{0.0} & 47.0\tse{1.4} & 25.0\tse{0.0} & 47.0\tse{1.4} & 6.3\tse{0.1} & 44.6\tse{1.0} & 24.8\tse{0.7} & \textbf{48.0}\tse{0.9} \\
TravelPlanner & 20.0\tse{0.0} & 61.3\tse{0.1} & 20.0\tse{0.0} & 61.3\tse{0.1} & 20.0\tse{0.0} & 61.3\tse{0.1} & 5.1\tse{0.0} & 59.6\tse{0.1} & 19.5\tse{0.0} & \textbf{62.3}\tse{0.1} \\
GPQA Diamond & 19.0\tse{0.0} & 66.2\tse{0.4} & 19.0\tse{0.0} & 66.2\tse{0.4} & 19.0\tse{0.0} & 66.2\tse{0.4} & 5.0\tse{0.0} & 65.5\tse{0.4} & 18.6\tse{0.1} & \textbf{67.6}\tse{0.4} \\
SuperGPQA & 19.0\tse{0.0} & 41.7\tse{0.3} & 19.0\tse{0.0} & 41.7\tse{0.3} & 19.0\tse{0.0} & 41.7\tse{0.3} & 5.0\tse{0.0} & 41.4\tse{0.2} & 18.8\tse{0.0} & \textbf{42.2}\tse{0.3} \\
SciBench & 21.0\tse{0.0} & 66.1\tse{0.1} & 21.0\tse{0.0} & 66.1\tse{0.1} & 21.0\tse{0.0} & 66.1\tse{0.1} & 5.0\tse{0.0} & 65.3\tse{0.2} & 20.2\tse{0.0} & \textbf{66.3}\tse{0.1} \\
TheoremQA & 21.0\tse{0.0} & 70.2\tse{0.1} & 21.0\tse{0.0} & \textbf{70.2}\tse{0.1} & 21.0\tse{0.0} & \textbf{70.2}\tse{0.1} & 5.0\tse{0.0} & 68.8\tse{0.2} & 20.4\tse{0.0} & \textbf{70.2}\tse{0.2} \\
\midrule
\textbf{Mean} & 25.8\tse{0.0} & 50.6\tse{0.2} & 25.8\tse{0.0} & 50.6\tse{0.2} & 25.5\tse{0.0} & 50.5\tse{0.2} & 6.7\tse{0.1} & 47.4\tse{0.2} & 25.3\tse{0.2} & \textbf{52.4}\tse{0.3} \\
\bottomrule
\end{tabular}
\end{table}

\subsubsection{Where Each Rule Stops}
\label{app:allocation}
Table~\ref{tab:allocation} gives the rounds that every rule of Table~\ref{tab:main} uses at
its setting of Table~\ref{tab:main} and the quality that it achieves. The table separates the scenarios that
apply every change, which are those without an evaluator or with an inspector, from the scenarios whose
evaluator can reject. A baseline stops every loop on the same event. PoR stops after a run of
rounds with $A_t = 0$. The run that stops PoU consists of rounds with updates of small magnitude, which include every round with $A_t = 0$ after the first change. RLF stops
once its posterior concentrates on the last $15$ rounds and the coherence pooled over their suffixes is below $1$. On most loops this condition holds at the first round at which RLF can stop. On the mean over the families, every baseline therefore spends more rounds on the
scenarios that apply every change than on the scenarios whose evaluator can reject. \loopstop{}
spends fewer rounds on the first kind of scenario and more rounds on the second kind. The updates of a loop
that applies every change soon share no direction, which brings the stop forward. After the warm-up, an unchanged round adds evidence for
stopping only while the smoothed statistic is below $\kappa$. \loopstop{} achieves the highest quality on
both kinds of scenario.

For every family, Table~\ref{tab:threshold-range} gives the range over its scenarios of the
threshold that maximizes the mean quality of each scenario on the loops of that scenario. The
range spans most of the grid on the controller families, e.g., from 3 rounds to 50 rounds for PoR
on cart-pole. A threshold that suits a scenario therefore misses another scenario of the same
family.

Table~\ref{tab:worst} in Section~\ref{sec:experiments} shows the consequence. For every
scenario of a family, the quality given up against the best budget per scenario is the mean
quality of the scenario's best budget minus the rule's mean quality on the scenario. Table~\ref{tab:worst} gives
the largest of these values over the scenarios of the family. The value is a maximum over scenario means,
and a seed holds a single loop of each controller scenario. The standard error of the value is therefore taken over
seeds by the jackknife, which recomputes the value with each seed left out in turn. The best budget per scenario is held at its choice on all the seeds. The
mean over the $F$ families carries the standard error $\sqrt{\sum_f \mathrm{se}_f^2}/F$, where $f$ indexes the families.
We observe that \loopstop{} gives up the least on most families. A patience rule gives up less on TravelPlanner and, within a standard error, on GPQA Diamond. A baseline gives up the most on a scenario whose
event comes too early or too late for its peak. For example, on most families RLF gives up the most on a scenario whose evaluator can
reject. There RLF stops the loop after about $5$ rounds while the quality still increases. On most families, PoR and PoU at their thresholds of Table~\ref{tab:main} instead give up the most on a scenario that applies every change. These rules run the loops of such a scenario past the peak to the budget. Consider a measure in rounds, e.g., the rounds between a rule's mean
stop and the scenario's peak round. Such a measure ranks the rules differently from their quality on families
whose quality holds nearly level after the first rounds. On these families small fluctuations
set the peak round, so the table gives the quality.

\begin{figure}[H]
\centering
\includegraphics[width=\linewidth]{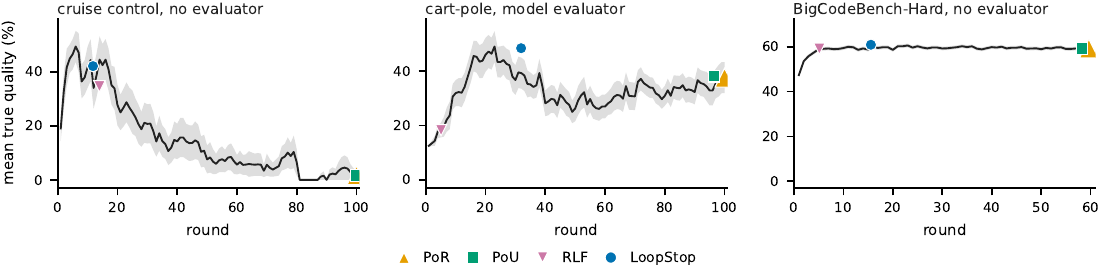}
\caption{The mean true quality of three scenarios by round with a band of one standard error, and each rule's mean stopping round and mean quality achieved at its setting of Table~\ref{tab:main}. PoR stops where PoU stops and is hidden by it.}
\label{fig:allocation-examples}
\end{figure}

Figure~\ref{fig:allocation-examples} and Table~\ref{tab:allocation-examples} show three
scenarios. For each scenario, the mean true quality of its loops by round is given together with every rule's mean
stopping round and mean quality achieved. A symbol can be above the curve, since a rule stops
each loop at its own round.
\begin{itemize}
\item In cruise control without an evaluator, every proposal is applied, and the mean quality
peaks at round 6 and then decreases. \loopstop{} stops after about 12 rounds, and RLF stops after about
14 rounds. PoR and PoU run every loop to round 100, after the quality has decreased to almost zero.
\item In cart-pole with the 9B model evaluator, the evaluator rejects most proposals, and the
mean quality increases until round 23 and then decreases. RLF stops after about 5
rounds, while the quality still increases. PoR and PoU run nearly every loop to round 100, after the quality
has decreased, and \loopstop{} stops after about 32 rounds.
\item In BigCodeBench-Hard without an evaluator, the mean quality increases within a few
rounds and then holds. \loopstop{} stops after about 16 rounds at the highest quality,
RLF stops after about 5 rounds, and PoR and PoU run about 58 to 60 rounds.
\end{itemize}

\begin{table}[H]
\centering
\scriptsize
\setlength{\tabcolsep}{4pt}
\setlength{\abovecaptionskip}{1pt}
\caption{For every family, the number of scenarios and the range over them of the threshold of PoR and of PoU that maximizes each scenario's own mean quality. Each threshold is chosen on that scenario's loops. Table~\ref{tab:main} uses a patience of 50 rounds for PoR and of 30 rounds for PoU.}
\label{tab:threshold-range}
\begin{tabular}{lccc}
\toprule
Family & Scenarios & PoR (rounds) & PoU (rounds) \\
\midrule
Cart-pole & 10 & 3 to 50 & 3 to 30 \\
Cruise control & 10 & 3 to 15 & 3 to 15 \\
Ship heading & 10 & 3 to 50 & 3 to 30 \\
Two-mass spring & 10 & 3 to 50 & 3 to 30 \\
ARC-AGI & 6 & 3 to 50 & 3 to 15 \\
BigCodeBench-Hard & 6 & 3 to 50 & 3 to 30 \\
MLAgentBench-Kaggle & 4 & 3 to 50 & 3 to 30 \\
TravelPlanner & 6 & 3 to 50 & 3 to 30 \\
GPQA Diamond & 6 & 3 to 15 & 3 to 15 \\
SuperGPQA & 6 & 3 to 15 & 3 to 15 \\
SciBench & 6 & 3 to 30 & 3 to 30 \\
TheoremQA & 6 & 3 to 30 & 5 to 30 \\
\bottomrule
\end{tabular}
\end{table}

\begin{table}[H]
\centering
\scriptsize
\setlength{\tabcolsep}{2pt}
\setlength{\abovecaptionskip}{1pt}
\caption{Every rule at its setting of Table~\ref{tab:main}, given in parentheses, on the scenarios that apply every change and on those whose evaluator can reject. Rounds used and quality achieved, means over all families with standard errors as in Table~\ref{tab:main}, and quality marked as in Table~\ref{tab:main}.}
\label{tab:allocation}
\begin{tabular}{lcccc}
\toprule
 & \multicolumn{2}{c}{Every change applied} & \multicolumn{2}{c}{Evaluator can reject} \\
\cmidrule(lr){2-3}\cmidrule(lr){4-5}
Rule & Rounds & Quality (\%) & Rounds & Quality (\%) \\
\midrule
PoR (50) & 73.2\tse{0.1} & 38.7\tse{0.2} & 69.4\tse{0.2} & 58.4\tse{0.3} \\
PoU (30) & 73.1\tse{0.0} & 38.8\tse{0.2} & 62.0\tse{0.3} & 58.0\tse{0.3} \\
RLF (0.5) & 12.7\tse{0.5} & 42.1\tse{0.4} & 5.6\tse{0.1} & 50.8\tse{0.3} \\
\textsc{LoopStop} & 16.2\tse{0.1} & \textbf{44.0}\tse{0.4} & 33.5\tse{0.4} & \textbf{59.0}\tse{0.3} \\
\bottomrule
\end{tabular}
\end{table}

\begin{table}[H]
\centering
\scriptsize
\setlength{\tabcolsep}{2pt}
\caption{For each scenario of Figure~\ref{fig:allocation-examples}, the round at which the mean
quality curve peaks and its quality there, and every rule's rounds used and quality achieved at
its setting of Table~\ref{tab:main}. Every value is a mean over the seeds of the scenario, with the
standard error as a subscript.}
\label{tab:allocation-examples}
\begin{tabular}{lcccccc}
\toprule
 & \multicolumn{2}{c}{Cruise control, no evaluator} & \multicolumn{2}{c}{Cart-pole, model evaluator 9B} & \multicolumn{2}{c}{BigCodeBench-Hard, no evaluator} \\
\cmidrule(lr){2-3}\cmidrule(lr){4-5}\cmidrule(lr){6-7}
 & Round & Quality (\%) & Round & Quality (\%) & Round & Quality (\%) \\
\midrule
Peak of the mean curve & 6 & 49.3\tse{5.8} & 23 & 48.9\tse{5.6} & 23 & 60.6\tse{0.6} \\
\midrule
PoR (50) & 100\tse{0.0} & 1.7\tse{1.7} & 100\tse{0.0} & 37.5\tse{5.7} & 59.6\tse{0.0} & 59.2\tse{0.5} \\
PoU (30) & 100\tse{0.0} & 1.7\tse{1.7} & 96.5\tse{2.9} & 38.0\tse{5.7} & 58.2\tse{0.1} & 59.2\tse{0.5} \\
RLF (0.5) & 13.9\tse{3.7} & 34.5\tse{7.4} & 5.1\tse{0.1} & 18.2\tse{2.6} & 5.2\tse{0.0} & 59.1\tse{0.5} \\
\textsc{LoopStop} & 11.8\tse{0.7} & 42.0\tse{7.1} & 31.9\tse{3.0} & 48.3\tse{5.2} & 15.6\tse{0.1} & 60.9\tse{0.5} \\
\bottomrule
\end{tabular}
\end{table}

\subsubsection{Sensitivity to the Memory and the Delay}
\label{app:sweep}
\begin{figure}[H]
\centering
\includegraphics[width=\linewidth]{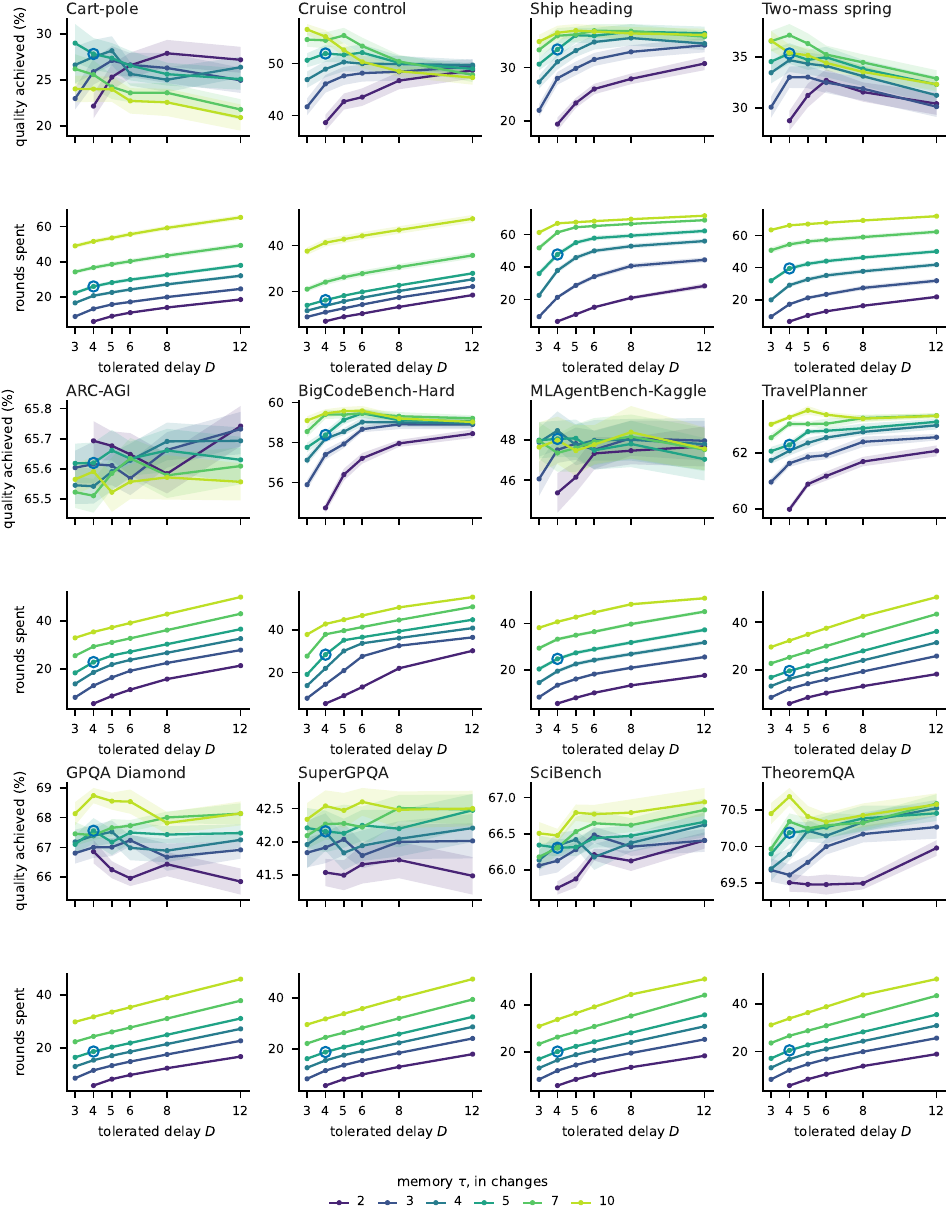}
\caption{Algorithm~\ref{alg:stop} over its memory $\mem$, in changes, and tolerated delay $D$,
in rounds. Quality achieved above and rounds spent below, mean over the trajectories of
each family. Each memory has a curve with a band of one standard error, and each plot has its own vertical range. The open circle
marks the setting used, $\mem = 5$ and $D = 4$. A memory of 2 changes has no point at $D = 3$,
where $\Lambda^* \le 0$.}
\label{fig:sweep}
\end{figure}

The memory and the delay are the only settings of \loopstop{}, and Figure~\ref{fig:sweep}
shows how its rounds and quality change with them.
In Figure~\ref{fig:sweep},
Algorithm~\ref{alg:stop} runs exactly as specified with the five constants of
\eqref{eq:derived} over memories of $2$ to $10$ changes and tolerated delays of $3$
to $12$ rounds. Both settings act in the same direction, since raising either setting raises the evidence that a
loop has to supply. Larger values of both settings therefore spend more rounds. A larger memory delays the stop
by about the memory, since the updates taken before settling stay in the average. On the
cruise-control loops at the delay used, the stop changes from $7.0$ rounds at a memory of
2 changes to $41.2$ rounds at a memory of 10 changes. Over the whole grid the
cruise-control quality is between $38.6\%$ and $56.5\%$, and the rounds spent range from
$7.0$ to $51.6$. The cart-pole quality instead peaks at the memory used and decreases beyond
it. The two families favor opposite memories. The cruise-control loops keep
improving while their evaluator still accepts, whereas the cart-pole loops reach their peak and
decrease within a few changes of settling.

At the memory used, the delay is the smallest value at which no single
round can reach the threshold. The memory used is the
smallest in the figure at which the algorithm achieved more than the previous version of the
algorithm. This comparison held on each of the four families with repeated seeds, as they
stood when the setting was fixed. At the setting used, the cruise-control quality is $51.9\%$ at $16.2$ rounds. The best cruise-control cell has the longest memory
in the figure and achieves $56.5\%$ at more rounds. The reason is that the model-evaluator scenarios of cruise control
keep increasing for 30 to 40 rounds. By then the cruise-control scenarios on the narrow criterion, with the inspector, and without an evaluator have decreased. An earlier
set of BigCodeBench-Hard trajectories was available when the memory was chosen, and the
trajectories reported here replaced it after the setting was fixed. The two
narrow-criterion scenarios of the cruise-control family were likewise added after the
setting was fixed.

\subsubsection{\loopstop{} with the Unchanged Rounds Left Unscored}
\label{app:ablation}
\loopstop{} scores a round that changed nothing, and the ablation below measures what that
score contributes by removing it.
Table~\ref{tab:ablate} runs Algorithm~\ref{alg:stop} on all the families with the
unchanged rounds left out of the algorithm. Such a round is then not scored after the warm-up,
does not shift the smoothed statistic toward $1$, and adds nothing before the
warm-up. Only the changing rounds then count. Leaving the unchanged rounds out changes the result in both directions. The ablation spends $46.3$ rounds on cruise
control, whereas \loopstop{} spends $16.2$ rounds. On cart-pole the values are $53.9$ rounds and
$26.1$ rounds. The extra rounds gain $3.7 \pm 1.1$ percentage points of quality on cruise control,
whose model-evaluator scenarios keep increasing for 30 to 40 rounds. On cart-pole the extra rounds give up
$6.9 \pm 2.0$ percentage points, since a loop whose evaluator has stopped accepting cannot
reach the threshold. Ship heading and two-mass spring gain $2.3 \pm
0.9$ and $2.4 \pm 0.5$ percentage points from the extra rounds, since their evaluator scenarios keep increasing slowly up to the
budget. In contrast, the extra rounds give up $3.0 \pm 0.7$,
$1.3 \pm 0.2$, $0.4 \pm 0.1$, and $1.1 \pm 0.2$ percentage points on GPQA Diamond, SuperGPQA, SciBench, and TheoremQA in this order.

\begin{table}[H]
\centering
\scriptsize
\setlength{\tabcolsep}{1.6pt}
\caption{\loopstop{} with the unchanged rounds left out of the algorithm, on all the families, scored by the protocol of Table~\ref{tab:main}.
The unchanged rounds are then not scored after the warm-up, do not shift the smoothed statistic, and add nothing before the
warm-up. Mean and
standard error over the seeds of a family.}
\label{tab:ablate}
\setlength{\tabcolsep}{1.3pt}
\begin{tabular}{lccccc}
\toprule
 & & \multicolumn{2}{c}{\textsc{LoopStop}} & \multicolumn{2}{c}{Unchanged rounds left unscored} \\
\cmidrule(lr){3-4}\cmidrule(lr){5-6}
Family & Loops & Rounds & Quality (\%) & Rounds & Quality (\%) \\
\midrule
Cart-pole & 200 & 26.1\tse{1.0} & 27.8\tse{1.7} & 53.9\tse{1.0} & 20.9\tse{1.6} \\
Cruise control & 200 & 16.2\tse{0.4} & 51.9\tse{1.6} & 46.3\tse{1.8} & 55.6\tse{1.2} \\
Ship heading & 200 & 47.7\tse{1.7} & 33.4\tse{1.5} & 65.4\tse{0.4} & 35.7\tse{1.3} \\
Two-mass spring & 200 & 39.5\tse{1.4} & 35.4\tse{1.0} & 63.3\tse{0.7} & 37.8\tse{0.9} \\
ARC-AGI & 44{,}834 & 22.9\tse{0.1} & 65.6\tse{0.1} & 35.0\tse{0.1} & 65.4\tse{0.0} \\
BigCodeBench-Hard & 13{,}427 & 28.4\tse{0.1} & 58.4\tse{0.2} & 40.3\tse{0.1} & 58.1\tse{0.2} \\
MLAgentBench-Kaggle & 240 & 24.8\tse{0.7} & 48.0\tse{0.9} & 35.3\tse{0.5} & 47.6\tse{0.8} \\
TravelPlanner & 10{,}800 & 19.5\tse{0.0} & 62.3\tse{0.1} & 33.6\tse{0.1} & 62.0\tse{0.1} \\
GPQA Diamond & 11{,}824 & 18.6\tse{0.1} & 67.6\tse{0.4} & 33.7\tse{0.1} & 64.6\tse{0.4} \\
SuperGPQA & 41{,}917 & 18.8\tse{0.0} & 42.2\tse{0.3} & 34.2\tse{0.0} & 40.8\tse{0.2} \\
SciBench & 34{,}727 & 20.2\tse{0.0} & 66.3\tse{0.1} & 32.5\tse{0.0} & 65.9\tse{0.1} \\
TheoremQA & 41{,}150 & 20.4\tse{0.0} & 70.2\tse{0.2} & 33.2\tse{0.0} & 69.1\tse{0.1} \\
\bottomrule
\end{tabular}
\end{table}

\subsection{How the Settings Are Chosen}
\label{app:choice}
A setting chosen on the same loops on which it is scored can look better than it would on
new loops. The first three subsections below measure this effect for the best budget, the choices
made in the design of \loopstop{}, and the settings chosen with a whole family left out. Appendix~\ref{app:tau-d} shows how the memory and the delay trade the speed of the stop against its reliability.

\subsubsection{The Best Budget per Scenario, Cross-Fitted}
\label{app:honest}
The best budget per scenario uses the true quality, so it is a reference and not a rule
that a loop can run. The measurement below shows how much of its quality remains once the budget
is chosen on other seeds. A cross-fitted score carries a standard error over the scored seeds. Each seed also chooses the budgets of the other folds, so this standard error leaves out the dependence between folds.
The last column of Table~\ref{tab:paired} compares \loopstop{} with budgets from the
same trajectories on which it is scored, with a single budget per scenario. Each budget is the
maximum of a curve whose standard error over seeds at that round ranges from $0.1$ percentage points on
\emph{ARC-AGI} to $7.3$ percentage points on \emph{cart-pole}. Part of that reference is therefore noise
selected by the maximum.

Table~\ref{tab:honest} chooses every scenario's budget on the
other seeds and scores it on the seed held out. The reference decreases from $59.7\%$ to $53.0\%$ on cruise control
and from $33.5\%$ to $25.7\%$ on cart-pole. On ARC-AGI and BigCodeBench-Hard the decrease is smaller, from $65.4\%$ to $65.3\%$ and from $58.8\%$ to
$58.4\%$. On MLAgentBench-Kaggle the reference decreases from $49.4\%$ to $46.7\%$. Against the
cross-fitted reference, \loopstop{} achieves more on cart-pole, ARC-AGI,
and MLAgentBench-Kaggle, e.g., $48.0\%$ against $46.7\%$ on MLAgentBench-Kaggle. \loopstop{} is also within a standard error of the reference on cruise control, with $51.9\%$ against $53.0\%$, and
level with it on BigCodeBench-Hard.

On ship heading and two-mass spring the reference decreases from $40.5\%$ to $37.2\%$
and from $43.1\%$ to $41.4\%$. The decrease on TravelPlanner is from $62.5\%$ to $61.8\%$, and the decrease on GPQA Diamond is from $68.4\%$ to $66.7\%$. The reference decreases less on the other three
question-answering families. \loopstop{} achieves less than the reference on ship heading and two-mass spring,
with $33.4\%$ against $37.2\%$ and $35.4\%$ against $41.4\%$, since their evaluator scenarios keep
increasing up to the budget. On SciBench \loopstop{} is within a standard error of the reference, with $66.3\%$ against $66.4\%$.
\loopstop{} is above the reference on TravelPlanner and GPQA Diamond, and also on SuperGPQA and TheoremQA. Per scenario, the ARC-AGI quality curves are flat after round $3$, so a budget
chosen for a single scenario is largely the round at which the noise peaked.

\begin{table}[H]
\centering
\footnotesize
\caption{The best budget per scenario, taken from the same trajectories and
cross-fitted over seeds, and the quality that \loopstop{} achieves. Mean and standard error over seeds, in percent. A cross-fitted budget is chosen on the other seeds and scored on the seed held out.}
\label{tab:honest}
\setlength{\tabcolsep}{5pt}
\begin{tabular}{lccc}
\toprule
Family & In-sample & Cross-fitted & \textsc{LoopStop} \\
\midrule
cart-pole & 33.5\tse{1.6} & 25.7\tse{1.6} & 27.8\tse{1.7} \\
cruise control & 59.7\tse{1.5} & 53.0\tse{1.5} & 51.9\tse{1.6} \\
ship heading & 40.5\tse{1.3} & 37.2\tse{1.3} & 33.4\tse{1.5} \\
two-mass spring & 43.1\tse{1.0} & 41.4\tse{1.0} & 35.4\tse{1.0} \\
ARC-AGI & 65.4\tse{0.1} & 65.3\tse{0.1} & 65.6\tse{0.1} \\
BigCodeBench-Hard & 58.8\tse{0.2} & 58.4\tse{0.2} & 58.4\tse{0.2} \\
MLAgentBench-Kaggle & 49.4\tse{0.5} & 46.7\tse{0.6} & 48.0\tse{0.9} \\
TravelPlanner & 62.5\tse{0.1} & 61.8\tse{0.1} & 62.3\tse{0.1} \\
GPQA Diamond & 68.4\tse{0.4} & 66.7\tse{0.4} & 67.6\tse{0.4} \\
SuperGPQA & 42.7\tse{0.3} & 41.9\tse{0.3} & 42.2\tse{0.3} \\
SciBench & 67.0\tse{0.1} & 66.4\tse{0.1} & 66.3\tse{0.1} \\
TheoremQA & 70.6\tse{0.1} & 69.6\tse{0.1} & 70.2\tse{0.2} \\
\bottomrule
\end{tabular}
\end{table}

\subsubsection{The Selection Effect}
\label{app:selection}
The algorithm was designed on the cruise-control, cart-pole, and ARC-AGI families and is
scored on the same trajectories. The thresholds of the baselines in Table~\ref{tab:main} are likewise chosen on the trajectories that they are
scored on, and
Table~\ref{tab:crossfit} chooses them with the scenario held out. Three choices were made on the data, namely the
demonstrated peak as the quantity to use, the form of the cap in the reference value $\kappa_k$,
and the memory. The form of the cap was chosen after two alternatives were measured, and the memory was chosen as Appendix~\ref{app:sweep}
states. The convention $\rho = \mem/2$ was fixed after the form of the cap had been
chosen. The delay and the constants $\forget$, $\kappa$, and $\Lambda^*$ derived in Appendix~\ref{app:constants} were not chosen on the data.

The threshold of each baseline and each part of \loopstop{} were chosen by the procedures
below. Each procedure either compares the measured quality of a few alternatives or derives a value
from the constants of the rule. For every baseline, every threshold on its grid was scored, and
the threshold with the highest quality averaged over all the families was kept. Three parts of
\loopstop{} were chosen by comparing the measured quality of a few alternatives on the
trajectories of the cruise-control, cart-pole, and ARC-AGI families. The memory was also compared on an earlier set of BigCodeBench-Hard trajectories.
The three parts are the following:
\begin{itemize}
\item The demonstrated peak raises the reference value $\kappa_k$ above $1$. With a
constant reference value, the rule stopped the trajectories whose changes share no direction
after about the same number of rounds as a fixed budget stops them, e.g., on ARC-AGI.
\item The form of the cap in $\kappa_k$ was chosen after two alternative forms were measured on
the same trajectories.
\item The memory is the smallest value in Figure~\ref{fig:sweep} at which the algorithm
achieved higher quality than the previous version. This comparison held on each family with repeated seeds at
that time, as Appendix~\ref{app:sweep} states.
\end{itemize}
The delay and the constants were derived without a comparison of other values. At the memory used, the delay
is the smallest number of rounds at which no single round can reach the threshold. The constants $\forget$, $\kappa$, and $\Lambda^*$ follow from the
memory and the delay by \eqref{eq:derived}, as Appendix~\ref{app:constants} derives.
Table~\ref{tab:selection} places the setting used among the 35 settings of
Figure~\ref{fig:sweep}. We find that a search for the highest quality on any of the three
families or on the mean over all the families would have chosen a different setting. The
setting used ranks below several other settings on each of these families and on the mean.

\begin{table}[H]
\centering
\scriptsize
\caption{The setting used, $(\mem, D) = (5, 4)$, among the 35 settings of
Figure~\ref{fig:sweep}. The best setting by quality achieved and its quality, the quality of
the setting used, each with the standard error over seeds, and its rank by quality, ranked on exact values. A rank of $1$ would mean that the setting used achieves the highest quality of the 35 settings.}
\label{tab:selection}
\begin{tabular}{lcccc}
\toprule
Family & Best setting $(\mem, D)$ & Its quality (\%) & Quality at $(5, 4)$ (\%) & Rank of $(5, 4)$ \\
\midrule
Cart-pole & $(5, 3)$ & 29.0\tse{2.1} & 27.8\tse{1.7} & 4 of 35 \\
Cruise control & $(10, 3)$ & 56.5\tse{1.0} & 51.9\tse{1.6} & 9 of 35 \\
ARC-AGI & $(2, 12)$ & 65.7\tse{0.1} & 65.6\tse{0.1} & 15 of 35 \\
\textbf{Mean} over all families & $(10, 4)$ & 53.0\tse{0.2} & 52.4\tse{0.3} & 11 of 35 \\
\bottomrule
\end{tabular}
\end{table}

Each component has a reason of its own. The reference value starts at the no-direction
level $1$ and grows with the peak. The reason is that a loop that has shown a direction and lost it has
settled. A loop that has not shown a direction can only be held to the lowest reference value whose score has
a non-negative mean after settling. The cap $\kappa$ of the reference value is the limit over many changes of the mean of $y_k$ at a signal-to-noise
ratio of $1$ under the mean-ratio approximation. An unchanged round is scored so that a loop that settles because its evaluator
stops accepting is still stopped. The memory covers the few consecutive changes over which an
improving loop keeps its direction. The memory and the delay are the same for every family,
whereas Table~\ref{tab:lofo} chooses every rule's setting, \loopstop{}'s memory and delay
included, with a whole family left out.

\subsubsection{Leave One Family Out}
\label{app:lofo}
Settings chosen on the other families carry over to the family left out. Table~\ref{tab:lofo}
chooses every rule's setting on all the other families and scores it on the family left out, for each
family in turn. The setting is each baseline's threshold and \loopstop{}'s memory $\mem$ and
delay $D$. The setting chosen maximizes the mean quality over the other families, as RLF's
threshold does in Table~\ref{tab:main}. This criterion gives PoR a patience of 50 rounds on every fold. We find that \loopstop{} then achieves the highest quality on every family. The mean quality of \loopstop{} over all the families is slightly above its mean in Table~\ref{tab:main}, at more rounds. These rounds are more than RLF uses and fewer than PoR and PoU use (Table~\ref{tab:lofo-choices}). The quality of \loopstop{} also exceeds the best budget per scenario of Table~\ref{tab:main} on ARC-AGI and BigCodeBench-Hard, together with TravelPlanner and TheoremQA. These gains come at more rounds except on TravelPlanner. A rule can exceed this reference, since the reference stops every loop of a scenario at the same round, whereas a rule stops each loop at its own round. Against Table~\ref{tab:main}, \loopstop{} loses most on
cart-pole, where the larger memory chosen on the other families runs past the peak.

\begin{table}[H]
\centering
\scriptsize
\setlength{\tabcolsep}{3pt}
\caption{Every setting chosen on the other families, scored on the family left out. The quality (\%) of running to the budget and of each rule, with the setting and the rounds of each rule in Table~\ref{tab:lofo-choices}. Highest quality among the rules in bold, within its standard error underlined.}
\label{tab:lofo}
\begin{tabular}{lc|cccc}
\toprule
 & \begin{tabular}[b]{@{}c@{}}Fixed-budget\\reference\end{tabular} & \multicolumn{4}{c}{Adaptive quality-blind rules} \\
\cmidrule(lr){2-2}\cmidrule(lr){3-6}
Family left out & Run to budget & PoR & PoU & RLF & \textsc{LoopStop} \\
\midrule
Cart-pole & 20.4\tse{1.6} & 20.4\tse{1.6} & 20.1\tse{1.5} & 20.7\tse{1.2} & \textbf{24.0}\tse{1.4} \\
Cruise control & 39.3\tse{1.1} & 39.2\tse{1.1} & 39.5\tse{1.1} & 35.3\tse{1.6} & \textbf{55.1}\tse{1.3} \\
Ship heading & 31.2\tse{0.9} & 29.8\tse{0.9} & 26.0\tse{0.9} & 18.6\tse{1.1} & \textbf{34.9}\tse{1.3} \\
Two-mass spring & 31.6\tse{0.7} & 31.2\tse{0.7} & 27.9\tse{0.8} & 24.3\tse{1.0} & \textbf{35.4}\tse{0.8} \\
ARC-AGI & 65.0\tse{0.1} & 65.0\tse{0.1} & 65.1\tse{0.1} & 65.2\tse{0.1} & \textbf{65.6}\tse{0.1} \\
BigCodeBench-Hard & 57.9\tse{0.1} & 57.8\tse{0.1} & 57.8\tse{0.1} & 54.1\tse{0.2} & \textbf{59.4}\tse{0.2} \\
MLAgentBench-Kaggle & 47.2\tse{0.8} & \underline{47.1}\tse{0.8} & \underline{47.3}\tse{0.8} & 44.5\tse{1.0} & \textbf{48.0}\tse{1.2} \\
TravelPlanner & 62.3\tse{0.1} & 62.3\tse{0.1} & 62.3\tse{0.1} & 59.6\tse{0.1} & \textbf{63.3}\tse{0.1} \\
GPQA Diamond & 67.0\tse{0.2} & 67.0\tse{0.2} & 67.1\tse{0.2} & 65.5\tse{0.4} & \textbf{67.4}\tse{0.2} \\
SuperGPQA & 41.6\tse{0.3} & 41.6\tse{0.3} & 41.6\tse{0.3} & 41.4\tse{0.2} & \textbf{42.5}\tse{0.2} \\
SciBench & 66.4\tse{0.2} & \underline{66.4}\tse{0.2} & \underline{66.4}\tse{0.2} & 65.3\tse{0.2} & \textbf{66.5}\tse{0.1} \\
TheoremQA & 69.9\tse{0.1} & 69.9\tse{0.1} & 70.0\tse{0.1} & 68.8\tse{0.2} & \textbf{70.7}\tse{0.1} \\
\midrule
\textbf{Mean} & 50.0\tse{0.2} & 49.8\tse{0.2} & 49.3\tse{0.2} & 46.9\tse{0.2} & \textbf{52.7}\tse{0.2} \\
\bottomrule
\end{tabular}
\end{table}

Table~\ref{tab:lofo-choices} lists the setting that each rule receives on each fold
and the rounds that it uses on the family left out. Table~\ref{tab:lofo-cost} repeats the selection
under the objective of Table~\ref{tab:crossfit}, which charges $0.2$ percentage points of quality per round used,
so that stopping earlier is rewarded. The settings
chosen under this objective and the rounds used are listed in Table~\ref{tab:lofo-cost-choices}. Under the charge the selection gives \loopstop{} a memory of $3$ changes and a
delay of $4$ rounds on most folds. \loopstop{} then stops after fewer rounds and stays ahead
of every baseline on the mean. Per family, \loopstop{} achieves the highest quality on MLAgentBench-Kaggle and on every controller
family except ship heading. On ARC-AGI, \loopstop{} is within a standard error of the best rule. On
ship heading running to the budget achieves more, and on the other 6 families a baseline achieves more, all at more rounds.

\begin{table}[H]
\centering
\scriptsize
\setlength{\tabcolsep}{2pt}
\caption{The setting that each rule receives when the family named is left out and the rounds that each rule uses on the family left out.
The setting is each baseline's threshold and \loopstop{}'s memory and delay, chosen on the other families to maximize the mean quality.}
\label{tab:lofo-choices}
\begin{tabular}{lcccc|ccccc}
\toprule
 & \multicolumn{4}{c|}{Setting chosen} & \multicolumn{5}{c}{Rounds used} \\
\cmidrule(lr){2-5}\cmidrule(lr){6-10}
Family left out & PoR & PoU & RLF & \textsc{LoopStop} $(\mem, D)$ & Run to budget & PoR & PoU & RLF & \textsc{LoopStop} \\
\midrule
Cart-pole & 50 & 30 & 0.5 & $(10, 4)$ & 100\tse{0.0} & 98.2\tse{0.4} & 92.5\tse{0.9} & 6.2\tse{0.5} & 51.6\tse{1.3} \\
Cruise control & 50 & 30 & 0.5 & $(10, 4)$ & 100\tse{0.0} & 93.8\tse{0.7} & 83.1\tse{1.0} & 21.1\tse{1.4} & 41.2\tse{1.7} \\
Ship heading & 50 & 15 & 0.5 & $(10, 3)$ & 100\tse{0.0} & 89.2\tse{1.1} & 59.5\tse{0.8} & 17.0\tse{1.6} & 61.2\tse{1.3} \\
Two-mass spring & 50 & 15 & 0.5 & $(10, 4)$ & 100\tse{0.0} & 93.7\tse{0.6} & 60.1\tse{0.8} & 15.4\tse{1.4} & 66.4\tse{0.5} \\
ARC-AGI & 50 & 30 & 0.5 & $(10, 4)$ & 60.0\tse{0.0} & 59.7\tse{0.1} & 59.5\tse{0.0} & 5.0\tse{0.0} & 35.5\tse{0.1} \\
BigCodeBench-Hard & 50 & 30 & 0.5 & $(10, 4)$ & 60.0\tse{0.0} & 57.6\tse{0.0} & 55.6\tse{0.1} & 5.1\tse{0.0} & 42.8\tse{0.0} \\
MLAgentBench-Kaggle & 50 & 30 & 0.5 & $(10, 4)$ & 60.0\tse{0.0} & 59.7\tse{0.1} & 56.5\tse{0.4} & 6.8\tse{0.3} & 40.7\tse{0.4} \\
TravelPlanner & 50 & 30 & 0.5 & $(10, 4)$ & 60.0\tse{0.0} & 60.0\tse{0.0} & 59.9\tse{0.0} & 5.1\tse{0.0} & 32.3\tse{0.1} \\
GPQA Diamond & 50 & 30 & 0.5 & $(7, 4)$ & 60.0\tse{0.0} & 60.0\tse{0.0} & 59.7\tse{0.0} & 5.0\tse{0.0} & 24.3\tse{0.1} \\
SuperGPQA & 50 & 30 & 0.5 & $(10, 4)$ & 60.0\tse{0.0} & 59.9\tse{0.0} & 59.7\tse{0.0} & 5.0\tse{0.0} & 31.7\tse{0.0} \\
SciBench & 50 & 30 & 0.5 & $(10, 4)$ & 60.0\tse{0.0} & 59.9\tse{0.0} & 59.7\tse{0.0} & 5.0\tse{0.0} & 33.9\tse{0.0} \\
TheoremQA & 50 & 30 & 0.5 & $(10, 4)$ & 60.0\tse{0.0} & 59.8\tse{0.0} & 59.5\tse{0.0} & 5.0\tse{0.0} & 33.8\tse{0.0} \\
\midrule
\textbf{Mean} &  &  &  &  & 73.3\tse{0.0} & 71.0\tse{0.1} & 63.8\tse{0.2} & 8.5\tse{0.2} & 41.3\tse{0.2} \\
\bottomrule
\end{tabular}
\end{table}

\begin{table}[H]
\centering
\scriptsize
\setlength{\tabcolsep}{3pt}
\caption{Table~\ref{tab:lofo} with every setting chosen on the other families to
minimize $1 - q + 0.002\,t$, the objective of Table~\ref{tab:crossfit}.}
\label{tab:lofo-cost}
\begin{tabular}{lc|cccc}
\toprule
 & \begin{tabular}[b]{@{}c@{}}Fixed-budget\\reference\end{tabular} & \multicolumn{4}{c}{Adaptive quality-blind rules} \\
\cmidrule(lr){2-2}\cmidrule(lr){3-6}
Family left out & Run to budget & PoR & PoU & RLF & \textsc{LoopStop} \\
\midrule
Cart-pole & 20.4\tse{1.6} & 20.2\tse{1.1} & 21.5\tse{1.3} & 20.7\tse{1.2} & \textbf{25.9}\tse{1.4} \\
Cruise control & 39.3\tse{1.1} & 35.4\tse{1.5} & 31.3\tse{0.9} & 35.3\tse{1.6} & \textbf{43.5}\tse{1.7} \\
Ship heading & 31.2\tse{0.9} & 17.4\tse{1.0} & 20.8\tse{0.7} & 18.6\tse{1.1} & \textbf{25.9}\tse{1.0} \\
Two-mass spring & 31.6\tse{0.7} & 21.4\tse{0.8} & 23.2\tse{0.7} & 24.3\tse{1.0} & \textbf{33.0}\tse{1.1} \\
ARC-AGI & 65.0\tse{0.1} & 64.9\tse{0.0} & \textbf{65.7}\tse{0.1} & 65.2\tse{0.1} & \underline{65.6}\tse{0.1} \\
BigCodeBench-Hard & 57.9\tse{0.1} & 54.9\tse{0.1} & \textbf{58.8}\tse{0.2} & 54.1\tse{0.2} & 57.4\tse{0.2} \\
MLAgentBench-Kaggle & 47.2\tse{0.8} & 45.3\tse{0.8} & \underline{47.0}\tse{0.9} & 44.5\tse{1.0} & \textbf{47.5}\tse{0.6} \\
TravelPlanner & 62.3\tse{0.1} & 61.0\tse{0.1} & \textbf{62.5}\tse{0.1} & 59.6\tse{0.1} & 61.6\tse{0.1} \\
GPQA Diamond & 67.0\tse{0.2} & \textbf{67.7}\tse{0.4} & 66.4\tse{0.3} & 65.5\tse{0.4} & 66.0\tse{0.3} \\
SuperGPQA & 41.6\tse{0.3} & \textbf{42.3}\tse{0.3} & \underline{42.2}\tse{0.2} & 41.4\tse{0.2} & 41.9\tse{0.2} \\
SciBench & 66.4\tse{0.2} & \underline{66.5}\tse{0.2} & \textbf{66.6}\tse{0.1} & 65.3\tse{0.2} & 66.1\tse{0.2} \\
TheoremQA & 69.9\tse{0.1} & \textbf{70.3}\tse{0.1} & 70.0\tse{0.2} & 68.8\tse{0.2} & 69.6\tse{0.1} \\
\midrule
\textbf{Mean} & 50.0\tse{0.2} & 47.3\tse{0.2} & 48.0\tse{0.2} & 46.9\tse{0.2} & \textbf{50.3}\tse{0.2} \\
\bottomrule
\end{tabular}
\end{table}

\begin{table}[H]
\centering
\scriptsize
\setlength{\tabcolsep}{2pt}
\caption{Table~\ref{tab:lofo-choices} under the objective that charges $0.2$ percentage points of
quality per round.}
\label{tab:lofo-cost-choices}
\begin{tabular}{lcccc|ccccc}
\toprule
 & \multicolumn{4}{c|}{Setting chosen} & \multicolumn{5}{c}{Rounds used} \\
\cmidrule(lr){2-5}\cmidrule(lr){6-10}
Family left out & PoR & PoU & RLF & \textsc{LoopStop} $(\mem, D)$ & Run to budget & PoR & PoU & RLF & \textsc{LoopStop} \\
\midrule
Cart-pole & 5 & 3 & 0.5 & $(3, 4)$ & 100\tse{0.0} & 46.8\tse{0.6} & 35.1\tse{1.3} & 6.2\tse{0.5} & 13.5\tse{0.4} \\
Cruise control & 5 & 3 & 0.5 & $(2, 6)$ & 100\tse{0.0} & 50.4\tse{0.6} & 37.3\tse{0.9} & 21.1\tse{1.4} & 10.3\tse{0.2} \\
Ship heading & 5 & 3 & 0.5 & $(2, 6)$ & 100\tse{0.0} & 44.8\tse{0.2} & 38.4\tse{0.9} & 17.0\tse{1.6} & 15.2\tse{0.5} \\
Two-mass spring & 5 & 3 & 0.5 & $(3, 4)$ & 100\tse{0.0} & 45.8\tse{0.2} & 44.5\tse{0.7} & 15.4\tse{1.4} & 17.2\tse{0.7} \\
ARC-AGI & 5 & 3 & 0.5 & $(3, 4)$ & 60.0\tse{0.0} & 44.2\tse{0.1} & 32.8\tse{0.4} & 5.0\tse{0.0} & 13.1\tse{0.1} \\
BigCodeBench-Hard & 5 & 3 & 0.5 & $(3, 4)$ & 60.0\tse{0.0} & 32.3\tse{0.1} & 34.5\tse{0.1} & 5.1\tse{0.0} & 14.5\tse{0.0} \\
MLAgentBench-Kaggle & 5 & 3 & 0.5 & $(3, 4)$ & 60.0\tse{0.0} & 36.0\tse{0.2} & 27.7\tse{0.5} & 6.8\tse{0.3} & 13.6\tse{0.6} \\
TravelPlanner & 5 & 3 & 0.5 & $(3, 4)$ & 60.0\tse{0.0} & 46.9\tse{0.1} & 32.9\tse{0.1} & 5.1\tse{0.0} & 11.9\tse{0.1} \\
GPQA Diamond & 5 & 3 & 0.5 & $(2, 6)$ & 60.0\tse{0.0} & 38.8\tse{0.2} & 20.4\tse{0.1} & 5.0\tse{0.0} & 9.8\tse{0.0} \\
SuperGPQA & 5 & 3 & 0.5 & $(3, 4)$ & 60.0\tse{0.0} & 39.0\tse{0.1} & 25.0\tse{0.1} & 5.0\tse{0.0} & 11.6\tse{0.0} \\
SciBench & 5 & 3 & 0.5 & $(3, 4)$ & 60.0\tse{0.0} & 38.5\tse{0.0} & 31.7\tse{0.0} & 5.0\tse{0.0} & 12.0\tse{0.0} \\
TheoremQA & 5 & 3 & 0.5 & $(3, 4)$ & 60.0\tse{0.0} & 37.9\tse{0.1} & 30.1\tse{0.1} & 5.0\tse{0.0} & 12.1\tse{0.0} \\
\midrule
\textbf{Mean} &  &  &  &  & 73.3\tse{0.0} & 41.8\tse{0.1} & 32.5\tse{0.2} & 8.5\tse{0.2} & 12.9\tse{0.1} \\
\bottomrule
\end{tabular}
\end{table}

\subsubsection{Choosing the Memory and the Delay}
\label{app:tau-d}
Deciding whether a loop is still improving is a hypothesis test between updates that share a
direction and updates that do not. As in any hypothesis test, a signal that is weak against the
noise of the observations needs many observations before a test can separate it from the noise.
The coherence compares the shared part of the recent updates with their scatter. Over $W$
rounds of updates that are independent with a common distribution, the squared magnitude of the
shared part grows as $W^2\|\E u\|^2$, and that of the noise grows as $W\,\E\|u-\E u\|^2$ (proof of
Theorem~\ref{pr:cert}). Their ratio is $W\dn$, with $\dn$ being the squared signal-to-noise ratio
of a single update in Theorem~\ref{thm:rest}. A direction therefore contributes as much as the noise
only after about $1/\dn$ rounds, which is why the memory covers several changes. An improvement with
a small $\dn$ or an improvement that begins only after a plateau has little effect on the coherence at
the stop. A detector with further knowledge of the updates, e.g., of the coordinates that carry the
noise, may separate such a direction earlier.

The memory $\mem$ and the tolerated delay $D$ decide how much evidence \loopstop{} collects before
it stops. The memory sets how many recent updates the statistic averages over, and the delay sets
how many rounds of evidence a stop requires. Together they set the threshold
$\Lambda^* = ((\mem-1)D-(\mem+1))/2$, which increases with both $\mem$ and $D$.
Theorem~\ref{thm:test} states the resulting tradeoff between the reliability and the speed of the
stop:
\begin{itemize}[leftmargin=1.5em,topsep=1pt,itemsep=0pt]
\item \textbf{Reliability (Theorem~\ref{thm:test}(i)).} At a fixed memory, a larger delay raises the threshold and lowers the bound on the probability
that \loopstop{} stops a loop whose updates still share a direction, under the conditions of part (i). This bound
decreases exponentially in the threshold at a fixed margin $\delta$ and a fixed bound $B$. A larger memory also raises $B = \mem$, so at a fixed $\delta$ the bound
can increase with the memory. The bound decreases with the memory if $\delta$ is a fixed share of $B - \kappa$, as in the window column of Table~\ref{tab:tau-d}. With a larger $\mem$, the statistic also averages over
more updates, which lowers the limit $\rest = 1/\mem$ of the noise level (Theorem~\ref{thm:rest}).
\item \textbf{Speed (Theorem~\ref{thm:test}(ii)).} A higher threshold also lets more rounds pass
between settling and the stop. The threshold is set so that the bound of part (ii) at the cap
equals $D$, and Appendix~\ref{app:constants} bounds the delay of a running loop at the cap.
\end{itemize}
A deployment that aims to miss fewer later improvements should increase $\mem$ if the loop
improves through a weak direction, e.g., through edits that partly offset each other. A larger
$\mem$ then separates that direction from the noise. The deployment should increase $D$ if the
loop improves with a clear direction but has plateaus between improvements, since a larger $D$ waits
more rounds after the direction decays. Both choices cost more rounds.

Table~\ref{tab:tau-d} gives \loopstop{} at several values of $(\mem, D)$, together with the
longest window over which the bound of Theorem~\ref{thm:test}(i) can stay below $1$. We find that a larger
$\mem$ or $D$ lowers the share of loops with a later better round, at more rounds. The share of
BigCodeBench-Hard loops stopped before a later solution decreases in the same way. Of these values,
$(10, 4)$ achieves the highest quality, namely a quality of $53.0\%$ at $42.4$ rounds. The main
results use $(5, 4)$, which achieves a quality of $52.4\%$ at $25.3$ rounds. At $(10, 8)$
\loopstop{} achieves a quality of $52.1\%$ at $49.7$ rounds, since the extra rounds also expose
the loops to later losses (Appendix~\ref{app:after-stop}).

\begin{table}[H]
\centering
\scriptsize
\setlength{\tabcolsep}{4pt}
\caption{\loopstop{} at several values of the memory $\mem$ and the delay $D$, as means over all
the families. The window of Theorem~\ref{thm:test}(i) is the largest integer $n$ at which its bound stays
below $1$, at $\gamma = 0$ and the margin $\delta = B - \kappa = (\mem - 1)/2$, which is a limiting value, since $y_k < B$ at every change. A later better round is
a round after the stop, within the budget, whose quality exceeds the quality at the stop by more
than $1$ percentage point. Missed is the share of BigCodeBench-Hard loops unsolved at the stop
although a later round is solved, as in Table~\ref{tab:success}. Standard errors are over seeds.}
\label{tab:tau-d}
\begin{tabular}{ccccccc}
\toprule
$(\mem, D)$ & $\Lambda^*$ & Window (rounds) & Rounds used & Quality (\%) & Later better round (\%) & Missed (\%) \\
\midrule
$(3, 4)$ & 2 & 2 & 13.6\tse{0.1} & 50.8\tse{0.2} & 52.4\tse{0.6} & 13.6\tse{0.3} \\
$(4, 4)$ & 3.5 & 3 & 20.2\tse{0.2} & 51.8\tse{0.3} & 47.4\tse{0.6} & 12.3\tse{0.3} \\
$(5, 4)$ & 5 & 4 & 25.3\tse{0.2} & 52.4\tse{0.3} & 44.2\tse{0.6} & 11.2\tse{0.3} \\
$(7, 4)$ & 8 & 7 & 33.7\tse{0.2} & 52.9\tse{0.3} & 38.1\tse{0.5} & 9.6\tse{0.2} \\
$(10, 4)$ & 12.5 & 9 & 42.4\tse{0.2} & 53.0\tse{0.2} & 32.2\tse{0.4} & 8.5\tse{0.2} \\
$(5, 3)$ & 3 & 2 & 20.5\tse{0.2} & 52.0\tse{0.3} & 47.5\tse{0.6} & 12.6\tse{0.3} \\
$(5, 6)$ & 9 & 17 & 30.1\tse{0.2} & 52.6\tse{0.3} & 41.5\tse{0.5} & 9.8\tse{0.3} \\
$(5, 8)$ & 13 & 64 & 33.1\tse{0.2} & 52.3\tse{0.2} & 39.8\tse{0.5} & 9.4\tse{0.3} \\
$(10, 8)$ & 30.5 & 242 & 49.7\tse{0.2} & 52.1\tse{0.2} & 27.1\tse{0.5} & 5.5\tse{0.2} \\
\bottomrule
\end{tabular}
\end{table}

In practice, $\mem$ and $D$ can be chosen for the balance of quality and rounds that a deployment
needs. The selection of Table~\ref{tab:lofo} maximizes the quality alone and picks $(10, 4)$ on most folds.
This larger memory accounts for the extra rounds of \loopstop{} in Table~\ref{tab:lofo-choices},
since the warm-up of \loopstop{} lasts until the $\mem$-th change of a loop.
The selection of Table~\ref{tab:select} instead chooses $(\mem, D)$ on the other families and
scores the choice on the family left out. This selection maximizes either the mean quality minus a cost per
round or the mean quality under a limit on the mean rounds. A higher cost per round selects a smaller $\mem$ and fewer
rounds. Under a limit of $25$ rounds, the selection achieves a quality of $52.3\%$ at $24.1$
rounds. The memory $\mem$ thus sets the tradeoff. For example, $\mem = 3$ suits a loop whose rounds are
expensive, and $\mem = 10$ suits a loop whose quality matters most.

\begin{table}[H]
\centering
\scriptsize
\setlength{\tabcolsep}{4pt}
\caption{The values of $(\mem, D)$ chosen most frequently on the other families, scored on the
family left out, as means over all the families. Costs are in percentage points of quality per
round. Standard errors are over seeds.}
\label{tab:select}
\begin{tabular}{lccc}
\toprule
Selection on the other families & $(\mem, D)$ & Quality (\%) & Rounds used \\
\midrule
Highest quality, cost 0 & $(10, 4)$ & 52.7\tse{0.2} & 41.3\tse{0.2} \\
Cost 0.05 per round & $(7, 4)$ & 52.2\tse{0.2} & 31.1\tse{0.2} \\
Cost 0.1 per round & $(5, 3)$ & 51.7\tse{0.3} & 20.8\tse{0.2} \\
Cost 0.2 per round & $(3, 4)$ & 50.3\tse{0.2} & 12.9\tse{0.1} \\
Mean rounds at most 20 & $(3, 6)$ & 51.5\tse{0.2} & 19.9\tse{0.2} \\
Mean rounds at most 25 & $(4, 5)$ & 52.3\tse{0.3} & 24.1\tse{0.2} \\
\midrule
Main results & $(5, 4)$ & 52.4\tse{0.3} & 25.3\tse{0.2} \\
\bottomrule
\end{tabular}
\end{table}

\subsection{Results by Mechanism, Seed, and Scenario}
\label{app:breakdown}
The tables of Section~\ref{sec:experiments} average over the scenarios and seeds of a
family. The five subsections below split these averages by mechanism, seed, and scenario, and
they split the evidence of \loopstop{} into its two sources.

\subsubsection{The Rules Split by Mechanism}
\label{app:split-mechanism}
\begin{figure}[H]
\centering
\includegraphics[width=\linewidth]{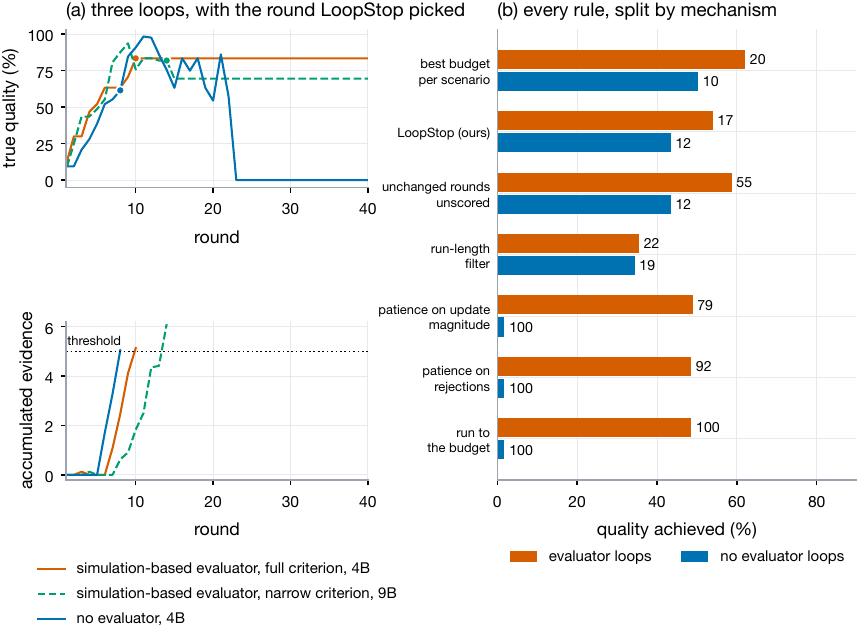}
\caption{\loopstop{} on three loops and every rule. \emph{(a)} True quality by round, the chosen
round marked, $\Lambda_t$ below. \emph{(b)} Quality every rule achieves on the cruise-control
loops with and without an evaluator, rounds next to each bar.}
\label{fig:detector}
\end{figure}

The presence of an evaluator decides whether the artifact of a loop keeps changing, and this
mechanism decides where each rule stops.
Figure~\ref{fig:detector} draws the sum $\Lambda_t$
against the round on three loops and the quality that every rule of
Tables~\ref{tab:main} and~\ref{tab:ablate} achieves split by mechanism.

\subsubsection{Paired Differences by Seed}
\label{app:paired}
Table~\ref{tab:paired}
gives the difference in quality achieved between \loopstop{} and every other rule, which is computed
within a seed and then averaged. The seed-to-seed variation that both rules share therefore
vanishes from the difference. A positive value means that \loopstop{} achieves more. Against leaving the unchanged
rounds unscored, \loopstop{} is $6.9 \pm 2.0$ percentage points above on cart-pole. On cruise control, whose model-evaluator scenarios keep increasing,
\loopstop{} is $3.7 \pm 1.1$ percentage points below. On \emph{ARC-AGI} the difference is
$0.2 \pm 0.1$ percentage points, and on BigCodeBench-Hard it is $0.3 \pm 0.1$ percentage points. The difference is
about a standard error above zero on MLAgentBench-Kaggle,
where two of the four scenarios apply every proposal. Against the same ablation \loopstop{} is $0.3 \pm 0.1$ percentage points above on
TravelPlanner, and the remaining families are discussed with the ablation above.

\begin{table}[H]
\centering
\tiny
\setlength{\tabcolsep}{1.5pt}
\caption{Quality achieved by \loopstop{} minus that of each rule, paired by seed, mean and
standard error over seeds in percentage points. A positive value favors \loopstop{}. The columns hold the rules of
Table~\ref{tab:main}, the ablation of Table~\ref{tab:ablate}, and the two fixed budgets.}
\label{tab:paired}
\begin{tabular}{lcccccc}
\toprule
Family & \begin{tabular}[b]{@{}c@{}}PoR\\\citep{openhands2026stuck}\end{tabular} & \begin{tabular}[b]{@{}c@{}}PoU\\\citep{shrivastava2026semantic}\end{tabular} & \begin{tabular}[b]{@{}c@{}}RLF\\\citep{adams2007bayesian}\end{tabular} & \begin{tabular}[b]{@{}c@{}}Unchanged rounds\\left unscored\end{tabular} & \begin{tabular}[b]{@{}c@{}}Run to the budget\\(\citealp{wang2025openhands},\\\citealp{wu2023autogen, yang2024sweagent})\end{tabular} & \begin{tabular}[b]{@{}c@{}}Best budget\\per scenario\end{tabular} \\
\midrule
Cart-pole & +7.4\tse{2.2} & +7.7\tse{1.9} & +7.1\tse{2.1} & +6.9\tse{2.0} & +7.4\tse{2.3} & \textminus{}5.7\tse{1.7} \\
Cruise control & +12.7\tse{2.2} & +12.4\tse{2.3} & +16.6\tse{1.6} & \textminus{}3.7\tse{1.1} & +12.6\tse{2.2} & \textminus{}7.8\tse{1.2} \\
Ship heading & +3.6\tse{1.0} & +5.4\tse{1.2} & +14.8\tse{1.2} & \textminus{}2.3\tse{0.9} & +2.2\tse{1.1} & \textminus{}7.2\tse{1.3} \\
Two-mass spring & +4.2\tse{1.0} & +5.6\tse{1.0} & +11.1\tse{1.2} & \textminus{}2.4\tse{0.5} & +3.7\tse{0.9} & \textminus{}7.7\tse{1.2} \\
ARC-AGI & +0.6\tse{0.1} & +0.5\tse{0.1} & +0.4\tse{0.1} & +0.2\tse{0.1} & +0.6\tse{0.1} & +0.2\tse{0.1} \\
BigCodeBench-Hard & +0.6\tse{0.2} & +0.6\tse{0.2} & +4.2\tse{0.3} & +0.3\tse{0.1} & +0.5\tse{0.2} & \textminus{}0.4\tse{0.2} \\
MLAgentBench-Kaggle & +0.9\tse{0.8} & +0.7\tse{0.8} & +3.5\tse{1.3} & +0.4\tse{0.4} & +0.8\tse{0.8} & \textminus{}1.4\tse{1.0} \\
TravelPlanner & 0.0\tse{0.2} & 0.0\tse{0.2} & +2.7\tse{0.1} & +0.3\tse{0.1} & 0.0\tse{0.2} & \textminus{}0.3\tse{0.2} \\
GPQA Diamond & +0.5\tse{0.4} & +0.5\tse{0.4} & +2.1\tse{0.4} & +3.0\tse{0.7} & +0.5\tse{0.4} & \textminus{}0.9\tse{0.5} \\
SuperGPQA & +0.6\tse{0.2} & +0.5\tse{0.2} & +0.8\tse{0.2} & +1.3\tse{0.2} & +0.6\tse{0.2} & \textminus{}0.5\tse{0.2} \\
SciBench & \textminus{}0.1\tse{0.3} & \textminus{}0.1\tse{0.3} & +1.0\tse{0.2} & +0.4\tse{0.1} & \textminus{}0.1\tse{0.3} & \textminus{}0.7\tse{0.1} \\
TheoremQA & +0.3\tse{0.2} & +0.2\tse{0.2} & +1.3\tse{0.2} & +1.1\tse{0.2} & +0.3\tse{0.2} & \textminus{}0.5\tse{0.1} \\
\bottomrule
\end{tabular}
\end{table}

\subsubsection{The Cruise-Control Family by Evaluator}
\label{app:cruise-evaluator}
The cruise-control family holds scenarios with and without an evaluator, which stop in
different ways.
Table~\ref{tab:split} therefore splits the cruise-control row of Table~\ref{tab:main} into the
8 scenarios with an evaluator and the two scenarios without an evaluator. With an evaluator
\loopstop{} stops at $17.2$ rounds and achieves a quality of $54.0\%$, whereas the best budget
per scenario achieves $62.1\%$ at $20.1$ rounds. PoR stops after $92.2$ rounds there and achieves $48.5\%$, and PoU stops after $78.9$ rounds and
achieves $48.9\%$. Both rules are within a standard error of running to the budget at $48.6\%$ and below \loopstop{}. On the two
no-evaluator scenarios the patience rules rarely
stop the loop and spend the
budget. \loopstop{} stops those loops at $12.2$ rounds, which is about two rounds after the best budget per
scenario at $10.5$ rounds. There \loopstop{} achieves a quality of $43.4\%$, and the best budget per scenario achieves $50.3\%$.

\begin{table}[H]
\centering
\scriptsize
\setlength{\tabcolsep}{1.6pt}
\caption{The cruise-control family, all scenarios and split by evaluator. Rounds are
the mean over the 20 seeds, and quality is their mean and standard error, each seed
averaged over the column's scenarios. The blocks hold the rules, the ablation of Table~\ref{tab:ablate},
and the two fixed budgets.}
\label{tab:split}
\begin{tabular}{>{\raggedright\arraybackslash}p{4.0cm}cccccc}
\toprule
 & \multicolumn{2}{c}{All 10 scenarios} & \multicolumn{2}{c}{8 with an evaluator} & \multicolumn{2}{c}{Two without} \\
\cmidrule(lr){2-3}\cmidrule(lr){4-5}\cmidrule(lr){6-7}
Rule & Rounds & Quality (\%) & Rounds & Quality (\%) & Rounds & Quality (\%) \\
\midrule
PoR {\tiny\citep{openhands2026stuck}} & 93.8\tse{0.7} & 39.2\tse{1.1} & 92.2\tse{0.9} & 48.5\tse{1.3} & 100.0\tse{0.0} & 1.8\tse{1.2} \\
PoU {\tiny\citep{shrivastava2026semantic}} & 83.1\tse{1.0} & 39.5\tse{1.1} & 78.9\tse{1.3} & 48.9\tse{1.3} & 100.0\tse{0.0} & 1.8\tse{1.2} \\
RLF {\tiny\citep{adams2007bayesian}} & 21.1\tse{1.4} & 35.3\tse{1.6} & 21.7\tse{1.0} & 35.5\tse{1.3} & 18.9\tse{4.3} & 34.4\tse{5.3} \\
\textsc{LoopStop} (ours) & 16.2\tse{0.4} & 51.9\tse{1.6} & 17.2\tse{0.4} & 54.0\tse{1.4} & 12.2\tse{0.5} & 43.4\tse{4.5} \\
\midrule
rounds that changed nothing left unscored & 46.3\tse{1.8} & 55.6\tse{1.2} & 54.8\tse{2.2} & 58.7\tse{1.0} & 12.2\tse{0.5} & 43.4\tse{4.5} \\
\midrule
run to the budget {\tiny\citep{wang2025openhands, wu2023autogen, yang2024sweagent}} & 100.0\tse{0.0} & 39.3\tse{1.1} & 100.0\tse{0.0} & 48.6\tse{1.3} & 100.0\tse{0.0} & 1.8\tse{1.2} \\
best budget per scenario & 18.2\tse{0.0} & 59.7\tse{1.5} & 20.1\tse{0.0} & 62.1\tse{1.5} & 10.5\tse{0.0} & 50.3\tse{3.4} \\
\bottomrule
\end{tabular}
\end{table}

\subsubsection{Every Scenario on Its Own}
\label{app:scenarios}

A family mean can hide a scenario on which a rule stops much too early or too late, so
every scenario is given on its own below.
Table~\ref{tab:percond} gives Table~\ref{tab:main} for every scenario on its own, with
rounds used and quality achieved by every rule. Each baseline runs at its setting of
Table~\ref{tab:main}, and every value carries the standard error over the seeds of the scenario.
The table adds CUSUM, which is Page's cumulative sum on the accept decisions with the settings of
Table~\ref{tab:rules}. The scenarios differ in where a rule stops. On the mean over the families, every baseline of Table~\ref{tab:main} spends more rounds on the scenarios that apply every change than on those whose
evaluator can reject (Table~\ref{tab:allocation}). The ranges over single scenarios overlap. For example, PoR spends 59.4 to 100 rounds on the first kind and 53.0 to 100 rounds on the
second kind. \loopstop{} instead spends 11.8 to 27.4 rounds on the first kind.

{\scriptsize
\setlength{\tabcolsep}{2.5pt}
\renewcommand{\arraystretch}{1.2}
\setlength{\LTcapwidth}{\linewidth}
\begin{longtable}{@{}>{\raggedright\arraybackslash}p{88pt}l*{2}{>{\centering\arraybackslash}p{29pt}}|*{4}{>{\centering\arraybackslash}p{29pt}}>{\centering\arraybackslash}p{33pt}@{}}
\caption{Every rule of Table~\ref{tab:main} on every scenario, and CUSUM, Page's cumulative
sum on the accept decisions, whose settings Table~\ref{tab:rules} gives. Rounds used and quality achieved in percent,
mean over the seeds of the scenario with the standard error. Each
baseline runs at its setting of Table~\ref{tab:main}. Best budget is the best budget per scenario, which uses the true quality and stops every loop of a scenario at the same round. A rule can therefore exceed it.}
\label{tab:percond} \\
\toprule
 & & \multicolumn{2}{c}{Fixed-budget references} & \multicolumn{5}{c}{Adaptive quality-blind rules} \\
\cmidrule(lr){3-4}\cmidrule(lr){5-9}
Scenario & & Run to the budget & Best budget & PoR & CUSUM & PoU & RLF & \textsc{LoopStop} \\
\midrule
\endfirsthead
\multicolumn{9}{@{}l}{\emph{Table~\ref{tab:percond}, continued}} \\
\toprule
 & & \multicolumn{2}{c}{Fixed-budget references} & \multicolumn{5}{c}{Adaptive quality-blind rules} \\
\cmidrule(lr){3-4}\cmidrule(lr){5-9}
Scenario & & Run to the budget & Best budget & PoR & CUSUM & PoU & RLF & \textsc{LoopStop} \\
\midrule
\endhead
\midrule
\multicolumn{9}{r@{}}{\emph{continued on the next page}} \\
\endfoot
\bottomrule
\endlastfoot
\multicolumn{9}{l}{\emph{cart-pole}} \\
\multirow{2}{88pt}{\raggedright model evaluator, 4B} & rounds & 100\tse{0.0} & 23.0\tse{0.0} & 98.2\tse{1.8} & 93.3\tse{4.0} & 94.7\tse{3.4} & 5.2\tse{0.1} & 32.9\tse{4.0} \\*
 & quality (\%) & 37.4\tse{6.5} & 43.8\tse{6.2} & 37.4\tse{6.5} & 38.6\tse{6.5} & 36.0\tse{6.2} & 20.5\tse{3.1} & 41.7\tse{5.6} \\
\multirow{2}{88pt}{\raggedright model evaluator, 9B} & rounds & 100\tse{0.0} & 23.0\tse{0.0} & 100\tse{0.0} & 94.8\tse{3.6} & 96.5\tse{2.9} & 5.1\tse{0.1} & 31.9\tse{3.0} \\*
 & quality (\%) & 37.5\tse{5.7} & 48.9\tse{5.6} & 37.5\tse{5.7} & 35.3\tse{5.9} & 38.0\tse{5.7} & 18.2\tse{2.6} & 48.3\tse{5.2} \\
\multirow{2}{88pt}{\raggedright inspector, 4B} & rounds & 100\tse{0.0} & 2.0\tse{0.0} & 100\tse{0.0} & 100\tse{0.0} & 99.2\tse{0.8} & 6.3\tse{0.6} & 17.1\tse{0.9} \\*
 & quality (\%) & 0.0\tse{0.0} & 12.0\tse{4.3} & 0.0\tse{0.0} & 0.0\tse{0.0} & 0.0\tse{0.0} & 7.4\tse{3.8} & 4.0\tse{4.0} \\
\multirow{2}{88pt}{\raggedright inspector, 9B} & rounds & 100\tse{0.0} & 10.0\tse{0.0} & 97.5\tse{2.4} & 99.0\tse{1.0} & 100\tse{0.0} & 6.2\tse{0.7} & 16.6\tse{1.4} \\*
 & quality (\%) & 5.1\tse{4.0} & 29.9\tse{7.3} & 5.1\tse{4.0} & 5.1\tse{4.0} & 5.1\tse{4.0} & 25.7\tse{6.1} & 9.6\tse{4.2} \\
\multirow{2}{88pt}{\raggedright no evaluator, 4B} & rounds & 100\tse{0.0} & 3.0\tse{0.0} & 100\tse{0.0} & 100\tse{0.0} & 100\tse{0.0} & 10.8\tse{4.7} & 14.8\tse{1.0} \\*
 & quality (\%) & 2.2\tse{2.2} & 7.3\tse{3.4} & 2.2\tse{2.2} & 2.2\tse{2.2} & 2.2\tse{2.2} & 3.6\tse{2.5} & 0.2\tse{0.2} \\
\multirow{2}{88pt}{\raggedright no evaluator, 9B} & rounds & 100\tse{0.0} & 88.0\tse{0.0} & 100\tse{0.0} & 98.7\tse{1.4} & 100\tse{0.0} & 6.5\tse{0.5} & 14.6\tse{0.6} \\*
 & quality (\%) & 7.5\tse{4.1} & 7.8\tse{4.5} & 7.5\tse{4.1} & 7.5\tse{4.1} & 7.5\tse{4.1} & 1.0\tse{1.0} & 2.0\tse{1.4} \\
\multirow{2}{88pt}{\raggedright simulation-based evaluator, full criterion, 4B} & rounds & 100\tse{0.0} & 74.0\tse{0.0} & 97.0\tse{1.9} & 80.7\tse{5.8} & 79.2\tse{4.9} & 5.2\tse{0.1} & 42.0\tse{5.5} \\*
 & quality (\%) & 30.9\tse{3.7} & 38.4\tse{4.5} & 29.3\tse{3.8} & 27.1\tse{4.3} & 29.6\tse{4.1} & 27.8\tse{4.2} & 33.8\tse{5.2} \\
\multirow{2}{88pt}{\raggedright simulation-based evaluator, full criterion, 9B} & rounds & 100\tse{0.0} & 17.0\tse{0.0} & 93.2\tse{2.6} & 63.5\tse{6.8} & 80.3\tse{4.3} & 5.2\tse{0.1} & 36.2\tse{5.6} \\*
 & quality (\%) & 23.2\tse{4.1} & 47.5\tse{6.0} & 25.4\tse{4.1} & 36.4\tse{5.3} & 26.2\tse{4.1} & 36.9\tse{5.3} & 47.6\tse{5.8} \\
\multirow{2}{88pt}{\raggedright simulation-based evaluator, narrow criterion, 4B} & rounds & 100\tse{0.0} & 43.0\tse{0.0} & 98.7\tse{1.4} & 82.6\tse{5.7} & 88.6\tse{4.3} & 5.0\tse{0.0} & 32.3\tse{4.4} \\*
 & quality (\%) & 42.3\tse{4.9} & 47.5\tse{6.2} & 41.7\tse{5.2} & 37.6\tse{4.0} & 38.8\tse{4.8} & 28.6\tse{3.5} & 41.0\tse{6.1} \\
\multirow{2}{88pt}{\raggedright simulation-based evaluator, narrow criterion, 9B} & rounds & 100\tse{0.0} & 18.0\tse{0.0} & 97.0\tse{1.8} & 76.9\tse{5.8} & 86.7\tse{4.4} & 6.0\tse{0.6} & 22.4\tse{2.5} \\*
 & quality (\%) & 17.8\tse{2.2} & 51.9\tse{5.5} & 17.7\tse{2.2} & 19.9\tse{2.2} & 18.1\tse{2.3} & 37.3\tse{4.8} & 49.9\tse{5.0} \\
\multicolumn{9}{l}{\emph{cruise control}} \\
\multirow{2}{88pt}{\raggedright no evaluator, 4B} & rounds & 100\tse{0.0} & 15.0\tse{0.0} & 100\tse{0.0} & 100\tse{0.0} & 100\tse{0.0} & 23.8\tse{7.5} & 12.7\tse{0.6} \\*
 & quality (\%) & 1.9\tse{1.9} & 51.3\tse{5.8} & 1.9\tse{1.9} & 1.9\tse{1.9} & 1.9\tse{1.9} & 34.3\tse{6.3} & 44.8\tse{6.3} \\
\multirow{2}{88pt}{\raggedright no evaluator, 9B} & rounds & 100\tse{0.0} & 6.0\tse{0.0} & 100\tse{0.0} & 100\tse{0.0} & 100\tse{0.0} & 13.9\tse{3.7} & 11.8\tse{0.7} \\*
 & quality (\%) & 1.7\tse{1.7} & 49.3\tse{5.8} & 1.7\tse{1.7} & 1.7\tse{1.7} & 1.7\tse{1.7} & 34.5\tse{7.4} & 42.0\tse{7.1} \\
\multirow{2}{88pt}{\raggedright simulation-based evaluator, full criterion, 4B} & rounds & 100\tse{0.0} & 26.0\tse{0.0} & 85.7\tse{4.2} & 14.6\tse{2.3} & 56.5\tse{4.7} & 10.9\tse{0.9} & 12.3\tse{0.7} \\*
 & quality (\%) & 77.4\tse{2.7} & 78.7\tse{2.9} & 77.6\tse{2.7} & 72.0\tse{3.4} & 76.6\tse{2.9} & 68.3\tse{4.1} & 74.3\tse{3.2} \\
\multirow{2}{88pt}{\raggedright simulation-based evaluator, full criterion, 9B} & rounds & 100\tse{0.0} & 26.0\tse{0.0} & 85.0\tse{2.9} & 14.5\tse{1.6} & 60.8\tse{3.5} & 9.3\tse{0.8} & 17.8\tse{2.4} \\*
 & quality (\%) & 78.6\tse{2.4} & 81.9\tse{2.4} & 78.8\tse{2.4} & 76.8\tse{4.1} & 78.4\tse{2.4} & 70.5\tse{4.6} & 77.4\tse{3.8} \\
\multirow{2}{88pt}{\raggedright simulation-based evaluator, narrow criterion, 4B} & rounds & 100\tse{0.0} & 11.0\tse{0.0} & 85.0\tse{4.2} & 15.9\tse{2.1} & 61.2\tse{4.8} & 12.7\tse{1.9} & 17.0\tse{2.2} \\*
 & quality (\%) & 55.3\tse{3.0} & 65.7\tse{4.3} & 55.4\tse{3.4} & 59.2\tse{3.9} & 57.0\tse{3.1} & 56.6\tse{3.7} & 62.4\tse{3.7} \\
\multirow{2}{88pt}{\raggedright simulation-based evaluator, narrow criterion, 9B} & rounds & 100\tse{0.0} & 10.0\tse{0.0} & 82.2\tse{3.5} & 18.8\tse{3.2} & 56.6\tse{3.1} & 16.5\tse{1.7} & 15.1\tse{1.0} \\*
 & quality (\%) & 51.6\tse{5.5} & 67.7\tse{6.4} & 50.5\tse{5.8} & 60.5\tse{5.7} & 51.3\tse{5.8} & 55.5\tse{6.2} & 61.7\tse{6.8} \\
\multirow{2}{88pt}{\raggedright model evaluator, 4B} & rounds & 100\tse{0.0} & 31.0\tse{0.0} & 100\tse{0.0} & 80.0\tse{7.3} & 97.5\tse{2.5} & 9.0\tse{3.0} & 22.6\tse{1.5} \\*
 & quality (\%) & 60.3\tse{6.3} & 73.6\tse{3.7} & 60.3\tse{6.3} & 66.6\tse{4.9} & 59.4\tse{6.2} & 12.9\tse{2.2} & 58.5\tse{4.6} \\
\multirow{2}{88pt}{\raggedright model evaluator, 9B} & rounds & 100\tse{0.0} & 41.0\tse{0.0} & 100\tse{0.0} & 85.8\tse{5.5} & 98.2\tse{1.4} & 6.5\tse{1.0} & 23.4\tse{1.4} \\*
 & quality (\%) & 65.8\tse{4.8} & 82.1\tse{4.2} & 65.8\tse{4.8} & 71.1\tse{3.4} & 68.5\tse{4.0} & 16.7\tse{5.6} & 60.9\tse{4.9} \\
\multirow{2}{88pt}{\raggedright inspector, 4B} & rounds & 100\tse{0.0} & 2.0\tse{0.0} & 100\tse{0.0} & 100\tse{0.0} & 100\tse{0.0} & 20.5\tse{5.1} & 14.3\tse{0.9} \\*
 & quality (\%) & 0.0\tse{0.0} & 6.0\tse{0.6} & 0.0\tse{0.0} & 0.0\tse{0.0} & 0.0\tse{0.0} & 3.0\tse{0.7} & 2.0\tse{0.7} \\
\multirow{2}{88pt}{\raggedright inspector, 9B} & rounds & 100\tse{0.0} & 14.0\tse{0.0} & 100\tse{0.0} & 100\tse{0.0} & 100\tse{0.0} & 87.9\tse{5.4} & 15.3\tse{0.8} \\*
 & quality (\%) & 0.0\tse{0.0} & 40.9\tse{6.4} & 0.0\tse{0.0} & 0.0\tse{0.0} & 0.0\tse{0.0} & 0.5\tse{0.5} & 35.0\tse{5.6} \\
\multicolumn{9}{l}{\emph{ship heading}} \\
\multirow{2}{88pt}{\raggedright model evaluator, 4B} & rounds & 100\tse{0.0} & 100\tse{0.0} & 90.7\tse{3.2} & 75.0\tse{6.3} & 63.5\tse{5.1} & 5.0\tse{0.0} & 57.3\tse{5.9} \\*
 & quality (\%) & 57.3\tse{3.1} & 57.3\tse{3.1} & 56.8\tse{3.3} & 56.7\tse{3.8} & 52.6\tse{3.2} & 25.5\tse{2.2} & 52.8\tse{3.6} \\
\multirow{2}{88pt}{\raggedright model evaluator, 9B} & rounds & 100\tse{0.0} & 100\tse{0.0} & 77.2\tse{3.7} & 71.9\tse{6.7} & 51.2\tse{4.0} & 5.2\tse{0.1} & 85.2\tse{5.0} \\*
 & quality (\%) & 48.6\tse{3.4} & 48.6\tse{3.4} & 45.7\tse{3.6} & 45.4\tse{3.0} & 43.9\tse{3.9} & 26.2\tse{3.0} & 46.1\tse{3.7} \\
\multirow{2}{88pt}{\raggedright inspector, 4B} & rounds & 100\tse{0.0} & 5.0\tse{0.0} & 100\tse{0.0} & 100\tse{0.0} & 100\tse{0.0} & 13.3\tse{3.6} & 13.4\tse{0.7} \\*
 & quality (\%) & 0.0\tse{0.0} & 9.7\tse{2.4} & 0.0\tse{0.0} & 0.0\tse{0.0} & 0.0\tse{0.0} & 5.9\tse{2.1} & 6.2\tse{3.5} \\
\multirow{2}{88pt}{\raggedright inspector, 9B} & rounds & 100\tse{0.0} & 26.0\tse{0.0} & 100\tse{0.0} & 100\tse{0.0} & 100\tse{0.0} & 16.5\tse{6.4} & 13.3\tse{0.6} \\*
 & quality (\%) & 3.2\tse{1.9} & 56.4\tse{6.7} & 3.2\tse{1.9} & 3.2\tse{1.9} & 3.2\tse{1.9} & 24.6\tse{3.9} & 36.7\tse{4.6} \\
\multirow{2}{88pt}{\raggedright no evaluator, 4B} & rounds & 100\tse{0.0} & 2.0\tse{0.0} & 100\tse{0.0} & 100\tse{0.0} & 100\tse{0.0} & 63.5\tse{9.0} & 14.3\tse{0.8} \\*
 & quality (\%) & 0.2\tse{0.2} & 5.8\tse{1.9} & 0.2\tse{0.2} & 0.2\tse{0.2} & 0.2\tse{0.2} & 0.0\tse{0.0} & 0.0\tse{0.0} \\
\multirow{2}{88pt}{\raggedright no evaluator, 9B} & rounds & 100\tse{0.0} & 2.0\tse{0.0} & 100\tse{0.0} & 100\tse{0.0} & 100\tse{0.0} & 45.0\tse{9.1} & 14.2\tse{1.1} \\*
 & quality (\%) & 1.9\tse{1.1} & 23.7\tse{3.4} & 1.9\tse{1.1} & 1.9\tse{1.1} & 1.9\tse{1.1} & 2.8\tse{1.5} & 2.7\tse{2.3} \\
\multirow{2}{88pt}{\raggedright simulation-based evaluator, full criterion, 4B} & rounds & 100\tse{0.0} & 98.0\tse{0.0} & 76.9\tse{4.2} & 93.9\tse{3.3} & 53.1\tse{4.6} & 5.0\tse{0.0} & 78.0\tse{5.7} \\*
 & quality (\%) & 37.5\tse{2.8} & 37.5\tse{2.8} & 35.2\tse{3.4} & 36.9\tse{2.9} & 31.5\tse{2.6} & 13.5\tse{1.8} & 34.8\tse{3.3} \\
\multirow{2}{88pt}{\raggedright simulation-based evaluator, full criterion, 9B} & rounds & 100\tse{0.0} & 95.0\tse{0.0} & 79.0\tse{4.4} & 62.0\tse{7.0} & 52.5\tse{4.1} & 5.5\tse{0.2} & 65.5\tse{5.6} \\*
 & quality (\%) & 52.5\tse{4.4} & 52.5\tse{4.4} & 49.6\tse{3.8} & 49.2\tse{3.8} & 47.3\tse{4.0} & 33.6\tse{3.7} & 48.7\tse{3.7} \\
\multirow{2}{88pt}{\raggedright simulation-based evaluator, narrow criterion, 4B} & rounds & 100\tse{0.0} & 99.0\tse{0.0} & 80.3\tse{4.3} & 90.4\tse{5.1} & 65.7\tse{4.8} & 5.2\tse{0.2} & 76.2\tse{6.2} \\*
 & quality (\%) & 49.3\tse{4.9} & 49.3\tse{4.9} & 44.1\tse{4.9} & 47.7\tse{4.5} & 45.1\tse{4.4} & 19.6\tse{4.1} & 44.3\tse{5.5} \\
\multirow{2}{88pt}{\raggedright simulation-based evaluator, narrow criterion, 9B} & rounds & 100\tse{0.0} & 61.0\tse{0.0} & 87.7\tse{4.1} & 59.9\tse{6.9} & 59.7\tse{5.4} & 5.3\tse{0.2} & 59.4\tse{6.1} \\*
 & quality (\%) & 61.1\tse{4.5} & 64.5\tse{4.0} & 60.9\tse{4.3} & 59.5\tse{3.8} & 54.4\tse{4.5} & 34.2\tse{3.8} & 61.5\tse{5.4} \\
\multicolumn{9}{l}{\emph{two-mass spring}} \\
\multirow{2}{88pt}{\raggedright model evaluator, 4B} & rounds & 100\tse{0.0} & 98.0\tse{0.0} & 93.1\tse{2.7} & 88.5\tse{5.3} & 67.5\tse{5.2} & 5.0\tse{0.0} & 69.0\tse{6.5} \\*
 & quality (\%) & 37.0\tse{2.8} & 37.1\tse{2.7} & 36.2\tse{2.9} & 34.7\tse{2.9} & 34.6\tse{3.3} & 18.1\tse{2.1} & 34.0\tse{3.4} \\
\multirow{2}{88pt}{\raggedright model evaluator, 9B} & rounds & 100\tse{0.0} & 92.0\tse{0.0} & 96.5\tse{1.8} & 99.5\tse{0.5} & 71.2\tse{4.8} & 5.0\tse{0.0} & 79.1\tse{5.0} \\*
 & quality (\%) & 35.5\tse{3.7} & 36.7\tse{3.7} & 36.0\tse{3.6} & 35.5\tse{3.7} & 34.7\tse{3.2} & 17.0\tse{2.0} & 32.3\tse{3.5} \\
\multirow{2}{88pt}{\raggedright inspector, 4B} & rounds & 100\tse{0.0} & 6.0\tse{0.0} & 100\tse{0.0} & 100\tse{0.0} & 100\tse{0.0} & 30.5\tse{7.7} & 14.6\tse{0.9} \\*
 & quality (\%) & 0.0\tse{0.0} & 29.9\tse{1.6} & 0.0\tse{0.0} & 0.0\tse{0.0} & 0.0\tse{0.0} & 15.0\tse{3.1} & 20.0\tse{4.1} \\
\multirow{2}{88pt}{\raggedright inspector, 9B} & rounds & 100\tse{0.0} & 7.0\tse{0.0} & 100\tse{0.0} & 98.5\tse{1.6} & 99.8\tse{0.1} & 23.5\tse{6.4} & 13.9\tse{0.7} \\*
 & quality (\%) & 0.0\tse{0.0} & 31.8\tse{1.3} & 0.0\tse{0.0} & 0.0\tse{0.0} & 0.0\tse{0.0} & 20.8\tse{3.5} & 27.1\tse{3.4} \\
\multirow{2}{88pt}{\raggedright no evaluator, 4B} & rounds & 100\tse{0.0} & 2.0\tse{0.0} & 100\tse{0.0} & 100\tse{0.0} & 100\tse{0.0} & 45.0\tse{9.4} & 12.9\tse{0.7} \\*
 & quality (\%) & 0.0\tse{0.0} & 30.5\tse{4.9} & 0.0\tse{0.0} & 0.0\tse{0.0} & 0.0\tse{0.0} & 6.3\tse{3.3} & 10.5\tse{3.7} \\
\multirow{2}{88pt}{\raggedright no evaluator, 9B} & rounds & 100\tse{0.0} & 2.0\tse{0.0} & 100\tse{0.0} & 100\tse{0.0} & 100\tse{0.0} & 21.5\tse{7.6} & 14.2\tse{0.7} \\*
 & quality (\%) & 0.0\tse{0.0} & 18.7\tse{2.3} & 0.0\tse{0.0} & 0.0\tse{0.0} & 0.0\tse{0.0} & 8.2\tse{3.5} & 7.3\tse{3.2} \\
\multirow{2}{88pt}{\raggedright simulation-based evaluator, full criterion, 4B} & rounds & 100\tse{0.0} & 98.0\tse{0.0} & 82.6\tse{3.8} & 54.6\tse{6.7} & 55.5\tse{3.5} & 5.7\tse{0.4} & 64.4\tse{6.7} \\*
 & quality (\%) & 62.4\tse{3.8} & 62.4\tse{3.8} & 59.7\tse{3.3} & 60.9\tse{3.7} & 58.7\tse{3.4} & 46.0\tse{3.8} & 61.0\tse{3.8} \\
\multirow{2}{88pt}{\raggedright simulation-based evaluator, full criterion, 9B} & rounds & 100\tse{0.0} & 86.0\tse{0.0} & 88.3\tse{3.1} & 77.5\tse{6.4} & 63.8\tse{4.1} & 5.1\tse{0.1} & 59.0\tse{7.9} \\*
 & quality (\%) & 50.6\tse{2.2} & 51.3\tse{2.3} & 49.2\tse{2.9} & 48.7\tse{2.7} & 46.8\tse{3.3} & 23.7\tse{3.1} & 48.3\tse{2.7} \\
\multirow{2}{88pt}{\raggedright simulation-based evaluator, narrow criterion, 4B} & rounds & 100\tse{0.0} & 70.0\tse{0.0} & 85.0\tse{4.3} & 31.3\tse{3.0} & 60.8\tse{5.6} & 7.2\tse{0.6} & 35.6\tse{5.1} \\*
 & quality (\%) & 69.3\tse{3.4} & 71.0\tse{3.9} & 67.4\tse{3.9} & 60.9\tse{3.9} & 65.0\tse{4.2} & 51.7\tse{3.1} & 60.6\tse{3.6} \\
\multirow{2}{88pt}{\raggedright simulation-based evaluator, narrow criterion, 9B} & rounds & 100\tse{0.0} & 100\tse{0.0} & 91.5\tse{3.0} & 43.9\tse{5.7} & 65.2\tse{4.3} & 5.5\tse{0.2} & 32.1\tse{5.8} \\*
 & quality (\%) & 61.6\tse{2.3} & 61.6\tse{2.3} & 63.2\tse{2.2} & 52.7\tse{2.3} & 57.7\tse{2.9} & 36.1\tse{2.7} & 52.4\tse{2.7} \\
\multicolumn{9}{l}{\emph{ARC-AGI}} \\
\multirow{2}{88pt}{\raggedright model evaluator, 4B} & rounds & 60.0\tse{0.0} & 27.0\tse{0.0} & 58.0\tse{0.4} & 56.8\tse{0.4} & 58.6\tse{0.2} & 5.0\tse{0.0} & 41.5\tse{0.2} \\*
 & quality (\%) & 66.0\tse{0.2} & 66.0\tse{0.2} & 65.9\tse{0.2} & 65.9\tse{0.2} & 66.1\tse{0.2} & 65.6\tse{0.2} & 66.0\tse{0.2} \\
\multirow{2}{88pt}{\raggedright model evaluator, 9B} & rounds & 60.0\tse{0.0} & 19.0\tse{0.0} & 60.0\tse{0.0} & 54.8\tse{0.1} & 58.9\tse{0.0} & 5.0\tse{0.0} & 34.2\tse{0.1} \\*
 & quality (\%) & 66.0\tse{0.2} & 66.3\tse{0.1} & 66.0\tse{0.2} & 66.0\tse{0.2} & 66.1\tse{0.2} & 66.1\tse{0.2} & 66.1\tse{0.2} \\
\multirow{2}{88pt}{\raggedright inspector, 4B} & rounds & 60.0\tse{0.0} & 2.0\tse{0.0} & 60.0\tse{0.0} & 57.0\tse{0.1} & 60.0\tse{0.0} & 5.0\tse{0.0} & 14.1\tse{0.0} \\*
 & quality (\%) & 64.6\tse{0.2} & 65.1\tse{0.2} & 64.6\tse{0.2} & 64.4\tse{0.2} & 64.6\tse{0.2} & 64.7\tse{0.1} & 65.6\tse{0.2} \\
\multirow{2}{88pt}{\raggedright inspector, 9B} & rounds & 60.0\tse{0.0} & 2.0\tse{0.0} & 60.0\tse{0.0} & 56.9\tse{0.1} & 60.0\tse{0.0} & 5.0\tse{0.0} & 14.3\tse{0.0} \\*
 & quality (\%) & 65.1\tse{0.1} & 65.4\tse{0.2} & 65.1\tse{0.1} & 65.0\tse{0.1} & 65.1\tse{0.1} & 65.1\tse{0.2} & 65.8\tse{0.1} \\
\multirow{2}{88pt}{\raggedright no evaluator, 4B} & rounds & 60.0\tse{0.0} & 2.0\tse{0.0} & 60.0\tse{0.0} & 52.6\tse{0.2} & 59.7\tse{0.0} & 5.0\tse{0.0} & 18.0\tse{0.1} \\*
 & quality (\%) & 63.7\tse{0.1} & 64.3\tse{0.2} & 63.7\tse{0.1} & 63.5\tse{0.1} & 63.7\tse{0.1} & 64.2\tse{0.1} & 64.1\tse{0.2} \\
\multirow{2}{88pt}{\raggedright no evaluator, 9B} & rounds & 60.0\tse{0.0} & 2.0\tse{0.0} & 60.0\tse{0.0} & 57.2\tse{0.1} & 59.8\tse{0.0} & 5.0\tse{0.0} & 15.4\tse{0.1} \\*
 & quality (\%) & 65.0\tse{0.1} & 65.5\tse{0.1} & 65.0\tse{0.1} & 65.0\tse{0.1} & 65.0\tse{0.1} & 65.3\tse{0.1} & 66.0\tse{0.1} \\
\multicolumn{9}{l}{\emph{BigCodeBench-Hard}} \\
\multirow{2}{88pt}{\raggedright no evaluator, 4B} & rounds & 60.0\tse{0.0} & 34.0\tse{0.0} & 59.7\tse{0.0} & 55.8\tse{0.2} & 58.4\tse{0.1} & 5.2\tse{0.0} & 15.4\tse{0.2} \\*
 & quality (\%) & 52.9\tse{0.6} & 53.5\tse{0.7} & 52.9\tse{0.6} & 53.0\tse{0.5} & 53.0\tse{0.6} & 50.0\tse{0.5} & 54.1\tse{0.5} \\
\multirow{2}{88pt}{\raggedright no evaluator, 9B} & rounds & 60.0\tse{0.0} & 23.0\tse{0.0} & 59.6\tse{0.0} & 54.9\tse{0.2} & 58.2\tse{0.1} & 5.2\tse{0.0} & 15.6\tse{0.1} \\*
 & quality (\%) & 59.2\tse{0.5} & 60.6\tse{0.6} & 59.2\tse{0.5} & 59.2\tse{0.5} & 59.2\tse{0.5} & 59.1\tse{0.5} & 60.9\tse{0.5} \\
\multirow{2}{88pt}{\raggedright visible tests, 4B} & rounds & 60.0\tse{0.0} & 59.0\tse{0.0} & 53.4\tse{0.1} & 52.0\tse{0.2} & 48.9\tse{0.2} & 5.0\tse{0.0} & 45.3\tse{0.1} \\*
 & quality (\%) & 61.4\tse{0.4} & 61.4\tse{0.4} & 61.0\tse{0.4} & 61.3\tse{0.4} & 61.2\tse{0.4} & 52.5\tse{0.6} & 60.3\tse{0.4} \\
\multirow{2}{88pt}{\raggedright visible tests, 9B} & rounds & 60.0\tse{0.0} & 60.0\tse{0.0} & 53.0\tse{0.1} & 52.7\tse{0.1} & 50.1\tse{0.2} & 5.0\tse{0.0} & 44.6\tse{0.1} \\*
 & quality (\%) & 66.7\tse{0.4} & 66.7\tse{0.4} & 66.5\tse{0.3} & 66.6\tse{0.4} & 66.6\tse{0.3} & 60.4\tse{0.5} & 66.0\tse{0.4} \\
\multirow{2}{88pt}{\raggedright model evaluator, 9B} & rounds & 60.0\tse{0.0} & 58.0\tse{0.0} & 59.8\tse{0.0} & 51.0\tse{0.2} & 58.2\tse{0.1} & 5.0\tse{0.0} & 34.2\tse{0.2} \\*
 & quality (\%) & 61.0\tse{0.4} & 61.3\tse{0.3} & 61.1\tse{0.4} & 60.8\tse{0.4} & 60.9\tse{0.4} & 54.8\tse{0.4} & 59.9\tse{0.4} \\
\multirow{2}{88pt}{\raggedright inspector, 9B} & rounds & 60.0\tse{0.0} & 3.0\tse{0.0} & 60.0\tse{0.0} & 59.7\tse{0.1} & 59.9\tse{0.0} & 5.2\tse{0.0} & 15.2\tse{0.1} \\*
 & quality (\%) & 46.0\tse{0.6} & 49.5\tse{0.5} & 46.0\tse{0.6} & 45.9\tse{0.6} & 46.0\tse{0.6} & 48.0\tse{0.6} & 49.1\tse{0.6} \\
\multicolumn{9}{l}{\emph{MLAgentBench-Kaggle}} \\
\multirow{2}{88pt}{\raggedright no evaluator, Haiku} & rounds & 60.0\tse{0.0} & 56.0\tse{0.0} & 60.0\tse{0.0} & 59.9\tse{0.1} & 60.0\tse{0.0} & 10.2\tse{1.4} & 14.3\tse{0.4} \\*
 & quality (\%) & 45.8\tse{1.6} & 48.2\tse{1.0} & 45.8\tse{1.6} & 45.8\tse{1.6} & 45.8\tse{1.6} & 44.6\tse{2.4} & 43.5\tse{1.7} \\
\multirow{2}{88pt}{\raggedright validation check, Haiku} & rounds & 60.0\tse{0.0} & 47.0\tse{0.0} & 59.3\tse{0.2} & 38.6\tse{2.3} & 49.7\tse{1.6} & 5.2\tse{0.1} & 39.6\tse{1.3} \\*
 & quality (\%) & 51.2\tse{2.3} & 52.5\tse{1.5} & 51.2\tse{2.3} & 51.6\tse{1.8} & 52.1\tse{1.7} & 46.1\tse{2.2} & 51.9\tse{1.7} \\
\multirow{2}{88pt}{\raggedright model evaluator, Haiku} & rounds & 60.0\tse{0.0} & 58.0\tse{0.0} & 59.7\tse{0.2} & 38.3\tse{2.5} & 56.2\tse{0.6} & 5.8\tse{0.2} & 30.8\tse{2.3} \\*
 & quality (\%) & 52.1\tse{1.6} & 52.1\tse{1.6} & 51.7\tse{1.5} & 51.3\tse{1.8} & 51.6\tse{1.6} & 44.6\tse{1.6} & 53.2\tse{1.4} \\
\multirow{2}{88pt}{\raggedright inspector, Haiku} & rounds & 60.0\tse{0.0} & 6.0\tse{0.0} & 60.0\tse{0.0} & 60.0\tse{0.0} & 60.0\tse{0.0} & 6.2\tse{0.3} & 14.7\tse{0.4} \\*
 & quality (\%) & 39.8\tse{1.6} & 44.8\tse{1.6} & 39.8\tse{1.6} & 39.8\tse{1.6} & 39.8\tse{1.6} & 42.9\tse{2.1} & 43.5\tse{2.1} \\
\multicolumn{9}{l}{\emph{TravelPlanner}} \\
\multirow{2}{88pt}{\raggedright model evaluator, 4B} & rounds & 60.0\tse{0.0} & 59.0\tse{0.0} & 60.0\tse{0.0} & 54.9\tse{0.4} & 59.9\tse{0.0} & 5.0\tse{0.0} & 22.7\tse{0.2} \\*
 & quality (\%) & 64.7\tse{0.4} & 64.8\tse{0.3} & 64.7\tse{0.4} & 64.1\tse{0.4} & 64.7\tse{0.4} & 60.0\tse{0.4} & 63.3\tse{0.4} \\
\multirow{2}{88pt}{\raggedright model evaluator, 9B} & rounds & 60.0\tse{0.0} & 60.0\tse{0.0} & 59.9\tse{0.0} & 55.4\tse{0.3} & 59.2\tse{0.1} & 5.0\tse{0.0} & 34.9\tse{0.3} \\*
 & quality (\%) & 65.6\tse{0.3} & 65.6\tse{0.3} & 65.6\tse{0.3} & 65.2\tse{0.3} & 65.5\tse{0.3} & 59.4\tse{0.3} & 64.7\tse{0.4} \\
\multirow{2}{88pt}{\raggedright inspector, 4B} & rounds & 60.0\tse{0.0} & 30.0\tse{0.0} & 60.0\tse{0.0} & 60.0\tse{0.0} & 60.0\tse{0.0} & 5.1\tse{0.0} & 14.4\tse{0.1} \\*
 & quality (\%) & 60.6\tse{0.4} & 61.2\tse{0.4} & 60.6\tse{0.4} & 60.6\tse{0.4} & 60.6\tse{0.4} & 59.9\tse{0.4} & 61.0\tse{0.4} \\
\multirow{2}{88pt}{\raggedright inspector, 9B} & rounds & 60.0\tse{0.0} & 12.0\tse{0.0} & 60.0\tse{0.0} & 60.0\tse{0.0} & 60.0\tse{0.0} & 5.1\tse{0.0} & 14.2\tse{0.0} \\*
 & quality (\%) & 61.6\tse{0.3} & 61.7\tse{0.4} & 61.6\tse{0.3} & 61.6\tse{0.3} & 61.6\tse{0.3} & 59.8\tse{0.4} & 61.9\tse{0.4} \\
\multirow{2}{88pt}{\raggedright no evaluator, 4B} & rounds & 60.0\tse{0.0} & 35.0\tse{0.0} & 60.0\tse{0.0} & 60.0\tse{0.0} & 60.0\tse{0.0} & 5.0\tse{0.0} & 15.7\tse{0.1} \\*
 & quality (\%) & 58.9\tse{0.3} & 59.5\tse{0.5} & 58.9\tse{0.3} & 58.9\tse{0.3} & 58.9\tse{0.3} & 58.1\tse{0.2} & 60.0\tse{0.4} \\
\multirow{2}{88pt}{\raggedright no evaluator, 9B} & rounds & 60.0\tse{0.0} & 59.0\tse{0.0} & 60.0\tse{0.0} & 60.0\tse{0.0} & 60.0\tse{0.0} & 5.1\tse{0.0} & 14.9\tse{0.1} \\*
 & quality (\%) & 62.3\tse{0.4} & 62.5\tse{0.4} & 62.3\tse{0.4} & 62.3\tse{0.4} & 62.3\tse{0.4} & 60.2\tse{0.3} & 62.8\tse{0.3} \\
\multicolumn{9}{l}{\emph{GPQA Diamond}} \\
\multirow{2}{88pt}{\raggedright model evaluator, 4B} & rounds & 60.0\tse{0.0} & 41.0\tse{0.0} & 60.0\tse{0.0} & 53.3\tse{0.4} & 60.0\tse{0.0} & 5.0\tse{0.0} & 17.1\tse{0.1} \\*
 & quality (\%) & 71.2\tse{0.8} & 72.7\tse{1.0} & 71.2\tse{0.8} & 71.7\tse{1.1} & 71.2\tse{0.8} & 68.4\tse{1.1} & 71.5\tse{1.0} \\
\multirow{2}{88pt}{\raggedright model evaluator, 9B} & rounds & 60.0\tse{0.0} & 46.0\tse{0.0} & 60.0\tse{0.0} & 51.6\tse{0.3} & 59.7\tse{0.0} & 5.0\tse{0.0} & 23.2\tse{0.2} \\*
 & quality (\%) & 73.6\tse{0.5} & 74.3\tse{1.1} & 73.6\tse{0.5} & 73.3\tse{0.6} & 73.7\tse{0.6} & 68.8\tse{0.7} & 71.8\tse{0.9} \\
\multirow{2}{88pt}{\raggedright inspector, 4B} & rounds & 60.0\tse{0.0} & 34.0\tse{0.0} & 59.8\tse{0.0} & 51.4\tse{0.3} & 59.2\tse{0.1} & 5.0\tse{0.0} & 22.5\tse{0.2} \\*
 & quality (\%) & 64.0\tse{0.9} & 64.4\tse{0.5} & 64.0\tse{0.9} & 64.3\tse{1.0} & 64.0\tse{0.9} & 61.8\tse{0.6} & 62.9\tse{0.9} \\
\multirow{2}{88pt}{\raggedright inspector, 9B} & rounds & 60.0\tse{0.0} & 18.0\tse{0.0} & 59.9\tse{0.0} & 50.5\tse{0.3} & 59.5\tse{0.1} & 5.0\tse{0.0} & 19.9\tse{0.2} \\*
 & quality (\%) & 63.2\tse{0.8} & 65.7\tse{0.9} & 63.2\tse{0.8} & 64.9\tse{0.8} & 63.4\tse{0.8} & 63.8\tse{0.8} & 66.1\tse{0.7} \\
\multirow{2}{88pt}{\raggedright no evaluator, 4B} & rounds & 60.0\tse{0.0} & 11.0\tse{0.0} & 60.0\tse{0.0} & 58.6\tse{0.2} & 60.0\tse{0.0} & 5.0\tse{0.0} & 15.1\tse{0.1} \\*
 & quality (\%) & 60.2\tse{0.9} & 61.9\tse{0.8} & 60.2\tse{0.9} & 60.3\tse{0.8} & 60.2\tse{0.9} & 59.4\tse{0.9} & 62.4\tse{0.7} \\
\multirow{2}{88pt}{\raggedright no evaluator, 9B} & rounds & 60.0\tse{0.0} & 8.0\tse{0.0} & 60.0\tse{0.0} & 59.2\tse{0.1} & 60.0\tse{0.0} & 5.0\tse{0.0} & 13.8\tse{0.0} \\*
 & quality (\%) & 69.8\tse{0.7} & 71.5\tse{0.7} & 69.8\tse{0.7} & 69.5\tse{0.7} & 69.8\tse{0.7} & 70.5\tse{0.7} & 70.7\tse{0.6} \\
\multicolumn{9}{l}{\emph{SuperGPQA}} \\
\multirow{2}{88pt}{\raggedright model evaluator, 4B} & rounds & 60.0\tse{0.0} & 46.0\tse{0.0} & 60.0\tse{0.0} & 53.4\tse{0.2} & 60.0\tse{0.0} & 5.0\tse{0.0} & 16.0\tse{0.1} \\*
 & quality (\%) & 43.7\tse{0.5} & 45.0\tse{0.4} & 43.7\tse{0.5} & 43.7\tse{0.4} & 43.7\tse{0.5} & 43.5\tse{0.4} & 44.2\tse{0.3} \\
\multirow{2}{88pt}{\raggedright model evaluator, 9B} & rounds & 60.0\tse{0.0} & 56.0\tse{0.0} & 60.0\tse{0.0} & 52.6\tse{0.2} & 59.9\tse{0.0} & 5.0\tse{0.0} & 21.3\tse{0.0} \\*
 & quality (\%) & 45.2\tse{0.3} & 45.6\tse{0.6} & 45.2\tse{0.3} & 45.0\tse{0.4} & 45.1\tse{0.3} & 44.7\tse{0.4} & 45.7\tse{0.3} \\
\multirow{2}{88pt}{\raggedright inspector, 4B} & rounds & 60.0\tse{0.0} & 2.0\tse{0.0} & 59.7\tse{0.0} & 51.4\tse{0.2} & 59.2\tse{0.0} & 5.0\tse{0.0} & 22.8\tse{0.1} \\*
 & quality (\%) & 38.3\tse{0.6} & 40.3\tse{0.4} & 38.3\tse{0.6} & 38.6\tse{0.4} & 38.3\tse{0.5} & 38.9\tse{0.5} & 39.8\tse{0.6} \\
\multirow{2}{88pt}{\raggedright inspector, 9B} & rounds & 60.0\tse{0.0} & 11.0\tse{0.0} & 59.8\tse{0.0} & 51.1\tse{0.2} & 59.1\tse{0.0} & 5.0\tse{0.0} & 24.1\tse{0.1} \\*
 & quality (\%) & 41.3\tse{0.5} & 41.9\tse{0.6} & 41.3\tse{0.5} & 41.6\tse{0.4} & 41.5\tse{0.4} & 40.3\tse{0.6} & 41.0\tse{0.4} \\
\multirow{2}{88pt}{\raggedright no evaluator, 4B} & rounds & 60.0\tse{0.0} & 12.0\tse{0.0} & 60.0\tse{0.0} & 59.5\tse{0.0} & 60.0\tse{0.0} & 5.0\tse{0.0} & 14.6\tse{0.0} \\*
 & quality (\%) & 37.5\tse{0.4} & 38.1\tse{0.4} & 37.5\tse{0.4} & 37.4\tse{0.4} & 37.5\tse{0.4} & 37.5\tse{0.3} & 38.0\tse{0.4} \\
\multirow{2}{88pt}{\raggedright no evaluator, 9B} & rounds & 60.0\tse{0.0} & 37.0\tse{0.0} & 60.0\tse{0.0} & 59.8\tse{0.0} & 60.0\tse{0.0} & 5.0\tse{0.0} & 14.3\tse{0.0} \\*
 & quality (\%) & 43.5\tse{0.5} & 45.2\tse{0.5} & 43.5\tse{0.5} & 43.5\tse{0.5} & 43.5\tse{0.5} & 43.2\tse{0.3} & 44.3\tse{0.7} \\
\multicolumn{9}{l}{\emph{SciBench}} \\
\multirow{2}{88pt}{\raggedright model evaluator, 4B} & rounds & 60.0\tse{0.0} & 59.0\tse{0.0} & 60.0\tse{0.0} & 53.3\tse{0.2} & 60.0\tse{0.0} & 5.0\tse{0.0} & 15.0\tse{0.1} \\*
 & quality (\%) & 68.5\tse{0.3} & 68.7\tse{0.2} & 68.5\tse{0.3} & 67.9\tse{0.4} & 68.5\tse{0.3} & 66.7\tse{0.5} & 67.7\tse{0.3} \\
\multirow{2}{88pt}{\raggedright model evaluator, 9B} & rounds & 60.0\tse{0.0} & 39.0\tse{0.0} & 60.0\tse{0.0} & 53.8\tse{0.1} & 59.7\tse{0.0} & 5.0\tse{0.0} & 27.1\tse{0.1} \\*
 & quality (\%) & 69.2\tse{0.5} & 69.3\tse{0.3} & 69.2\tse{0.5} & 69.2\tse{0.5} & 69.2\tse{0.5} & 66.1\tse{0.5} & 68.7\tse{0.3} \\
\multirow{2}{88pt}{\raggedright inspector, 4B} & rounds & 60.0\tse{0.0} & 44.0\tse{0.0} & 59.6\tse{0.0} & 51.8\tse{0.3} & 59.2\tse{0.0} & 5.0\tse{0.0} & 24.5\tse{0.1} \\*
 & quality (\%) & 63.4\tse{0.3} & 64.4\tse{0.6} & 63.4\tse{0.3} & 64.2\tse{0.4} & 63.3\tse{0.3} & 63.0\tse{0.5} & 63.6\tse{0.4} \\
\multirow{2}{88pt}{\raggedright inspector, 9B} & rounds & 60.0\tse{0.0} & 52.0\tse{0.0} & 59.6\tse{0.0} & 51.6\tse{0.2} & 59.1\tse{0.0} & 5.0\tse{0.0} & 24.5\tse{0.1} \\*
 & quality (\%) & 63.8\tse{0.4} & 64.5\tse{0.3} & 63.8\tse{0.4} & 64.6\tse{0.2} & 63.8\tse{0.4} & 63.9\tse{0.2} & 64.8\tse{0.4} \\
\multirow{2}{88pt}{\raggedright no evaluator, 4B} & rounds & 60.0\tse{0.0} & 34.0\tse{0.0} & 60.0\tse{0.0} & 59.2\tse{0.1} & 60.0\tse{0.0} & 5.0\tse{0.0} & 14.9\tse{0.0} \\*
 & quality (\%) & 65.6\tse{0.4} & 66.7\tse{0.4} & 65.6\tse{0.4} & 65.4\tse{0.5} & 65.6\tse{0.4} & 64.9\tse{0.4} & 65.6\tse{0.3} \\
\multirow{2}{88pt}{\raggedright no evaluator, 9B} & rounds & 60.0\tse{0.0} & 38.0\tse{0.0} & 60.0\tse{0.0} & 59.5\tse{0.0} & 60.0\tse{0.0} & 5.0\tse{0.0} & 14.8\tse{0.0} \\*
 & quality (\%) & 68.1\tse{0.4} & 68.6\tse{0.4} & 68.1\tse{0.4} & 68.0\tse{0.4} & 68.1\tse{0.4} & 67.0\tse{0.3} & 67.5\tse{0.3} \\
\multicolumn{9}{l}{\emph{TheoremQA}} \\
\multirow{2}{88pt}{\raggedright model evaluator, 4B} & rounds & 60.0\tse{0.0} & 19.0\tse{0.0} & 60.0\tse{0.0} & 52.9\tse{0.2} & 60.0\tse{0.0} & 5.0\tse{0.0} & 15.1\tse{0.0} \\*
 & quality (\%) & 72.3\tse{0.4} & 72.8\tse{0.4} & 72.3\tse{0.4} & 72.0\tse{0.5} & 72.3\tse{0.4} & 70.6\tse{0.4} & 72.5\tse{0.4} \\
\multirow{2}{88pt}{\raggedright model evaluator, 9B} & rounds & 60.0\tse{0.0} & 21.0\tse{0.0} & 60.0\tse{0.0} & 52.5\tse{0.1} & 59.6\tse{0.0} & 5.0\tse{0.0} & 26.1\tse{0.1} \\*
 & quality (\%) & 73.6\tse{0.3} & 73.7\tse{0.3} & 73.6\tse{0.3} & 73.5\tse{0.3} & 73.7\tse{0.3} & 70.9\tse{0.4} & 73.5\tse{0.3} \\
\multirow{2}{88pt}{\raggedright inspector, 4B} & rounds & 60.0\tse{0.0} & 21.0\tse{0.0} & 59.6\tse{0.0} & 51.2\tse{0.1} & 58.9\tse{0.0} & 5.0\tse{0.0} & 24.3\tse{0.1} \\*
 & quality (\%) & 67.2\tse{0.4} & 68.8\tse{0.5} & 67.2\tse{0.4} & 68.1\tse{0.3} & 67.3\tse{0.4} & 66.7\tse{0.5} & 68.0\tse{0.3} \\
\multirow{2}{88pt}{\raggedright inspector, 9B} & rounds & 60.0\tse{0.0} & 24.0\tse{0.0} & 59.4\tse{0.0} & 51.4\tse{0.2} & 58.7\tse{0.1} & 5.0\tse{0.0} & 27.4\tse{0.1} \\*
 & quality (\%) & 67.7\tse{0.3} & 68.8\tse{0.5} & 67.8\tse{0.3} & 68.8\tse{0.3} & 67.9\tse{0.4} & 67.2\tse{0.4} & 68.3\tse{0.4} \\
\multirow{2}{88pt}{\raggedright no evaluator, 4B} & rounds & 60.0\tse{0.0} & 36.0\tse{0.0} & 60.0\tse{0.0} & 59.2\tse{0.0} & 60.0\tse{0.0} & 5.0\tse{0.0} & 14.9\tse{0.0} \\*
 & quality (\%) & 67.2\tse{0.4} & 67.8\tse{0.3} & 67.2\tse{0.4} & 67.0\tse{0.4} & 67.2\tse{0.4} & 66.4\tse{0.4} & 67.4\tse{0.4} \\
\multirow{2}{88pt}{\raggedright no evaluator, 9B} & rounds & 60.0\tse{0.0} & 56.0\tse{0.0} & 60.0\tse{0.0} & 59.5\tse{0.0} & 60.0\tse{0.0} & 5.0\tse{0.0} & 14.7\tse{0.0} \\*
 & quality (\%) & 71.3\tse{0.3} & 71.9\tse{0.3} & 71.3\tse{0.3} & 71.1\tse{0.4} & 71.3\tse{0.3} & 71.3\tse{0.4} & 71.4\tse{0.3} \\
\end{longtable}
}

\begin{figure}[H]
\centering
\includegraphics[width=\linewidth]{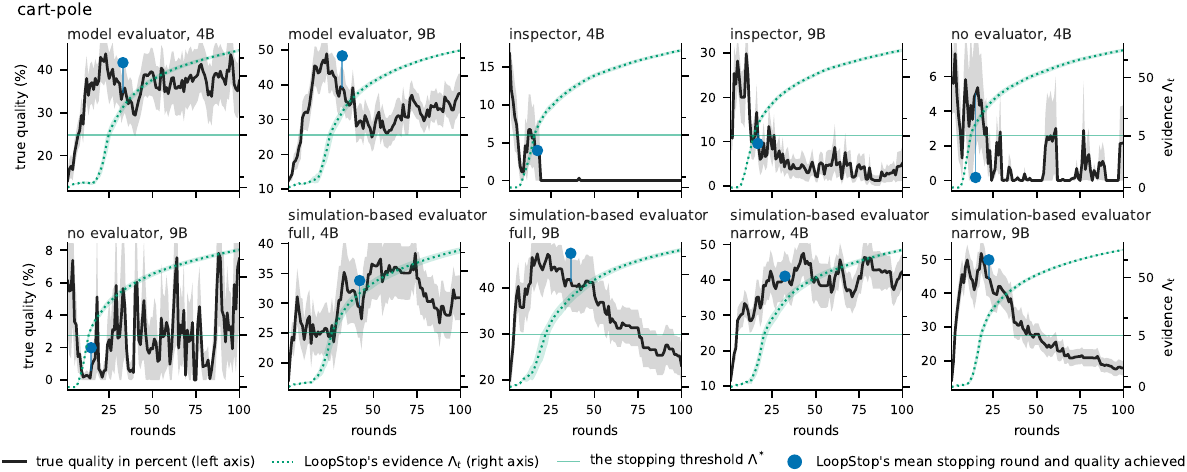}
\caption{Every cart-pole scenario by round, drawn as in Figure~\ref{fig:quality},
with the true quality on the left axis and \loopstop{}'s evidence $\Lambda_t$ on the right. Each curve is a mean over the loops with a band of one standard error. The figure also marks the threshold $\Lambda^*$ and \loopstop{}'s mean stopping round and quality achieved.}
\label{fig:cond-cartpole}
\end{figure}

\begin{figure}[H]
\centering
\includegraphics[width=\linewidth]{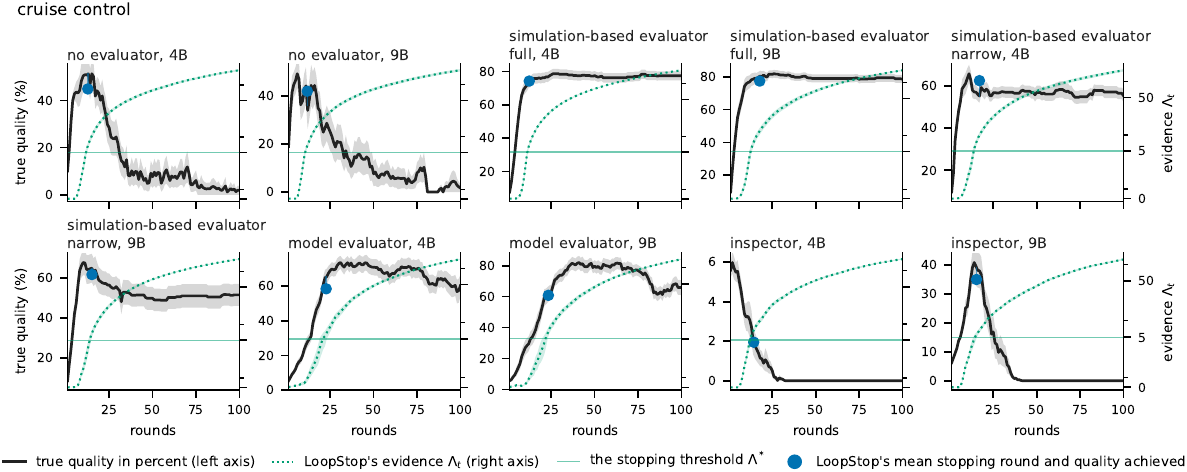}
\caption{Every cruise-control scenario by round, drawn as in Figure~\ref{fig:quality},
with the true quality on the left axis and \loopstop{}'s evidence $\Lambda_t$ on the right. Each curve is a mean over the loops with a band of one standard error. The figure also marks the threshold $\Lambda^*$ and \loopstop{}'s mean stopping round and quality achieved. The short vertical segment joins the dot to the quality curve.}
\label{fig:cond-control}
\end{figure}

\begin{figure}[H]
\centering
\includegraphics[width=\linewidth]{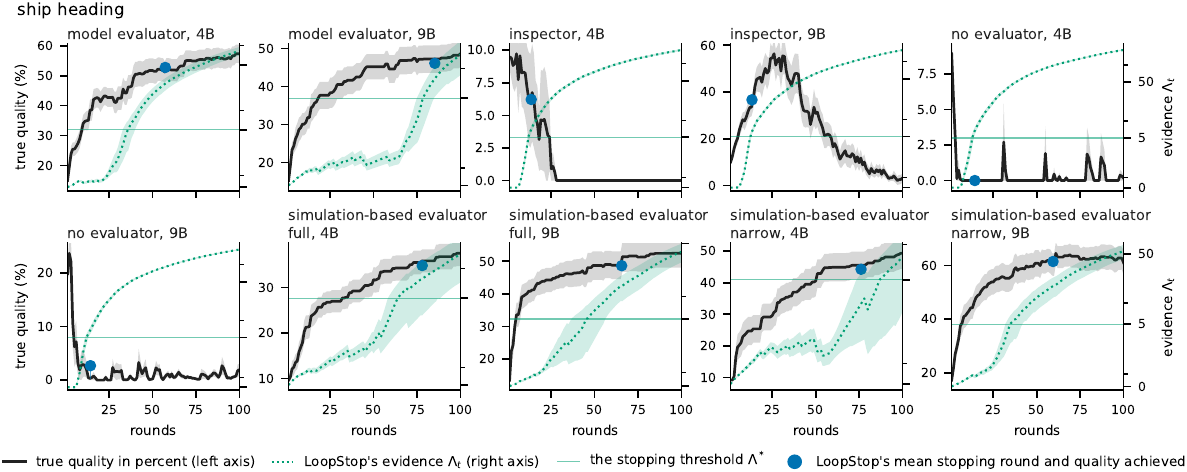}
\caption{Every ship-heading scenario by round, drawn as in Figure~\ref{fig:quality}, with the true quality on the left axis and \loopstop{}'s evidence $\Lambda_t$ on the right. Each curve is a mean over the loops with a band of one standard error. The figure also marks the threshold $\Lambda^*$ and \loopstop{}'s mean stopping round and quality achieved.}
\label{fig:cond-ship}
\end{figure}

\begin{figure}[H]
\centering
\includegraphics[width=\linewidth]{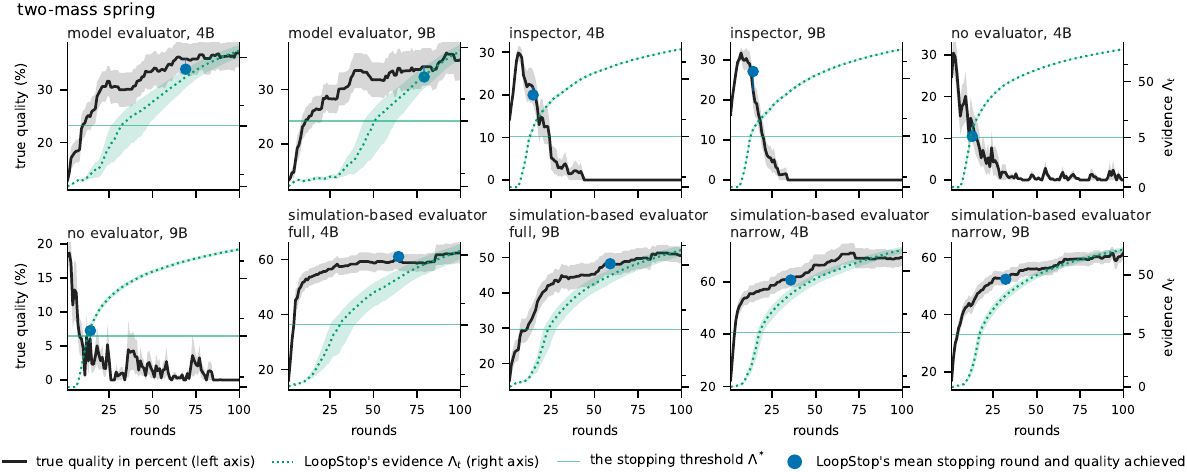}
\caption{Every two-mass spring scenario by round, drawn as in Figure~\ref{fig:quality}, with the true quality on the left axis and \loopstop{}'s evidence $\Lambda_t$ on the right. Each curve is a mean over the loops with a band of one standard error. The figure also marks the threshold $\Lambda^*$ and \loopstop{}'s mean stopping round and quality achieved.}
\label{fig:cond-twomass}
\end{figure}

\begin{figure}[H]
\centering
\includegraphics[width=\linewidth]{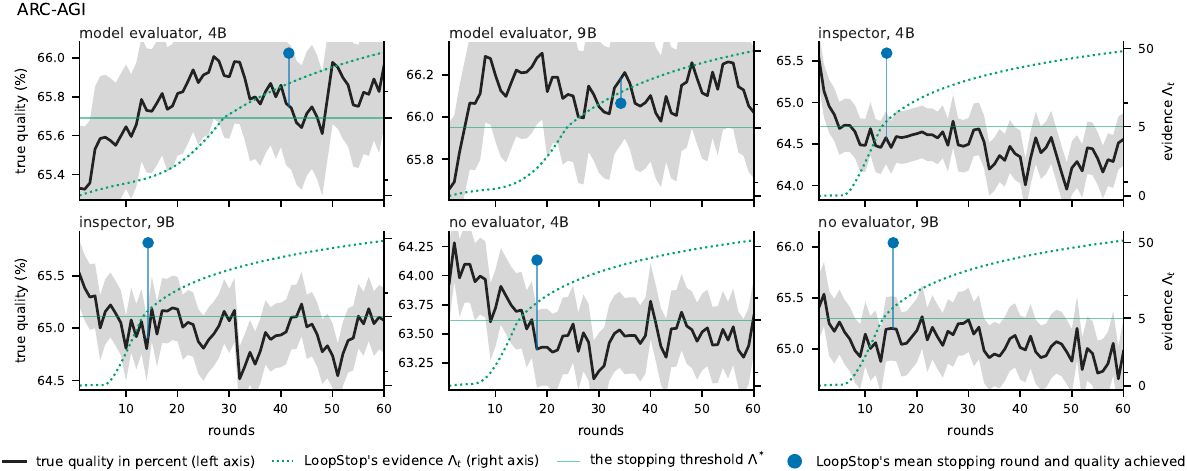}
\caption{Every ARC-AGI scenario by round, drawn as in Figure~\ref{fig:quality},
with the true quality on the left axis and \loopstop{}'s evidence $\Lambda_t$ on the right. Each curve is a mean over the loops with a band of one standard error. The figure also marks the threshold $\Lambda^*$ and \loopstop{}'s mean stopping round and quality achieved.}
\label{fig:cond-arc}
\end{figure}

\begin{figure}[H]
\centering
\includegraphics[width=\linewidth]{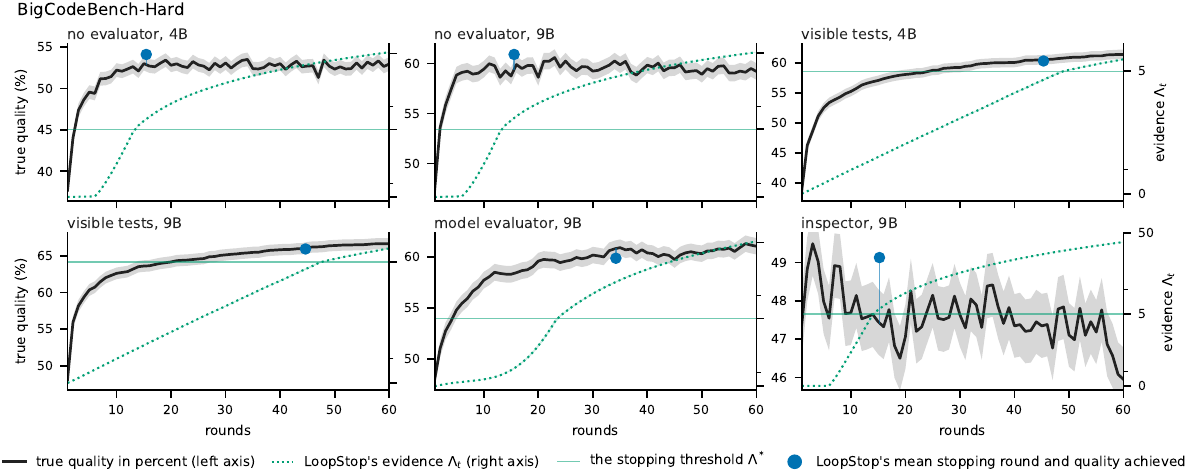}
\caption{Every scenario of BigCodeBench-Hard by round, drawn as in
Figure~\ref{fig:quality}, with the true quality on the left axis and \loopstop{}'s evidence $\Lambda_t$ on the right. Each curve is a mean over the loops with a band of one standard error. The figure also marks the threshold $\Lambda^*$ and \loopstop{}'s mean stopping round and quality achieved.}
\label{fig:cond-code}
\end{figure}

\begin{figure}[H]
\centering
\includegraphics[width=0.7\linewidth]{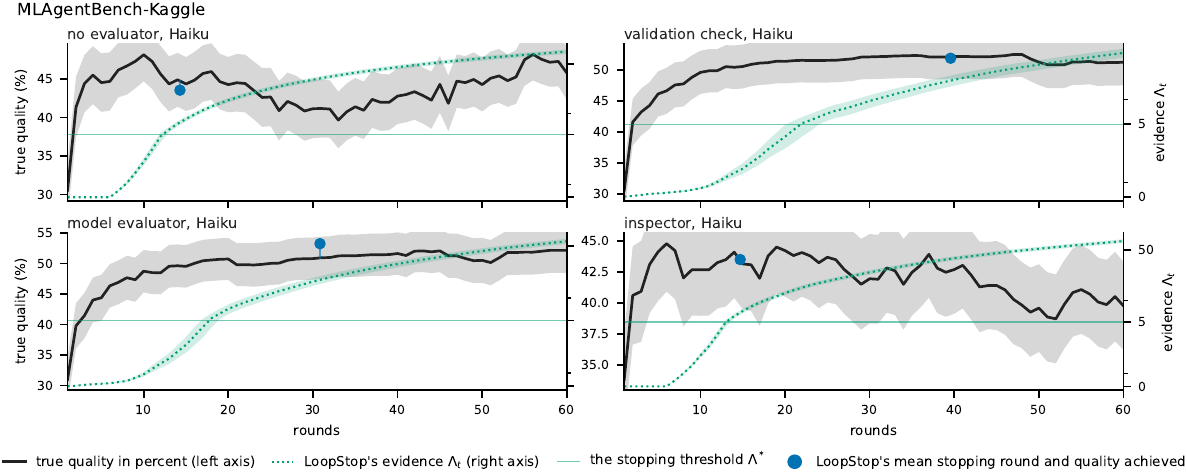}
\caption{Every MLAgentBench-Kaggle scenario by round, drawn as in Figure~\ref{fig:quality},
with the true quality on the left axis and \loopstop{}'s evidence $\Lambda_t$ on the right. Each curve is a mean over the loops with a band of one standard error. The figure also marks the threshold $\Lambda^*$ and \loopstop{}'s mean stopping round and quality achieved.}
\label{fig:cond-mlab}
\end{figure}

\begin{figure}[H]
\centering
\includegraphics[width=\linewidth]{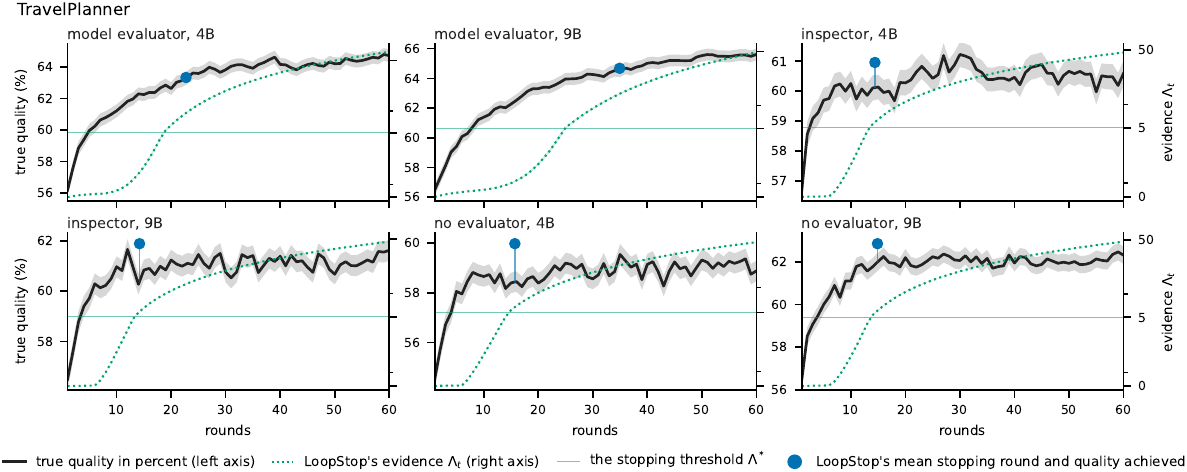}
\caption{Every TravelPlanner scenario by round, drawn as in Figure~\ref{fig:quality}, with the true quality on the left axis and \loopstop{}'s evidence $\Lambda_t$ on the right. Each curve is a mean over the loops with a band of one standard error. The figure also marks the threshold $\Lambda^*$ and \loopstop{}'s mean stopping round and quality achieved.}
\label{fig:cond-travel}
\end{figure}

\begin{figure}[H]
\centering
\includegraphics[width=\linewidth]{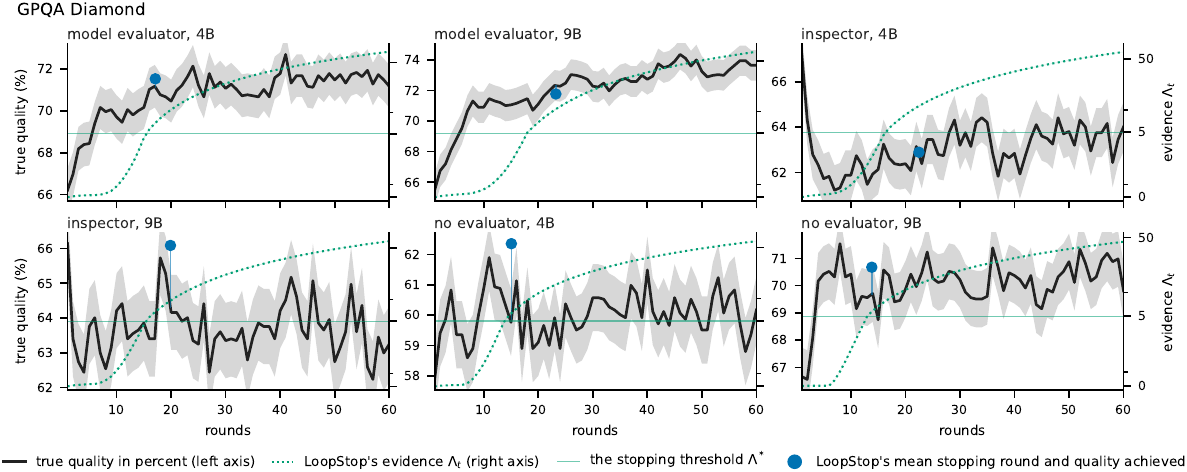}
\caption{Every GPQA Diamond scenario by round, drawn as in Figure~\ref{fig:quality}, with the true quality on the left axis and \loopstop{}'s evidence $\Lambda_t$ on the right. Each curve is a mean over the loops with a band of one standard error. The figure also marks the threshold $\Lambda^*$ and \loopstop{}'s mean stopping round and quality achieved.}
\label{fig:cond-gpqa}
\end{figure}

\begin{figure}[H]
\centering
\includegraphics[width=\linewidth]{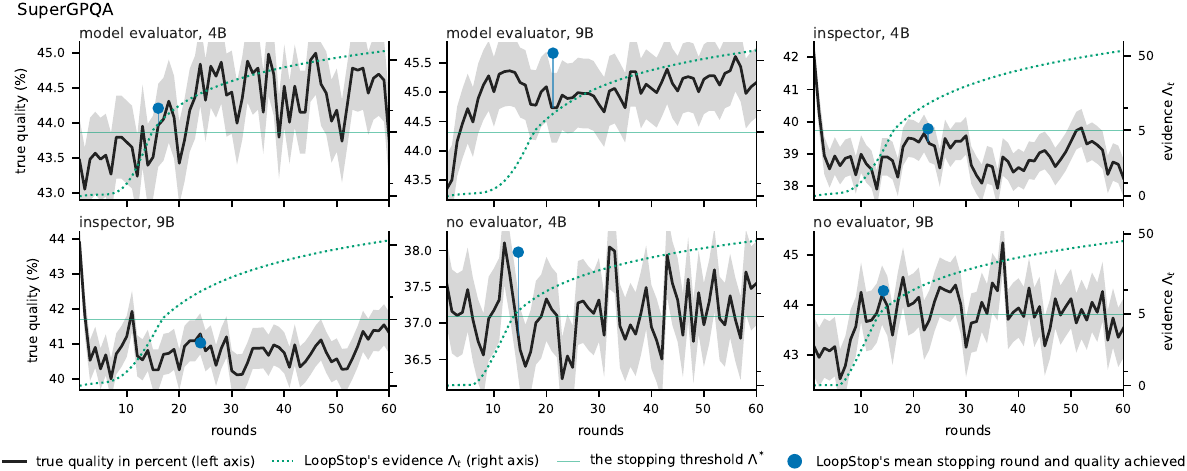}
\caption{Every SuperGPQA scenario by round, drawn as in Figure~\ref{fig:quality}, with the true quality on the left axis and \loopstop{}'s evidence $\Lambda_t$ on the right. Each curve is a mean over the loops with a band of one standard error. The figure also marks the threshold $\Lambda^*$ and \loopstop{}'s mean stopping round and quality achieved.}
\label{fig:cond-supergpqa}
\end{figure}

\begin{figure}[H]
\centering
\includegraphics[width=\linewidth]{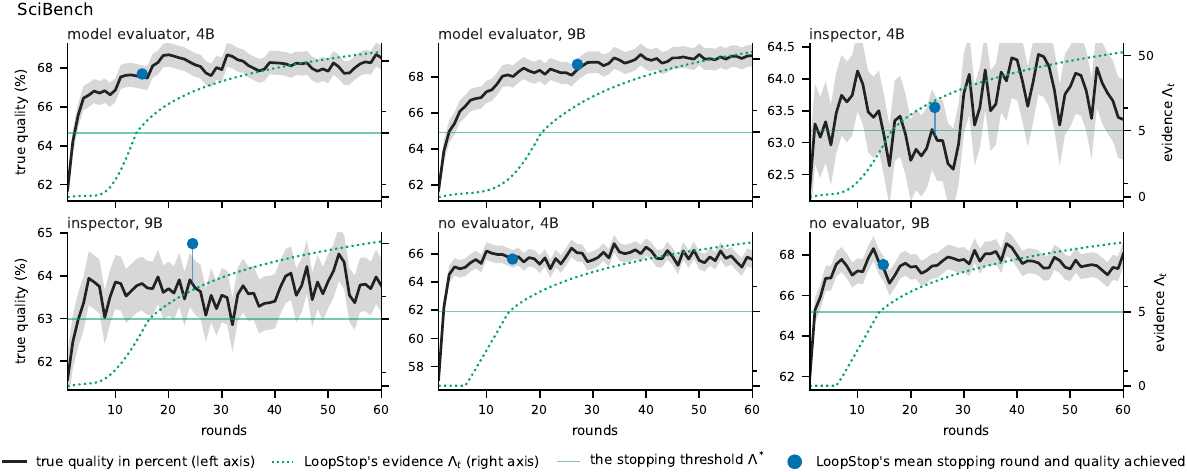}
\caption{Every SciBench scenario by round, drawn as in Figure~\ref{fig:quality}, with the true quality on the left axis and \loopstop{}'s evidence $\Lambda_t$ on the right. Each curve is a mean over the loops with a band of one standard error. The figure also marks the threshold $\Lambda^*$ and \loopstop{}'s mean stopping round and quality achieved.}
\label{fig:cond-scibench}
\end{figure}

\begin{figure}[H]
\centering
\includegraphics[width=\linewidth]{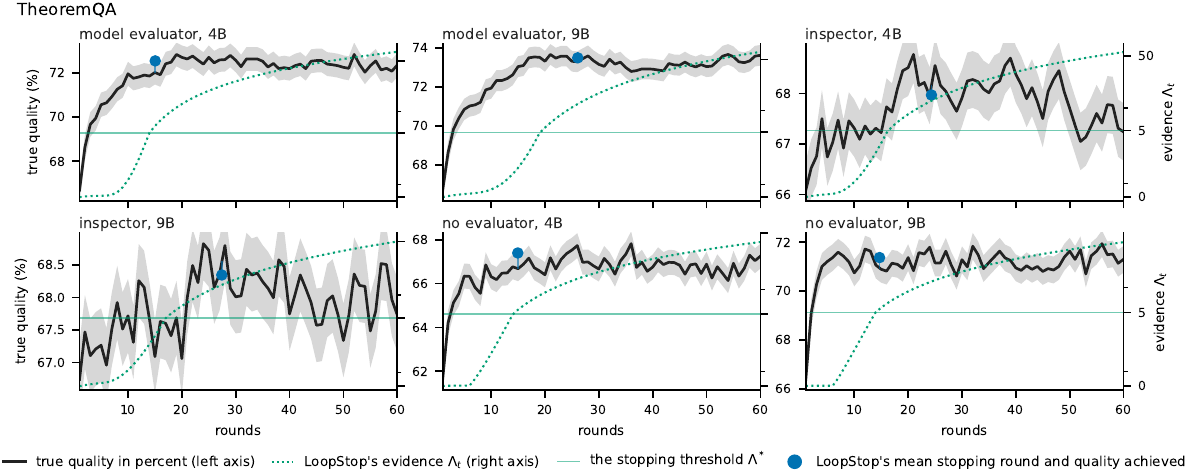}
\caption{Every TheoremQA scenario by round, drawn as in Figure~\ref{fig:quality}, with the true quality on the left axis and \loopstop{}'s evidence $\Lambda_t$ on the right. Each curve is a mean over the loops with a band of one standard error. The figure also marks the threshold $\Lambda^*$ and \loopstop{}'s mean stopping round and quality achieved.}
\label{fig:cond-theoremqa}
\end{figure}

The scenarios of a family differ enough that their average hides where each rule stops.
Figures~\ref{fig:cond-cartpole}, \ref{fig:cond-control}, \ref{fig:cond-ship}, \ref{fig:cond-twomass}, \ref{fig:cond-arc}, \ref{fig:cond-code}, \ref{fig:cond-mlab},
\ref{fig:cond-travel}, \ref{fig:cond-gpqa}, \ref{fig:cond-supergpqa}, \ref{fig:cond-scibench}{} and~\ref{fig:cond-theoremqa} therefore repeat Figure~\ref{fig:quality}
scenario by scenario. Each figure marks \loopstop{}'s stop and draws its evidence against the
threshold, which shows where the stop comes from.

\subsubsection{The Sources of the Evidence}
\label{app:evidence}

\begin{figure}[H]
\centering
\includegraphics[width=\linewidth]{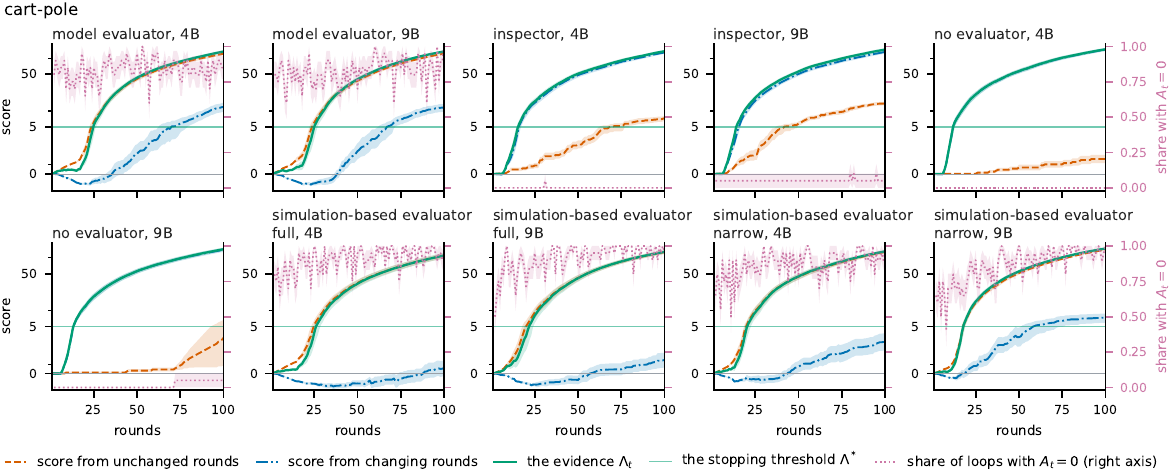}
\caption{The sources of the evidence on every cart-pole scenario, namely the realized contribution of unchanged rounds to $\Lambda_t$, that of changing rounds, and the evidence $\Lambda_t$ against the threshold $\Lambda^*$. Each curve is a mean over the loops with a band of one standard error, and the right axis gives the share of loops rejected at each round.}
\label{fig:evid-cartpole}
\end{figure}

\begin{figure}[H]
\centering
\includegraphics[width=\linewidth]{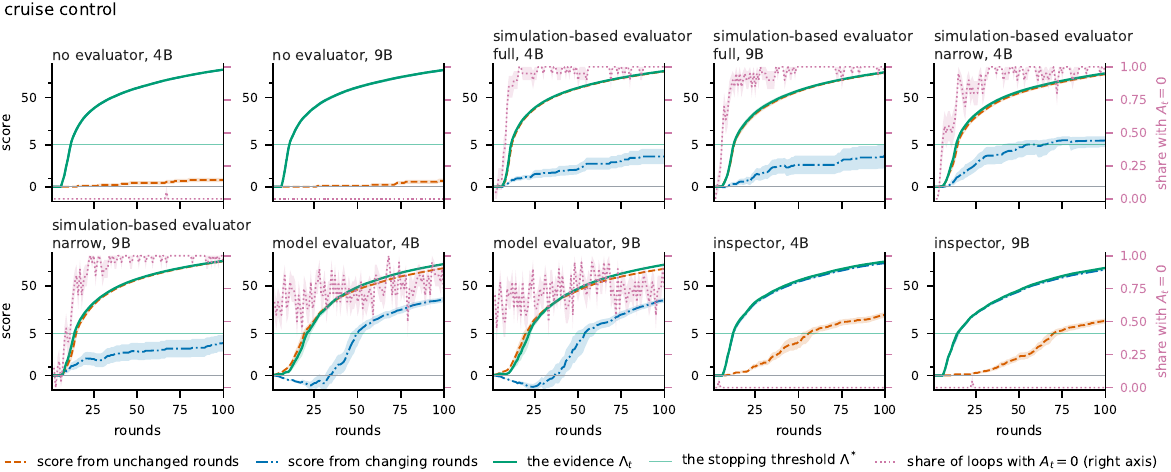}
\caption{The sources of the evidence on every cruise-control scenario, namely the realized contribution of unchanged rounds to $\Lambda_t$, that of changing rounds, and the evidence $\Lambda_t$ against the threshold $\Lambda^*$. Each curve is a mean over the loops with a band of one standard error, and the right axis gives the share of loops rejected at each round.}
\label{fig:evid-control}
\end{figure}

\begin{figure}[H]
\centering
\includegraphics[width=\linewidth]{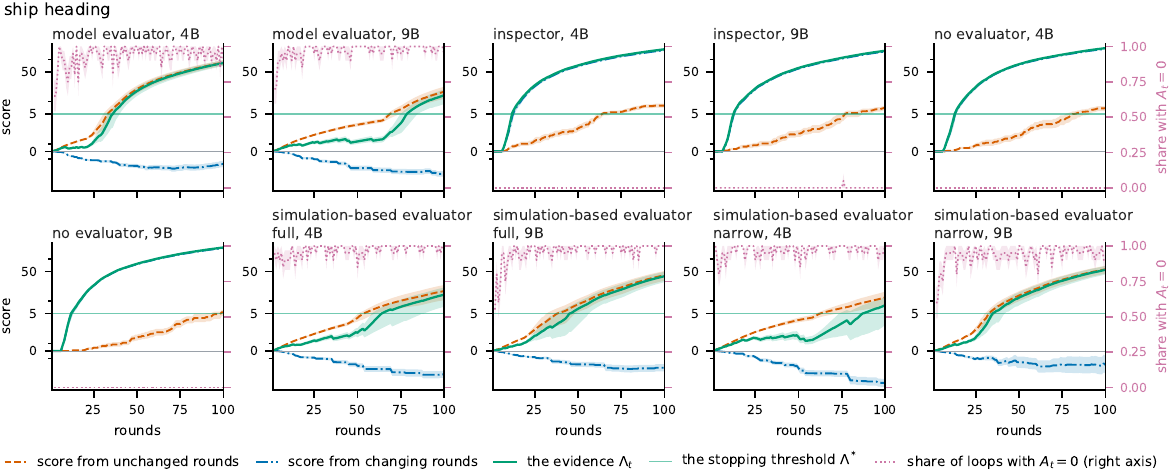}
\caption{The sources of the evidence on every ship-heading scenario, namely the realized contribution of unchanged rounds to $\Lambda_t$, that of changing rounds, and the evidence $\Lambda_t$ against the threshold $\Lambda^*$. Each curve is a mean over the loops with a band of one standard error, and the right axis gives the share of loops rejected at each round.}
\label{fig:evid-ship}
\end{figure}

\begin{figure}[H]
\centering
\includegraphics[width=\linewidth]{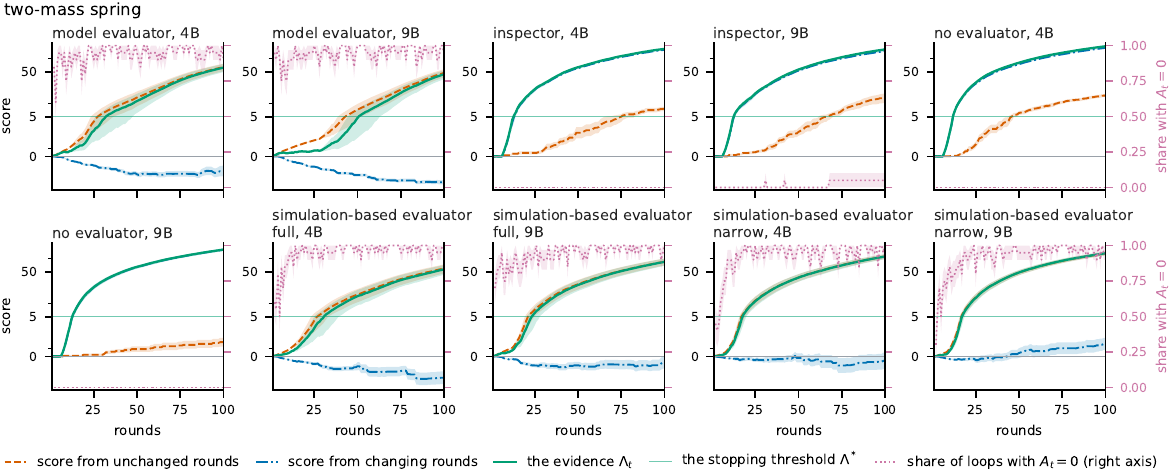}
\caption{The sources of the evidence on every two-mass spring scenario, namely the realized contribution of unchanged rounds to $\Lambda_t$, that of changing rounds, and the evidence $\Lambda_t$ against the threshold $\Lambda^*$. Each curve is a mean over the loops with a band of one standard error, and the right axis gives the share of loops rejected at each round.}
\label{fig:evid-twomass}
\end{figure}

\begin{figure}[H]
\centering
\includegraphics[width=\linewidth]{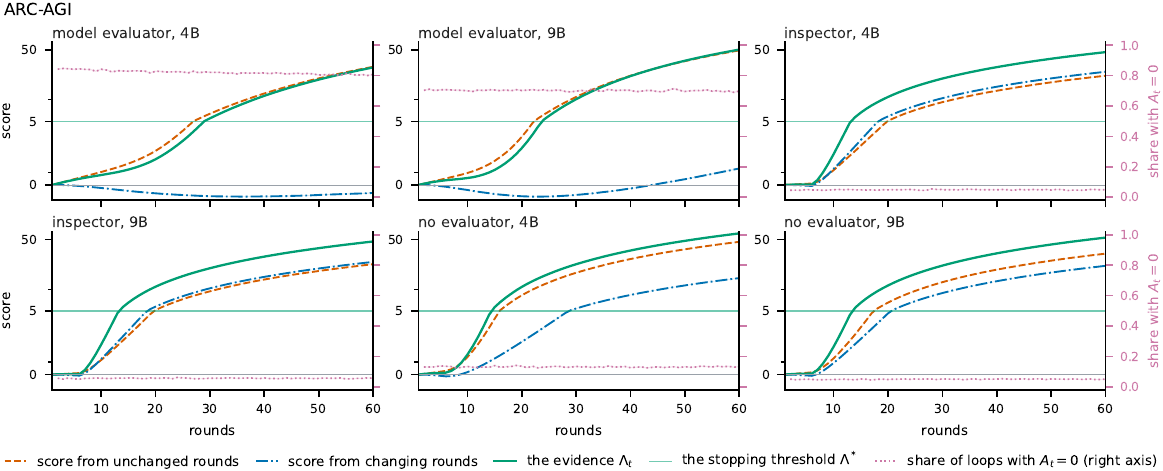}
\caption{The sources of the evidence on every ARC-AGI scenario, namely the realized contribution of unchanged rounds to $\Lambda_t$, that of changing rounds, and the evidence $\Lambda_t$ against the threshold $\Lambda^*$. Each curve is a mean over the loops with a band of one standard error, and the right axis gives the share of loops rejected at each round.}
\label{fig:evid-arc}
\end{figure}

\begin{figure}[H]
\centering
\includegraphics[width=\linewidth]{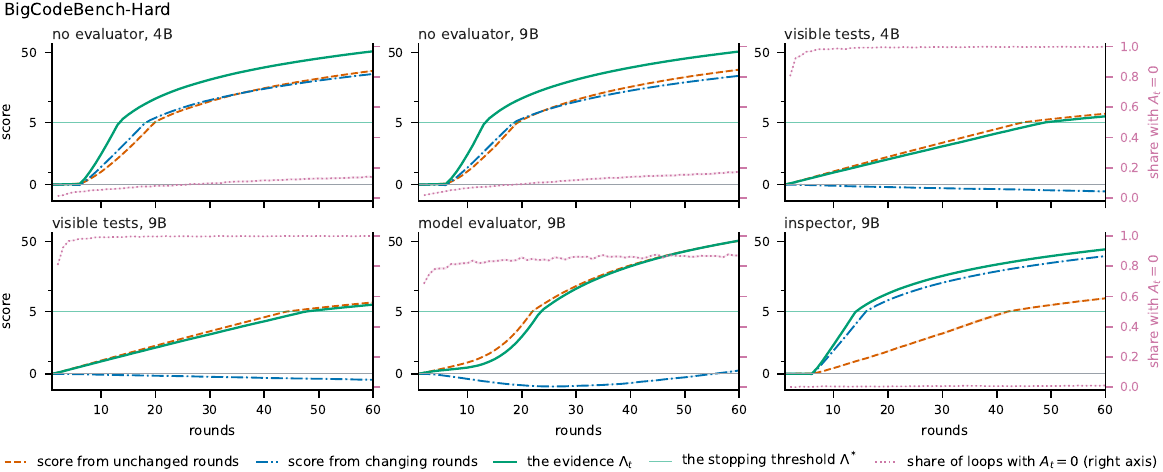}
\caption{The sources of the evidence on every scenario of BigCodeBench-Hard, namely the realized contribution of unchanged rounds to $\Lambda_t$, that of changing rounds, and the evidence $\Lambda_t$ against the threshold $\Lambda^*$. Each curve is a mean over the loops with a band of one standard error, and the right axis gives the share of loops rejected at each round.}
\label{fig:evid-code}
\end{figure}

\begin{figure}[H]
\centering
\includegraphics[width=0.7\linewidth]{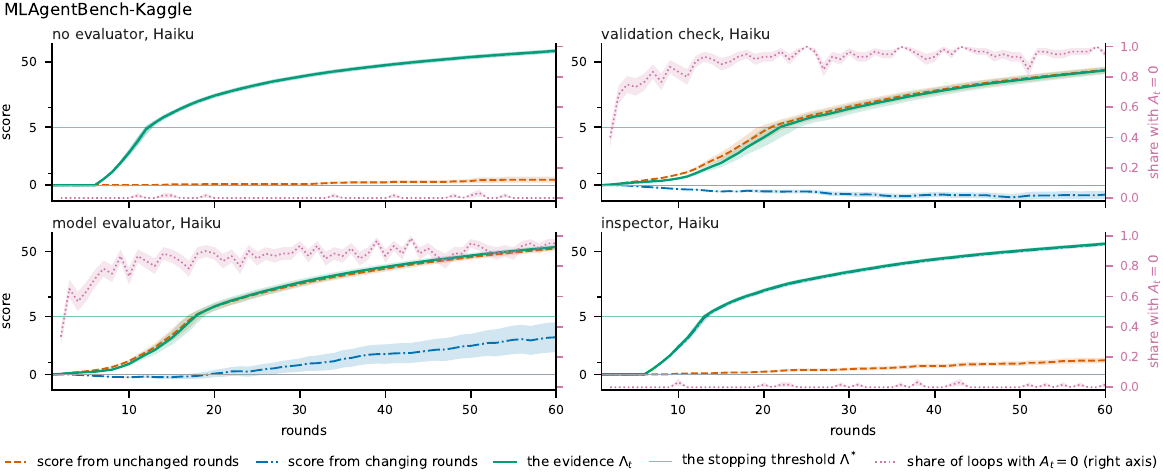}
\caption{The sources of the evidence on every MLAgentBench-Kaggle scenario, namely the realized contribution of unchanged rounds to $\Lambda_t$, that of changing rounds, and the evidence $\Lambda_t$ against the threshold $\Lambda^*$. Each curve is a mean over the loops with a band of one standard error, and the right axis gives the share of loops rejected at each round.}
\label{fig:evid-mlab}
\end{figure}

\begin{figure}[H]
\centering
\includegraphics[width=\linewidth]{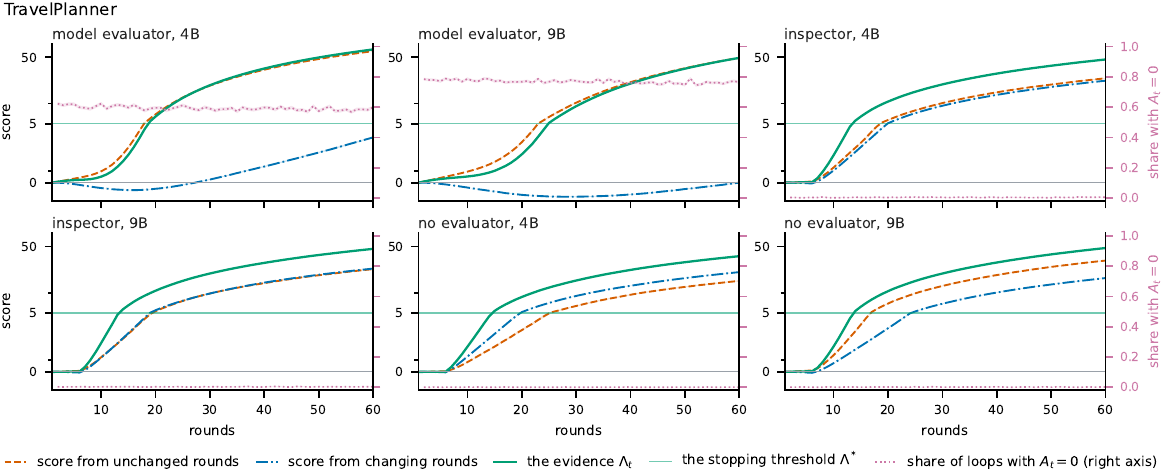}
\caption{The sources of the evidence on every TravelPlanner scenario, namely the realized contribution of unchanged rounds to $\Lambda_t$, that of changing rounds, and the evidence $\Lambda_t$ against the threshold $\Lambda^*$. Each curve is a mean over the loops with a band of one standard error, and the right axis gives the share of loops rejected at each round.}
\label{fig:evid-travel}
\end{figure}

\begin{figure}[H]
\centering
\includegraphics[width=\linewidth]{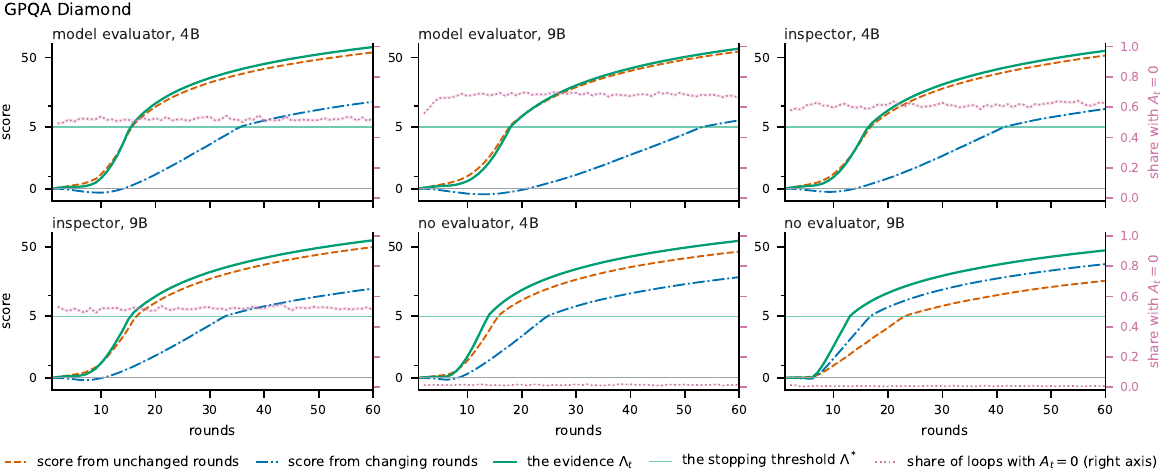}
\caption{The sources of the evidence on every GPQA Diamond scenario, namely the realized contribution of unchanged rounds to $\Lambda_t$, that of changing rounds, and the evidence $\Lambda_t$ against the threshold $\Lambda^*$. Each curve is a mean over the loops with a band of one standard error, and the right axis gives the share of loops rejected at each round.}
\label{fig:evid-gpqa}
\end{figure}

\begin{figure}[H]
\centering
\includegraphics[width=\linewidth]{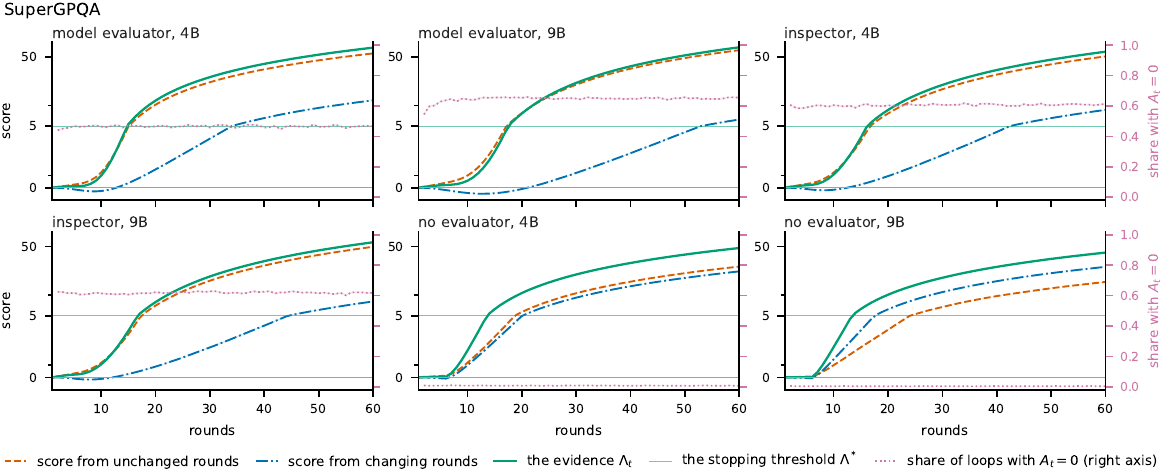}
\caption{The sources of the evidence on every SuperGPQA scenario, namely the realized contribution of unchanged rounds to $\Lambda_t$, that of changing rounds, and the evidence $\Lambda_t$ against the threshold $\Lambda^*$. Each curve is a mean over the loops with a band of one standard error, and the right axis gives the share of loops rejected at each round.}
\label{fig:evid-supergpqa}
\end{figure}

\begin{figure}[H]
\centering
\includegraphics[width=\linewidth]{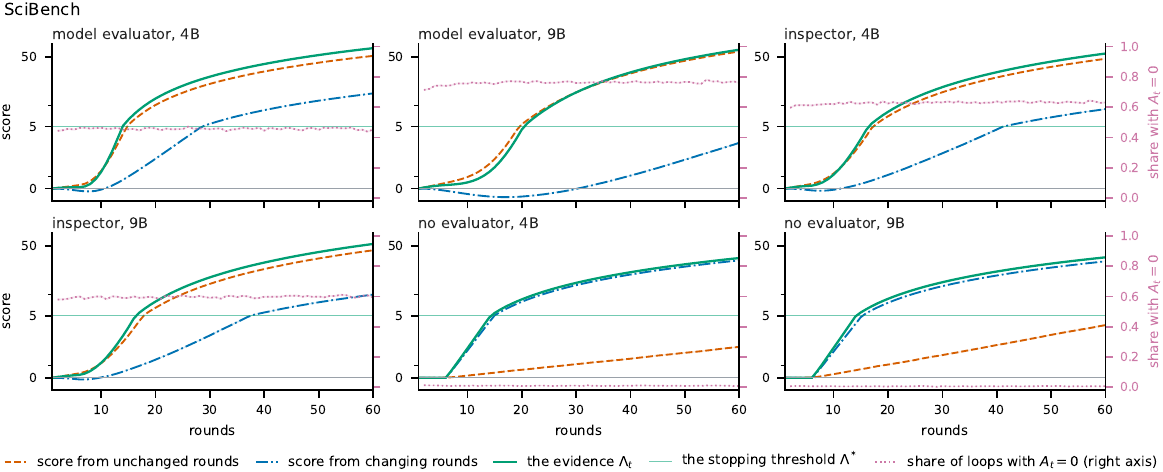}
\caption{The sources of the evidence on every SciBench scenario, namely the realized contribution of unchanged rounds to $\Lambda_t$, that of changing rounds, and the evidence $\Lambda_t$ against the threshold $\Lambda^*$. Each curve is a mean over the loops with a band of one standard error, and the right axis gives the share of loops rejected at each round.}
\label{fig:evid-scibench}
\end{figure}

\begin{figure}[H]
\centering
\includegraphics[width=\linewidth]{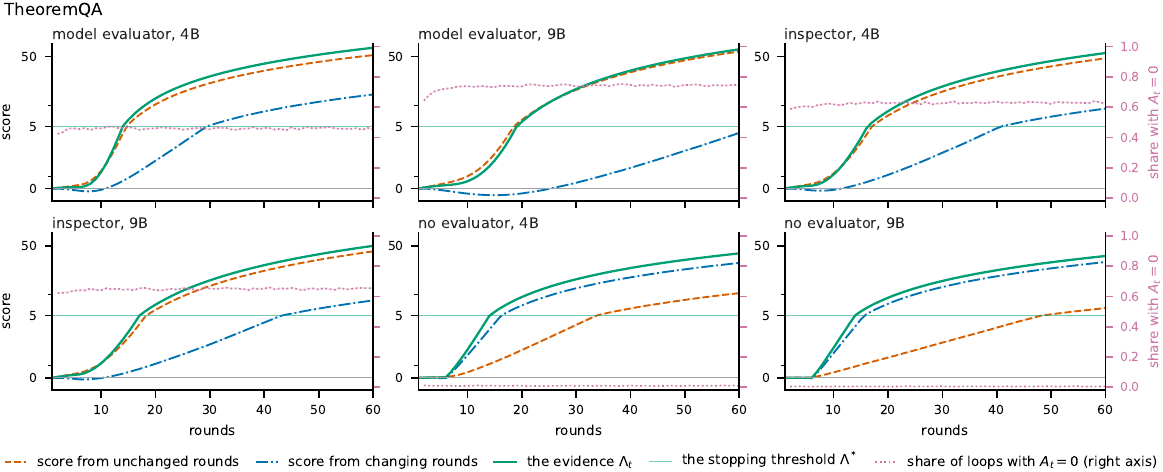}
\caption{The sources of the evidence on every TheoremQA scenario, namely the realized contribution of unchanged rounds to $\Lambda_t$, that of changing rounds, and the evidence $\Lambda_t$ against the threshold $\Lambda^*$. Each curve is a mean over the loops with a band of one standard error, and the right axis gives the share of loops rejected at each round.}
\label{fig:evid-theoremqa}
\end{figure}

The evidence of Algorithm~\ref{alg:stop} has two sources. After the warm-up, a round that changed nothing
scores $\kappa - \min\{\bar y, \kappa\}$, which is zero while $\bar y \ge \kappa$
and approaches $\kappa - 1$ as $\bar y$ decreases to $1$. Before the warm-up, such a round adds the pace $1/(2\max\{G_k, D\})$. A round after the warm-up that
changed the artifact scores $\kappa_k - y_k$, which is negative if $y_k > \kappa_k$
and positive if $y_k < \kappa_k$.
Figures~\ref{fig:evid-cartpole}, \ref{fig:evid-control}, \ref{fig:evid-ship}, \ref{fig:evid-twomass}, \ref{fig:evid-arc}, \ref{fig:evid-code}, \ref{fig:evid-mlab},
\ref{fig:evid-travel}, \ref{fig:evid-gpqa}, \ref{fig:evid-supergpqa}, \ref{fig:evid-scibench}{} and~\ref{fig:evid-theoremqa} show these two sources for
every scenario. For each kind of round, a figure accumulates the realized contribution, which is the change of $\Lambda_t$ that each round causes, including the resets and the floor at zero. The curves extend past the stop as if the loop had run on. The figures draw the
evidence $\Lambda_t$, which is the sum of the two realized contributions, next to these contributions. The axes are
linear up to the threshold and logarithmic beyond it. The figures also draw the share of loops
with $A_t = 0$ at each round.

We observe that under an evaluator that rejects most
proposals, the unchanged rounds supply most of the evidence. If every proposal is applied, the split depends on how frequently an applied proposal
leaves the sketch unchanged. This case arises if the generator returns the artifact that the loop already holds. On the no-evaluator and inspector scenarios of the controller families and of MLAgentBench-Kaggle,
an applied proposal rarely leaves the sketch unchanged, and the changing rounds supply most of the evidence. In contrast, the generator frequently returns the artifact unchanged on the no-evaluator scenarios of ARC-AGI, BigCodeBench-Hard, and TravelPlanner,
and also of GPQA Diamond and SuperGPQA. The unchanged rounds then supply a large part of the evidence, and they supply most of it on the 4B no-evaluator scenarios of ARC-AGI and GPQA Diamond.
On the visible-tests scenarios of
BigCodeBench-Hard the changes contribute little beyond the resets of the sum before the warm-up, since the warm-up of $\mem$ changes
rarely completes. The unchanged rounds contribute at the pace of each loop's own gaps, so
the loops whose first change came within the first few rounds are stopped near round
40.

\end{document}